\pdfoutput=1
\documentclass[11pt]{article}
\usepackage{smile}
\usepackage{subcaption}
\usepackage{pdflscape}   
\usepackage{pifont}
\usepackage{xcolor}
\usepackage{tikz}
\usepackage{booktabs}
\usepackage{longtable}
\usetikzlibrary{arrows.meta, positioning, calc, shapes.geometric}
\definecolor{morandiGreen}{RGB}{140,160,140}
\definecolor{morandiPink}{RGB}{244,186,180}  
\definecolor{morandiBlue}{RGB}{190,210,250}  
\definecolor{morandiOrange}{RGB}{200,160,120}
\definecolor{morandiPurple}{RGB}{150,140,160}
\definecolor{morandiGray}{RGB}{160,160,160}
\usepackage[margin=1in]{geometry}
\usepackage[most]{tcolorbox}

\newcommand{\bbP}{\mathbb{P}}
\newcommand{\bbR}{\mathbb{R}}
\newcommand{\bbE}{\mathbb{E}}
\newcommand{\bbN}{\mathbb{N}}
\newcommand{\wh}{\widehat}
\newcommand{\wt}{\widetilde}
\newcommand{\ol}{\overline}
\title{Uncovering Incentives in Large Populations:\\ Statistical Foundations of Inverse Mean-Field Games}
\author{Junyi Liao$^1$, Ethan X. Fang $^2$, Zhuoran Yang $^3$, Vahid Tarokh$^1$
\\ 
$^1$\small\it Department of Electrical and Computer Engineering, Duke University\\
$^2$\small\it Department of Biostatistics and Bioinformatics, Duke University\\
$^3$\small\it Department of Statistics and Data Science, Yale University\\
\small\sf \{junyi.liao, ethan.fang, vahid.tarokh\}@duke.edu,\ \ zhuoran.yang@yale.edu
}

\date{}
\begin{document}
\maketitle

\begin{abstract}
We study offline inverse reinforcement learning (IRL) in entropy-regularized mean-field games (MFGs), where the objective is to recover unknown reward functions from equilibrium demonstrations. For stationary and non-stationary MFGs with linearly parameterized rewards, we establish an exact linear characterization of the identified reward set and derive rank conditions for unique identification. Building on this characterization, we develop a unified estimation framework that accommodates both point and partial identification with unknown transition dynamics. We then establish non-asymptotic error bounds for point estimation and construct confidence sets with simultaneous coverage and Hausdorff convergence guarantees under partial identification. Under suitable regularity conditions, our estimators achieve $\widetilde{\mathcal O}(N^{-1/2})$ convergence rates in the sample size $N$, with complementary minimax lower bounds establishing the optimality of the sample-size exponent. Numerical experiments further support our theoretical findings and demonstrate the effectiveness of the proposed framework. Together, these results provide a statistical foundation for reward inference from equilibrium behavior in large-population games.
\end{abstract}

\section{Introduction}

Mean-field games (MFGs) \citep{huang2006large,lasry2007mean} provide a mathematical framework for modeling strategic interactions among large populations of agents, with applications in diverse domains such as financial markets \citep{cardaliaguet2018mean,gomes2021mean}, traffic networks \citep{cabannes2021solving,huang2021dynamic}, epidemic control \citep{elie2020contact,doncel2022mean}, and collective human behavior \citep{yang2018learning,achdou2018mean}. In the infinite-population limit, the influence of any individual agent on the population becomes negligible, and interactions among agents are captured through an aggregate population distribution. This mean-field approximation substantially reduces the complexity of analyzing large-scale multi-agent systems while providing an approximation to equilibria in large finite-agent games \citep{adlakha2015equilibria,saldi2018markov}. A central solution concept for MFGs is the mean-field equilibrium (MFE), which is characterized by individual optimality and population consistency: each agent acts optimally in response to the population trend, while the collective behavior induced by individual decisions reproduces that distribution \citep{huang2006large}.

Classical MFG theory and the literature on equilibrium learning typically seek to characterize or compute equilibria given the underlying objectives of individual agents \citep{achdou2010mean,cardaliaguet2017learning, guo2023general,anahtarci2023learning,cui2021approximately}. In many practical applications, however, these objectives are unknown or difficult to specify explicitly, whereas observations of individual and collective behavior may be available. This motivates the study of inverse reinforcement learning (IRL) in MFGs, which aims to infer the underlying reward functions from observed equilibrium behavior \citep{yang2018learning,anahtarci2025maximum}. Recovering these rewards is helpful not only for understanding the incentives that govern individual decisions, but also for predicting collective behavior under changing environments and informing the design of interventions. For example, understanding the preferences of drivers in a traffic network may facilitate congestion management \citep{zhao2023deep,mo2024game}, while recovering individual preferences in an epidemic model may inform the design of public health policies \citep{elie2020contact,doncel2022mean}. When further interaction with the environment is costly or infeasible, reward inference naturally reduces to an offline learning problem based on a fixed dataset of demonstrations \citep{lazzati2024offline}.

Despite recent advances in IRL for MFGs \citep{yang2018learning,chen2022individual,chen2023adversarial,anahtarci2025kernel,anahtarci2025maximum}, several fundamental challenges remain. First, reward identification is inherently ill-posed: distinct reward functions may induce the same mean-field equilibrium, even when the equilibrium is perfectly observed \citep{cao2021identifiability,skalse2023invariance, anahtarci2025maximum,lambrecht2026inverse}. Second, in the offline setting, the equilibrium policy, population distribution, and transition dynamics may all be unknown and must be estimated from finite observations \citep{herman2016inverse,lazzati2024offline}. Unlike single-agent IRL, the dependence of rewards and transition dynamics on the population distribution introduces additional sources of uncertainty \citep{ramponi2023imitation}. Third, in MFGs with non-stationary dynamics, estimation errors may accumulate across time through the backward Bellman recursion, making reward recovery particularly challenging over long planning horizons \citep{metelli2023towards}. While existing approaches to inverse MFGs have largely focused on problem formulation and algorithmic convergence \citep{anahtarci2025kernel,anahtarci2025maximum}, a unified framework of reward identification, statistical inference under partial identification, and the fundamental statistical limits of offline inverse learning in MFGs remains underdeveloped.

In this work, we develop a unified framework for offline IRL in entropy-regularized MFGs with linearly parameterized rewards, covering both infinite-horizon stationary and finite-horizon non-stationary settings. Complementary to existing approaches that primarily focus on the formulation and computational solution of inverse learning problems, we approach inverse MFGs from the perspective of statistical identification and inference. Our analysis is guided by the following fundamental questions: \emph{What can be identified about the underlying reward function from an observed mean-field equilibrium, how accurately can the reward parameter or its identified set be estimated from finite offline demonstrations, what are the fundamental statistical limits of inverse learning, and how do they depend on the sample size and planning horizon?}

Our key idea is to linearize the entropy-regularized Bellman equations and eliminate the nuisance value functions through orthogonal projection. The resulting linear characterization of reward identifiability naturally leads to a two-stage estimation framework based on convex optimization, decoupling the statistical analysis of equilibrium estimation from the perturbation analysis of reward recovery. Our main contributions are summarized as follows.

\begin{itemize}[itemsep=-2pt,topsep=1pt,leftmargin=5mm]
\item \textbf{Reward identification.} We give an exact linear characterization of the identified reward set and derive rank conditions for unique identification in both stationary and non-stationary MFGs.
\item \textbf{Statistical estimation and inference.} We develop computationally tractable estimators with finite-sample error bounds under point identification, and confidence sets with coverage and Hausdorff convergence guarantees under partial identification.
\item \textbf{Minimax statistical complexity.} We establish minimax lower bounds for both point and identified-set estimation, demonstrating the optimality of our estimators in the sample-size exponent and revealing the distinct horizon dependence in discounted and undiscounted MFGs.
\item \textbf{Numerical experiments.} We conduct numerical experiments to verify our theoretical findings and demonstrate the effectiveness of our framework under both point and partial identification.
\end{itemize}

\subsection{Related Works}
{\noindent\bf Inverse reinforcement learning and reward identifiability.} Inverse reinforcement learning (IRL) aims to recover the underlying reward function from observed expert behavior \citep{ng2000algorithms,arora2021survey}, providing a means of understanding the objectives that govern decision-making. A prominent framework is maximum (causal) entropy IRL \citep{ziebart2008maximum,ziebart2010modeling,wulfmeier2015maximum, snoswell2020revisiting}, with subsequent developments addressing reward generalization and simultaneous estimation of rewards and dynamics \citep{fu2018learning,herman2016inverse}. A fundamental challenge in IRL is reward non-identifiability, as distinct reward functions may induce the same optimal policy \citep{ng1999policy}. 

Recent works have systematically studied reward identifiability under entropy regularization. \citet{cao2021identifiability} characterize the class of reward functions compatible with a given policy, while \citet{kim2021reward} establish necessary and sufficient conditions for reward identification in deterministic MDPs. \citet{rolland2022identifiability} derive rank-based identifiability conditions for linearly parameterized rewards, and \citet{shehab2024learning,shehab2025efficient} further study reward identification in finite-horizon settings. Related works extend the identifiability analysis to constrained MDPs, more general regularizers, and broader notions of reward invariance and partial identifiability \citep{schlaginhaufen2023identifiability,skalse2023invariance,skalse2026partial}. Beyond single-agent settings, reward learning has also been studied in inverse game theory \citep{vorobeychik2007learning,celikok2024inverse, liao2025decoding,wu2022inverse} and inverse equilibrium problems \citep{waugh2013computational}.

\vspace{0.3cm}
{\noindent\bf Learning and inverse learning in mean-field games.} Mean-field games (MFGs), pioneered by \cite{huang2006large,lasry2007mean}, provide a tractable framework for modeling strategic interactions among large populations of agents. A growing body of literature has investigated the computation and learning of mean-field equilibria through reinforcement learning, fictitious play, and fixed-point methods \citep{guo2023general,cardaliaguet2017learning,perrin2020fictitious,xie2021learning, lauriere2022scalable,lauriere2024learning,anahtarci2023learning}. In particular, regularization has been introduced to facilitate equilibrium computation and improve convergence properties of algorithms \citep{cui2021approximately,guan2022shaping,anahtarci2023q}. 

The inverse problem of recovering unknown objectives in MFGs has also received increasing attention, including PDE-based inverse problems \citep{ding2022mean,liu2023inverse,zhang2025learning}, IRL from expert demonstrations \citep{yang2018learning,chen2022individual,chen2023adversarial,chen2024meta}, and imitation learning with population-dependent dynamics \citep{ramponi2023imitation,lambrecht2026population}. More recently, \citet{anahtarci2025maximum} formulate maximum entropy IRL in MFGs as a convex optimization problem over occupation measures. \citet{anahtarci2025kernel} further extend this framework to kernel-based reward models and finite-horizon settings, while \citet{alkir2026maximum} investigate the average-reward setting. Recent studies have also explored parameter identifiability in MFGs with common noise and linear-quadratic MFGs \citep{lambrecht2026bayesian,lambrecht2026inverse}. 

\vspace{0.3cm}
{\noindent\bf Statistical inference under partial identification.} To address reward ambiguity, recent studies have formulated IRL as the estimation of feasible reward sets or, more generally, reward compatibility \citep{metelli2021provably,metelli2023towards,lazzati2026reward}. Statistical guarantees for reward estimation have been investigated under various observation models and in both single-agent and multi-agent settings \citep{komanduru2019correctness,komanduru2021lower,lazzati2024offline, freihaut2025feasible,liao2025decoding,belomestny2026statistical}. Our work is also closely related to the econometric literature on partial identification, particularly the estimation of identified sets and the construction of confidence regions \citep{chernozhukov2007estimation,beresteanu2008asymptotic, romano2010inference,bontemps2017set,molinari2020microeconometrics}. We extend these lines of research by establishing finite-sample guarantees for point and identified-set estimation in MFGs, along with complementary minimax lower bounds.

\subsection{Organization of the Paper}

The remainder of the paper is organized as follows. In \S\ref{sec:preliminaries}, we introduce mean-field games and their entropy-regularized equilibria. In \S\ref{sec:stat-inverse-mfg}, we develop the inverse learning framework for stationary MFGs, covering reward identification, estimation, finite-sample guarantees, and minimax lower bounds. In \S\ref{sec:nonstat-inverse-mfg}, we extends the framework to finite-horizon non-stationary MFGs and investigates the horizon dependence of statistical complexity. In \S\ref{sec:numerical-experiments}, we present numerical experiments in both settings. In \S\ref{sec:conclusion}, we conclude the paper and discusses future research directions. 

\vspace{-0.2cm}
\paragraph{Notation.} For any positive integer $n$, let $[n]=\{1,\ldots,n\}$. For a set $\mathcal X$, let $|\mathcal X|$ denote its cardinality and $\mathcal P(\mathcal X)$ denote the space of probability measures on $\mathcal X$. For nonempty subsets $A,B$ of a metric space $(\mathcal X,d)$, the \emph{Hausdorff distance} is defined as
\[
d_{\mathrm H}(A,B)= \max\left\{\sup_{x\in A}\operatorname{dist}(x,B),\sup_{y\in B}\operatorname{dist}(y,A)\right\},
\]
where $\operatorname{dist}(x,A)=\inf_{y\in A}d(x,y)$. Additional mathematical notations are collected in Appendix~\ref{app:notation}.

\section{Mean-Field Games}
\label{sec:preliminaries}

We begin by introducing discrete-time, infinite-horizon discounted MFGs with finite state and action spaces \citep{gomes2010discrete,saldi2018markov,anahtarci2023learning}. In an MFG, interactions among agents are captured through the population distribution, which may influence both individual rewards and transition dynamics.

\begin{definition}[Mean-field game]
\label{def:mfg}
A discrete-time, infinite-horizon discounted mean-field game is specified by a tuple $\mathcal G=(\mathcal S,\mathcal A,P,r,\gamma)$, where $\mathcal S$ and $\mathcal A$ are finite state and action spaces, respectively, $P:\mathcal S\times\mathcal A\times\mathcal P(\mathcal S)\to\mathcal P(\mathcal S)$ is the transition kernel, $r:\mathcal S\times\mathcal A\times \mathcal P(\mathcal S)\to\mathbb R$ is the one-step reward function, and $\gamma\in(0,1)$ is the discount factor.

At time $t\in\mathbb{N}_{\geq 0}$, let $m_t\in\mathcal P(\mathcal S)$ denote the population distribution, where $m_t(s)$ is the proportion of agents occupying state $s$. The population evolution and individual optimization problems are described as follows.

\begin{itemize}[itemsep=-2mm, topsep=1pt, leftmargin=6mm]
\item[(i)] (Population flow). Given an initial population distribution $m_0\in\mathcal P(\mathcal S)$ and a common sequence of Markov policies $\boldsymbol\pi=\{\pi_t\}_{t\geq0}$, where $\pi_t(\cdot|s)\in\mathcal P(\mathcal A)$ is the action distribution of agents at time $t$ given state $s$, the induced population flow $\boldsymbol m^{\boldsymbol\pi}=\{m_t^{\boldsymbol\pi}\}_{t\geq0}$ evolves according to the \emph{McKean-Vlasov (MKV) equation}:
\begin{equation*}
m_{t+1}^{\boldsymbol\pi}(s') =\sum_{s\in\mathcal S}m_t^{\boldsymbol\pi}(s)\sum_{a\in\mathcal A}\pi_t(a|s)P(s'|s,a,m_t^{\boldsymbol\pi}).
\label{eq:mfg-forward}
\end{equation*}
\item[(ii)] (Individual optimization). Since the influence of an individual agent on the population is negligible, a representative agent treats the population flow $\boldsymbol m=\{m_t\}_{t\geq0}$ as exogenous and seeks a policy $\wt{\boldsymbol\pi}=\{\wt\pi_t\}_{t\geq0}$ maximizing the expected discounted return
\begin{equation*}
J(\wt{\boldsymbol\pi};\boldsymbol m)=\mathbb E^{\wt{\boldsymbol\pi}}_{\boldsymbol m}\left[\sum_{t=0}^{\infty}\gamma^t r(s_t,a_t,m_t)\right],
\label{eq:mfg-objective}
\end{equation*}
where $s_0\sim m_0$, and the individual dynamics satisfy $a_t\sim\wt\pi_t(\cdot|s_t)$, $s_{t+1}\sim P(\cdot|s_t,a_t,m_t)$.
\end{itemize}
\end{definition}

\paragraph{Stationary mean-field equilibria.} In this work, we primarily focus on stationary equilibria, for which both the population distribution and policy are time-independent, i.e., $m_t=m$ and $\pi_t=\pi$ for all $t\geq0$. Let $\Pi$ denote the set of stationary Markov policies. For a fixed population distribution $m\in\mathcal P(\mathcal S)$, the representative agent faces a stationary Markov decision process (MDP) with reward $r(\cdot,\cdot,m)$ and transition kernel $P(\cdot|\cdot,\cdot,m)$. The value function under policy $\pi\in\Pi$ is given by
\begin{equation*}
V^{m,\pi}(s)=\mathbb E_m^\pi\left[\sum_{t=0}^{\infty}\gamma^t r(s_t,a_t,m)\,\middle|\,s_0=s\right].
\label{eq:mfg-value}
\end{equation*}
Define the \emph{best-response correspondence} $\Psi:\mathcal P(\mathcal S)\to 2^\Pi$ by
\begin{equation}
\Psi(m)=\left\{\pi\in\Pi:V^{m,\pi}(s)=\sup_{\widetilde\pi\in\Pi}V^{m,\widetilde\pi}(s),\ \forall s\in\mathcal S\right\}.
\label{eq:mfg-best-response}
\end{equation}
For stationary policies in $\Pi$, define the \emph{invariant-distribution correspondence} $\Lambda:\Pi\to 2^{\mathcal P(\mathcal S)}$ by collecting the invariant population distributions under the policy-induced population dynamics:
\begin{equation*}
\Lambda(\pi) =\bigg\{m\in\mathcal P(\mathcal S):\, m(s')=\sum_{s\in\mathcal S}m(s)\sum_{a\in\mathcal A}\pi(a|s) P(s'|s,a,m),\quad \forall s'\in\mathcal S \bigg\}.
\label{eq:mfg-consistency}
\end{equation*}
A stationary mean-field equilibrium is characterized by individual optimality and population consistency \citep{saldi2018markov,anahtarci2023learning}.

\begin{definition}[Stationary mean-field Nash equilibrium]
\label{def:mfg-equilibrium}
A pair $(\pi^\star,m^\star)\in\Pi\times\mathcal P(\mathcal S)$ is called a \textit{stationary mean-field Nash equilibrium} if it satisfies $\pi^\star\in\Psi(m^\star)$ and $m^\star\in\Lambda(\pi^\star)$.
\end{definition}

The first condition requires every agent to respond optimally to the population distribution, while the second ensures that the population distribution is invariant under the induced dynamics.

\subsection{Entropy-Regularized Mean-Field Games}
\label{sec:entropy-mfg}
Entropy regularization provides a natural way to model stochastic decision-making and can facilitate equilibrium computation in MFGs \citep{cui2021approximately,anahtarci2023q,guan2022shaping}. It is also closely connected to the maximum causal entropy framework in IRL \citep{ziebart2010modeling,chen2023adversarial,anahtarci2025maximum}, providing a probabilistic model of expert behavior. Following these works, we introduce entropy regularization into the representative agent's optimization problem.  For a probability distribution $p\in\mathcal P(\mathcal A)$, define its \textit{Shannon entropy} as $\mathcal H(p):=-\sum_{a\in\mathcal A}p(a)\log p(a)$, with the convention $0\log 0=0$. For a fixed population distribution $m\in\mathcal P(\mathcal S)$, the entropy-regularized value function under a stationary policy $\pi\in\Pi$ is
\begin{equation*}
V_\eta^{m,\pi}(s)=\mathbb E^\pi_m\bigg[\sum_{t=0}^{\infty}\gamma^t\big(r(s_t,a_t,m)+\eta\mathcal H(\pi(\cdot|s_t))\big)\,\bigg|\,s_0=s\bigg],
\label{eq:regularized-objective}
\end{equation*}
where $\eta>0$ is the entropy-regularization parameter. Equivalently, by the law of total expectation,
\begin{equation*}
V_\eta^{m,\pi}(s)=\mathbb E^\pi_m\bigg[\sum_{t=0}^{\infty}\gamma^t\big(r(s_t,a_t,m)-\eta\log\pi(a_t|s_t)\big)\,\bigg|\,s_0=s\bigg].
\label{eq:regularized-objective2}
\end{equation*}
For a fixed mean field $m\in\mathcal P(\mathcal S)$, define the \textit{optimal entropy-regularized value function} by
\[
V^m_\eta(s)=\sup_{\pi\in\Pi}V_\eta^{m,\pi}(s).
\]
By the optimality theory of entropy-regularized MDPs \citep{geist2019theory}, the optimal value functions satisfy the \emph{soft Bellman equations}
\begin{equation}
\begin{aligned}
Q^m_\eta(s,a)&=r(s,a,m)+\gamma\sum_{s'\in\mathcal S}P(s'|s,a,m)V^m_\eta(s'),\\
V^m_\eta(s)&=\eta\log\sum_{a\in\mathcal A}\exp\left(\frac{Q^m_\eta(s,a)}{\eta}\right).
\end{aligned}
\label{eq:soft-bellman}
\end{equation}
Moreover, the statewise optimal stationary policy is unique and admits the softmax representation
\begin{equation}
\pi_\eta^m(a|s)=\frac{\exp(Q_\eta^m(s,a)/\eta)}{\sum_{b\in\mathcal A}\exp(Q_\eta^m(s,b)/\eta)}.
\label{eq:soft-optimal-policy}
\end{equation}
In particular, $\pi^m_\eta(a|s)>0$ for every $(s,a)\in\mathcal S\times\mathcal A$. Combining \eqref{eq:soft-bellman} and \eqref{eq:soft-optimal-policy} yields
\begin{equation}
\eta\log\pi^m_\eta(a|s)=Q^m_\eta(s,a)-V^m_\eta(s). \label{eq:soft-policy-identity}
\end{equation}

\paragraph{Entropy-regularized mean-field equilibrium.}
Unlike the unregularized best-response correspondence $\Psi$ in \eqref{eq:mfg-best-response}, entropy regularization yields a single-valued \emph{best-response operator} $\operatorname{SoftBR}_\eta:\mathcal P(\mathcal S)\to\Pi$, defined by
\begin{equation*}
\operatorname{SoftBR}_\eta(m)=\pi^m_\eta, \label{eq:soft-best-response}
\end{equation*}
where $\pi_\eta^m$ is given by \eqref{eq:soft-optimal-policy}. This leads to the following equilibrium notion.

\begin{definition}[Stationary entropy-regularized mean-field equilibrium]
\label{def:regularized-mfg-equilibrium}
A pair $(\pi^\star,m^\star)\in\Pi\times\mathcal P(\mathcal S)$
is called a stationary \textit{entropy-regularized
mean-field Nash equilibrium} if
\begin{equation}
\pi^\star=\operatorname{SoftBR}_\eta(m^\star), \qquad m^\star\in\Lambda(\pi^\star).
\label{eq:regularized-mfg-equilibrium}
\end{equation}
\end{definition}
The existence and computation of equilibria in regularized MFGs have been studied in prior work \citep{anahtarci2023q,guan2022shaping}. For completeness, we establish the existence and compactness of the equilibrium set under continuity assumptions.

\begin{theorem}[Existence of stationary
entropy-regularized MFG equilibrium]
\label{thm:regularized-mfg-existence}
Suppose that, for every $s,s'\in\mathcal S$ and $a\in\mathcal A$, the reward function $r(s,a,m)$ and transition kernel $P(s'|s,a,m)$ are continuous in $m\in\mathcal P(\mathcal S)$. Then, for any $\eta>0$, the set of stationary entropy-regularized mean-field equilibria
\[
\mathcal E_\eta=\left\{(\pi,m)\in\Pi\times\mathcal P(\mathcal S):\pi=\operatorname{SoftBR}_\eta(m),\ m\in\Lambda(\pi)\right\}
\]
is a nonempty and compact set, and each equilibrium policy has full support on $\mathcal{A}$ at every state.
\end{theorem}

Notably, the uniqueness of the entropy-regularized best response for a fixed mean field does not imply the uniqueness of the mean-field equilibrium, and our subsequent inverse learning framework does not require equilibrium uniqueness.

At any such equilibrium $(\pi^\star,m^\star)$, the soft Bellman equations \eqref{eq:soft-bellman} and optimality \eqref{eq:soft-policy-identity} imply
\begin{equation}
\begin{aligned}
r(s,a,m^\star)+\gamma\sum_{s'\in\mathcal S} P(s'|s,a,m^\star)V^{m^\star}_{\eta}(s')-V^{m^\star}_{\eta}(s)=\eta\log\pi^\star(a|s),
\end{aligned}\label{eq:equilibrium-logit-identity}
\end{equation}
for all $(s,a)\in\mathcal S\times\mathcal A$. This identity connects the equilibrium policy to the underlying reward function through the regularized value function, providing the basis for our inverse MFG formulation.

\section{Stationary Inverse Mean-Field Games}\label{sec:stat-inverse-mfg}
In this section, we develop the inverse learning framework for infinite-horizon stationary MFGs. We begin by characterizing the set of reward parameters compatible with an observed equilibrium and establishing conditions for unique identification in \S\ref{sec:inverse-formulation}. Based on this characterization, we construct point and identified-set estimators from finite offline trajectories in \S\ref{sec:offline-imfg}, and establish finite-sample guarantees for these estimators under different models of the transition dynamics in \S\ref{sec:imfg-finite-sample}. Finally in \S\ref{sec:minimax-mfg}, we investigate the fundamental statistical limits of offline inverse learning in MFGs through minimax lower bounds.

\subsection{Reward Identification}\label{sec:inverse-formulation}
We first study reward identification from a single stationary entropy-regularized mean-field equilibrium $(\pi^\star,m^\star)$, assuming that the equilibrium and $(P,\gamma,\eta)$ are known. To make reward inference from expert demonstrations tractable, it is common in IRL to impose structural assumptions on the class of admissible reward functions. In particular, linear reward parametrization has been widely adopted in the literature \citep{abbeel2004apprenticeship,rolland2022identifiability,anahtarci2025maximum}. In the MFG setting, we allow the reward features to depend on the population distribution, thereby capturing population effects through a finite-dimensional parameter vector.

\begin{assumption}[Linear reward functions]\label{assump:linear-reward}
	Let $\phi:\mathcal S\times\mathcal A\times
	\mathcal P(\mathcal S)\to\mathbb R^d$ be a known feature mapping such that the following properties hold:
	\begin{itemize}[topsep=2pt,itemsep=-1pt]
		\item[(i)] (Boundedness). $\Vert\phi(s,a,m)\Vert_2\leq 1$ for all $s\in\mathcal S,a\in\mathcal A$ and $m\in\mathcal P(\mathcal S)$. 
		\item[(ii)] (Lipschitz continuity). There exists a constant $L_\phi>0$ such that for all $s\in\mathcal S,a\in\mathcal A$ and $m,m^\prime\in\mathcal P(\mathcal S)$,
		$$\Vert\phi(s,a,m)-\phi(s,a,m^\prime)\Vert_2\leq L_\phi d_{\mathsf{TV}}(m,m^\prime).$$
	\end{itemize}
	Let $\Theta\subseteq\bbR^d$ be a compact parameter space. We assume there exists an unknown \emph{true parameter} $\theta^\star\in\Theta$ that the reward function $r:\mathcal{S}\times\mathcal{A}\times\mathcal{P}(\mathcal{S})\to\bbR$ admits the linear parametrization
	\begin{equation*}
		r(s,a,m)=\phi(s,a,m)^\top\theta^\star. \label{eq:linear-reward}
	\end{equation*}
\end{assumption}

The boundedness condition normalizes the feature scale, while Lipschitz continuity controls the sensitivity of reward features to perturbations in the population distribution in our subsequent statistical analysis in \S\ref{sec:imfg-finite-sample}.

\paragraph{Identified parameter set.} According to the linear parametrization, for each $\theta\in\Theta$, we write $r_\theta(s,a,m)=\phi(s,a,m)^\top\theta$, and let $\operatorname{SoftBR}_\eta^\theta(m)$ denote the entropy-regularized best response under reward $r_\theta$. The observed equilibrium satisfies 
\begin{equation*}
	\pi^\star=\operatorname{SoftBR}_\eta^{\theta^\star}(m^\star),\qquad m^\star\in\Lambda(\pi^\star).
	\label{eq:inverse-mfg-observation}
\end{equation*}
Since distinct reward parameters may induce the same equilibrium, we characterize the entire set of parameters compatible with the observation.

For the observed distribution-policy pair $(\pi^\star,m^\star)$, the \emph{identified set} consists of the reward parameters under which this pair is an equilibrium:
\begin{equation}
\Theta_{\mathrm{id}}(\pi^\star,m^\star)=\bigl\{\theta\in\Theta:\pi^\star=\operatorname{SoftBR}_\eta^\theta(m^\star),\ m^\star\in\Lambda(\pi^\star)\bigr\}.
\label{eq:identified-set-definition}
\end{equation}
The parameter $\theta^\star$ is said to be \emph{identifiable} if  $\Theta_{\mathrm{id}}(\pi^\star,m^\star)=\{\theta^\star\}$, and \emph{partially identified} otherwise. Since population consistency depends only on the observed equilibrium and the transition kernel, reward identification reduces to characterizing the parameters under which $\pi^\star$ is optimal at $m^\star$.

\paragraph{Inverse Bellman system.} Let $V^\star$ denote the optimal entropy-regularized value function associated with $(\theta^\star,m^\star)$. Combining the equilibrium identity \eqref{eq:equilibrium-logit-identity} with the linear reward parametrization yields that, for $(s,a)\in\mathcal S\times\mathcal A$,
\begin{equation}
\phi(s,a,m^\star)^\top\theta^\star+\gamma\sum_{s'\in\mathcal S}P(s'|s,a,m^\star)V^\star(s')-V^\star(s)=\eta\log\pi^\star(a|s).
\label{eq:inverse-soft-bellman}
\end{equation}
To express these equations in matrix form, define the reward feature matrix $F(m)\in\mathbb R^{|\mathcal S||\mathcal A|\times d}$ and the state--action transition matrix $P(m)\in\mathbb R^{|\mathcal S||\mathcal A|\times|\mathcal S|}$
by
\begin{equation*}
	[F(m)]_{(s,a),j}=\phi_j(s,a,m),\label{eq:feature-matrix}
\end{equation*}
and
\begin{equation*}
	[P(m)]_{(s,a),s'}=P(s'|s,a,m).\label{eq:transition-matrix}
\end{equation*}
Let $E\in\mathbb R^{\vert\mathcal{S}\vert\vert\mathcal{A}\vert\times \vert\mathcal{S}\vert}$ denote the state-selection matrix with entries $E_{(s,a),s'}=\mathbf 1\{s=s'\}$, so that $(Ev)(s,a)=v(s)$ for any $v\in\mathbb R^{|\mathcal S|}$. Define the Bellman difference matrix
\begin{equation*}
	D(m)=\gamma P(m)-E \in\mathbb R^{\vert\mathcal{S}\vert\vert\mathcal{A}\vert\times \vert\mathcal{S}\vert}.
\end{equation*}
For a full-support policy $\pi:\mathcal S\mapsto\mathcal P(\mathcal A)$, define the log-policy vector
\begin{equation*}
g(\pi)=[\eta\log\pi(a|s)]_{(s,a)\in\mathcal S\times\mathcal A},\label{eq:log-policy-vector}
\end{equation*} 
and let 
$v^\star=[V^\star(s)]_{s\in\mathcal S}$. Then \eqref{eq:inverse-soft-bellman} is linear in $(\theta^\star,v^\star)$ and can be expressed as a linear system:
\begin{equation}
F(m^\star)\theta^\star+D(m^\star)v^\star=g(\pi^\star).
\label{eq:inverse-linear-system}
\end{equation}
To eliminate the unknown value vector, consider the orthogonal projector onto the complement of the column space of $D(m)$,
\begin{equation*}
\Pi_D^\perp(m)=I_{|\mathcal S||\mathcal A|}-D(m)D(m)^\dagger,
\end{equation*}
where $D(m)^\dagger$ is the Moore-Penrose inverse of $D(m)$. Applying this projector to \eqref{eq:inverse-linear-system} gives
\begin{equation}
\Pi_D^\perp(m^\star)F(m^\star)\theta^\star=\Pi_D^\perp(m^\star)g(\pi^\star),
\end{equation}
which is a linear system of parameter $\theta^\star$. In the following theorem, we establish that this projected linear system exactly characterizes the identified set \eqref{eq:identified-set-definition}.

\begin{theorem}[Identification of reward parameters]\label{thm:reward-identification}
Suppose $(\pi^\star,m^\star)$ is a stationary entropy-regularized mean-field equilibrium under $\theta^\star\in\Theta$. Then
\begin{equation}
\begin{aligned}
\Theta_{\mathrm{id}}(\pi^\star,m^\star)&=\bigl\{\theta\in\Theta:\Pi_D^\perp(m^\star)F(m^\star)\theta=\Pi_D^\perp(m^\star)g(\pi^\star)\bigr\}\\
&=\bigl(\theta^\star+\ker(\Pi_D^\perp(m^\star)F(m^\star))\bigr)\cap\Theta.
\end{aligned}
\label{eq:identified-set}
\end{equation}
Furthermore, if $\theta^\star\in\operatorname{int}\Theta$, then $\theta^\star$ is identifiable if and only if either of the equivalent rank conditions holds,
\begin{equation*}
\begin{aligned}
	\operatorname{rank}\left(\Pi_D^\perp(m^\star)F(m^\star)\right)&=d,\\
	\operatorname{rank}\left([F(m^\star)\;\;D(m^\star)]\right)&=d+|\mathcal S|.
\end{aligned}\label{eq:identification-rank}
\end{equation*}
If $\theta^\star\notin\operatorname{int}\Theta$, the rank condition remains sufficient, but is not necessarily required.
\end{theorem}

Theorem~\ref{thm:reward-identification} reveals that reward ambiguity arises from parameter directions whose effects on the reward can be absorbed into the value function without altering the observed equilibrium. The identified set is thus the intersection of an affine space with the parameter domain $\Theta$. Since $D(m^\star)$ has full column rank $|\mathcal S|$, the projection removes $|\mathcal S|$ dimensions from the state-action equations. Consequently, point identification at an interior parameter requires $d\leq|\mathcal S|(|\mathcal A|-1)$. A complete proof of the theorem is provided in Appendix~\ref{append:proof-stationary-identifiability}.

\subsection{Reward Estimation}\label{sec:offline-imfg}
In \S\ref{sec:inverse-formulation}, we use a projected linear system to characterize the rewards compatible with a single equilibrium and gave a rank condition for point identification. We now study reward estimation from finite offline demonstrations. Our approach consists of estimating the equilibrium quantities and substituting them into the projected linear system, which provides a unified framework for both point and identified-set estimation.

\paragraph{Offline setting.} Let $(\pi^\star,m^\star)$ be an entropy-regularized mean-field equilibrium under $r_{\theta^\star}$ for an unknown parameter $\theta^\star\in\Theta$. In an offline setting, the feature map $\phi$, parameter set $\Theta$, discount factor $\gamma$, and entropy parameter $\eta$ are prescribed, while the transition kernel $P$ and the exact equilibrium pair $(\pi^\star,m^\star)$ are unknown. We observe a fixed dataset $\mathcal D=\{\tau_i\}_{i=1}^M$ of $M$ independent trajectories from this equilibrium, each with $T$ transitions,
\[
\tau_i=(s_0^{(i)},a_0^{(i)},s_1^{(i)},\cdots, a_{T-1}^{(i)},s_T^{(i)}).
\]
The trajectories are generated according to
\begin{equation}
s_0^{(i)}\sim m^\star,\quad a_t^{(i)}\sim\pi^\star(\cdot|s_t^{(i)}),\quad s_{t+1}^{(i)}\sim P(\cdot|s_t^{(i)},a_t^{(i)},m^\star).
\label{eq:offline-mfg-data}
\end{equation}
In particular, the corresponding reward values $r(s_t^{(i)},a_t^{(i)},m^\star)$ are unobserved.

\paragraph{Empirical inverse Bellman system.} Let $\widehat m$, $\widehat\pi$, and $\widehat P$ denote estimators of population $m^\star$, policy $\pi^\star$, and transition $P(m^\star)$, respectively, constructed from offline dataset $\mathcal D$. Substituting these estimates into the projected linear system, we define
\begin{equation}
	\widehat F=F(\widehat m),\qquad
	\widehat D=\gamma\widehat P-E,\qquad
	\widehat g=g(\widehat\pi),\qquad
	\Pi_{\widehat D}^\perp=I-\widehat D\widehat D^\dagger,
	\label{eq:estimated-linear-system-coeffs}
\end{equation}
where $\widehat\pi$ is assumed to have full support. Plugging-in these estimators to the identification system in \eqref{eq:identified-set} yields the empirical squared residual
\[
\widehat L(\theta):=\big\|\Pi_{\widehat D}^\perp(\widehat F\theta-\widehat g)\big\|_2^2,\qquad\theta\in\Theta.
\]
We denote the corresponding first-stage estimation errors by
\begin{equation}
\varepsilon_m:=d_{\mathsf{TV}}(\widehat m,m^\star),\qquad
\varepsilon_g:=\|g(\widehat\pi)-g(\pi^\star)\|_2,\qquad
\varepsilon_P:=\|\widehat P-P(m^\star)\|_2.\label{eq:first-stage-est-errors}
\end{equation}
Our subsequent analysis relates these errors to the accuracy of reward estimation. Specific estimators and their statistical guarantees are developed in the next subsection. 

\subsubsection{Point Estimation}
Under the rank condition in Theorem~\ref{thm:reward-identification}, the identification system $\Pi_D^\perp(m^\star)F(m^\star)\theta=\Pi_D^\perp(m^\star)g(\pi^\star)$ in \eqref{eq:identified-set} has the unique solution $\theta^\star$ in $\Theta$. Since estimation errors may render the empirical system inconsistent, we estimate $\theta^\star$ by minimizing the squared projected residual:
\begin{equation}
	\widehat\theta\in\argmin_{\theta\in\Theta}\widehat L(\theta)=\argmin_{\theta\in\Theta}\big\|\Pi_{\widehat D}^\perp(\widehat F\theta-\widehat g)\big\|_2^2.
	\label{eq:offline-projected-estimator}
\end{equation}
When $\Theta$ is convex, this is a convex least-squares problem. We summarize the whole estimation procedure in Algorithm~\ref{alg:offline-point-estimation}.

\begin{algorithm}[H]
	\caption{Point estimation from offline trajectories}
	\label{alg:offline-point-estimation}
	\begin{algorithmic}[1]
		\REQUIRE Trajectories $\mathcal D=\{\tau_i\}$, feature map $\phi$, parameter set $\Theta$, discount $\gamma$, entropy parameter $\eta$.
		\STATE Compute $\widehat m$, $\widehat\pi$, and $\widehat P$ from the trajectories using the frequency or parametric estimators below. \vspace{-5mm}
		\STATE Form $\widehat F$, $\widehat D$, $\widehat g$, and $\Pi_{\wh D}^\perp$ by \eqref{eq:estimated-linear-system-coeffs} to construct loss function $\widehat L$.
		\STATE Solve the constrained least-squares problem \eqref{eq:offline-projected-estimator}.
		\ENSURE Point estimate $\widehat\theta$.
	\end{algorithmic}
\end{algorithm}

The following theorem establishes the stability of the estimator with respect to the first-stage estimation errors.

\begin{theorem}[Error bound for offline reward estimation]\label{thm:offline-error-bound}
Suppose that $(\pi^\star,m^\star)$ is a stationary entropy-regularized mean-field equilibrium under $\theta^\star\in\Theta$, where $\Theta$ is closed and convex. Assume the identifiability condition
\begin{equation}
	\kappa:=\sigma_{\min}\left(\Pi_D^\perp(m^\star)F(m^\star)\right)>0.\label{eq:identifiability-smallest-sv}
\end{equation}
Assume the estimation errors \eqref{eq:first-stage-est-errors} are small enough, so that
\begin{equation}
\sqrt{\vert\mathcal S\vert\vert\mathcal A\vert}L_\phi\varepsilon_m+\frac{\gamma\,\vert\mathcal S\vert}{1-\gamma}\varepsilon_P<\kappa.\label{eq:error-largest-tolerance}
\end{equation}
Then the point estimator \eqref{eq:offline-projected-estimator} is unique and satisfies
\begin{equation*}
    \big\Vert\theta^\star-\wh\theta\,\big\Vert_2\leq\frac{\sqrt{\vert\mathcal S\vert\vert\mathcal A\vert}L_\phi\Vert\theta^\star\Vert_2\,\varepsilon_m+ \frac{\gamma}{1-\gamma}\sqrt{\vert\mathcal S\vert}(\Vert\theta^\star\Vert_2+\eta\log\vert\mathcal{A}\vert)\varepsilon_P+\varepsilon_g}{\kappa-\sqrt{\vert\mathcal S\vert\vert\mathcal A\vert}L_\phi\varepsilon_m-\frac{\gamma}{1-\gamma}\vert\mathcal S\vert\varepsilon_P},
\end{equation*}
\end{theorem}
\begin{proof}
See Appendix~\S\ref{append:point-est-error-bound}.
\end{proof}

Theorem~\ref{thm:offline-error-bound} separates the first-stage estimation errors from the conditioning of the inverse problem. In particular, the smallest singular value $\kappa$ of the projected feature matrix governs the sensitivity of reward parameter estimation to perturbations in the equilibrium quantities.

The parameter error also controls the reward function error. By Assumption~\ref{assump:linear-reward}, the estimated reward $\wh r:=r_{\widehat\theta}$ and true reward $r^\star:=r_{\theta^\star}$ satisfy
\begin{equation}
	\left\|\wh r-r^\star\right\|_\infty=\sup_{s\in\mathcal S,a\in\mathcal A,m\in\mathcal P(\mathcal S)}\big|\phi(s,a,m)^\top(\widehat\theta-\theta^\star)\big|\leq\|\widehat\theta-\theta^\star\|_2.\label{eq:reward-function-error}
\end{equation}
Therfore, the parameter estimation bound directly yields a uniform error bound for the estimated reward function.

\subsubsection{Estimation under Partial Identification}
When the reward parameter is only partially identified, estimating a single parameter may not capture the ambiguity inherent in the inverse problem. Instead, we seek to estimate the entire identified set $\Theta_{\mathrm{id}}=\Theta_{\mathrm{id}}(\pi^\star,m^\star)$. Although every parameter in $\Theta_{\mathrm{id}}$ has zero residual in the identification system, its empirical residual may be positive due to estimation errors. We therefore construct a confidence set by thresholding the empirical loss:
\[
\widehat\Theta_\alpha:=\{\theta\in\Theta:\widehat L(\theta)\leq\alpha\},
\]
where $\alpha\geq0$ is a tolerance level accounting for the first-stage estimation errors.

We aim to construct confidence sets that contain the entire identified set with high probability and converge to it in Hausdorff distance. To establish a quantitative Hausdorff error bound, we introduce the following geometric condition on the identified set and parameter domain.

\begin{assumption}[Strict feasibility]\label{assump:strict-feasibility}
Let $\Theta\subseteq\overline B_2(0,R)\subset\mathbb R^d$ be nonempty, compact, and convex, and suppose $\Theta_{\mathrm{id}}\cap\operatorname{int}(\Theta)\neq\emptyset$. Define the \emph{interior feasibility radius} and the \emph{identification geometry constant} by
\[
\rho_{\mathrm{id}}:=\max_{\theta^\circ\in\Theta_{\mathrm{id}}}\operatorname{dist}(\theta^\circ,\partial\Theta)>0,\qquad C_\Theta:=1+\frac{\operatorname{diam}(\Theta)}{\rho_{\mathrm{id}}}.
\]
\end{assumption}

The radius $\rho_{\mathrm{id}}$ is the largest radius of a Euclidean ball centered at an identified parameter and contained in $\Theta$. The constant $C_\Theta$ captures the effect of the geometry of the parameter domain on the stability of identified-set estimation. Strict feasibility is not required for identification or set inclusion, but enables a sharper quantitative bound on the Hausdorff error.

The following theorem relates the tolerance to the first-stage errors, giving conditions for identified-set inclusion and quantitative Hausdorff error bound under strict feasibility.

\begin{theorem}[Set estimation under partial identification]
\label{thm:offline-set-estimation}
Let $\Theta$ be a compact subset of $\ol{B}(0,R)$, and suppose the identified parameter set $\Theta_{\mathrm{id}}=\Theta_{\mathrm{id}}(\pi^\star,m^\star)$ is nonempty. Define
\[
\Delta_R=\sqrt{\vert\mathcal S\vert\vert\mathcal A\vert}RL_\phi\varepsilon_m+\frac{\gamma\sqrt{\vert\mathcal S\vert}}{1-\gamma}\left(R+\eta\log\vert\mathcal A\vert\right)\varepsilon_P+\varepsilon_g,
\]
and, for $\alpha\ge0$, let
\begin{equation}
\widehat\Theta_\alpha=\left\{\theta\in\Theta:\big\|\Pi_{\wh D}^\perp(\wh F\theta-\wh g)\big\|_2^2\le\alpha\right\}.
\label{eq:offline-set-estimator}
\end{equation}
\begin{itemize}[itemsep=-2pt,leftmargin=8mm]
\item[(i)] (Identified set inclusion). If $\alpha\ge\Delta_R^2$, then $\Theta_{\mathrm{id}}\subseteq\widehat\Theta_\alpha$.
\item[(ii)] (Hausdorff convergence). If $\Delta_R\to0$, and $\alpha\to0$ with $\alpha\ge\Delta_R^2$, then $d_{\mathrm H}(\widehat\Theta_\alpha,\Theta_{\mathrm{id}})\to 0$.
\item[(iii)] (Hausdorff error bound). Let Assumption~\ref{assump:strict-feasibility} hold, with identification geometry constant $C_\Theta$, and $\alpha\ge\Delta_R^2$. Furthermore, assume $A=\Pi_D^\perp(m^\star)F(m^\star)\neq 0$, and let $\kappa_+$ denote its smallest positive singular value. Assume the estimation errors above are small enough, so that
\begin{equation*}
\sqrt{\vert\mathcal S\vert\vert\mathcal A\vert}L_\phi\varepsilon_m+\frac{\gamma\,\vert\mathcal S\vert}{1-\gamma}\varepsilon_P<\frac{\kappa_+}{C_\Theta}.
\end{equation*}
Then
\begin{equation*}
d_{\mathrm H}(\widehat\Theta_\alpha,\Theta_{\mathrm{id}}) \le\frac{C_\Theta(\sqrt\alpha+\Delta_R)}{\kappa_+ -\sqrt{\vert\mathcal S\vert\vert\mathcal A\vert}L_\phi C_\Theta\varepsilon_m-\frac{\gamma}{1-\gamma}C_\Theta\vert\mathcal S\vert\varepsilon_P}.
\end{equation*}
If $A=0$, then $\Theta_{\mathrm{id}}=\Theta$ and $\widehat\Theta_\alpha=\Theta$ whenever $\alpha\ge\Delta_R^2$.
\end{itemize}
\end{theorem}
\begin{proof}
See Appendix~\S\ref{append:conf-est-error-bound}.
\end{proof}

Under strict feasibility, the Hausdorff error is governed by both the identification geometry constant $C_\Theta$ and the smallest positive singular value $\kappa_+$ of the projected feature matrix, which measures the weakest restriction among the directions the equilibrium identifies. The tolerance level $\alpha$ can be chosen using a high-probability upper bound on $\Delta_R$, as developed in the subsequent statistical analysis.

To relate parameter set estimation to reward recovery, define the \emph{identified reward set} and its estimator by
\[
\mathcal R_{\mathrm{id}}:=\{r_\theta:\theta\in\Theta_{\mathrm{id}}\},\qquad
\widehat{\mathcal R}_\alpha:=\{r_\theta:\theta\in\widehat\Theta_\alpha\}.
\]
Since the mapping $\theta\mapsto r_\theta$ is $1$-Lipschitz with respect to the Euclidean norm and the supremum norm by \eqref{eq:reward-function-error}, we have
\begin{equation*}
	d_{\mathrm H,\infty}
	(\widehat{\mathcal R}_\alpha,\mathcal R_{\mathrm{id}})
	\leq
	d_{\mathrm H}(\widehat\Theta_\alpha,\Theta_{\mathrm{id}}),
\end{equation*}
where $d_{\mathrm H,\infty}$ denotes the Hausdorff distance induced by the supremum norm. Moreover, $\Theta_{\mathrm{id}}\subseteq\widehat\Theta_\alpha$ implies $\mathcal R_{\mathrm{id}}\subseteq\widehat{\mathcal R}_\alpha$. Thus, both coverage and convergence guarantees for the identified parameter set carry over to the identified reward set.

Algorithm~\ref{alg:offline-confidence-set} summarizes the confidence-set construction procedure, with the tolerance level calibrated using the finite-sample bounds developed in the next subsection.

\begin{algorithm}[H]
\caption{Confidence set from a single equilibrium}
\label{alg:offline-confidence-set}
\begin{algorithmic}[1]
\REQUIRE Inputs to Algorithm~\ref{alg:offline-point-estimation} and target error probability $\delta$.
\STATE Run the first two steps of Algorithm~\ref{alg:offline-point-estimation} to construct the projected residual.
\STATE Use a finite-sample upper bound $\ol\Delta_R$ on $\Delta_R$ at confidence level $1-\delta$ and set $\alpha=\ol\Delta_R^2$.
\STATE Collect the parameters in $\Theta$ satisfying \eqref{eq:offline-set-estimator}.
\ENSURE Confidence set $\widehat\Theta_\alpha$.
\end{algorithmic}
\end{algorithm}

\subsection{Finite-Sample Guarantees}\label{sec:imfg-finite-sample}
Our algorithms in \S\ref{sec:offline-imfg} reduce the reward estimation problem to the estimation of the equilibrium population, policy, and transition. Now we study both frequency-based (\S\ref{sec:frequency-imfg}) and structured parametric estimators (\S\ref{sec:linear-transition}) for those quantities and establish finite-sample guarantees for the resulting reward estimators.

\subsubsection{Frequency-Based Estimators}\label{sec:frequency-imfg}
By the population consistency condition, $m^\star$ is an invariant distribution of the state transition kernel induced by the equilibrium $(\pi^\star,m^\star)$. Since each trajectory is initialized from $m^\star$, the marginal distribution of $s_t^{(i)}$ is $m^\star$ at every time step. This motivates estimating the equilibrium population distribution using empirical state visitation frequencies. Pooling the $MT$ transitions generated according to \eqref{eq:offline-mfg-data}, we have
\begin{equation}
N(s)=\sum_{i=1}^M\sum_{t=0}^{T-1}\mathbf1\{s_t^{(i)}=s\},\qquad \widehat m(s)=\frac{N(s)}{MT}.\label{eq:empirical-population-measure}
\end{equation}
Similarly, we collect the visitation counts
\[
\begin{aligned}
N(s,a)=\sum_{i=1}^M\sum_{t=0}^{T-1}\mathbf1\{s_t^{(i)}=s,a_t^{(i)}=a\},\quad N(s,a,s')=\sum_{i=1}^M\sum_{t=0}^{T-1}\mathbf1\{s_t^{(i)}=s,a_t^{(i)}=a,s_{t+1}^{(i)}=s'\}.
\end{aligned}
\]
Then the frequency estimators for policy $\pi$ and transition $P$ are
\begin{equation}
\widehat\pi(a|s)=\frac{N(s,a)}{N(s)},\qquad \widehat P(s'| s,a)=\frac{N(s,a,s')}{N(s,a)}.\label{eq:empirical-policy-transition}
\end{equation}
To ensure sufficient coverage of the state-action space, we impose the following positivity condition.

\begin{assumption}[Positivity]\label{assump:measure-positivity}
The equilibrium population distribution $m^\star\in\mathcal P(\mathcal S)$ has positive probability on each state:
\begin{equation*}
    m_{\min}=\min_{s\in\mathcal S}m^\star(s)>0.
\end{equation*}
\end{assumption}

According to Theorem \ref{thm:regularized-mfg-existence}, the equilibrium policy $\pi^\star$ has full support on the action space $\mathcal A$ at every state $s$, and hence
\[
\pi_{\min}:=\min_{s\in\mathcal S,a\in\mathcal A}\pi^\star(a|s)>0,\qquad\rho_{\min}:=\min_{s\in\mathcal S,a\in\mathcal A}m^\star(s)\pi^\star(a|s)>0.
\]
Together, these properties ensure that every state-action pair has positive probability under the equilibrium. For sufficiently large sample sizes, all visitation counts $N(s,a)$ are positive with high probability, so the conditional frequency estimators and the empirical log-policy vector are well-defined. Without further assumptions on the temporal dependence within each trajectory, we exploit independence across trajectories and the conditional sampling structure of actions and state transitions to establish the following statistical guarantees.

\begin{theorem}[Convergence of offline inverse MFG]\label{thm:freq-error-bound}
Let Assumption~\ref{assump:measure-positivity} hold. Let $\widehat m$, $\widehat\pi$, and $\widehat P$ be the frequency estimators defined in \eqref{eq:empirical-population-measure} and \eqref{eq:empirical-policy-transition}. For any $\delta\in(0,1)$, define the problem-dependent coefficients
\[
\begin{aligned}
\mathfrak{C}_m(\delta)&:=L_\phi R\sqrt{\vert\mathcal S\vert^3\vert\mathcal A\vert\log\frac{6\vert\mathcal S\vert}{\delta}},\\
\mathfrak{C}_{P,\pi}(\delta)&:=\sqrt{\frac{\log(6\vert\mathcal S\vert\vert\mathcal A\vert/\delta)}{m_{\min}\pi_{\min}}}\left(\frac{\gamma\sqrt{\vert\mathcal S\vert^2\vert\mathcal A\vert}(R+\eta\log\vert\mathcal A\vert)}{1-\gamma}+\frac{\eta\sqrt{\vert\mathcal S\vert\vert\mathcal A\vert^2}}{\sqrt{m_{\min}\pi_{\min}}}\right).
\end{aligned}
\]
Consider the point estimator $\widehat{\theta}$ and identified-set estimator $\widehat\Theta_\alpha$ in \eqref{eq:offline-projected-estimator} and \eqref{eq:offline-set-estimator}, respectively. For any $\delta\in(0,1)$ and all sufficiently large sample size $M$, the following conclusions hold.
\begin{itemize}
\item[(i)] \textbf{Point estimation.}
Assume the identificability condition \eqref{eq:identifiability-smallest-sv} holds. Then, with probability at least \(1-\delta\), all empirical conditional frequencies are well-defined, and
\begin{equation*}
    \Vert\theta^\star-\wh\theta\Vert_2=\mathcal O\left(\frac{\mathfrak{C}_m(\delta)}{\kappa\sqrt{M}}+\frac{\mathfrak{C}_{P,\pi}(\delta)}{\kappa\sqrt{MT}}\right).\label{eq:nonergodic-offline-point-rate}
\end{equation*}
\item[(ii)] \textbf{Set estimation.} Assume $A=\Pi_D^\perp(m^\star)F(m^\star)\neq 0$, and let $\kappa_+>0$ be the \textit{smallest positive singular value} of $A$. Let Assumption~\ref{assump:strict-feasibility} hold. Choose a sufficiently large confidence radius $\ol\Delta_R$ such that
\begin{equation}
\ol\Delta_R\asymp\frac{\mathfrak{C}_m(\delta)}{\sqrt{M}}+\frac{\mathfrak{C}_{P,\pi}(\delta)}{\sqrt{MT}},\label{eq:freq-conf-radius}
\end{equation}
and take $\alpha=\ol\Delta_R^2$. Then
\begin{equation*}
\bbP\left(\Theta_{\mathrm{id}}\subseteq\wh\Theta_\alpha\right)\geq 1-\delta.
\end{equation*}
If $A=\Pi_D^\perp(m^\star)F(m^\star)\neq 0$, then, on the same event,
\begin{equation}
d_{\mathrm H}(\widehat\Theta_\alpha,\Theta_{\mathrm{id}})=\mathcal O\left(\frac{C_\Theta}{\kappa_+}\left(\frac{\mathfrak{C}_m(\delta)}{\sqrt{M}}+\frac{\mathfrak{C}_{P,\pi}(\delta)}{\sqrt{MT}}\right)\right),
\label{eq:nonergodic-offline-set-rate}
\end{equation}
\end{itemize}
\end{theorem}
\begin{proof}
See Appendix~\S\ref{append:proof-freq-error-bound}.
\end{proof}

\begin{remark}[Choice of confidence radius]
	More precisely, the asymptotic notation $\asymp$ in \eqref{eq:freq-conf-radius} means that there exists a constant $C_0>0$, independent of the sample sizes $M$ and $T$, such that choosing
	\[
	\overline\Delta_R=C\left(\frac{\mathfrak C_m(\delta)}{\sqrt M}+\frac{\mathfrak C_{P,\pi}(\delta)}{\sqrt{MT}}\right)
	\]
	for any fixed constant $C\ge C_0$ guarantees the high-probability inclusion $\mathbb P(\Theta_{\mathrm{id}}\subseteq\widehat\Theta_\alpha)\ge1-\delta$. Keeping $C$ fixed as the sample sizes increase preserves the stated Hausdorff convergence rate under the corresponding regularity and sample-size conditions. The finite-sample guarantees below use this convention.
\end{remark}

Theorem~\ref{thm:freq-error-bound} distinguishes two sources of statistical error. Without additional assumptions on temporal dependence, our population estimation bound $\varepsilon_m$ relies on independence across trajectories, giving rise to the term $\mathfrak{C}_m(\delta)/\sqrt M$. In contrast, the martingale difference structure of the centered action and transition indicators allows us to exploit all $MT$ observations, yielding the term $\mathfrak{C}_{P,\pi}(\delta)/\sqrt{MT}$. Consequently, increasing the trajectory length $T$ alone may improve estimation accuracy but does not generally ensure consistent reward estimation.

\paragraph{Estimation under ergodicity.} Although stationarity ensures that the population frequency estimator is unbiased, it does not preclude persistent dependence among state visits within a trajectory. To exploit the information contained in long trajectories, we further consider the case where the equilibrium-induced state process is ergodic.

\begin{assumption}[Ergodicity]\label{assump:ergodic-mixing}
Let $P_{\pi^\star,m^\star}$ be the state transition kernel induced by the mean field equilibrium $(\pi^\star,m^\star)$, i.e.
\begin{equation*}
    P_{\pi^\star,m^\star}(s,s^\prime)=\sum_{a\in\mathcal A} P(s^\prime|s,a,m^\star)\pi^\star(a|s),\qquad s,s^\prime\in\mathcal{S}.
\end{equation*}
We assume $P_{\pi^\star,m^\star}$ is irreducible and aperiodic. Define its \textit{mixing time} by
\begin{equation*}
    \tau_{\mathrm{mix}}^\star=\min\left\{t\geq 1:\max_{s\in\mathcal S} d_\mathsf{TV}\left(P_{\pi^\star,m^\star}^t(s,\cdot),m^\star\right)\leq\frac{1}{4}\right\}.
\end{equation*}
\end{assumption}

Under Assumption~\ref{assump:ergodic-mixing}, the equilibrium-induced state process admits a unique invariant distribution $m^\star$ with full support (satisfying Assumption~\ref{assump:measure-positivity}) and has finite mixing time. By the ergodic theorem, even a single trajectory yields a consistent estimate of the equilibrium population distribution:
\[
\lim_{T\to\infty}\frac1T \sum_{t=0}^{T-1}\mathbf1\{s_t=s\}=m^\star(s),\qquad\text{a.s.}
\]
for every $s\in\mathcal S$. Hence the equilibrium population distribution can be consistently estimated from a single sufficiently long trajectory, as also discussed in \citet{anahtarci2025maximum}.

While the ergodic theorem establishes asymptotic consistency, the mixing time quantifies the strength of temporal dependence and governs the finite-sample accuracy of population estimation. We apply concentration inequalities for Markov chains \citep{paulin2015concentration} to quantify the finite-sample estimation error and obtain the following improved statistical guarantees.

\begin{theorem}[Convergence of offline inverse MFG under ergodicity]
\label{thm:ergodic-offline-reward-convergence}
Let Assumption~\ref{assump:ergodic-mixing} holds. Let $\widehat m$, $\widehat\pi$, and $\widehat P$ be the frequency estimators defined in \eqref{eq:empirical-population-measure} and \eqref{eq:empirical-policy-transition}. For any $\delta\in(0,1)$, define the problem-dependent coefficients
\begin{equation*}
\begin{aligned}
\mathfrak{M}_{\mathrm{freq}}(\delta)&=L_\phi R\sqrt{\vert\mathcal S\vert\vert\mathcal A\vert\tau_{\mathrm{mix}}^\star\left(\vert\mathcal S\vert+\log\frac{12}{\delta}\right)},\\
\mathfrak{P}_{\mathrm{freq}}(\delta)&=\frac{\gamma(R+\eta\log\vert\mathcal A\vert)}{1-\gamma}\sqrt{\frac{\vert\mathcal S\vert^2\vert\mathcal A\vert\log(6\vert\mathcal S\vert\vert\mathcal A\vert/\delta)}{m_{\min}\pi_{\min}}},\\
\mathfrak{G}_{\mathrm{freq}}(\delta)&=\frac{\eta\sqrt{\vert\mathcal S\vert\vert\mathcal A\vert^2\log(6\vert\mathcal S\vert\vert\mathcal A\vert/\delta)}}{m_{\min}\pi_{\min}}.
\end{aligned}
\end{equation*}
Consider the least-squares estimator $\widehat\theta$ and the identified-set estimator $\widehat\Theta_\alpha$ defined previously. For any $\delta\in(0,1)$ and all sufficiently large sample size $MT$, the following conclusions hold.
\begin{itemize}
\item[(i)] \textbf{Point estimation.} Suppose the identifiability condition \eqref{eq:identifiability-smallest-sv} holds. Then, with probability at least $1-\delta$, all empirical conditional frequencies are well-defined, and
\begin{equation}
\|\widehat\theta-\theta^\star\|_2=\mathcal O\left(\frac{\mathfrak{M}_{\mathrm{freq}}(\delta)+\mathfrak{P}_{\mathrm{freq}}(\delta)+\mathfrak{G}_{\mathrm{freq}}(\delta)}{\kappa\sqrt{MT}}\right).
\label{eq:offline-point-rate}
\end{equation}
\item[(ii)] \textbf{Set estimation.} Let Assumption~\ref{assump:strict-feasibility} hold. Choose a sufficiently large confidence radius $\ol\Delta_R$ such that
\begin{equation*}
\ol\Delta_R\asymp\frac{\mathfrak{M}_{\mathrm{freq}}(\delta)+\mathfrak{P}_{\mathrm{freq}}(\delta)+\mathfrak{G}_{\mathrm{freq}}(\delta)}{\sqrt{MT}},
\end{equation*}
and choose $\alpha=\overline\Delta_R^2$. Then
\[
\mathbb P\left(\Theta_{\mathrm{id}}\subseteq\widehat\Theta_\alpha\right)\ge1-\delta.
\]
If $A=\Pi_D^\perp(m^\star)F(m^\star)\neq 0$, then, on the same event,
\begin{equation*}
d_{\mathrm H}(\widehat\Theta_\alpha,\Theta_{\mathrm{id}})=\mathcal O\left(\frac{C_\Theta\big(\mathfrak{M}_{\mathrm{freq}}(\delta)+\mathfrak{P}_{\mathrm{freq}}(\delta)+\mathfrak{G}_{\mathrm{freq}}(\delta)\big)}{\kappa_+\sqrt{MT}}\right),
\end{equation*}
\end{itemize}
Here $\mathcal{O}$ only hides universal numerical constants.
\end{theorem}
\begin{proof}
See Appendix~\S\ref{append:proof-ergodic-freq-bound}.
\end{proof}

In Theorem~\ref{thm:ergodic-offline-reward-convergence}, the coefficients $\mathfrak{M}_{\mathrm{freq}}(\delta)$, $\mathfrak{P}_{\mathrm{freq}}(\delta)$, and $\mathfrak{G}_{\mathrm{freq}}(\delta)$ capture the contributions of population, transition, and log-policy estimation errors, respectively. Compared with Theorem~\ref{thm:freq-error-bound}, ergodicity allows us to exploit the temporal information within each trajectory, improving the population estimation rate from $\mathcal O(M^{-1/2})$ to $\mathcal O(\sqrt{\tau_{\mathrm{mix}}^\star/(MT)})$, while the transition and policy estimation rates remain unchanged. Consequently, both point and identified-set estimators achieve the $(MT)^{-1/2}$ convergence rate, and consistency can be achieved by increasing either the number of trajectories or their lengths.

\subsubsection{Linear-Model Estimators}\label{sec:linear-transition}
Frequency estimators treat each state-action pair separately and may be statistically inefficient when individual pairs are rarely observed. To exploit structural information in the transition dynamics, we consider a linear transition model, as widely studied in the RL literature \citep{yang2019sample,jin2020provably}. In the MFG setting, we allow the transition features to depend on the population distribution. Together with the linear reward model, this structure naturally leads to a regression-based transition estimator and a softmax-parametrized policy estimator.

\begin{assumption}[Linear transition kernel]\label{assump:linear-transition}
Let $\psi:\mathcal S\times\mathcal A\times\mathcal P(\mathcal S)\to\mathbb R^q$ be a known feature mapping satisfying:
\begin{itemize}[topsep=2pt,itemsep=-2pt]
    \item[(i)] (Boundedness). $\|\psi(s,a,m)\|_2\le1$ for all $(s,a,m)\in\mathcal S\times\mathcal A\times\mathcal P(\mathcal S)$.
    \item[(ii)] (Lipschitz). There exists $L_\psi>0$ such that $\|\psi(s,a,m)-\psi(s,a,m')\|_2\le L_\psi d_{\mathsf{TV}}(m,m')$ for all $s\in\mathcal S,a\in\mathcal A$ and $m,m'\in\mathcal P(\mathcal S)$.
\end{itemize}
Suppose there exists a mapping $\mu^\star:\mathcal S\to\mathbb R^q$ such that
\begin{equation*}
P(s'|s,a,m)=\psi(s,a,m)^\top\mu^\star(s').\label{eq:linear-transition-kernel}
\end{equation*}
\end{assumption}

As in Assumption~\ref{assump:linear-reward}, boundedness normalizes the feature scale, while Lipschitz continuity controls the effect of population estimation errors on the transition features.

\paragraph{Transition estimation via ridge regression.} By collecting the transition parameters into a matrix $U^\star=[\mu^\star(s)]_{s\in\mathcal S} \in\mathbb R^{q\times|\mathcal S|}$, we write the state-action transition matrix as
\begin{equation*}
P(m)=\Psi(m)U^\star,\qquad\text{where}\ \ \Psi(m)\in\mathbb R^{|\mathcal S||\mathcal A|\times q}\ \text{with}\ \ [\Psi(m)]_{(s,a),:}= \psi(s,a,m)^\top.
\end{equation*}
Let $N=MT$ denote the number of observed transitions, reindexed as $\{(s_j,a_j,s'_j)\}_{j=1}^N$. Using the empirical population distribution $\widehat m$, define the design and response matrices
\[
X=\begin{bmatrix}
\psi(s_1,a_1,\widehat m)^\top\\ \vdots\\ \psi(s_N,a_N,\widehat m)^\top
\end{bmatrix} \in\mathbb R^{N\times q},
\qquad
Y=\begin{bmatrix}
e_{s'_1}^\top\\ \vdots\\ e_{s'_N}^\top
\end{bmatrix}\in\mathbb R^{N\times|\mathcal S|},
\]
where $e_s$ denotes the canonical basis vector associated with state $s$. The conditional mean of the one-hot response given the current state and action is the corresponding row of $P(m^\star)$. This motivates regression on the transition features. For $\lambda>0$, we estimate the transition parameters by ridge regression \citep{jin2020provably,yang2020reinforcement}:
\begin{equation}
\widehat P=\Psi(\widehat m)\widehat U_\lambda,\qquad\widehat U_\lambda=\argmin_{U\in\mathbb R^{q\times|\mathcal S|}}\left\{\|XU-Y\|_{\mathrm F}^2+\lambda\|U\|_{\mathrm F}^2\right\}=(X^\top X+\lambda I_q)^{-1}X^\top Y.
\label{eq:linear-ridge-estimator}
\end{equation}
To estimate the transition coefficients reliably, the equilibrium data must provide information along every feature direction.

\begin{assumption}[Feature coverage]
\label{assump:linear-feature-coverage}
Suppose $\|U^\star\|_2\le R_U$ for some $R_U\geq\sqrt{2}$. Furthermore, there exists $\lambda_\psi>0$ such that
\begin{equation*}
G_\psi:=\bbE_{s\sim m^\star,a\sim\pi^\star(\cdot|s)}\left[\psi(s,a,m^\star)\psi(s,a,m^\star)^\top\right]\succeq\lambda_\psi I_q.
\label{eq:linear-feature-coverage}
\end{equation*}
\end{assumption}

This assumption ensures sufficient coverage of the transition feature space under the equilibrium state-action distribution. The constant $\lambda_\psi$ governs the conditioning of the regression problem, while $R_U$ controls the effects of feature perturbations and ridge regularization bias.

\paragraph{Softmax policy estimator.} The linear reward and transition models together induce a finite-dimensional parametrization of the equilibrium policy. Let $v^\star\in\mathbb R^{|\mathcal S|}$ denote the optimal entropy-regularized value vector at the equilibrium population $m^\star$. By the soft Bellman equation \eqref{eq:soft-bellman},
\[
Q^\star(s,a)=\phi(s,a,m^\star)^\top\theta^\star+\gamma\psi(s,a,m^\star)^\top U^\star v^\star.
\]
We define the augmented feature mapping and parameter vector
\[
\chi(s,a,m)=\begin{bmatrix}\phi(s,a,m)\\ \psi(s,a,m)\end{bmatrix}\in\mathbb R^{d+q},\qquad
\omega^\star=\frac1\eta \begin{bmatrix}\theta^\star\\ \gamma U^\star v^\star\end{bmatrix}.
\]
Then $Q^\star(s,a)/\eta=\chi(s,a,m^\star)^\top\omega^\star$, and the equilibrium policy \eqref{eq:soft-optimal-policy} satisfies
\begin{equation*}
\pi^\star(a|s)=\frac{\exp(\chi(s,a,m^\star)^\top\omega^\star)}{\sum_{b\in\mathcal A}\exp(\chi(s,b,m^\star)^\top\omega^\star)},\quad s\in\mathcal S,\ a\in\mathcal A.
\label{eq:linear-equilibrium-softmax}
\end{equation*}
Motivated by this representation, we define the policy class
\[
\pi_{\omega,m}(a|s)=\frac{\exp(\chi(s,a,m)^\top\omega)}{\sum_{b\in\mathcal A}\exp(\chi(s,b,m)^\top\omega)},
\]
where $\omega$ belongs to a compact convex set $\Omega\subseteq\mathbb R^{d+q}$ containing $\omega^\star$, with
\[
\sup_{\omega\in\Omega} \|\omega\|_2\le R_\omega:=\frac{1}{\eta}\left[R^2+\frac{\gamma^2\vert\mathcal S\vert}{(1-\gamma)^2}R_U^2(R+\eta\log\vert\mathcal A\vert)^2\right]^{1/2}.
\]
Using the empirical population distribution $\widehat m$, we estimate the policy parameter by maximum likelihood:
\begin{equation}
\widehat\pi=\pi_{\widehat\omega,\widehat m},\qquad \widehat\omega\in\argmax_{\omega\in\Omega}\sum_{j=1}^N\left[\chi(s_j,a_j,\wh m)^\top\omega-\log\sum_{b\in\mathcal A}\exp\big(\chi(s_j,b,\wh m)^\top\omega\big)\right],
\label{eq:linear-policy-mle}
\end{equation}
and define log-policy vector estimator $\widehat g=g(\widehat\pi)$.

The softmax parametrization ensures that $\widehat\pi$ has full support and hence $\widehat g$ is well defined. Importantly, our analysis directly controls the log-policy estimation error directly without requiring identifiability of $\omega^\star$. See Theorem~\ref{thm:softmax-policy-estimation} for details.

Substituting $\widehat m$, $\widehat P$, and $\widehat g$ into \eqref{eq:offline-projected-estimator} and \eqref{eq:offline-set-estimator} yields the corresponding point and set estimators, whose finite-sample guarantees are established below.

\begin{theorem}[Finite-sample guarantees under linear transition models]
\label{thm:linear-model-reward-error}
Let Assumptions \ref{assump:ergodic-mixing}, \ref{assump:linear-transition}, and \ref{assump:linear-feature-coverage} hold. Let $\widehat m$, $\widehat\pi$, and $\widehat P$ be the estimators defined in \eqref{eq:empirical-population-measure}, \eqref{eq:linear-ridge-estimator} and \eqref{eq:linear-policy-mle}. For any fixed $\delta\in(0,1)$, define the problem-dependent coefficients
\begin{align*}
    &\mathfrak{M}_{\text{lin}}(MT,\delta):=\sqrt{\tau_{\mathrm{mix}}^\star\bigg(\vert\mathcal S\vert+\log\frac{24}{\delta}\bigg)}\Bigg[\sqrt{\vert\mathcal S\vert\vert\mathcal A\vert}L_\phi R + \frac{\gamma\sqrt{\vert\mathcal S\vert^2\vert\mathcal A\vert}L_\psi R_U(R+\eta\log\vert\mathcal A\vert)}{(1-\gamma)\lambda_\psi}\Bigg]\\[2mm]
    &\qquad\qquad\ + R_\omega\eta(L_\phi+L_\psi)\sqrt{\frac{\tau_{\mathrm{mix}}^\star(\vert\mathcal S\vert+\log(24/\delta))}{m_{\min}\pi_{\min}}}+\eta\sqrt{\frac{\vert\mathcal S\vert\log(1+8MTR_\omega(L_\phi+ L_\psi))}{m_{\min}\pi_{\min}}},\\[3mm]
    &\mathfrak{P}_{\text{lin}}(MT,\delta):=\frac{\gamma\sqrt{\vert\mathcal S\vert^2\vert\mathcal A\vert}(R+\eta\log\vert\mathcal A\vert)}{(1-\gamma)\lambda_\psi }\left[\sqrt{\log\frac{6}{\delta}}+\frac{1}{\sqrt{MT}}\left(\log\frac{6}{\delta}+\lambda R_U\right)\right],\\[3mm]
    &\mathfrak{G}_{\text{lin}}(MT,\delta):=\frac{\eta}{\sqrt{m_{\min}\pi_{\min}}}\sqrt{(d+q)\log(1+8\sqrt{2}MTR_\omega)+\log\frac{12}{\delta}+1}.
\end{align*}
Consider the least-squares estimator $\widehat\theta$ and the identified-set estimator $\widehat\Theta_\alpha$ defined previously. For any $\delta\in(0,1)$ and all sufficiently large sample size $MT$, the following conclusions hold.
\begin{itemize}[leftmargin=5mm]
\item[(i)] \textbf{Point estimation.}
Suppose the identifiability condition \eqref{eq:identifiability-smallest-sv} holds. Then with probability at least $1-\delta$,
\begin{equation*}
\|\widehat\theta-\theta^\star\|_2=\mathcal{O}\left(\frac{\mathfrak{M}_{\text{lin}}(MT,\delta)+\mathfrak{P}_{\text{lin}}(MT,\delta)+\mathfrak{G}_{\text{lin}}(MT,\delta)}{\kappa\sqrt{MT}}\right).
\end{equation*}

\item[(ii)] \textbf{Set estimation.} Let Assumption~\ref{assump:strict-feasibility} hold. Choose a sufficiently large confidence radius $\ol\Delta_R$ such that
\begin{equation*}
\ol\Delta_R\asymp\frac{\mathfrak{M}_{\text{lin}}(MT,\delta)+\mathfrak{P}_{\text{lin}}(MT,\delta)+\mathfrak{G}_{\text{lin}}(MT,\delta)}{\sqrt{MT}},\label{eq:linear-model-det-radius}
\end{equation*}
and choose $\alpha=\overline\Delta_R^2$. Then
\[
\mathbb P\left(\Theta_{\mathrm{id}}\subseteq\widehat\Theta_\alpha\right)\ge1-\delta.
\]
If $A\neq 0$, and $\kappa_+$ is the smallest positive singular value of $A$, then, on the same event, 
\[
\begin{aligned}
d_{\mathrm H}(\widehat\Theta_\alpha,\Theta_{\mathrm{id}})=\mathcal O\bigg(\frac{C_\Theta}
{\kappa_+\sqrt{MT}}\big[\mathfrak{M}_{\text{lin}}(MT,\delta)+\mathfrak{P}_{\text{lin}}(MT,\delta)+\mathfrak{G}_{\text{lin}}(MT,\delta)\big]\bigg).
\end{aligned}
\]
\end{itemize}
Here $\mathcal{O}(\cdot)$ hides only universal numerical constants.
\end{theorem}
\begin{proof}
See Appendix~\S\ref{append:proof-linear-model-reward-error}.
\end{proof}

The error bounds in Theorem~\ref{thm:linear-model-reward-error} decompose the statistical error into three components. The coefficient $\mathfrak{M}_{\mathrm{lin}}$ captures the direct effect of population estimation errors on reward features and their propagation through transition and policy estimation, with the mixing time $\tau_{\mathrm{mix}}^\star$ governing the effect of temporal dependence. The coefficient $\mathfrak{P}_{\mathrm{lin}}$ accounts for transition sampling errors and ridge regularization bias, with $\lambda_\psi$ governing the conditioning of the regression problem. The coefficient $\mathfrak{G}_{\mathrm{lin}}$ reflects the statistical complexity of the softmax policy class, depending on the augmented feature dimension $d+q$ instead of space size $\sqrt{|\mathcal S||\mathcal A|^2}$. In particular, compared with the corresponding coefficient $\mathfrak{G}_{\mathrm{freq}}$ in Theorem~\ref{thm:ergodic-offline-reward-convergence}, the dependence on the coverage lower bound improves from $1/(m_{\min}\pi_{\min})$ to $1/\sqrt{m_{\min}\pi_{\min}}$, suggesting a potential advantage of the linear-model estimator under limited state-action coverage.

For fixed problem parameters, confidence level $1-\delta$, and ridge penalty $\lambda=\mathcal O(1)$, coefficients $\mathfrak{M}_{\mathrm{lin}}$ and $\mathfrak{G}_{\mathrm{lin}}$ grow at most as $\mathcal O(\sqrt{\log(MT)})$, while $\mathfrak{P}_{\mathrm{lin}}$ remains bounded. Consequently, both point and identified-set estimators achieve the $\widetilde{\mathcal O}((MT)^{-1/2})$ convergence rate. Compared with frequency estimators, linear-model estimators exploit shared feature structure across state-action pairs and can therefore improve estimation accuracy when the feature representation is sufficiently informative and low-dimensional. We examine these benefits empirically in \S\ref{sec:numerical-experiments}.

\subsection{Minimax Lower Bounds and Statistical Optimality}\label{sec:minimax-mfg}
Having established finite-sample guarantees for both frequency-based and linear-model estimators in \S\ref{sec:imfg-finite-sample}, we now investigate whether their sample-size dependence can be improved. 

Using Le Cam's two-point method \citep{yu1997assouad}, we establish minimax lower bounds for point and identified-set estimation over all measurable estimators based on offline equilibrium demonstrations.

\begin{theorem}[Minimax lower bounds for stationary inverse MFGs]\label{thm:minimax-lower-bound}
	Fix finite state and action spaces $\mathcal S$ and $\mathcal A$, with $|\mathcal S|\ge1$ and $|\mathcal A|\ge2$, a discount factor $\gamma\in(0,1)$, and an entropy coefficient $\eta>0$. Let $\Theta\subset\mathbb R^d$ be a compact, convex set with nonempty interior. Suppose we observe $M$ independent stationary equilibrium trajectories of length $T$.
	
	Let $\mathfrak G$ denote the class of stationary entropy-regularized MFGs with linearly parameterized rewards and transition kernels satisfying the boundedness and Lipschitz feature assumptions. Then the following statements hold.
	\begin{itemize}[itemsep=-1pt,topsep=0pt,leftmargin=8mm]
		\item[(i)] \textbf{Identified-set estimation.} There exists a subclass $\mathfrak G_{\rm set}\subset\mathfrak G$, satisfying:
		\begin{enumerate}[itemsep=-1pt,topsep=-1pt,leftmargin=5mm]
			\item Each MFG $\mathcal G\in\mathfrak{G}_{\mathrm{set}}$ admits a unique equilibrium $(m_{\mathcal G}^\star,\pi_{\mathcal G}^\star)$ satisfying Assumption~\ref{assump:ergodic-mixing}.
			\item The identification matrices $A_{\mathcal G}=\Pi_D^\perp(m_{\mathcal G}^\star)F(m_{\mathcal G}^\star)$ are nonzero, and their smallest positive singular values are uniformly bounded away from $0$: $\inf_{\mathcal G\in\mathfrak G_{\rm set}}\sigma_+(A_{\mathcal G})>0$.
			\item The identified sets $\Theta_{\mathrm{id}}(\mathcal G)$ satisfy Assumption~\ref{assump:strict-feasibility}, with uniformly bounded identification geometry constants: $\sup_{\mathcal G\in\mathfrak{G}_{\mathrm{set}}}C_\Theta(\mathcal G)<\infty.$
		\end{enumerate}
		Moreover, there exists $c_{\rm set}>0$ such that, for all sufficiently large $MT$,
		\begin{equation*}
			\inf_{\widehat\Theta}\sup_{\mathcal G\in\mathfrak G_{\rm set}}\mathbb E_{\mathcal G}\left[d_{\rm H}\bigl(\widehat\Theta,\Theta_{\rm id}(\mathcal G)\bigr)\right]\ge\frac{c_{\rm set}}{\sqrt{MT}}.
		\end{equation*}
		
		\item[(ii)] \textbf{Point estimation.} If $d\le|\mathcal S|(|\mathcal A|-1)$, there exists a subclass $\mathfrak G_{\rm pt}\subset\mathfrak G$ satisfying:
		\begin{enumerate}[itemsep=-1pt,topsep=-1pt,leftmargin=5mm]
			\item Each MFG $\mathcal G\in\mathfrak{G}_{\mathrm{pt}}$ admits a unique equilibrium $(m_{\mathcal G}^\star,\pi_{\mathcal G}^\star)$ satisfying Assumption~\ref{assump:ergodic-mixing}.
			\item The identification matrices $A_{\mathcal G}=\Pi_D^\perp(m_{\mathcal G}^\star)F(m_{\mathcal G}^\star)$ have full column rank, and their smallest singular values are uniformly bounded away from $0$: $\inf_{\mathcal G\in\mathfrak G_{\rm pt}}\sigma_{\min}(A_{\mathcal G})>0$.
		\end{enumerate}
		Moreover, there exists $c_{\rm pt}>0$ such that, for all sufficiently large $MT$,
		\begin{equation*}
			\inf_{\widehat\theta}\sup_{\mathcal G\in\mathfrak G_{\rm pt}}\mathbb E_{\mathcal G}\left[\|\widehat\theta-\theta^\star(\mathcal G)\|_2\right]\ge\frac{c_{\rm pt}}{\sqrt{MT}}.
		\end{equation*}
	\end{itemize}
	Both infima range over all measurable estimators based on the complete offline dataset. The positive constants $c_{\rm set}$ and $c_{\rm pt}$ may depend on the fixed model classes but not on $M$ or $T$.
\end{theorem}

Theorem~\ref{thm:minimax-lower-bound} establishes that, in the offline setting, the $(MT)^{-1/2}$ sample-size dependence is unavoidable in the minimax sense, even for MFGs with linear transition models, ergodic equilibrium dynamics, and well-conditioned identification matrices. Importantly, these lower bounds match the sample-size exponent of our preceding finite-sample upper bounds: the frequency-based estimators (Theorem~\ref{thm:ergodic-offline-reward-convergence}) achieve the $(MT)^{-1/2}$ rate at any fixed confidence level, while the linear-model estimators (Theorem~\ref{thm:linear-model-reward-error}) achieve the same rate up to logarithmic factors. Thus, no estimator can attain a uniformly faster sample-size exponent than our method in the minimax sense.

\paragraph{Statistical optimality.} To compare the expected-risk lower bounds with our high-probability upper bounds in Theorems \ref{thm:ergodic-offline-reward-convergence} and \ref{thm:linear-model-reward-error}, we write $N=MT$ and let $\mathcal L_N$ denote either the Euclidean point-estimation loss $\Vert\wh\theta_N-\theta^\star\Vert_2$ or the Hausdorff identified-set loss $d_\mathrm{H}(\wh\Theta_N,\Theta_{\mathrm{id}})$. Under uniform regularity and identification conditions over a model class $\mathfrak G_0$, the preceding theorems yield
\[
\sup_{\mathcal G\in\mathfrak G_0}\mathbb P_{\mathcal G}(\mathcal L_N>B_N(\delta))\le\delta,\qquad\text{where}\ B_N(\delta)=\mathcal O\left(\sqrt{\frac{\log N+\log(1/\delta)}{N}}\right)
\]
Since $\Theta$ is compact, the estimators can be chosen to take values in $\Theta$ (or nonempty subsets thereof), so that $\mathcal L_N\le \operatorname{diam}(\Theta)<\infty$. Consequently,
\[
\sup_{\mathcal G\in\mathfrak G_0}\mathbb E_{\mathcal G}[\mathcal L_N]\le B_N(\delta)+\delta\operatorname{diam}(\Theta).
\]
Choosing $\delta=N^{-1}$ gives
\begin{equation}
\sup_{\mathcal G\in\mathfrak G_0}\mathbb E_{\mathcal G}[\mathcal L_N]=\mathcal O\left(\sqrt{\frac{\log N}{N}}\right)+\frac{\operatorname{diam}(\Theta)}{N}=\widetilde{\mathcal O}(N^{-1/2}).\label{eq:expected-empirical-risk}
\end{equation}
Therefore, for any uniformly regular model classes $\mathfrak G_0$ containing the corresponding hard subclass constructed in Theorem~\ref{thm:minimax-lower-bound}, we have the following inequality chain for all sufficiently large $N$:
\[
	\underbrace{\Omega(N^{-1/2})}_{\text{Minimax lower bound}}
	\;\lesssim\;\underbrace{
		\inf_{\widehat{\mathcal T}}\sup_{\mathcal G\in\mathfrak G_0}\mathbb E_{\mathcal G}\,\ell(\widehat{\mathcal T},\mathcal T(\mathcal G))
	}_{\text{Minimax risk}}
	\;\le\;\underbrace{
		\sup_{\mathcal G\in\mathfrak G_0}\mathbb E_{\mathcal G}[\mathcal L_N]
	}_{\text{Our estimator}}
	\;\lesssim\;\underbrace{
		\widetilde{\mathcal O}(N^{-1/2})
	}_{\text{Statistical upper bound}}.
\]
Here $\mathcal T(\mathcal G)$ denotes the reward parameter or its identified set, and $\ell$ denotes the corresponding Euclidean or Hausdorff loss. Hence, both estimation frameworks achieve the minimax-optimal sample-size exponent, up to logarithmic factors.

\section{Non-stationary Inverse Mean-Field Games}\label{sec:nonstat-inverse-mfg}
We now extend our inverse learning framework to finite-horizon MFGs with time-dependent rewards, transition dynamics, policies, and population distributions. We first formulate finite-horizon entropy-regularized MFGs and characterize their equilibria (\S\ref{subsec:finite-horizon-mfg}). We then establish joint reward identification (\S\ref{subsec:finite-horizon-identifiability}) and develop point and identified-set estimators with finite-sample guarantees (\S\ref{sec:fh-reward-estimation}). Finally, we establish minimax lower bounds and investigate the dependence of statistical complexity on the planning horizon (\S\ref{sec:minimax-fh-mfg}).

\subsection{Finite-Horizon Mean-Field Games with Non-stationary Dynamics}
\label{subsec:finite-horizon-mfg}
We first introduce the finite-horizon non-stationary counterpart of the entropy-regularized MFG in \S\ref{sec:preliminaries} and characterize its equilibrium.

\begin{definition}[Finite-horizon entropy-regularized MFG]
\label{def:finite-horizon-mfg}
Let $\mathcal S$ and $\mathcal A$ be finite state and action spaces, respectively, and let $H\geq 1$ be a finite horizon. Consider a mean-field game
\[
    \mathcal G
    =
    \big(
        \mathcal S,\mathcal A,H,m_1,
        \{P_h\}_{h=1}^{H},
        \{r_h\}_{h=1}^{H},
        \gamma,\eta
    \big),
\]
where
\begin{itemize}[topsep=2pt,itemsep=-3pt]
\item $m_1\in\mathcal P(\mathcal S)$ is the prescribed initial population distribution;
\item $P_h:\mathcal S\times\mathcal A\times\mathcal P(\mathcal S)\to\mathcal P(\mathcal S)$ is the transition kernel at time $h$;
\item $r_h:\mathcal S\times\mathcal A\times\mathcal P(\mathcal S)\to\mathbb R$ is the reward function at time $h$;
\item $\gamma\in(0,1]$ is the discount factor and
    $\eta>0$ is the entropy regularization coefficient.
\end{itemize}
A non-stationary Markov policy is a sequence $\boldsymbol{\pi}=(\pi_h)_{h=1}^{H},$ where $\pi_h:\mathcal S\to\mathcal P(\mathcal A)$, and a population distribution flow is a sequence $\boldsymbol{m}=(m_h)_{h=1}^{H+1},$ where $m_h\in\mathcal P(\mathcal S)$.

Given an exogenous population flow $\boldsymbol{\mu}=(\mu_h)_{h=1}^{H+1}$ with $\mu_1=m_1$, a representative agent following policy $\boldsymbol{\pi}$ receives the entropy-regularized expected cumulative reward
\begin{equation*}
\label{eq:finite-horizon-objective}
J_\eta(\boldsymbol{\pi};\boldsymbol{\mu})=\mathbb E^{\boldsymbol{\pi},\boldsymbol{\mu}}\left[\sum_{h=1}^{H}\gamma^{h-1}\left(r_h(s_h,a_h,\mu_h)+\eta\mathcal H(\pi_h(\cdot| s_h))\right)\right],
\end{equation*}
and the expectation is taken under $s_1\sim m_1$, and $a_h\sim\pi_h(\cdot| s_h)$, $s_{h+1}\sim P_h(\cdot| s_h,a_h,\mu_h)$ for $h\in[H]$.
We adopt zero terminal reward $r_{H+1}\equiv 0$ for simplicity.
\end{definition}

\paragraph{Non-stationary equilibria.} For a prescribed population flow $\boldsymbol\mu=(\mu_h)_{h=1}^{H+1}$, the representative agent solves a finite-horizon entropy-regularized MDP. With terminal condition $V_{H+1}^{\boldsymbol\mu}\equiv0$, the soft Bellman equations give the backward recursion, for $h=H,\ldots,1$,
\begin{equation}
\label{eq:finite-horizon-soft-bellman}
\begin{aligned}
Q_h^{\boldsymbol{\mu}}(s,a)&=r_h(s,a,\mu_h)+\gamma\sum_{s'\in\mathcal S}P_h(s'\mid s,a,\mu_h)V_{h+1}^{\boldsymbol{\mu}}(s'),\\
V_h^{\boldsymbol{\mu}}(s)&=\eta\log\sum_{a\in\mathcal A}\exp\left(\frac{Q_h^{\boldsymbol{\mu}}(s,a)}{\eta}\right).
\end{aligned}
\end{equation}
The corresponding optimal policy is
\begin{equation}
\label{eq:finite-horizon-soft-policy}
    \pi_h^{\boldsymbol{\mu}}(a|s)=\frac{\exp\big(Q_h^{\boldsymbol{\mu}}(s,a)/\eta\big)}{\sum_{b\in\mathcal A} \exp\big(Q_h^{\boldsymbol{\mu}}(s,b)/\eta\big)},\quad s\in\mathcal S,\ a\in\mathcal A.
\end{equation}
As in the stationary setting, the statewise optimal policy is unique and has full support at every step $h$. Denote the resulting best response by
\[
    \operatorname{SoftBR}_\eta(\boldsymbol{\mu})=(\pi_h^{\boldsymbol{\mu}})_{h=1}^{H}.
\]
On the other hand, for a given policy sequence $\boldsymbol{\pi}$, the population distribution evolves according to the McKean-Vlasov equation
\begin{equation}\label{eq:finite-horizon-population}
m_{h+1}(s')=\sum_{s\in\mathcal S}\sum_{a\in\mathcal A}m_h(s)\pi_h(a| s)P_h(s'| s,a,m_h),\qquad h=1\ldots,H,
\end{equation}
with initial distribution $m_1$. We denote this population evolution mapping by $\Lambda_H(\boldsymbol{\pi})=\boldsymbol{m}$. Then we can characterize the Nash equilibrium of the non-stationary game.

\begin{definition}[Finite-horizon mean-field equilibrium]
\label{def:finite-horizon-mfe}
A pair of sequences
\[
(\boldsymbol{\pi}^\star,\boldsymbol{m}^\star)=\left((\pi_h^\star)_{h=1}^{H},(m_h^\star)_{h=1}^{H+1}\right)
\]
is an entropy-regularized mean-field equilibrium (MFE) if it satisfies
\begin{equation}
\boldsymbol{\pi}^\star=\operatorname{SoftBR}_\eta(\boldsymbol{m}^\star),\qquad \boldsymbol{m}^\star=\Lambda_H(\boldsymbol{\pi}^\star).
\label{eq:finite-horizon-mfe}
\end{equation}
\end{definition}

As in Definition~\ref{def:regularized-mfg-equilibrium}, these conditions express individual optimality and population consistency. In contrast to the stationary case \eqref{eq:regularized-mfg-equilibrium}, the equilibrium couples a backward Bellman recursion with forward population evolution. The following existence result is the finite-horizon, non-stationary counterpart of Theorem~\ref{thm:regularized-mfg-existence}.

\begin{theorem}[Existence of finite-horizon MFE]
\label{thm:finite-horizon-mfe-existence}
Suppose that $\mathcal S$ and $\mathcal A$ are finite, and for every $h\in[H]$, $s,s'\in\mathcal S$, and $a\in\mathcal A$, the mappings
\[
    m\mapsto r_h(s,a,m), \qquad m\mapsto P_h(s'\mid s,a,m)
\]
are continuous on $\mathcal P(\mathcal S)$. Then, for any $\gamma\in(0,1]$, $\eta>0$ and prescribed $m_1\in\mathcal P(\mathcal S)$, the finite-horizon entropy-regularized MFG admits at least one mean-field equilibrium $(\boldsymbol{\pi}^\star,\boldsymbol{m}^\star)$.
\end{theorem}

\begin{remark}[Existence versus uniqueness]\label{rem:finite-horizon-uniqueness}
Although the best response for a prescribed population flow is unique,  the coupled equilibrium system \eqref{eq:finite-horizon-mfe} may admit multiple solutions. As in the stationary setting, our inverse learning framework does not require equilibrium uniqueness.
\end{remark}

\subsection{Reward Identification}
\label{subsec:finite-horizon-identifiability}
As in \S\ref{sec:inverse-formulation}, we first consider exact identification from an observed equilibrium sequence $(\boldsymbol\pi^\star,\boldsymbol m^\star)$, with $(P_h)_{h=1}^H$, $\gamma$, and $\eta$ known. We adopt the linear reward model of Assumption~\ref{assump:linear-reward} at each step,
\begin{equation*}
\label{eq:fh-linear-reward}
    r_{\theta_h}(s,a,m)=\phi(s,a,m)^\top\theta_h,\qquad h\in[H],
\end{equation*}
where the shared feature map $\phi:\mathcal S\times\mathcal A \times\mathcal P(\mathcal S)\to\mathbb R^d$ satisfies the same boundedness and Lipschitz conditions. The unknown reward parameters are collected into
\[
\boldsymbol{\theta}=(\theta_1,\cdots,\theta_H)\in\Theta:=\prod_{h=1}^{H}\Theta_h\subseteq\mathbb R^{Hd},
\]
where each $\Theta_h\subseteq\mathbb R^d$ is compact. We denote the generating parameter by $\boldsymbol\theta^\star$. Our goal is to characterize all reward parameters that are consistent with the observed equilibrium.

\paragraph{Linear characterization of the equilibrium.} In finite-horizon entropy regularized MFGs, combining \eqref{eq:finite-horizon-soft-bellman} and \eqref{eq:finite-horizon-soft-policy} gives the stepwise equilibrium identity
\begin{equation*}
r_h(s,a,m^\star_h)+\gamma\sum_{s'\in\mathcal S}P_h(s'|s,a,m^\star_h)V^\star_{h+1}(s')-V^\star_h(s)=\eta\log\pi^\star_h(a|s),\qquad h=1,\cdots,H.\label{eq:fh-mfg-soft-bellman}
\end{equation*}
Using matrices $F(m)$, $P_h(m)$, $E$, and log-policy vector $g(\pi)$ as defined in \S\ref{sec:inverse-formulation}, with the transition matrix now indexed by step $h$, we obtain
\begin{equation}
\label{eq:fh-linear-bellman}
    F(m_h^\star)\theta_h^\star-EV_h^\star+\gamma P_h(m_h^\star)V_{h+1}^\star=g(\pi_h^\star), \qquad h\in[H],
\end{equation}
where $V_h^\star\in\mathbb R^{|\mathcal S|}$ is the equilibrium value function and $V_{H+1}^\star\equiv 0$. To combine these conditions, introduce the block-diagonal feature matrix
\[
\mathbf F(\boldsymbol{m})= \operatorname{diag}\big\{F(m_1),\ldots,F(m_H)\big\}\in\mathbb R^{H|\mathcal S||\mathcal A|\times Hd},
\]
and the block-bidiagonal matrix $\mathbf D(\boldsymbol{m})\in\mathbb R^{H|\mathcal S||\mathcal A|\times H|\mathcal S|}$ by
\begin{equation}
\label{eq:fh-D-matrix}
\mathbf D(\boldsymbol{m})=\begin{bmatrix}
E & -\gamma P_1(m_1) & & &\\
 & E & -\gamma P_2(m_2) & &\\
 &   & \ddots & \ddots &\\
 &   &        & E & -\gamma P_{H-1}(m_{H-1})\\
 &   &        &   & E
\end{bmatrix}.
\end{equation}
Define
\[
    \mathbf v^\star=\begin{bmatrix}
    V_1^\star\\ \vdots \\ V_H^\star
    \end{bmatrix},\qquad
    \mathbf g(\boldsymbol{\pi})=\begin{bmatrix}
        g(\pi_1)\\ \vdots\\ g(\pi_H)
    \end{bmatrix}.
\]
Stacking the stepwise equations \eqref{eq:fh-linear-bellman} gives the joint inverse Bellman system
\begin{equation}
\label{eq:fh-stacked-linear-system}
    \mathbf F(\boldsymbol{m}^\star)\boldsymbol{\theta}^\star
    -\mathbf D(\boldsymbol{m}^\star)\mathbf v^\star=\mathbf g(\boldsymbol{\pi}^\star).
\end{equation}
As in the stationary case, define the orthogonal projector onto the orthogonal complement of $\operatorname{Im}(\mathbf D(\boldsymbol{m}^\star))$ by
\begin{equation*}
    \boldsymbol{\Pi}_{\mathbf D}^{\perp}(\boldsymbol{m}^\star)=I_{H|\mathcal S||\mathcal A|} - \mathbf D(\boldsymbol{m}^\star)\mathbf D(\boldsymbol{m}^\star)^\dagger.
\end{equation*}
Applying this projector to \eqref{eq:fh-stacked-linear-system} eliminates the nuisance value functions, yielding
\begin{equation}
\label{eq:fh-projected-system}
    \boldsymbol{\Pi}_{\mathbf D}^{\perp}(\boldsymbol{m}^\star)
    \mathbf F(\boldsymbol{m}^\star)\boldsymbol{\theta}^\star
    =\boldsymbol{\Pi}_{\mathbf D}^{\perp}(\boldsymbol{m}^\star)\mathbf g(\boldsymbol{\pi}^\star).
\end{equation}
The temporal coupling is captured by the off-diagonal blocks of $\mathbf D$. Thus, a single projection eliminates the entire sequence of nuisance value functions.

\begin{definition}[Identifiable reward parameters]
\label{def:fh-identifiability}
Given an observed MFE
$(\boldsymbol{\pi}^\star,\boldsymbol{m}^\star)$,
define the \textit{identified set}
\[
\Theta_{\mathrm{id}}(\boldsymbol{\pi}^\star,\boldsymbol{m}^\star)=\left\{\boldsymbol{\theta}\in\Theta:(\boldsymbol{\pi}^\star,\boldsymbol{m}^\star)\text{ is an MFE under }\boldsymbol{\theta}\right\}.
\]
The reward parameter $\boldsymbol{\theta}^\star$ is said to be \textit{identifiable} if  $\Theta_{\mathrm{id}}(\boldsymbol{\pi}^\star,\boldsymbol{m}^\star)=\{\boldsymbol{\theta}^\star\}$.
\end{definition}
We next show that the projected linear system \eqref{eq:fh-stacked-linear-system} completely characterizes the set of reward parameters consistent with the observed MFE.

\begin{theorem}[Joint reward identifiability]
\label{thm:fh-identifiability}
Suppose that $(\boldsymbol{\pi}^\star,\boldsymbol{m}^\star)$ is an MFE generated by some $\boldsymbol{\theta}^\star\in\Theta$. Then the identified set is
\begin{equation}
\label{eq:fh-identification-set}
\Theta_{\mathrm{id}}(\boldsymbol{\pi}^\star,\boldsymbol{m}^\star)
=\left\{\boldsymbol{\theta}\in\Theta:
\boldsymbol{\Pi}_{\mathbf D}^{\perp}(\boldsymbol{m}^\star)\mathbf F(\boldsymbol{m}^\star)\boldsymbol{\theta}
=\boldsymbol{\Pi}_{\mathbf D}^{\perp}(\boldsymbol{m}^\star)\mathbf g(\boldsymbol{\pi}^\star)\right\}.
\end{equation}
In particular, if $\boldsymbol{\theta}^\star\in\operatorname{int}\Theta$, then $\boldsymbol{\theta}^\star$ is identifiable if and only if
\begin{equation*}
\label{eq:fh-rank-condition}
    \operatorname{rank}
    \left(
        \boldsymbol{\Pi}_{\mathbf D}^{\perp}(\boldsymbol{m}^\star)
        \mathbf F(\boldsymbol{m}^\star)
    \right)=Hd.
\end{equation*}
If $\boldsymbol{\theta}^\star\notin\operatorname{int}\Theta$, the rank condition remains sufficient, but is not necessarily required.
\end{theorem}

Theorem~\ref{thm:fh-identifiability} characterizes the joint reward parameters compatible with a finite-horizon equilibrium through the projected system \eqref{eq:fh-projected-system}. As in Theorem~\ref{thm:reward-identification}, the identified set is the intersection of the parameter domain with an affine space. Here, however, the null directions of the joint projected system can couple reward parameters across steps. Since the projection eliminates $H|\mathcal S|$ dimensions, point identification at an interior parameter still requires $d\leq|\mathcal S|(|\mathcal A|-1)$. Appendix~\S\ref{append:proof-nonstationary-identifiability} gives a detailed proof.

\subsection{Reward Estimation}\label{sec:fh-reward-estimation}
We now extend the two-stage estimation framework of \S\ref{sec:offline-imfg} by estimating the equilibrium quantities at each decision step and fitting the joint projected system \eqref{eq:fh-projected-system}.

\paragraph{Offline setting.}
We observe $N$ independent trajectories $\{\tau^{(i)}\}_{i=1}^N$ from the same equilibrium $(\boldsymbol\pi^\star,\boldsymbol m^\star)$, with
\[
\tau^{(i)}=(s_1^{(i)},a_1^{(i)},\ldots,s_H^{(i)},a_H^{(i)},s_{H+1}^{(i)}),\qquad i=1,\cdots,N.
\]
At each fixed $h\in[H]$, the triples $\{(s_h^{(i)},a_h^{(i)},s_{h+1}^{(i)})\}_{i=1}^N$ are i.i.d., with
\[
\mathbb P(s_h=s,a_h=a,s_{h+1}=s') =m_h^\star(s)\pi_h^\star(a\,|\, s)P_h(s'\,|\, s,a,m_h^\star).
\]
The feature map $\phi$, parameter set $\Theta$, discount factor $\gamma$, and entropy parameter $\eta$ are known, while the rewards, equilibrium quantities, and transition kernels are unobserved. Observations at different steps of the same trajectory need not be independent. 

\subsubsection{Point and Identified-Set Estimators}\label{sec:fh-estimators}
For the statistical inference, we assume the parameter space $\Theta$ is nonempty, compact, and convex, with $\max_{h\in[H]}\|\theta_h\|_2\leq R$ for all $\boldsymbol\theta\in\Theta$. At each step $h\in[H]$, let $\widehat m_h$, $\widehat\pi_h$, and $\widehat P_h$ estimate the population $m_h^\star$, policy $\pi_h^\star$, and transition $P_h(m_h^\star)$, respectively, with $\widehat\pi_h$ having full support. Form
\[
\widehat{\mathbf F}=\operatorname{diag}\left\{F(\widehat m_1),\cdots,F(\widehat m_H)\right\}\qquad \text{and}\qquad\widehat{\mathbf g}=\big(g(\widehat\pi_1),\cdots,g(\widehat\pi_H)\big),
\]
and construct $\widehat{\mathbf D}$ by replacing the transition blocks $P_h(m_h^\star)$ in \eqref{eq:fh-D-matrix} with their estimates $\wh P_h$, together with orthogonal projector $\boldsymbol\Pi_{\widehat{\mathbf D}}^\perp=I-\widehat{\mathbf D}\widehat{\mathbf D}^\dagger$. 

As in the stationary case, we minimize the empirical squared residual for point estimation
\begin{equation}
\widehat L(\boldsymbol{\theta})
=\left\|\boldsymbol{\Pi}_{\widehat{\mathbf D}}^\perp
\left(\widehat{\mathbf F}\boldsymbol{\theta}-\widehat{\mathbf g}\right)\right\|_2^2,\qquad
\widehat{\boldsymbol\theta}\in\arg\min_{\boldsymbol{\theta}\in\Theta}
\widehat L(\boldsymbol{\theta}), \label{eq:fh-point-estimator-main-body}
\end{equation}
and threshold it to estimate the full identified set,
\begin{equation}
	\widehat\Theta_\alpha=\{\boldsymbol{\theta}\in\Theta:\widehat L(\boldsymbol{\theta})\le\alpha\}.\label{eq:fh-identified-set-estimator}
\end{equation}
The deterministic stability bounds in Theorems~\ref{thm:fh-point-estimation} and~\ref{thm:fh-confidence} (see Appendix~\S\ref{append:fh-inverse-stability}) extend the stationary perturbation analysis to the joint estimators. To cover the full identified set, we choose $\alpha=\overline\Delta_{H,R}^2$, where $\overline\Delta_{H,R}$ is a high-probability upper bound on the residual norm over the identified set. As before, a quantitative Hausdorff bound is obtained under the following strict feasibility condition, which is the finite-horizon counterpart of Assumption~\ref{assump:strict-feasibility}.

\begin{assumption}[Strict feasibility]\label{assump:fh-strict-feasibility}
Let the parameter space $$\Theta\subseteq\{(\theta_1,\cdots,\theta_H):\theta_h\in\bbR^d\ \text{and}\ \|\theta_h\|_2\leq R,\ h=1,\cdots,H\}\subset\bbR^{Hd}$$ be nonempty, compact, and convex. Suppose $\Theta_{\mathrm{id}}\cap\operatorname{int}(\Theta)\neq\emptyset$. 
Define the \emph{identification geometry constant}
\[
C_\Theta:=1+\frac{\operatorname{diam}(\Theta)}{\rho_{\mathrm{id}}},\qquad \text{where}\ \rho_{\mathrm{id}}:=\max_{\,\theta^\circ\in\Theta_{\mathrm{id}}}\operatorname{dist}(\theta^\circ,\partial\Theta)>0.
\]
\end{assumption}

Assumption~\ref{assump:fh-strict-feasibility} extends Assumption~\ref{assump:strict-feasibility} to the joint parameter space across all decision steps $h\in[H]$. The interior feasibility radius $\rho_{\mathrm{id}}$ measures the largest Euclidean ball centered at a compatible joint parameter and contained in $\Theta$, while $C_\Theta$ characterizes the geometric sensitivity of the joint identified set to estimation errors.

\paragraph{Reward function and reward set estimation.}
For each parameter $\boldsymbol\theta=(\theta_h)_{h=1}^H\in\Theta$, write $\boldsymbol r_{\boldsymbol\theta}=(r_{\theta_h})_{h=1}^H$ for the corresponding sequence of reward functions. We measure the distance between two reward sequences by
\[
\|\boldsymbol r-\boldsymbol r'\|_{2,\infty}:=\sqrt{\sum_{h=1}^H\|r_h-r_h'\|_\infty^2},
\]
By Assumption~\ref{assump:linear-reward}, under point identification, the reward estimation error satisfies
\begin{equation}
\begin{aligned}
\|\boldsymbol r_{\widehat{\boldsymbol\theta}}-\boldsymbol r_{\boldsymbol\theta^\star}\|_{2,\infty}\leq\sqrt{\sum_{h=1}^H\|\wh\theta_h-\theta_h^\star\|_2^2}=\|\widehat{\boldsymbol\theta}-\boldsymbol\theta^\star\|_2.
\end{aligned}\label{eq:fh-reward-function-error}
\end{equation}
Under partial identification, define the identified reward set and its estimator by
\[
\mathcal R_{\mathrm{id}}:=\{\boldsymbol r_{\boldsymbol\theta}:\boldsymbol\theta\in\Theta_{\mathrm{id}}\},\qquad
\widehat{\mathcal R}_\alpha:=\{\boldsymbol r_{\boldsymbol\theta}:\boldsymbol\theta\in\widehat\Theta_\alpha\}.
\]
Then $\Theta_{\mathrm{id}}\subseteq\widehat\Theta_\alpha$ implies $\mathcal R_{\mathrm{id}}\subseteq\widehat{\mathcal R}_\alpha$. Moreover, let $d_{\mathrm H,2,\infty}$ denote the Hausdorff distance induced by $\|\cdot\|_{2,\infty}$. By \eqref{eq:fh-reward-function-error},
\begin{equation*}
d_{\mathrm H,2,\infty}(\widehat{\mathcal R}_\alpha,\mathcal R_{\mathrm{id}}) \leq d_{\mathrm H}(\widehat\Theta_\alpha,\Theta_{\mathrm{id}}).
\label{eq:fh-reward-set-error}
\end{equation*}
Thus, for a fixed horizon, the parameter-space coverage and convergence guarantees carry over to the corresponding reward functions and identified reward sets.

\subsubsection{Analysis of Frequency-Based Estimators}
As in the stationary setting \S\ref{sec:frequency-imfg}, we use empirical frequencies to estimate the equilibrium population, policy, and transition matrices. Here, the estimators are constructed separately at each decision step using observations from the $N$ independent trajectories, allowing us to establish finite-sample guarantees without mixing assumptions. For step $h\in[H+1]$, the empirical population distribution $\wh m_h$ is
\begin{equation}
\widehat m_h(s)=\frac1N\sum_{i=1}^N\mathbf 1\{s_h^{(i)}=s\}.\label{eq:fh-empirical-population}
\end{equation}
Define
\[
\rho_h^\star(s,a)=m_h^\star(s)\pi_h^\star(a\mid s),\qquad
\widehat\rho_h(s,a)=\frac1N\sum_{i=1}^N\mathbf 1\{s_h^{(i)}=s,a_h^{(i)}=a\}.
\]
The conditional frequency estimators at each decision step are
\begin{equation}
\widehat\pi_h(a|s)=\frac{\widehat\rho_h(s,a)}{\widehat m_h(s)},\qquad\widehat P_h(s'|s,a)=\frac{\sum_{i=1}^N\mathbf 1\{s_h^{(i)}=s,\,a_h^{(i)}=a,\,s_{h+1}^{(i)}=s'\}}{N\widehat\rho_h(s,a)}.\label{eq:fh-empirical-policy-transition}
\end{equation}

To estimate the conditional frequencies at every step, we require state coverage throughout the horizon. The stationary positivity assumption is extended to every decision step.

\begin{assumption}[Positivity]\label{assump:fh-measure-positivity}
At each step $h\in[H]$, the equilibrium population distribution $m_h^\star\in\mathcal P(\mathcal S)$ has positive probability on each state:
\begin{equation*}
    m_{\min}=\min_{h\in[H],s\in\mathcal S}m_h^\star(s)>0.
\end{equation*}
\end{assumption}
Full support of the entropy-regularized policies $(\pi_h^\star)_{h\in[H]}$ further implies positive action and state-action probabilities:
\[
\pi_{\min}:=\min_{h\in[H],s\in\mathcal S,a\in\mathcal A}\pi_h^\star(a|s)>0,\qquad \rho_{\min}:=\min_{h\in[H],s\in\mathcal S,a\in\mathcal A}\rho_h^\star(s,a)>0.
\]
As in the stationary setting, these conditions ensure that all conditional frequency estimates are well-defined and the estimated policies have full support with high probability for sufficiently large sample size $N$. The following theorem controls reward error and calibrates the confidence set.

\begin{theorem}\label{thm:fh-freq-convergence}
Let Assumption \ref{assump:fh-measure-positivity} hold. For each $h\in[H]$, let $\widehat m_h$, $\widehat\pi_h$, and $\widehat P_h$ be the frequency estimators defined in \eqref{eq:fh-empirical-population} and \eqref{eq:fh-empirical-policy-transition}. Fix $\delta\in(0,1)$ and define problem-dependent coefficients
\begin{equation*}
\begin{aligned}
\mathfrak{M}^H_{\mathrm{freq}}(\delta)&=L_\phi R\sqrt{\vert\mathcal S\vert\vert\mathcal A\vert\left(|\mathcal S|+\log\frac{12H}{\delta}\right)},\\
\mathfrak{P}^H_{\mathrm{freq}}(\delta)&=c_{H,\gamma}|\mathcal S||\mathcal A|^{1/2}(R+\eta\log\vert\mathcal A\vert)\frac{1+\sqrt{\log(3H\vert\mathcal S\vert\vert\mathcal A\vert/\delta)}}{\sqrt{\rho_{\min}}},\\
\mathfrak{G}^H_{\mathrm{freq}}(\delta)&=\eta\sqrt{\frac{\vert\mathcal S\vert\vert\mathcal A\vert+\log(3H/\delta)}{\rho_{\min}}},
\end{aligned}
\end{equation*}
where
\begin{equation*}
	c_{H,\gamma}=\min\left\{\frac{\gamma H}{\sqrt 3},\frac{\gamma}{1-\gamma}\right\},\quad \text{with the convention $\frac{1}{1-\gamma}=\infty$ when $\gamma=1$.}
\end{equation*}
Consider the corresponding point estimator $\widehat{\boldsymbol\theta}$ and identified-set estimator $\widehat\Theta_\alpha$ given by \eqref{eq:fh-point-estimator-main-body} and \eqref{eq:fh-identified-set-estimator}, respectively. Suppose the sample size $N$ is sufficiently large.
\begin{itemize}[itemsep=-2pt, leftmargin=6mm]
\item[(i)] \textbf{Point estimation.} Suppose the joint identifiability condition holds:
\[
\kappa:=\sigma_{\min}\left(\boldsymbol{\Pi}_{\mathbf D}^\perp(\boldsymbol m^\star)\mathbf F(\boldsymbol m^\star)\right)>0.
\]
Then, with probability at least $1-\delta$, the point estimator $\widehat{\boldsymbol\theta}$ is unique and satisfies
\begin{equation*}
\label{eq:fh-freq-point-bound}
\|\widehat{\boldsymbol\theta}
-\boldsymbol\theta^\star\|_2
=\mathcal{O}\left(\frac{\sqrt H}{\kappa\sqrt N}\left[\mathfrak{M}^H_{\mathrm{freq}}(\delta)+\mathfrak{P}^H_{\mathrm{freq}}(\delta)+\mathfrak{G}^H_{\mathrm{freq}}(\delta)\right]\right).
\end{equation*}

\item[(ii)] \textbf{Confidence-set estimation.} Let Assumption \ref{assump:fh-strict-feasibility} hold. Choose a sufficiently large confidence radius $\ol\Delta_{H,R}$ with
\begin{equation*}
\ol\Delta_{H,R}\asymp\frac{\sqrt{H}\,\big[\mathfrak{M}^H_{\mathrm{freq}}(\delta)+\mathfrak{P}^H_{\mathrm{freq}}(\delta)+\mathfrak{G}^H_{\mathrm{freq}}(\delta)\big]}{\sqrt{N}},
\end{equation*}
and take $\alpha=\overline\Delta_{H,R}^2$. Then
\begin{equation*}
\label{eq:fh-freq-set-inclusion}
\bbP(\Theta_{\mathrm{id}}\subseteq\widehat\Theta_\alpha)\geq 1-\delta.
\end{equation*}
Furthermore, suppose $\mathbf A=\boldsymbol{\Pi}_{\mathbf D}^\perp(\boldsymbol m^\star)\mathbf F(\boldsymbol m^\star)\ne0$, and let $\kappa_+=\sigma_+(\mathbf A)>0$ denote its smallest positive singular value. Let Assumption \ref{assump:fh-strict-feasibility} hold with identification geometry constant $C_\Theta$. Then, on the same event,
\begin{equation*}\label{eq:fh-freq-Hausdorff}
d_{\mathrm H}\left(\widehat\Theta_\alpha,\Theta_{\mathrm{id}}\right) =\mathcal{O}\left(\frac{C_\Theta\sqrt H}{\kappa_+\sqrt N}\big[\mathfrak{M}^H_{\mathrm{freq}}(\delta)+\mathfrak{P}^H_{\mathrm{freq}}(\delta)+\mathfrak{G}^H_{\mathrm{freq}}(\delta)\big]\right).
\end{equation*}
\end{itemize}
\end{theorem}

The coefficients $\mathfrak M^H_{\mathrm{freq}}$, $\mathfrak P^H_{\mathrm{freq}}$, and $\mathfrak G^H_{\mathrm{freq}}$ in Theorem~\ref{thm:fh-freq-convergence} correspond to population, transition, and log-policy estimation errors, respectively. Unlike in the stationary setting, each decision step provides $N$ independent observations across trajectories, eliminating the need for mixing assumptions. The horizon $H$ dependence arises from two sources: the factor $\sqrt H$ reflects the  aggregation of stepwise estimation errors, while $c_{H,\gamma}$ captures the amplification of transition estimation errors through the continuation values in the backward Bellman recursion. For fixed $\gamma<1$, discounting ensures that $c_{H,\gamma}\leq\gamma/(1-\gamma)$, whereas $c_{H,1}=H/\sqrt{3}$ in the undiscounted setting. Consequently, the transition-related error bound scales as $\sqrt{H/N}$ and $H^{3/2}/\sqrt N$ in the discounted and undiscounted settings, respectively, up to logarithmic factors and other problem-dependent quantities. For a fixed horizon, both point and identified-set estimators attain the $N^{-1/2}$ convergence rate. A complete proof of Theorem~\ref{thm:fh-freq-convergence} is given in Appendix~\S\ref{sec:fh-freq-statistical}. 

\subsubsection{Analysis of Linear Parametric Models}
As in the stationary setting \S\ref{sec:linear-transition}, we exploit the linear structure of rewards and transition dynamics to share information across state-action pairs. To accommodate non-stationary dynamics, we fit the transition and policy models separately at each decision step and establish the resulting finite-sample guarantees for the joint reward estimators.

\vspace{-0.2cm}
\paragraph{Linear transition kernels.} We adopt the linear transition model of \S\ref{sec:linear-transition} stepwise. In particular, the transition kernel at each decision step $h\in[H]$ admits the representation
\begin{equation*}\label{eq:fh-linear-P}
P_h(m)=\Psi(m)U_h^\star,\qquad [\Psi(m)]_{(s,a),:}=\psi(s,a,m)^\top,
\end{equation*}
where $\psi$ satisfies the boundedness and Lipschitz conditions of Assumption~\ref{assump:linear-transition}, and $U_h^\star\in\mathbb R^{q\times|\mathcal S|}$ is unknown. At each step $h\in[H]$, form the design matrix $\widehat X_h\in\mathbb R^{N\times q}$ and response matrix $Y_h\in\mathbb R^{N\times|\mathcal S|}$ with rows
\[
[\widehat X_h]_{i,:}=\psi(s_h^{(i)},a_h^{(i)},\widehat m_h)^\top,
\quad\ [Y_h]_{i,:}=e_{s_{h+1}^{(i)}}^\top.
\]
For $\lambda>0$, applying \eqref{eq:linear-ridge-estimator} separately at each decision step yields
\begin{equation}
\widehat U_h=\argmin_{U\in\mathbb R^{q\times|\mathcal S|}}
\left\{\|\widehat X_hU-Y_h\|_F^2+\lambda\|U\|_F^2\right\},\qquad \widehat P_h=\Psi(\widehat m_h)\widehat U_h.\label{eq:fh-ridge-transition}
\end{equation}
We impose the following stepwise counterpart of Assumption~\ref{assump:linear-feature-coverage}.

\begin{assumption}[Stepwise feature coverage]
\label{assump:fh-linear-feature-coverage}
Suppose $\max_{h\in[H]}\|U_h^\star\|_2\le R_U$ for some $R_U\geq\sqrt{2}$. Furthermore, there exists $\lambda_\psi>0$ such that for each $h\in[H]$,
\begin{equation*}
G_{h,\psi}:=\bbE_{s\sim m_h^\star,a\sim\pi_h^\star(\cdot|s)}\left[\psi(s,a,m_h^\star)\,\psi(s,a,m_h^\star)^\top\right]\succeq\lambda_\psi I_q.
\label{eq:fh-linear-feature-coverage}
\end{equation*}
\end{assumption}

The uniform lower bound $\lambda_\psi$ controls regression conditioning across the horizon.

\paragraph{Policy estimation via maximum likelihood.} Using the augmented features $\chi$ and softmax family $\pi_{\omega,m}$ from \S\ref{sec:linear-transition}, the equilibrium policy at step $h$ is where
\[
\pi_h^\star=\pi_{\omega_h^\star,m_h^\star},\qquad\text{where}\ \omega_h^\star=\frac1\eta\begin{bmatrix}\theta_h^\star\\\gamma U_h^\star V_{h+1}^\star\end{bmatrix}.
\]
Let $\Omega\subseteq\mathbb R^{d+q}$ be a compact convex set containing all $\omega_h^\star$, with $\sup_{\omega\in\Omega}\|\omega\|_2\leq R_\omega$. By the finite-horizon value bound, one may take $\Omega$ to be the Euclidean ball of radius
\[
R_\omega=\frac1\eta\left[R^2+\gamma^2|\mathcal S|R_U^2
(R+\eta\log|\mathcal A|)^2\left(\sum_{j=0}^{H-2}\gamma^j\right)^2\right]^{1/2},
\]
with an empty sum interpreted as zero. Given the empirical population distributions $(\wh m_h)_{h\in[H]}$, we fit the policy separately at each step by maximum likelihood,
\begin{equation}
\widehat\pi_h=\pi_{\widehat\omega_h,\widehat m_h},\qquad\widehat\omega_h\in\argmax_{\omega\in\Omega}\sum_{i=1}^N\log\pi_{\omega,\widehat m_h}(a_h^{(i)}\,|\,s_h^{(i)}).\label{eq:fh-mle-policy}
\end{equation}
Substituting the stepwise estimates into the joint projected system \eqref{eq:fh-projected-system} yields the point and identified-set estimators, whose finite-sample guarantees are given below.

\begin{theorem}\label{thm:fh-linear-convergence}
Let Assumptions \ref{assump:fh-measure-positivity} and \ref{assump:fh-linear-feature-coverage} hold. For each $h\in[H]$, let $\widehat m_h$, $\widehat P_h$, and $\widehat\pi_h$ be the empirical population \eqref{eq:fh-empirical-population}, ridge estimator \eqref{eq:fh-ridge-transition}, and MLE \eqref{eq:fh-mle-policy}, respectively. Fix $\delta\in(0,1)$ and define the problem-dependent coefficients
\begin{equation*}
\begin{aligned}
\mathfrak{M}^H_{\mathrm{lin}}(\delta)&:=\sqrt{|\mathcal S|+\log\frac{12H}{\delta}}\\
&\qquad\times\left(\sqrt{|\mathcal S||\mathcal A|}RL_\phi+\frac{c_{H,\gamma}|\mathcal S|\sqrt{|\mathcal A|}}{\lambda_\psi}(R+\eta\log|\mathcal A|)R_UL_\psi+\frac{\eta R_\omega(L_\phi+L_\psi)}{\sqrt{\rho_{\min}}}\right),\\
\mathfrak{P}^H_{\mathrm{lin}}(\delta)&:=\frac{c_{H,\gamma}|\mathcal S|\sqrt{|\mathcal A|}}{\lambda_\psi}(R+\eta\log\vert\mathcal A\vert)\frac{1+\sqrt{\log(3H/\delta)}+\lambda\sqrt{|\mathcal S|}R_U}{\sqrt{\rho_{\min}}},\\
\mathfrak{G}^H_{\mathrm{lin}}(\delta)&:=\eta\sqrt{\frac{\vert\mathcal S\vert\vert\mathcal A\vert+\log(3H/\delta)}{\rho_{\min}}},
\end{aligned}
\end{equation*}
where
\[
c_{H,\gamma}:=\min\left\{\frac{\gamma H}{\sqrt 3},\frac{\gamma}{1-\gamma}\right\}.
\]
Suppose the sample size $N$ is sufficiently large. Consider the corresponding point estimator $\widehat{\boldsymbol\theta}$ and identified-set estimator $\widehat\Theta_\alpha$ given by \eqref{eq:fh-point-estimator-main-body} and \eqref{eq:fh-identified-set-estimator}, respectively.
\begin{itemize}[leftmargin=5mm]
\item[(i)] \textbf{Point estimation.} Suppose the joint identifiability condition holds:
\[
\kappa:=\sigma_{\min}\left(\boldsymbol{\Pi}_{\mathbf D}^\perp(\boldsymbol m^\star)\mathbf F(\boldsymbol m^\star)\right)>0.
\]
Then, with probability at least $1-\delta$, the point estimator $\widehat{\boldsymbol\theta}$ is unique and satisfies
\begin{equation}
\label{eq:fh-linear-point-bound}
\|\widehat{\boldsymbol\theta}
-\boldsymbol\theta^\star\|_2
=\mathcal{O}\left(\frac{\sqrt H}{\kappa\sqrt N}\big[\mathfrak{M}^H_{\mathrm{lin}}(\delta)+\mathfrak{P}^H_{\mathrm{lin}}(\delta)+\mathfrak{G}^H_{\mathrm{lin}}(\delta)\big]\right).
\end{equation}

\item[(ii)] \textbf{Confidence-set estimation.} Let Assumption \ref{assump:fh-strict-feasibility} hold. Choose a sufficiently large confidence radius $\ol\Delta_{H,R}$ such that
\begin{equation*}
\ol\Delta_{H,R}\asymp\frac{\sqrt H\left[\mathfrak{M}^H_{\mathrm{lin}}(\delta)+\mathfrak{P}^H_{\mathrm{lin}}(\delta)+\mathfrak{G}^H_{\mathrm{lin}}(\delta)\right]}{\sqrt N},
\end{equation*}
and take $\alpha=\overline\Delta_{H,R}^2$. Then 
\begin{equation*}
\bbP(\Theta_{\mathrm{id}}\subseteq\widehat\Theta_\alpha)\geq 1-\delta.
\end{equation*}
Furthermore, suppose $\mathbf A=\boldsymbol{\Pi}_{\mathbf D}^\perp(\boldsymbol m^\star)\mathbf F(\boldsymbol m^\star)\ne0$, and let $\kappa_+=\sigma_+(\mathbf A)>0$ denote its smallest positive singular value. Let Assumption~\ref{assump:fh-strict-feasibility} hold with identification geometry constant $C_\Theta$. Then, on the same event,
\begin{equation}
\label{eq:fh-linear-Hausdorff}
d_{\mathrm H}\left(\widehat\Theta_\alpha,\Theta_{\mathrm{id}}\right) =\mathcal{O}\left(\frac{C_\Theta\sqrt H}{\kappa_+\sqrt N}\big[\mathfrak{M}^H_{\mathrm{lin}}(\delta)+\mathfrak{P}^H_{\mathrm{lin}}(\delta)+\mathfrak{G}^H_{\mathrm{lin}}(\delta)\big]\right).
\end{equation}
\end{itemize}
\end{theorem}
\begin{proof}
See Appendix~\S\ref{sec:fh-linear-statistical}.
\end{proof}

In Theorem~\ref{thm:fh-linear-convergence}, $\mathfrak M^H_{\mathrm{lin}}$ includes the direct effect of population estimation errors and their propagation through both parametric fits, while $\mathfrak P^H_{\mathrm{lin}}$ accounts for transition sampling errors and ridge bias. The coefficient $\mathfrak G^H_{\mathrm{lin}}$ captures the log-policy sampling error and coincides with $\mathfrak G^H_{\mathrm{freq}}$. Unlike the stationary linear-model analysis, the stepwise analysis uses concentration of the empirical state-action distribution, avoiding an additional logarithmic factor in $N$ at fixed confidence level. For fixed $H$, confidence level, ridge penalty, and other problem parameters, both estimators achieve the $N^{-1/2}$ rate. The explicit horizon dependence again involves $\sqrt H$ and $c_{H,\gamma}$; the policy parameter bound $R_\omega$ may also grow with $H$ in the undiscounted case.

\subsection{Minimax Lower Bounds and Statistical Optimality}\label{sec:minimax-fh-mfg}
The preceding subsections introduce point and identified-set estimators~\eqref{eq:fh-point-estimator-main-body}-\eqref{eq:fh-identified-set-estimator} and establish their finite-sample guarantees under frequency-based and structured estimation frameworks. We now investigate the fundamental statistical limits of finite-horizon inverse MFGs. Specifically, we establish minimax lower bounds that demonstrate the optimality of the $N^{-1/2}$ sample-size exponent for fixed horizons and characterize the dependence on the horizon length $H$. 

We first introduce uniform identification and regularity conditions for parametric families of MFGs. Consider a parametric family of finite-horizon nonstationary entropy-regularized MFGs
\[
\mathfrak G=\left\{
\mathcal G_{\boldsymbol\theta,\boldsymbol U}\!:
(\boldsymbol\theta,\boldsymbol U)\in\Xi
\right\},
\]
where
$\boldsymbol\theta=(\theta_h)_{h=1}^H$ and $\boldsymbol U=(U_h)_{h=1}^H$ denote the reward and transition parameters, respectively. All other model quantities, including the initial population, parameter domain, and feature maps satisfying the boundedness and Lipschitz conditions, are fixed within the family. The rewards and transitions are given by
\[
r_h(s,a,m)=\phi(s,a,m)^\top\theta_h,\qquad
P_h(s'|s,a,m)=\psi(s,a,m)^\top U_h(:,s').
\]
The admissible set $\Xi$ ensures that the transition kernels are stochastic. 

Let $\mathbf A_{\mathcal G}$ denote the projected identification matrix of game $\mathcal G$, evaluated at its equilibrium. We consider the following uniform conditions:
\begin{itemize}[itemsep=0pt,topsep=1pt]
	\item[(U1)] Every $\mathcal G\in\mathfrak G$ admits a unique
	equilibrium
	$(\boldsymbol m^\star(\mathcal G),
	\boldsymbol\pi^\star(\mathcal G))$, and
	\begin{equation}
		\inf_{\mathcal G\in\mathfrak G}
		\min_{(h,s,a)\in[H]\times\mathcal S\times\mathcal A}
		m_h^\star(\mathcal G)(s)
		\pi_h^\star(\mathcal G)(a|s)>0.\label{eq:fh-unif-infima-1}
	\end{equation}
	Furthermore,
	\begin{equation}
		\inf_{\mathcal G\in\mathfrak G}
		\min_{h\in[H]}
		\lambda_{\min}\left(
		\mathbb E_{
				s\sim m_h^\star(\mathcal G),a\sim\pi_h^\star(\mathcal G)(\cdot|s)}
		\left[
		\psi(s,a,m_h^\star(\mathcal G))
		\psi(s,a,m_h^\star(\mathcal G))^\top
		\right]\right)>0. \label{eq:fh-unif-infima-2}
	\end{equation}
	These bounds can be viewed as the uniform versions of Assumptions \ref{assump:fh-measure-positivity} and \ref{assump:fh-linear-feature-coverage}.
	
	\item[(U2)] The projected identification matrix
	$\mathbf A_{\mathcal G}$ has full column rank for every
	$\mathcal G\in\mathfrak G$, with
	\begin{equation}
		\inf_{\mathcal G\in\mathfrak G}
		\sigma_{\min}(\mathbf A_{\mathcal G})>0.\label{eq:fh-unif-infima-3}
	\end{equation}
	\item[(U3)] The projected identification matrix
	$\mathbf A_{\mathcal G}$ is nonzero for every
	$\mathcal G\in\mathfrak G$, and its identified set
	$\Theta_{\mathrm{id}}(\mathcal G)$ satisfies
	Assumption~\ref{assump:fh-strict-feasibility}.
	Moreover,
	\begin{equation}
		\inf_{\mathcal G\in\mathfrak G}
		\sigma_+(\mathbf A_{\mathcal G})>0,
		\qquad
		\inf_{\mathcal G\in\mathfrak G}
		\rho_{\mathrm{id}}(\mathcal G)>0.\label{eq:fh-unif-infima-4}
	\end{equation}
\end{itemize}

\begin{definition}[Uniformly identifiable and uniformly regular families]
A parametric family $\mathfrak G$ of finite-hozion nonstationary entropy-regularized MFGs is called \emph{uniformly identifiable} if it satisfies properties (U1) and (U2). It is called \emph{uniformly regular} if it satisfies properties (U1) and (U3).
\end{definition}

The following theorem establishes the statistical lower bounds for both point and identified-set estimation, which characterize the unavoidable dependence on the sample size $N$ and horizon length $H$ under the uniform regularity and identification conditions introduced above.

\begin{theorem}[Finite-horizon minimax lower bounds]\label{thm:fh-minimax-lower-bound}
	Fix finite state and action spaces $\mathcal S$ and $\mathcal A$, with $|\mathcal S|\ge1$ and $|\mathcal A|\ge2$, a reward-parameter dimension $d\ge1$, a stepwise parameter bound $R>0$, and an entropy coefficient $\eta>0$. At each horizon $H\geq 1$, the reward-parameter domain $\Theta$ is a compact convex subset of
	\[
	\left\{
	\boldsymbol\theta\in\mathbb R^{Hd}:
	\max_{h\in[H]}\|\theta_h\|_2\le R
	\right\}.
	\]
	An estimator observes $N$ independent equilibrium trajectories of length $H$.
	\begin{enumerate}[itemsep=0pt,topsep=1pt,leftmargin=7mm]
		\item[(i)] \emph{Stepwise statistical difficulty.} For every $\gamma\in(0,1]$ and $H,N\ge 1$, the following hard families exist, with constants independent of $H,N$:
		\begin{itemize}[itemsep=-2pt,topsep=0pt,leftmargin=5mm]
			\item If $1\le d\le |\mathcal S|(|\mathcal A|-1)$, there exists a uniformly identifiable family $\mathfrak G_{\mathrm{pt}}^{\gamma,H}$ of MFGs with horizon $H$ and discount  $\gamma$, such that \vspace{-0.2cm}
			\begin{equation*}
				\inf_{\widehat{\boldsymbol\theta}}
				\sup_{\mathcal G\in\mathfrak G_{\mathrm{pt}}^{\gamma,H}}
				\mathbb E_{\mathcal G}\|\widehat{\boldsymbol\theta}-
				\boldsymbol\theta^*(\mathcal G)\|_2
				\ge c_{\mathrm{pt}}\sqrt{\frac{H}{N}}.
			\end{equation*}
			\item If $d\geq 2$, there exists a uniformly regular family $\mathfrak G_{\mathrm{set}}^{\gamma,H}$ of MFGs with horizon $H$ and discount $\gamma$, such that \vspace{-0.2cm}
			\begin{equation}\label{eq:fh-minimax-stagewise-set}
				\inf_{\widehat\Theta}
				\sup_{\mathcal G\in\mathfrak G_{\mathrm{set}}^{\gamma,H}}
				\mathbb E_{\mathcal G}
				d_{\mathrm H}(\widehat\Theta,\Theta_{\mathrm{id}}(\mathcal G))\ge c_{\mathrm{set}}\sqrt{\frac{H}{N}}.
			\end{equation}
		\end{itemize}
		The positive lower bounds in \eqref{eq:fh-unif-infima-1} and \eqref{eq:fh-unif-infima-2}, together with \eqref{eq:fh-unif-infima-3} for the point-identified families and \eqref{eq:fh-unif-infima-4} for the partially identified families, can all be chosen independently of $H$.
		
		\item[(ii)] \emph{Additional horizon difficulty.} Fix $\gamma=1$.
		Suppose $|\mathcal S|\ge2$ and $H\ge4$.  For the same respective ranges of $d$, there exist further uniformly identifiable family $\widetilde{\mathfrak G}_{\mathrm{pt}}^H$ and uniformly regular family $\widetilde{\mathfrak G}_{\mathrm{set}}^H$ of MFGs with horizon $H$, such that
		\begin{equation}\label{eq:fh-minimax-horizon-point}
			\inf_{\widehat{\boldsymbol\theta}}
			\sup_{\mathcal G\in\widetilde{\mathfrak G}_{\mathrm{pt}}^H}
			\mathbb E_{\mathcal G}
			\|\widehat{\boldsymbol\theta}-\boldsymbol\theta^*(\mathcal G)\|_2
			\ge \widetilde c_{\mathrm{pt}}
			\min\!\left\{\frac{H^{3/2}}{\sqrt N},\sqrt H\right\},
		\end{equation}
		and
		\begin{equation}\label{eq:fh-minimax-horizon-set}
			\inf_{\widehat\Theta}
			\sup_{\mathcal G\in\widetilde{\mathfrak G}_{\mathrm{set}}^H}
			\mathbb E_{\mathcal G}
			d_{\mathrm H}(\widehat\Theta,\Theta_{\mathrm{id}}(\mathcal G))
			\ge \widetilde c_{\mathrm{set}}
			\min\!\left\{\frac{H^{3/2}}{\sqrt N},\sqrt H\right\}.
		\end{equation}
	\end{enumerate}
	All infima are over measurable estimators based on the complete
	observed data. Every constant above is positive and depends
	at most on the fixed quantities $|\mathcal S|,|\mathcal A|,d,R,\eta$, but not on $H$ and $N$.
\end{theorem}

We conclude this subsection by discussing the implications of Theorem~\ref{thm:fh-minimax-lower-bound} for the statistical optimality of our estimators and their dependence on the horizon length.

\begin{itemize}[leftmargin=5mm,topsep=1pt,itemsep=0pt]
\item \textit{Sample-size optimality.} Theorem~\ref{thm:fh-minimax-lower-bound} establishes information-theoretic lower bounds for point and identified-set estimation over all measurable estimators based on offline demonstrations. For any fixed horizon $H\ge1$, these bounds imply that the $N^{-1/2}$ sample-size exponent is unavoidable, even under unique equilibria, uniform state-action coverage, and well-conditioned identification matrices. By the expected-risk argument  leading to \eqref{eq:expected-empirical-risk} in~\S\ref{sec:minimax-mfg}, the high-probability upper bounds in Theorems~\ref{thm:fh-freq-convergence} and \ref{thm:fh-linear-convergence} can be converted into $\widetilde{\mathcal O}(N^{-1/2})$ expected-risk bounds using the boundedness of the parameter domain $\Theta$. Thus, over suitable uniformly identifiable or uniformly regular model classes containing the corresponding hard families, both estimation frameworks achieve the minimax-optimal $N^{-1/2}$ sample-size exponent up to logarithmic factors.
	
\item \textit{Horizon dependence.} The theorem also reveals two distinct sources of horizon-dependent statistical difficulty. Recall that the transition-error component of our upper bounds in Theorems~\ref{thm:fh-freq-convergence} and \ref{thm:fh-linear-convergence} scales as
\[
\frac1{\sqrt N}\min\left\{\frac{\gamma H^{3/2}}{\sqrt3},\frac{\gamma\sqrt H}{1-\gamma}\right\},
\]
up to logarithmic factors on $H$, where the second term is omitted when $\gamma=1$. Part (i) establishes an $\Omega(\sqrt{H/N})$ lower bound for every $\gamma\in(0,1]$, even the identification and coverage constants remain uniformly bounded away from zero independently of $H$. This reflects the intrinsic difficulty of estimating $H$ distinct reward parameters. For fixed $\gamma<1$, the $\sqrt H$ dependence agrees with the horizon exponent in our upper bounds. Part (ii) identifies an additional difficulty in the undiscounted setting $\gamma=1$, where uncertainty in unknown transition kernels can propagate backward through the Bellman recursion and amplify reward-estimation errors. In this case, the stronger lower bound is
\[
\Omega\left(\min\left\{\frac{H^{3/2}}{\sqrt N},\sqrt H\right\}\right).
\]
In particular, when $N\ge H^2$, it becomes $\Omega(H^{3/2}/\sqrt N)$, matching the horizon exponent of the transition-error component in our upper bounds.
\end{itemize}

\section{Numerical Experiments}\label{sec:numerical-experiments}
In this section, we evaluate the proposed inverse learning framework in both stationary (\S\ref{sec:stationary-experiment}) and non-stationary MFGs (\S\ref{sec:finite-horizon-experiment}). We compare the performance of frequency-based and linear-model estimators under point and partial identification, examine their empirical convergence rates, and investigate the dependence of reward estimation errors on the planning horizon. Detailed experimental designs are provided in Appendix~\ref{append:experimental-design}.

\subsection{Infinite-horizon Discounted MFG}\label{sec:stationary-experiment}
We first investigate reward estimation and equilibrium recovery under point identification in two stationary MFGs with different mixing properties and identification conditioning. We then examine the accuracy and coverage of the proposed confidence sets under partial identification.

\paragraph{Point identification.} We evaluate Algorithm~\ref{alg:offline-point-estimation} on two stationary MFGs with $|\mathcal S|=10$, $|\mathcal A|=6$, and identifiable reward parameters $\theta^\star\in\bbR^4$. The two settings differ in their mixing properties and reward identification conditioning: the fast-mixing and slow-mixing settings have mixing times of $2$ and $10$, respectively, at a total variation threshold of $1/4$, and the smallest singular values of their projected feature matrices are $0.897$ and $0.175$, respectively. The slow-mixing setting also exhibits overlap between reward and transition features.

To examine the effects of trajectory length and the number of trajectories, we consider two sampling regimes: one with fixed $T=20$ and increasing $M$, and the other with fixed $M=50$ and increasing $T$. Both regimes share $11$ matched transition budgets $N=MT$, ranging from $10^3$ to $1.024\times10^6$. We conduct $300$ independent replications at each sample size and compare the estimators over replications in which both estimates are available. Details of the models and experimental protocol are provided in Appendix~\ref{append:stationary-experiment}.

\begin{figure}[!htbp]
	\centering
	\begin{subfigure}{0.95\linewidth}
		\centering
		\includegraphics[width=0.95\linewidth]{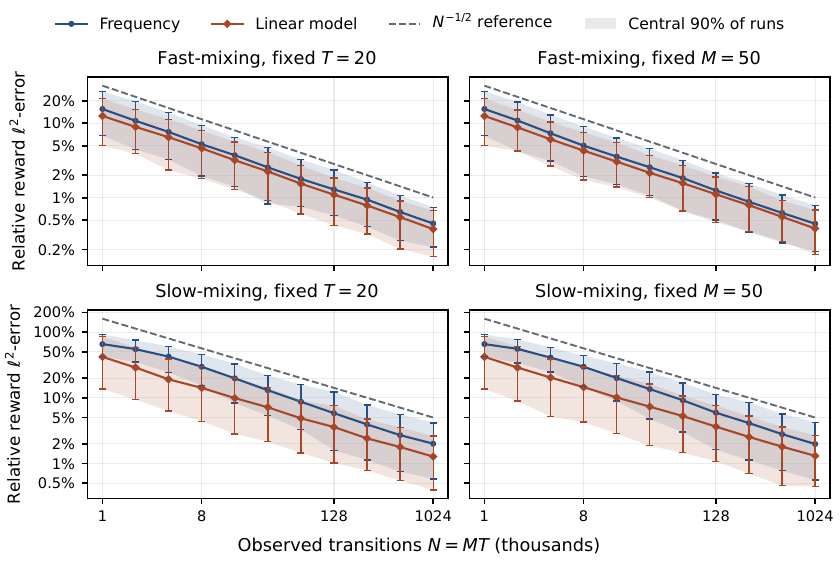}
		\caption{Mean relative $\ell^2$-error of the reward parameter for the fast-mixing (top) and slow-mixing (bottom) settings. Within each row the panels share a vertical scale and an $N^{-1/2}$ reference. }
		\label{fig:stationary-rmse}
	\end{subfigure}
	
	\vspace{0.8em}
	
	\begin{subfigure}{0.95\linewidth}
		\centering
		\includegraphics[width=\linewidth]{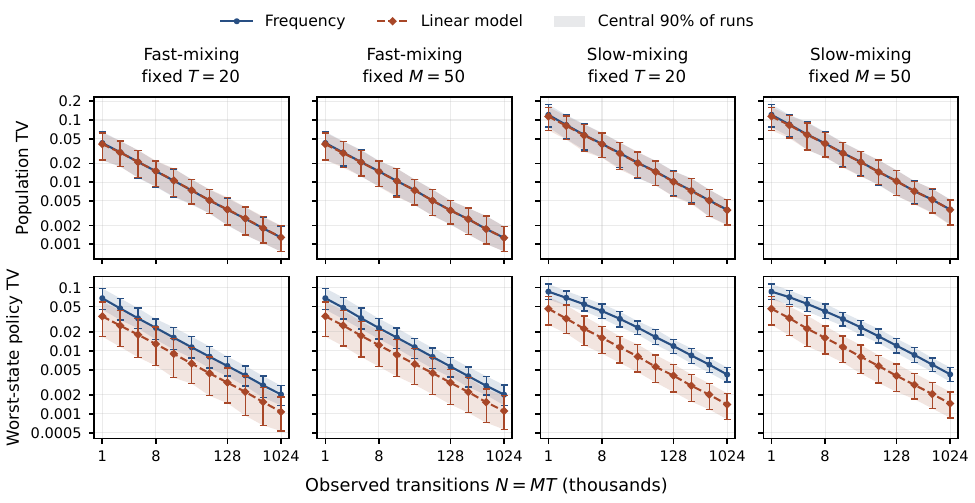}
		\caption{Mean total-variation errors of the recovered stationary equilibrium. The top row shows population TV, and the bottom row shows worst-state policy TV. The first two columns cover the fast-mixing setting and the last two cover the slow-mixing setting. }
		\label{fig:stationary-equilibrium-tv}
	\end{subfigure}
	
	\caption{Stationary MFG experiments under point identification. Panel (a) reports reward recovery, and (b) reports equilibrium recovery. Error bars and bands span the empirical $5$th and $95$th percentiles across 300 runs.}
	\label{fig:stationary-point-results}
\end{figure}

Figure~\ref{fig:stationary-rmse} reports the mean relative $\ell^2$-error of the estimated reward parameters. The linear-model estimator consistently outperforms the frequency estimator, with more pronounced improvements in the slow-mixing setting. At $N=10^3$, incorporating the linear model reduces the mean error by approximately $19\%$ in the fast-mixing setting and $36\%$ in the slow-mixing setting. Within each setting, the two sampling regimes yield comparable errors at matched sample sizes, suggesting that estimation accuracy depends primarily on the total number of observed transitions. Over $N\geq1.6\times10^4$, the fitted log-log slopes range from $-0.510$ to $-0.495$ in the fast-mixing setting and from $-0.562$ to $-0.497$ in the slow-mixing setting, consistent with the theoretical $N^{-1/2}$ scaling.

\vspace{-0.1cm}
\paragraph{Equilibrium recovery.} To assess how well the estimated models reproduce equilibrium behavior, we compute a stationary equilibrium $(\widetilde\pi,\widetilde m)$ under each estimated reward and transition model. We measure equilibrium recovery by the population error $d_{\mathsf{TV}}(\widetilde m,m^\star)$ and the worst-state policy error $\max_{s\in\mathcal S}d_{\mathsf{TV}}(\widetilde\pi(\cdot|s), \pi^\star(\cdot|s))$. As shown in Figure~\ref{fig:stationary-equilibrium-tv}, the two estimators achieve comparable population recovery errors, whereas the linear-model estimator yields substantially more accurate policy recovery at the largest sample size, reducing the policy error by $45$--$47\%$ in the fast-mixing setting and $66$--$67\%$ in the slow-mixing setting.

\vspace{-0.1cm}
\paragraph{Partial identification.} To evaluate the proposed set estimator \eqref{eq:offline-set-estimator}, we modify the fast-mixing game to include 6 reward parameters, with a projected
feature matrix of rank 4. The resulting identified set is a 2-dimensional square of diameter $8\sqrt{2}$. For both sampling regimes, we construct confidence sets using the residual-norm radius $C_e/\sqrt{N}$, where $C_e$ is an estimator-specific constant calibrated on independent simulations. We evaluate set recovery using the mean Hausdorff distance normalized by the diameter of the true identified set, together with the empirical coverage probability of the entire identified set. Details of the experimental design are provided in Appendix~\ref{append:stationary-partial-benchmark}.

\begin{figure}[t]
	\centering
	\includegraphics[width=\linewidth]{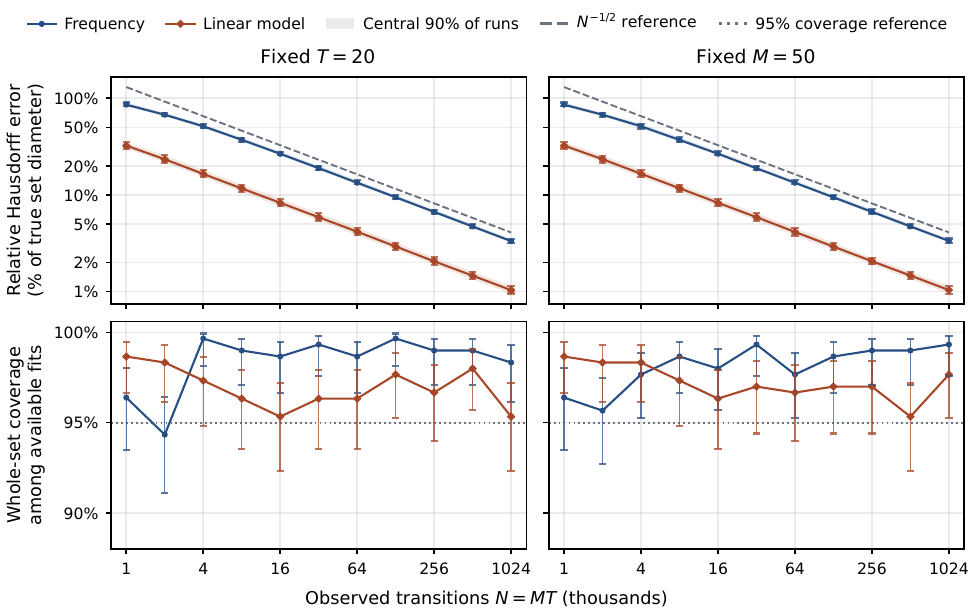}
	\caption{Recovery of a two-dimensional identified set in the stationary fast-mixing game with projected rank four out of six. The top row shows mean relative Hausdorff error with empirical $5$th and $95$th percentiles across runs and an $N^{-1/2}$ reference. The bottom row shows whole-set coverage with pointwise $95\%$ Wilson intervals and a dotted line at $95\%$ for reference.}
	\label{fig:stationary-set-recovery}
\end{figure}

Figure~\ref{fig:stationary-set-recovery} shows that the linear-model estimator achieves smaller Hausdorff errors across all sample sizes in both sampling regimes. At the largest sample size $N=1.024\times10^6$, the frequency estimator achieves mean relative Hausdorff errors of $3.33\%$ and $3.34\%$, compared with $1.03\%$ and $1.04\%$ for the linear-model estimator with fixed $T$ and fixed $M$, respectively. Over $N\geq16{,}000$, the four fitted log--log slopes range from $-0.502$ to $-0.499$, closely matching the theoretical $N^{-1/2}$ scaling. Meanwhile, both estimators maintain empirical coverage close to or above the $95\%$ reference across all tested sample sizes, with coverage ranging from $94.3\%$ to $99.7\%$ for the frequency estimator and from $95.3\%$ to $98.7\%$ for the linear-model estimator.

\subsection{Finite-horizon Non-stationary MFG} \label{sec:finite-horizon-experiment}
We extend our evaluation to non-stationary MFGs through two sets of experiments. We first fix the planning horizon and examine the sample-size dependence of reward estimation under point and partial identification. We then vary the planning horizon to investigate the distinct statistical complexities of discounted and undiscounted MFGs.

\vspace{-0.2cm}
\paragraph{Point identification.} We evaluate the joint point estimator \eqref{eq:fh-point-estimator-main-body} on a non-stationary MFG with $|\mathcal S|=10$, $|\mathcal A|=6$, and $H=6$. Each decision step has its own transition coefficients and four reward coefficients. The joint projected feature matrix has full column rank $24$, with a smallest singular value of $0.893$. To examine the sample-size dependence at a fixed horizon, we vary the number of independent trajectories over $N=2{,}000\cdot 2^j$, $j=0,\ldots,10$, with $300$ independent replications at each sample size. Both estimators use the same trajectories and estimate the equilibrium quantities separately at each step. Details of the experimental design are provided in Appendix~\ref{append:fh-point-design}.

\begin{figure}[h]
    \centering
    \includegraphics[width=0.96\linewidth]{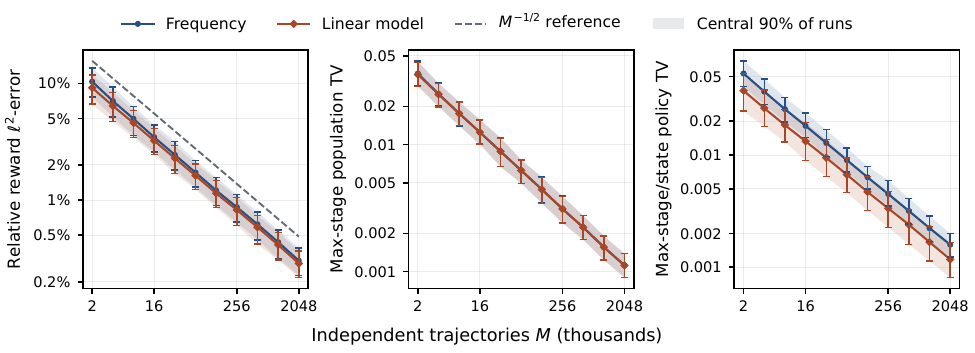}
    \caption{Reward and equilibrium recovery in the finite-horizon MFG with $H=6$. From left to right: mean relative $\ell^2$-error	of the stacked reward parameter, mean worst-step population TV error, and mean worst-step, worst-state policy TV error. Error bars and bands span the empirical $5$th and $95$th percentiles across replications.}
    \label{fig:finite-horizon-point-recovery}
\end{figure}

As shown in Figure~\ref{fig:finite-horizon-point-recovery}, the linear-model estimator achieves lower reward estimation errors across all tested sample sizes. Over $N\geq16{,}000$, the fitted log--log slopes are $-0.499$ and $-0.496$ for the frequency and linear-model estimators, respectively, closely matching the theoretical $N^{-1/2}$ scaling. At the largest sample size, their mean relative reward errors are $0.303\%$ and $0.287\%$, respectively. While both estimators achieve comparable population recovery errors, the linear-model estimator reduces the policy error by $26\%$ at this sample size.

\begin{figure}[p]
	\centering
	\includegraphics[width=\linewidth]{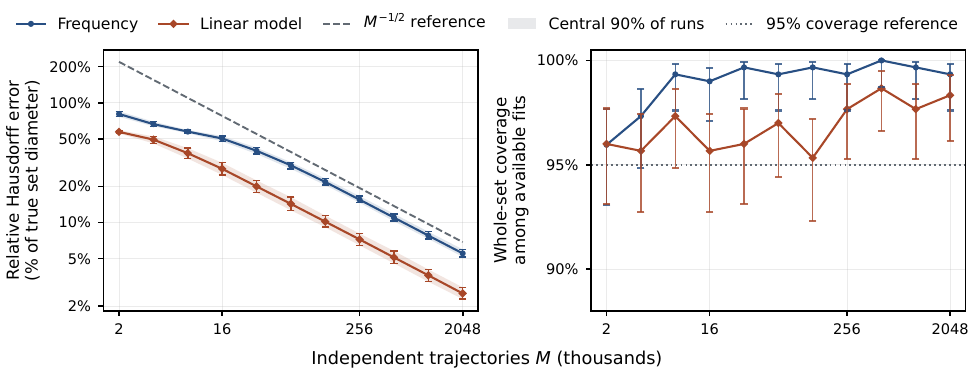}
	\caption{Finite-horizon recovery of a 6-dimensional identified set with projected rank $30$ out of $36$. The left panel shows mean relative Hausdorff error with empirical $5$th and $95$th percentiles across runs and an $N^{-1/2}$ reference. The right panel shows whole-set coverage with pointwise $95\%$ Wilson intervals and a dotted line at $95\%$ for reference.}
	\label{fig:finite-horizon-set-recovery}
\end{figure}

\begin{figure}[p]
	\centering
	\includegraphics[width=\linewidth]{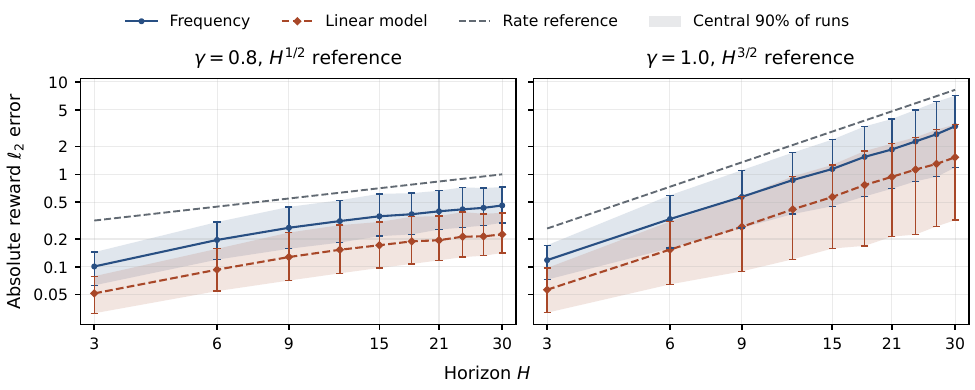}
	\caption{Horizon dependence of mean absolute reward $\ell_2$ error at $N=256{,}000$ trajectories per run. The reference slopes are $1/2$ for $\gamma=0.8$ and $3/2$ for $\gamma=1$. Bands and error bars show the empirical $5$th and $95$th percentiles over $900$ replications pooled across three sweeps.}
	\label{fig:finite-horizon-minimax}
\end{figure}

\begin{table}[p]
	\centering
	\caption{Fitted log--log slopes of mean absolute reward error at $N=256{,}000$. Entries are mean $\pm$ sample standard deviation across three independent sweeps.}
	\label{tab:finite-horizon-minimax-slopes}
	\renewcommand{\arraystretch}{1.25}
	\begin{tabular}{cccc}
		\hline
		Discount $\gamma$ & Theoretical reference in~\S\ref{sec:minimax-fh-mfg} & Frequency & Linear model \\
		\hline
		$0.8$ & $\sqrt{H/N}$ & $0.507\pm0.022$ & $0.529\pm0.008$ \\
		$1.0$ & $\min\{\sqrt{H^3/N},\,\sqrt H\}$ & $1.419\pm0.023$ & $1.433\pm0.003$ \\
		\hline
	\end{tabular}
\end{table}

\vspace{-0.2cm}
\paragraph{Partial identification.} To evaluate the joint set estimator \eqref{eq:fh-identified-set-estimator}, we consider a non-stationary MFG with a shared reward feature map of dimension $d=6$. The joint projected feature matrix has rank $30$ out of $36$, with two unidentified directions associated with each consecutive step pair $(1,2)$, $(3,4)$, and $(5,6)$. The resulting identified set is a 6-dimensional cube of diameter $8$. We adopt the same sampling regime as in the point-identification experiment and construct confidence sets using the residual-norm radius $C_e c_{H,\gamma}/\sqrt N$, where $C_e$ is calibrated separately for each estimator on independent simulations. Details of the experimental design are provided in Appendix~\ref{append:fh-set-design}.

Figure~\ref{fig:finite-horizon-set-recovery} shows that the linear-model estimator consistently achieves smaller Hausdorff errors. In the small-sample regime ($N\leq32{,}000$), the fitted log-log slopes are $-0.244$ and $-0.383$ for the frequency and linear-model estimators, respectively, indicating slower convergence at small sample sizes. Over $N\geq64{,}000$, the slopes approach $-0.491$ and $-0.497$, respectively, consistent with the theoretical $N^{-1/2}$ scaling. At the largest sample size $N=2.048\times 10^6$, the mean relative Hausdorff errors are $5.51\%$ and $2.55\%$, respectively. Across all tested sample sizes, the empirical whole-set coverage ranges from $96.0\%$ to $100\%$ for the frequency estimator and from $95.3\%$ to $98.7\%$ for the linear-model estimator, remaining above the $95\%$ reference.

\vspace{-0.2cm}
\paragraph{Horizon dependence.} To examine the dependence of reward estimation errors on the planning horizon, we consider a point-identified MFG with two communities, 10 states, 6 actions, and 4 reward parameters per step. We vary $H=3,6,\cdots,30$ while fixing the number of independent trajectories at $N=256{,}000$. The linear-model estimator exploits the transition structure by pooling observations within each source community and action group. For each $H$, we construct the discounted ($\gamma=0.8$) and undiscounted ($\gamma=1$) games to share the same generating trajectory law. Both estimators use the same observations within each setting. We measure reward recovery by the absolute error $\|\widehat{\boldsymbol\theta}-\boldsymbol\theta^\star\|_2$ and compare its empirical scaling with the theoretical references of $H^{1/2}$ and $H^{3/2}$ for the discounted and undiscounted settings, respectively. Details of the experimental design are provided in Appendix~\ref{append:fh-horizon-design}.

As shown in Figure~\ref{fig:finite-horizon-minimax} and Table~\ref{tab:finite-horizon-minimax-slopes}, the two settings exhibit markedly different horizon dependence, with fitted log-log slopes close to $1/2$ and $3/2$, respectively. The linear-model estimator consistently achieves lower mean reward errors under both discount factors. These findings are consistent with our minimax analysis and illustrate the greater statistical difficulty of reward recovery over long horizons in undiscounted MFGs.

\section{Conclusion}\label{sec:conclusion}
In this work, we develop a unified framework for offline IRL in entropy-regularized MFGs from the perspective of identification and statistical inference. By exploiting the linear structure of the inverse Bellman equations, we provide an linear algebraic characterization of the identified reward set and establish finite-sample guarantees for both point and identified-set estimation. Our minimax analysis further characterizes the fundamental statistical limits of inverse learning for MFGs, and reveals the additional difficulty of reward recovery over long horizons in undiscounted settings. Numerical experiments in both stationary and non-stationary settings support our theoretical findings. Promising directions for future research include extending the identification and estimation framework to more general reward classes and exploiting demonstrations from multiple equilibria or environments to improve reward identifiability.

\newpage
\bibliographystyle{ims}
\bibliography{reference}

\newpage

\appendix
\section{Mathematical Notation}
\label{app:notation}

Throughout, the superscript $\star$ to denote true parameters, e.g., $\theta^\star$, and the hat notation denotes their estimators, e.g., $\wh\theta$. Unless otherwise specified, bold symbols denote quantities stacked across decision steps in the finite-horizon setting \S\ref{sec:nonstat-inverse-mfg}. Table~\ref{tab:notation} summarizes the mathematical conventions and frequently used notation throughout the paper. 
\begin{longtable}{@{}p{0.21\linewidth}p{0.79\linewidth}@{}}
	\caption{Summary of mathematical notation.}
	\label{tab:notation}\\
	\toprule
	\textbf{Notation} & \textbf{Description}\\
	\midrule
	\endfirsthead
	
	\toprule
	\textbf{Notation} & \textbf{Description}\\
	\midrule
	\endhead
	
	\bottomrule
	\endfoot
	
	$\bbN_{\geq 0}$ & The set of natural numbers $\{0,1,2,\cdots\}$ \\
	$[n]$ & Integer index set $\{1,\ldots,n\}$.\\
	
	$|\mathcal X|$ & Cardinality of a set $\mathcal X$.\\
	
	$\mathcal P(\mathcal X)$ & Space of probability measures
	on $\mathcal X$.\\
	
	$\mathbf 1\{\cdot\},\,\mathbf 1_{\{\cdot\}}$ & Indicator function.\\
	
	$\mathbb P,\mathbb E$ & Probability and expectation.\\
	
	$\|\cdot\|_p,\ \ p\in[1,\infty]$ & Vector $\ell_p$ norm or induced matrix
	operator norm.\\
	
	$\|\cdot\|_{\mathrm F}$ & Frobenius norm.\\

	$A^\top,A^\dagger$ & Transpose and Moore--Penrose
	pseudoinverse of a matrix $A$.\\
	
	$A\otimes B$ & Kronecker product of matrices $A$ and $B$\\
	
	$\ker(A),\operatorname{Im}(A)$ & Null space and column
	space of $A$.\\
	
	$\lambda_{\min}(A)$ & Minumum eigenvalue of a real symmetric matrix $A$ \\
	
	$\sigma_{\min}(A),\sigma_+(A)$ & Minimum singular value
	and smallest positive singular value of $A$, respectively.
	We take $\sigma_{\min}(A)=0$ if $A$ has a nontrivial
	null space.\\
	
	$A\succeq B$ & $A-B$ is positive semidefinite.\\
	
	$\operatorname{dist}(x,B)$ & Distance from a point $x$
	to a set $B$.\\
	
	$\operatorname{diam}(B)$ & Diameter of a set $B$.\\ 
	
	$\mathcal H(p)$ & Shannon entropy: $-\sum_x p(x)\log p(x)$\\
	
	$d_{\mathsf{TV}}(p,q)$ & Total variation distance:
	$\frac12\sum_x|p(x)-q(x)|$ for discrete distributions.\\
	
	$D_{\mathrm{KL}}(p\|q)$ & Kullback-Leibler divergence: $\sum_x p(x)\log \frac{p(x)}{q(x)}$.\\
	
	$\mathsf H^2(p,q)$ & Squared Hellinger distance:
	$\sum_x(\sqrt{p(x)}-\sqrt{q(x)})^2$.\\
	
	$d_{\mathrm H}(B_1,B_2)$ & Hausdorff distance between
	two nonempty sets, induced by the Euclidean metric
	unless otherwise specified.\\
	
	$\mathcal O,\Omega,\asymp$ & Asymptotic upper bounds,
	lower bounds, and equivalence up to multiplicative constants.\\
	
	$\widetilde{\mathcal O}$ & Upper bounds suppressing
	logarithmic factors.\\
	
\end{longtable}

\newpage
\section{Existence of Entropy Regularized Mean-Field Equilibrium}
\begin{proof}[Proof of Theorem \ref{thm:regularized-mfg-existence}]
We divide our proof into four steps.
\vspace{0.1cm}

{\it\noindent Step I. Bellman fixed point.} For any fixed $m\in\mathcal P(\mathcal S)$, we define the soft Bellman operator $\mathcal T_m:\mathbb R^{|\mathcal S|}\to\mathbb R^{|\mathcal S|}$ by
\begin{equation}
(\mathcal T_m V)(s)=\eta\log\sum_{a\in\mathcal A}
\exp\left(\frac{r(s,a,m)+\gamma\sum_{s'\in\mathcal S}P(s'|s,a,m)V(s')}{\eta}\right).
\label{eq:soft-bellman-operator}
\end{equation}
Since the log-sum-exp function $x\mapsto\eta\log\sum_{a\in\mathcal A}e^{x_a/\eta}$ is $1$-Lipschitz with respect to the supremum norm, for any $V,V^\prime\in\mathbb R^{|\mathcal S|}$, we have
\begin{equation*}
\begin{aligned}
\|\mathcal T_m V-\mathcal T_m V^\prime\|_\infty&\leq \sup_{s\in\mathcal{S},a\in\mathcal{A}} \left\vert\sum_{s^\prime\in\mathcal S} \gamma P(s'|s,a,m)V(s')-\sum_{s^\prime\in\mathcal S} \gamma P(s'|s,a,m)V^\prime(s')\right\vert\\
&\leq\gamma\|V-V^\prime\|_\infty.
\end{aligned}
\end{equation*} 
Therefore, $\mathcal T_m$ is a $\gamma$-contraction on $(\mathbb R^{|\mathcal S|},\Vert\cdot\Vert_\infty)$ and admits a unique fixed point $V^m_\eta$.

\vspace{0.1cm}
{\it\noindent Step II. Continuity.} We show that the soft best response operator is continuous. We first show that $V^m_\eta$ is continuous in $m$. For any sequence $m_n\to m$, the fixed-point equations yield
\begin{align*}
\|V^{m_n,\eta}-V^m_\eta\|_\infty&=
\|\mathcal T_{m_n}V^{m_n,\eta}
-\mathcal T_mV^m_\eta\|_\infty\\
&\leq
\gamma\|V^{m_n,\eta}-V^m_\eta\|_\infty
+
\|\mathcal T_{m_n}V^m_\eta
-\mathcal T_mV^m_\eta\|_\infty.
\end{align*}
Consequently,
\begin{equation*}
\|V^{m_n,\eta}-V^m_\eta\|_\infty
\leq
\frac{1}{1-\gamma}
\|\mathcal T_{m_n}V^m_\eta
-\mathcal T_mV^m_\eta\|_\infty.
\end{equation*}
By the continuity of $r$ and $P$ in $m$, the right-hand side converges to zero. Hence, $m\mapsto V^m_\eta$ is continuous. It follows from the soft Bellman equations that $m\mapsto Q^m_\eta(s,a)$ is continuous for every $(s,a)\in\mathcal S\times\mathcal A$. Since the softmax function is continuous, the best-response operator $m\mapsto\operatorname{SoftBR}_\eta(m)$ is also continuous.

\vspace{0.1cm}
{\it\noindent Step III. Existence for population fixed point.} Now we define the population evolution operator $\Phi_\eta:\mathcal P(\mathcal S)\to\mathcal P(\mathcal S)$ by
\begin{equation*}
\Phi_\eta(m)(s')=\sum_{s\in\mathcal S}m(s)
\sum_{a\in\mathcal A}
\operatorname{SoftBR}_\eta(m)(a|s)
P(s'|s,a,m).
\end{equation*}
By construction, $\Phi_\eta(m)$ is a probability distribution for every $m\in\mathcal P(\mathcal S)$. Moreover, $\Phi_\eta$ is continuous, since $P$ and $\operatorname{SoftBR}_\eta$ are continuous in $m$.

Since $\mathcal P(\mathcal S)$ is a nonempty, compact, and convex subset of $\mathbb R^{|\mathcal S|}$, Brouwer's fixed-point theorem guarantees the existence of $m^\star\in\mathcal P(\mathcal S)$ such that
\[
m^\star=\Phi_\eta(m^\star).
\]
Let $\pi^\star=\operatorname{SoftBR}_\eta(m^\star)$. Then, by definition,
\[
\pi^\star=\operatorname{SoftBR}_\eta(m^\star), \qquad m^\star\in\Lambda(\pi^\star).
\]
Thus, $(\pi^\star,m^\star)$ is a stationary entropy-regularized mean-field equilibrium.

\vspace{0.1cm}
{\it\noindent Step IV. Compactness and full support.} To establish compactness, let
\[
\mathcal F_\eta
=
\{m\in\mathcal P(\mathcal S):\Phi_\eta(m)=m\}.
\]
Since $\Phi_\eta$ is continuous,
$\mathcal F_\eta$ is a closed subset of the
compact set $\mathcal P(\mathcal S)$, and is
therefore compact. Furthermore,
\[
\mathcal E_\eta
=
\left\{
(\operatorname{SoftBR}_\eta(m),m):
m\in\mathcal F_\eta
\right\}.
\]
As $\operatorname{SoftBR}_\eta$ is continuous, $\mathcal E_\eta$ is the continuous image of a compact set and is hence compact. Its nonemptiness follows from the existence argument above. Furthremore, for each $s\in\mathcal{S}$, the equilibrium policy $\pi_\eta^m(\cdot|s)$ has full support on $\mathcal{A}$ by \eqref{eq:soft-optimal-policy}.
\end{proof}

For completeness, we also include a proof of the optimality of $\pi_\eta^m=\operatorname{SoftBR}_\eta(m)$ here.

\begin{lemma}[Optimality of the soft best response]
\label{lem:soft-br-optimality}
For any fixed $m\in\mathcal P(\mathcal S)$ and $\eta>0$, let $V_\eta^m$ be the unique solution to the soft Bellman optimality equation, and let $\pi_\eta^m$ be given by \eqref{eq:soft-optimal-policy}. Then
\[
V_\eta^m(s) = \max_{\pi\in\Pi}V_\eta^{m,\pi}(s),
\qquad \text{for all}\ s\in\mathcal S.
\]
Moreover, $\pi_\eta^m$ is the unique stationary policy attaining optimality at every state.
\end{lemma}

\begin{proof}
Applying the Gibbs variational principle to the uniform measure on $\mathcal A$, for any measurable function $f:\mathcal{A}\to\mathbb{R}$, we have
\begin{equation}
\log\sum_{a\in\mathcal{A}} e^{f(a)}=\max_{p\in\mathcal P(\mathcal A)}\left\{\sum_{a\in\mathcal{A}}p(a)f(a)-\sum_{a\in\mathcal{A}}p(a)\log p(a)\right\},\label{eq:gibbs_var_org}
\end{equation}
and the unique maximizer is given by
$$p(a)=\frac{\exp(f(a))}{\sum_{b\in\mathcal A}\exp(f(b))},\quad a\in\mathcal{A}.$$
We fix $V\in\bbR^{\mathcal S}$, $s\in\mathcal S$ and assign $f(a) = \eta^{-1}[r(s,a,m)+\gamma\sum_{s'\in\mathcal S} P(s'|s,a,m)V(s')]$ in \eqref{eq:gibbs_var_org}. Multiplying both sides by $\eta$ gives
\begin{equation*}
(\mathcal T_m V)(s)
=
\max_{p\in\mathcal P(\mathcal A)}
\left\{
\sum_{a\in\mathcal A}p(a)
\left[
r(s,a,m)+\gamma\sum_{s'\in\mathcal S}
P(s'|s,a,m)V(s')
\right]
+\eta\mathcal H(p)
\right\}.
\end{equation*}
where $\mathcal{T}_m$ is the soft Bellman optimality operator \eqref{eq:soft-bellman-operator}. The maximizer is unique and has the softmax form. In particular, at the Bellman fixed point $V=V_\eta^m$, it is
$\pi_\eta^m$ given by \eqref{eq:soft-optimal-policy}. 

Now for any $\pi\in\Pi$, define the regularized policy evaluation operator
\[
(\mathcal T_m^\pi V)(s)
=
\sum_{a\in\mathcal A}\pi(a|s)
\left[
r(s,a,m)+\gamma\sum_{s'\in\mathcal S}
P(s'|s,a,m)V(s')
\right]
+\eta\mathcal H(\pi(\cdot|s)).
\]
Since $\mathcal T_m^\pi$ is a $\gamma$-contraction,
its unique fixed point is $V_\eta^{m,\pi}$. Furthermore, 
\begin{align*}
V_\eta^m(s)
-(\mathcal T_m^\pi V_\eta^m)(s)&=
V_\eta^m(s)
-\sum_{a\in\mathcal A}\pi(a|s)
\left[
Q_\eta^m(s,a)-\eta\log\pi(a|s)
\right]\\
&=
\eta\sum_{a\in\mathcal A}\pi(a|s)\log\pi(a|s)-\sum_{a\in\mathcal A}\pi(a|s)
\left[
Q_\eta^m(s,a)-V_\eta^m(s)
\right]\\
&=
\eta\sum_{a\in\mathcal A}\pi(a|s)
\log\frac{\pi(a|s)}{\pi_\eta^m(a|s)}\\
&=
\eta D_{\mathrm{KL}}
\left(
\pi(\cdot|s)\|
\pi_\eta^m(\cdot|s)
\right).
\end{align*}
Let $P_m^\pi$ denote the transition matrix induced
by $\pi$ and $m$, and define $d_\pi\in\bbR_{\geq 0}^{\vert\mathcal S\vert}$ by
\[
d_\pi(s)=D_{\mathrm{KL}}
\left(\pi(\cdot|s)\|\pi_\eta^m(\cdot|s)\right),\quad s\in\mathcal{S}.
\]
Using the policy evaluation equation
$V_\eta^{m,\pi}=\mathcal T_m^\pi V_\eta^{m,\pi}$,
we obtain
\[
V_\eta^m-V_\eta^{m,\pi}
=(V_\eta^m-\mathcal T_m^\pi V_\eta^m)+(\mathcal T_m^\pi V_\eta^m-\mathcal T_m^\pi V_\eta^{m,\pi})=
\eta d_\pi+
\gamma P_m^\pi
(V_\eta^m-V_\eta^{m,\pi}).
\]
Since $\gamma\in(0,1)$ and $P_m^\pi$ is stochastic,
$I-\gamma P_m^\pi$ is invertible. Therefore,
\begin{equation*}
V_\eta^m-V_\eta^{m,\pi}=\eta(I-\gamma P_m^\pi)^{-1}d_\pi=\eta\sum_{t=0}^\infty\gamma^t(P_m^\pi)^t d_\pi\geq 0.
\end{equation*}
The inequality holds componentwise, proving
the optimality of $\pi_\eta^m$.

Moreover, equality holds at every state if and only
if $d_\pi(s)=0$ for every $s\in\mathcal S$.
By the strict positivity of $\pi_\eta^m$ and
the properties of KL divergence, this is
equivalent to $\pi=\pi_\eta^m$.
Hence, $\pi_\eta^m$ is the unique stationary
policy attaining optimality at every state.
\end{proof}

\begin{proof}[Proof of Theorem~\ref{thm:finite-horizon-mfe-existence}]
Consider the space of admissible population flows
\[
    \mathcal M_H
    =
    \left\{
        \boldsymbol{\mu}
        =(\mu_h)_{h=1}^{H+1}:
        \mu_1=m_1,\;
        \mu_h\in\mathcal P(\mathcal S)
    \right\}.
\]
Since the state space $\mathcal S$ is finite, the admissible flow space $\mathcal M_H$ is a nonempty, compact, convex subset of a finite-dimensional Euclidean space.

We first show the continuity of the best-response mapping $\operatorname{SoftBR}_\eta$. For any fixed $\boldsymbol{\mu}\in\mathcal M_H$, the optimal value functions satisfy the backward recursion \eqref{eq:finite-horizon-soft-bellman}. Starting from $V_{H+1}^{\boldsymbol{\mu}}=0$, the continuity of $r_h$ and $P_h$ implies, by backward induction, that $Q_h^{\boldsymbol{\mu}}(s,a)$ and $V_h^{\boldsymbol{\mu}}(s)$ depend continuously on $\boldsymbol{\mu}$. Since $\eta>0$, the softmax mapping in \eqref{eq:finite-horizon-soft-policy} is continuous. Hence $\operatorname{SoftBR}_\eta$ is continuous.

Next, the continuity of $P_h$ implies that the population evolution mapping $\Lambda_H$ is continuous. Indeed, for a given policy sequence $\boldsymbol{\pi}$, the induced population flow is uniquely determined by the recursion \eqref{eq:finite-horizon-population}, and continuity follows by forward induction.

Consequently, the composite mapping
\[
    \Gamma_H
    :=\Lambda_H\circ\operatorname{SoftBR}_\eta
    :\mathcal M_H\to\mathcal M_H
\]
is continuous. By Brouwer's fixed-point theorem, there exists $\boldsymbol{m}^\star\in\mathcal M_H$ satisfying
\[
    \Gamma_H(\boldsymbol{m}^\star)=\boldsymbol{m}^\star.
\]
Define $\boldsymbol{\pi}^\star=\operatorname{SoftBR}_\eta(\boldsymbol{m}^\star)$. It follows that
\[
    \boldsymbol{\pi}^\star
    =\operatorname{SoftBR}_\eta(\boldsymbol{m}^\star),
    \qquad
    \boldsymbol{m}^\star
    =\Lambda_H(\boldsymbol{\pi}^\star).
\]
Thus, $(\boldsymbol{\pi}^\star,\boldsymbol{m}^\star)$
is an entropy-regularized MFE.
\end{proof}

\section{Identifiability}
\subsection{Infinite-horizon Discounted MFG}\label{append:proof-stationary-identifiability}
\begin{proof}[Proof of Theorem \ref{thm:reward-identification}]
Fix the mean-field equilibrium $(\pi^\star,m^\star)$. For notational simplicity, write $F=F(m^\star)$, $D=D(m^\star)$, $\Pi_D^\perp=\Pi_D^\perp(m^\star)$ and $g=g(\pi^\star)$.

We first show that $D$ has full column rank. For any $v\in\mathbb R^{|\mathcal S|}$, let $s_0\in\mathcal S$ satisfy $|v(s_0)|=\|v\|_\infty$. Then, for any $a\in\mathcal A$,
\begin{align*}
|(Dv)(s_0,a)|
&=\left|\gamma\sum_{s'\in\mathcal S}P(s'|s_0,a,m^\star)v(s')-v(s_0)\right|\\
&\geq|v(s_0)|-\gamma\left|\sum_{s'\in\mathcal S} P(s'|s_0,a,m^\star)v(s') \right|\\
&\geq(1-\gamma)\|v\|_\infty.
\end{align*}
Consequently,
\[
\|Dv\|_\infty\geq(1-\gamma)\|v\|_\infty,
\]
which implies $\ker(D)=\{0\}$ and $\operatorname{rank}(D)=|\mathcal S|$. Thus, $\Pi_D^\perp$ is well-defined.

We next characterize the identified parameter set. If $\theta\in\Theta_{\mathrm{id}}(\pi^\star,m^\star)$, then $(\pi^\star,m^\star)$ is an entropy-regularized mean-field equilibrium under reward $r_\theta$. By the soft Bellman optimality equations, there exists a value vector $v\in \mathbb R^{|\mathcal S|}$ such that
\begin{equation}
F\theta+Dv=g.\label{eq:inverse-bellman-proof}
\end{equation}
Multiplying both sides by $\Pi_D^\perp$ and using $\Pi_D^\perp D=0$ yields
\begin{equation}
\Pi_D^\perp F\theta=\Pi_D^\perp g.\label{eq:tmp-identification-system}
\end{equation}
Conversely, assume $\theta\in\Theta$ satisfies \eqref{eq:tmp-identification-system}. Since $\Pi_D^\perp$ is the orthogonal projection onto $\operatorname{Im}(D)^\perp$, we have $g-F\theta\in\operatorname{Im}(D)$. Since $D$ has full column rank, there exists a unique $v\in\mathbb R^{|\mathcal S|}$ such that \eqref{eq:inverse-bellman-proof} holds. Equivalently, for all $(s,a)\in
\mathcal S\times\mathcal A$,
\[
\phi(s,a,m^\star)^\top\theta
+\gamma\sum_{s'}P(s'|s,a,m^\star)v(s')
=
v(s)+\eta\log\pi^\star(a|s).
\]
Taking the log-sum-exp over actions gives
\begin{align*}
\eta\log\sum_{a\in\mathcal A}
\exp\bigg(
\frac{\phi(s,a,m^\star)^\top\theta
+\gamma\sum_{s'}P(s'|s,a,m^\star)v(s')}
{\eta}
\bigg)=
v(s)+\eta\log\sum_{a\in\mathcal A}
\pi^\star(a|s)=v(s).
\end{align*}
Hence, $v$ is a fixed point of the soft Bellman optimality operator associated with $(\theta,m^\star)$. By the contraction property, this fixed point is unique and therefore coincides with the optimal regularized value function. Moreover, the corresponding softmax policy is exactly $\pi^\star$.

Since $m^\star\in\Lambda(\pi^\star)$ depends only on the observed policy and the known transition kernel, population invariance is also satisfied under $\theta$. Thus, $(\pi^\star,m^\star)$ is an equilibrium under $\theta$, establishing
\[
\Theta_{\mathrm{id}}(\pi^\star,m^\star)=\left\{\theta\in\Theta:
\Pi_D^\perp(m^\star)F\theta=\Pi_D^\perp(m^\star)g
\right\}.
\]
Since $\theta^\star$ satisfies this system, we can equivalently write
\[
\Theta_{\mathrm{id}}(\pi^\star,m^\star)=\bigl(\theta^\star+\ker(\Pi_D^\perp(m^\star)F)\bigr)\cap\Theta.
\]
Then we can discuss the rank condition:
\begin{itemize}[itemsep=0pt, topsep=1pt]
\item If $\operatorname{rank}(\Pi_D^\perp(m^\star)F)=d$, the kernel is trivial, and hence $\Theta_{\mathrm{id}}(\pi^\star,m^\star)=\{\theta^\star\}$. This holds whether $\theta^\star$ is an interior point of $\Theta$ or not.

\item Conversely, suppose $\operatorname{rank}(\Pi_D^\perp F)<d$. Then there exists $h\neq0$ satisfying $\Pi_D^\perp Fh=0$. If $\theta^\star$ is an interior point of $\Theta$, there exists $\varepsilon>0$ such that $\theta^\star+th\in\Theta$ for all sufficiently small $|t|<\varepsilon$. For each such $t$,
\[
\Pi_D^\perp F(\theta^\star+th)=\Pi_D^\perp g.
\]
Thus, every sufficiently small nonzero $t$ provides another compatible parameter, so $\theta^\star$ is not identifiable. This establishes the necessary and sufficient rank condition.
\end{itemize}
Finally, since $\operatorname{rank}(D)=|\mathcal S|$, the dimension formula for the sum of two column spaces yields
\[
\begin{aligned}
\operatorname{rank}([F\;\;D])
&=\dim\bigl(\operatorname{Im}(F)+\operatorname{Im}(D) \bigr)\\
&=\operatorname{rank}(D) +\operatorname{rank}(\Pi_D^\perp F)\\
&=|\mathcal S| +\operatorname{rank}(\Pi_D^\perp F).
\end{aligned}
\]
Therefore,
\[
\operatorname{rank}(\Pi_D^\perp F)=d
\quad\Longleftrightarrow\quad
\operatorname{rank}([F\;\;D])=d+|\mathcal S|.
\]
The proof is complete.
\end{proof}

\subsection{Finite-horizon Non-stationary MFG}\label{append:proof-nonstationary-identifiability}
\begin{proof}[Proof of Theorem~\ref{thm:fh-identifiability}]
For any candidate parameter $\boldsymbol{\theta}\in\Theta$, the observed policy sequence $\boldsymbol{\pi}^\star$ satisfies the statewise entropy-regularized Bellman optimality conditions if and only if there exists a sequence of value functions $\mathbf v=(V_1,\cdots,V_H)\in\mathbb R^{H|\mathcal S\vert}$ such that
\[
    \mathbf F(\boldsymbol{m}^\star)\boldsymbol{\theta}
    -\mathbf D(\boldsymbol{m}^\star)\mathbf v
    =\mathbf g(\boldsymbol{\pi}^\star),
\]
Indeed, the reverse implication follows because the above equations give
\[
    \eta\log\pi_h^\star(a|s)=Q_h(s,a)-V_h(s),
\]
where
\[
Q_h(s,a)=\phi(s,a,m_h^\star)^\top\theta_h+\gamma\sum_{s'\in\mathcal S}P_h(s'|s,a,m_h^\star)V_{h+1}(s')
\]
Summing the exponentials over actions shows that
\[
    V_h(s)=\eta\log\sum_{a\in\mathcal A}\exp\left(\frac{Q_h(s,a)}{\eta}\right),
\]
so $\pi_h^\star$ is the stepwise entropy-regularized optimal policy. Together with $V_{H+1}=0$, these conditions characterize the finite-horizon soft Bellman recursion, and 
\[
\boldsymbol{\pi}^\star=\operatorname{SoftBR}_{\eta}^{\boldsymbol{\theta}}(\boldsymbol{m}^\star).
\]
Moreover, since the transition kernels $(P_h)_{h=1}^H$ are independent of $\boldsymbol{\theta}$, the population consistency equations remain satisfied under any candidate parameter for which $\boldsymbol{\pi}^\star$ is optimal. Therefore, $\boldsymbol{\theta}\in\Theta_{\mathrm{id}}(\boldsymbol{\pi}^\star,\boldsymbol{m}^\star)$ if and only if
\[
    \mathbf F(\boldsymbol{m}^\star)\boldsymbol{\theta}-\mathbf g(\boldsymbol{\pi}^\star)\in\operatorname{Im}(\mathbf D(\boldsymbol{m}^\star)),
\]
which holds if and only if
\[
    \boldsymbol{\Pi}_{\mathbf D}^{\perp}(\boldsymbol{m}^\star)
    (\mathbf F(\boldsymbol{m}^\star)\boldsymbol{\theta}-\mathbf g(\boldsymbol{\pi}^\star))
    =0.
\]
Since $\boldsymbol{\theta}^\star$ satisfies
the projected system, this proves
\eqref{eq:fh-identification-set}.

If $\operatorname{rank}
(\boldsymbol{\Pi}_{\mathbf D}^{\perp}(\boldsymbol{m}^\star)
\mathbf F(\boldsymbol{m}^\star))=Hd$, then its null space is trivial, implying unique identification. Conversely, suppose the rank condition fails and $\boldsymbol{\theta}^\star\in \operatorname{int}(\Theta)$.
Then there exists a nonzero vector
$u\in\ker(
\boldsymbol{\Pi}_{\mathbf D}^{\perp}(\boldsymbol{m}^\star)
\mathbf F(\boldsymbol{m}^\star))$.
For sufficiently small nonzero
$\varepsilon$,
$\boldsymbol{\theta}^\star+\varepsilon u$
belongs to $\Theta$ and satisfies
the same projected system.
Hence $\boldsymbol{\theta}^\star$ is
not identifiable.
\end{proof}

\section{Statistical Bounds for Infinite-horizon Stationary MFG}
\subsection{Point Estimator}\label{append:point-est-error-bound}
\begin{proof}[Proof of Theorem \ref{thm:offline-error-bound}]
For notation simplicity, we write
\begin{equation*}
g=g(\pi^\star),\quad F=F(m^\star),\quad P=P(m^\star),\quad D=D(m^\star),\quad \Pi_D^\perp=\Pi_D^\perp(m^\star).
\end{equation*}

\paragraph{Step I: Orthogonal complement perturbation.} We first prove that
\begin{equation}
    \sigma_{\min}(D)\geq(1-\gamma)\sqrt{\frac{\vert\mathcal A\vert}{\vert\mathcal S\vert}}.\label{eq:D-min-singular-est}
\end{equation}
So $D$ has full column rank, and $$\Pi^\perp_{D}=I_{\vert\mathcal S\vert\vert\mathcal A\vert}-D(D^\top D)^{-1}D^\top.$$

Assume $v\in\bbR^{\vert\mathcal S\vert}\backslash\{0\}$ and take $s_0\in\mathcal S$ such that $\vert v(s_0)\vert=\Vert v\Vert_\infty$. Then for every $a\in\mathcal A$,
\begin{equation*}
    \vert (Dv)(s_0,a)\vert=\left\vert\gamma\sum_{s^\prime\in\mathcal{S}}v(s^\prime)P(s^\prime|s_0,a,m^\star) - v(s_0)\right\vert\geq(1-\gamma)\Vert v\Vert_\infty
\end{equation*}
Using the inequality $\Vert v\Vert_2\leq\sqrt{|\mathcal S|}\Vert v\Vert_\infty$
\begin{equation*}
    \Vert Dv\Vert_2\geq\sqrt{\sum_{a\in\mathcal{A}}\vert (Dv)(s_0,a)\vert^2}\geq(1-\gamma)\sqrt{\vert\mathcal A\vert}\Vert v\Vert_\infty\geq(1-\gamma)\sqrt{\frac{\vert\mathcal A\vert}{\vert\mathcal S\vert}}\Vert v\Vert_2.
\end{equation*}
Since $v\in\bbR^{\vert\mathcal S\vert}\backslash\{0\}$ is arbitrary, we obtain
\eqref{eq:D-min-singular-est}. 

We also give a bound for the estimation error of orthogonal projection $\Pi_{\wh D}^\perp$, which is used in later anlysis. By Lemma \ref{lemma:projection-gap},
\begin{equation}
    \bigl\Vert\Pi_{\wh D}^\perp-\Pi_D^\perp\bigr\Vert_2\leq\frac{\Vert\wh D-D\Vert_2}{\sigma_{\min}(D)}\leq\frac{\sqrt{\vert\mathcal S\vert}\,\Vert\wh D-D\Vert_2}{(1-\gamma)\sqrt{\vert\mathcal A\vert}}\leq\frac{\gamma\sqrt{\vert\mathcal S\vert}\,\varepsilon_P}{(1-\gamma)\sqrt{\vert\mathcal A\vert}}.\label{eq:orthcompl-projection-error}
\end{equation}

\paragraph{Step II: Bound the least square error.} Since $F\theta^\star+Dv^\star=g$ and $\Pi_{\wh D}^\perp\wh D=0$, we have the decomposition
\begin{equation}
\begin{aligned}
    \big\Vert\Pi_{\wh D}^\perp(\wh F\theta^\star-\wh g) \big\Vert_2&=\big\Vert\Pi_{\wh D}^\perp\bigl[\wh F\theta^\star-\wh g-(F\theta^\star +Dv^\star - g)\bigr]\big\Vert_2\\
    &=\big\Vert\Pi_{\wh D}^\perp\big[(\wh F-F)\theta^\star+(\wh D-D)v^\star-(\wh g-g)\big]\big\Vert_2\\
    &\leq\Vert\wh F-F\Vert_2\Vert\theta^\star\Vert_2 + \Vert\wh D-D\Vert_2\Vert v^\star\Vert_2 + \Vert\wh g-g\Vert_2.
\end{aligned}
\label{eq:least-square-error-decomp}
\end{equation}
Now we analyze the error terms. By the Lipschitz condition on $\phi$, for any $\theta\in\bbR^d$,
\begin{align*}
    \Vert(F-\wh F)\theta\Vert_2^2&=\sum_{s\in\mathcal S}\sum_{a\in\mathcal A}\left\vert(\phi(s,a,m^\star)-\phi(s,a,\wh m))^\top\theta\right\vert^2\\
    &\leq \sum_{s\in\mathcal S}\sum_{a\in\mathcal A}\left\Vert\phi(s,a,m^\star)-\phi(s,a,\wh m)\right\Vert_2^2\left\Vert\theta\right\Vert_2^2\\
    &\leq \vert\mathcal S\vert\vert\mathcal A\vert L_\phi^2\varepsilon_m^2\Vert\theta\Vert_2^2.
\end{align*}
Therefore
\begin{equation}
    \Vert F-\wh F\Vert_2\leq\sqrt{\vert\mathcal S\vert\vert\mathcal A\vert}L_\phi\varepsilon_m.\label{eq:F-matrix-error}
\end{equation}
Similarly, since $\Vert\phi\Vert_2\leq 1$, we get 
\begin{equation}
    \Vert F\Vert_2\leq\sqrt{\vert\mathcal S\vert\vert\mathcal A\vert}.\label{eq:F-norm-bound}
\end{equation}
For the second term, note the true value function satisfies
\begin{equation*}
    \vert v^\star(s)\vert \leq\sum_{t=0}^\infty\gamma^t\bigg(\Vert\theta^\star\Vert_2+\eta\sup_{p\in\mathcal{P}(\mathcal A)}\mathcal{H}(p)\bigg)\leq\frac{\Vert\theta^\star\Vert_2+\eta\log\vert\mathcal{A}\vert}{1-\gamma}.
\end{equation*}
Then
\begin{equation}
\Vert\wh D-D\Vert_2\Vert v^\star\Vert_2\leq\gamma\Vert\wh P-P\Vert_2\sqrt{\vert\mathcal S\vert}\,\Vert v^\star\Vert_\infty\leq\frac{\gamma(\Vert\theta^\star\Vert_2+\eta\log\vert\mathcal{A}\vert)\sqrt{\vert\mathcal S\vert}}{1-\gamma}\varepsilon_P.\label{eq:D-approx-error}
\end{equation}
Combining \eqref{eq:least-square-error-decomp}, \eqref{eq:F-matrix-error}, and \eqref{eq:D-approx-error}, we obtain
\begin{equation}
\big\Vert\Pi_{\wh D}^\perp(\wh F\theta^\star-\wh g) \big\Vert_2\leq L_\phi\Vert\theta^\star\Vert_2\sqrt{\vert\mathcal S\vert\vert\mathcal A\vert}\varepsilon_m+ \frac{\gamma(\Vert\theta^\star\Vert_2+\eta\log\vert\mathcal{A}\vert)\sqrt{\vert\mathcal S\vert}}{1-\gamma}\varepsilon_P+\varepsilon_g.\label{eq:least-square-error}
\end{equation}

\paragraph{Step III: Obtain the final bound.} Now we compute the estimation error $\Vert\wh\theta-\theta^\star\Vert$. For notation simplicity, we write
\begin{equation}
    \wh A=\Pi_{\wh D}^\perp\wh F,\quad A=\Pi_D^\perp F,\quad \wh b =\Pi_{\wh D}^\perp g(\wh\pi),\quad b = \Pi_D^\perp g(\pi^\star),\label{eq:lstsq-coeffs}
\end{equation}
Then
\begin{equation*}
    \wh\theta = \argmin_{\theta\in\Theta}\big\Vert\wh A\theta-\wh b\big\Vert_2^2.
\end{equation*}
By the first-order optimality condition for constrained least squares over the convex set $\Theta$, the minimizer $\wh\theta$ satisfies
\begin{align*}
    0\leq\big\langle\wh A\wh\theta-\wh b,\wh A(\theta^\star-\wh\theta)\big\rangle
    &=\big\langle\wh A\theta^\star-\wh b,\wh A(\theta^\star-\wh\theta)\big\rangle+\big\langle\wh A(\wh\theta-\theta^\star),\wh A(\theta^\star-\wh\theta)\big\rangle\\
    &=\big\langle\wh A\theta^\star-\wh b,\wh A(\theta^\star-\wh\theta)\big\rangle-\big\Vert\wh A(\theta^\star-\wh\theta)\big\Vert_2^2
\end{align*}
By Cauchy-Schwarz inequality,
\begin{equation*}
\big\Vert\wh A(\theta^\star-\wh\theta)\big\Vert_2\leq\big\Vert\wh A\theta^\star-\wh b\big\Vert_2\big\Vert\wh A(\theta^\star-\wh\theta)\big\Vert_2
\end{equation*}
Hence
\begin{equation}
\big\Vert\theta^\star-\wh\theta\,\big\Vert_2\leq\frac{\big\Vert\wh A\theta^\star-\wh b\big\Vert_2}{\sigma_{\min}(\wh A)}\label{eq:theta-error-bound-by-lstsq}
\end{equation}
Using \eqref{eq:F-matrix-error}, \eqref{eq:F-norm-bound} and \eqref{eq:orthcompl-projection-error}, we obtain
\begin{equation}
\begin{aligned}
    \big\Vert \wh A-A\big\Vert_2&\leq\big\Vert\Pi_{\wh D}^\perp\wh F-\Pi_{\wh D}^\perp F\big\Vert_2+\big\Vert\Pi_{\wh D}^\perp F-\Pi_D^\perp F\big\Vert_2\\
    &\leq\big\Vert\wh F- F\big\Vert_2+\big\Vert\Pi_{\wh D}^\perp -\Pi_D^\perp \big\Vert_2\Vert F\Vert_2\\
    &\leq\sqrt{\vert\mathcal S\vert\vert\mathcal A\vert}L_\phi\varepsilon_m+\frac{\gamma\,\vert\mathcal S\vert}{1-\gamma}\varepsilon_P.
\end{aligned}\label{eq:lstsq-matrix-error}
\end{equation}
By Weyl's inequality,
\begin{equation}
\begin{aligned}
\sigma_{\min}(\wh A)&\geq\sigma_{\min}(A)-\big\Vert \wh A-A\big\Vert_2\\
&\geq\kappa-\sqrt{\vert\mathcal S\vert\vert\mathcal A\vert}L_\phi\varepsilon_m-\frac{\gamma\vert\mathcal S\vert}{1-\gamma}\varepsilon_P.
\end{aligned}\label{eq:lstsq-min-singular-value}
\end{equation}
By \eqref{eq:error-largest-tolerance}, this is a positive value. Combining \eqref{eq:theta-error-bound-by-lstsq}, \eqref{eq:lstsq-min-singular-value} and \eqref{eq:least-square-error}, we have
\begin{equation*}
    \big\Vert\theta^\star-\wh\theta\,\big\Vert_2\leq\frac{\sqrt{\vert\mathcal S\vert\vert\mathcal A\vert}L_\phi\Vert\theta^\star\Vert_2\,\varepsilon_m+ \frac{\gamma}{1-\gamma}(\Vert\theta^\star\Vert_2+\eta\log\vert\mathcal{A}\vert)\sqrt{\vert\mathcal S\vert}\varepsilon_P+\varepsilon_g}{\kappa-\sqrt{\vert\mathcal S\vert\vert\mathcal A\vert}L_\phi\varepsilon_m-\frac{\gamma\vert\mathcal S\vert}{1-\gamma}\varepsilon_P},
\end{equation*}
which is the desired bound.
\end{proof}

\subsection{Confidence Set}\label{append:conf-est-error-bound}
\begin{proof}[Proof of Theorem \ref{thm:offline-set-estimation}]
We divide our proof to four steps.
\paragraph{Step I: Set inclusion.} For simplicity, we use the notations \eqref{eq:lstsq-coeffs}. For any parameter $\theta\in\bbR^d$ satisfying $A\theta=b$, there exists $v_\theta\in\bbR^{\vert\mathcal S\vert}$ such that $$F\theta + Dv_\theta =g.$$ Because \(\pi^\star\) is the entropy-regularized optimal policy for every such \(\theta\), the corresponding value function satisfies
\[
\|v_\theta\|_\infty\le\frac{\|\theta\|_2+\eta\log\vert\mathcal A\vert}{1-\gamma}.
\]
For every \(\theta\in\Theta_{\mathrm{id}}\), similar to our derivation of \eqref{eq:least-square-error}, we have
\begin{equation}
\begin{aligned}
\|\widehat A\theta-\widehat b\|_2
&=\|\Pi_{\widehat D}^\perp(\widehat F\theta-\widehat g)\|_2\\
&\le
\|(\widehat F-F)\theta\|_2
+\|(\widehat D-D)v_\theta\|_2
+\|\widehat g-g\|_2\\
&\leq \sqrt{\vert\mathcal S\vert\vert\mathcal A\vert}L_\phi\Vert\theta\Vert_2\,\varepsilon_m+ \frac{\gamma(\Vert\theta\Vert_2+\eta\log\vert\mathcal{A}\vert)\sqrt{\vert\mathcal S\vert}}{1-\gamma}\varepsilon_P+\varepsilon_g\\
&\leq \sqrt{\vert\mathcal S\vert\vert\mathcal A\vert}L_\phi R\varepsilon_m+ \frac{\gamma(R+\eta\log\vert\mathcal{A}\vert)\sqrt{\vert\mathcal S\vert}}{1-\gamma}\varepsilon_P+\varepsilon_g=:\Delta_R.
\end{aligned}\label{eq:least-square-error-2}
\end{equation}
Thus $\Theta_{\mathrm{id}}\subseteq\widehat\Theta_\alpha$.

\paragraph{Step II: Hausdorff consistency without strict feasibility.} Define the affine space
\[
\mathcal{L}=\{\theta\in\mathbb R^d:A\theta=b\}.
\]
Since $\Theta_{\mathrm{id}}=\mathcal L\cap\Theta$ is nonempty, $\mathcal L$ is also nonempty. Fix \(\theta^\star\in\Theta_{\mathrm{id}}\). For any \(\theta\in\widehat\Theta_\alpha\),
\begin{equation}
\begin{aligned}
\|A\theta-b\|_2
&=\|A(\theta-\theta^\star)\|_2\\
&\le
\big\|\widehat A\theta-\widehat b\big\|_2+\big\|\widehat A\theta^\star-\widehat b\big\|_2+\big\|(\widehat A-A)(\theta-\theta^\star)\big\|_2\\
&\le\sqrt\alpha+\Delta_R+2R\xi,
\end{aligned}\label{eq:conf-residual-control}
\end{equation}
where $\xi$ is defined by \eqref{eq:lstsq-matrix-error}:
$$\Vert\widehat A-A\Vert_2\leq\sqrt{|\mathcal S||\mathcal A|}L_\phi\varepsilon_m+\frac{\gamma|\mathcal S|}{1-\gamma}\varepsilon_P=:\xi.$$
Now define the geometric modulus
\[
\omega_\Theta(t)=\sup\left\{
\operatorname{dist}(\theta,\Theta_{\mathrm{id}}):
\theta\in\Theta,\ \|A\theta-b\|_2\le t
\right\}.
\]
Because $\Theta$ is compact and $\Theta_{\mathrm{id}}=\Theta\cap\mathcal L$ is nonempty,
\[
\lim_{t\downarrow0}\omega_\Theta(t)=0.
\]
To see this, suppose otherwise. We could find sequence \((\theta_j)\subset\Theta\) with \(\|A\theta_j-b\|_2\to0\) but \(\operatorname{dist}(\theta_j,\Theta_{\mathrm{id}})\ge c>0\). By compactness, there exists a convergent subsequence with limit $\theta_\infty\in\Theta$. Continuity implies $A\theta_\infty=b$, contradicting the positive distance. By \eqref{eq:conf-residual-control},
\[
d_{\mathrm H}(\widehat\Theta_\alpha,\Theta_{\mathrm{id}})
=\sup_{\theta\in\wh\Theta_\alpha}\operatorname{dist}(\theta,\Theta_{\mathrm{id}})\le
\omega_\Theta(\sqrt\alpha+\Delta_R+2R\xi)
\to 0.
\]
This proves (ii).

\paragraph{Step III: Improved bound under strict feasibility.} For any $\theta\in\Theta$, consider its Euclidean projection onto $\mathcal{L}$:
$$y=A^\dagger b+(I_d-A^\dagger A)\theta.$$
Then 
$$
\operatorname{dist}(\theta,\mathcal L)=\|\theta-y\|_2=\|A^\dagger(A\theta-b)\|_2.
$$
Now observe that $\theta-y=A^\dagger(A\theta-b)\in\ker (A)^\perp$. By the definition of $\sigma_+(A)$, we have
\begin{equation}
    \Vert A\theta-b\Vert_2=\Vert A(\theta-y)\Vert_2\geq\kappa_+\Vert\theta-y\Vert_2=\kappa_+\operatorname{dist}(\theta,\mathcal L).\label{eq:ifh-confidence-geometric-1}
\end{equation}
If $\theta\in\mathcal L$, then $\theta\in\Theta_{\mathrm{id}}$ and the distance comparison is immediate. Otherwise, choose $\theta^\circ\in\Theta_{\mathrm{id}}$ such that $\overline B_2(\theta^\circ,\rho_{\mathrm{id}})\subseteq\Theta$ and define
\begin{equation*}
    z=\theta^\circ+\frac{\rho_{\mathrm{id}}}{\operatorname{dist}(\theta,\mathcal L)}(y-\theta),\qquad\text{and}\qquad t=\frac{\operatorname{dist}(\theta,\mathcal L)}{\operatorname{dist}(\theta,\mathcal L)+\rho_{\mathrm{id}}}.
\end{equation*}
Then $\Vert z-\theta^\circ\Vert_2=\rho_{\mathrm{id}}$, and $z\in\Theta$. By convexity of $\Theta$,
\begin{equation*}
    \theta'=(1-t)\theta + tz\in\Theta.
\end{equation*}
Substituting $z$ by its definition gives
\begin{equation*}
    \theta'=(1-t)y+t\theta^\circ\in\mathcal L.
\end{equation*}
Therefore $\theta'\in\Theta_{\mathrm{id}}=\mathcal{L}\cap\Theta$. Furthermore,
\[
\begin{aligned}
\|{\theta}-{\theta}'\|_2&\le(1-t)\|\theta-y\|_2+t\|\theta-\theta^\circ\|_2\le\frac{\rho_{\mathrm{id}}\operatorname{dist}(\theta,\mathcal L)}{\operatorname{dist}(\theta,\mathcal L)+\rho_{\mathrm{id}}}+\frac{\operatorname{dist}(\theta,\mathcal L)}{\operatorname{dist}(\theta,\mathcal L)+\rho_{\mathrm{id}}}\operatorname{diam}(\Theta).
\end{aligned}
\]
Consequently,
\begin{equation*}
\operatorname{dist}({\theta},\Theta_{\mathrm{id}})\le C_\Theta\operatorname{dist}
({\theta},\mathcal L),\quad\text{where}\ C_\Theta=1+\frac{\operatorname{diam}(\Theta)}{\rho_{\mathrm{id}}}.
\end{equation*}
Combining the distance comparison with \eqref{eq:ifh-confidence-geometric-1}, we obtain, for every $\theta\in\Theta$,
\begin{equation}
\label{eq:ifh-confidence-error-bound}
\operatorname{dist}
(\theta,\Theta_{\mathrm{id}})\le\frac{C_\Theta}{\kappa_+}\| A\theta- b\|_2.
\end{equation}

\paragraph{Step IV: Hausdorff error.}
Fix any ${\theta}\in\widehat\Theta_\alpha$ and choose a nearest point ${\theta}'\in\Theta_{\mathrm{id}}$. Such a point exists because $\Theta_{\mathrm{id}}$ is compact. By \eqref{eq:ifh-confidence-error-bound},
\[
\begin{aligned}
\|A({\theta}-{\theta}')\|_2
=\|A{\theta} - b\|_2\ge\frac{\kappa_+}{C_\Theta}\|{\theta}-{\theta}'\|_2.
\end{aligned}
\]
On the other hand, using \eqref{eq:lstsq-matrix-error} and \eqref{eq:least-square-error-2},
\[
\begin{aligned}
\|A(\theta-\theta')\|_2&\le
\|\widehat{A}
(\theta-\theta')\|_2
+\|\wh A-A\|_2\|\theta-\theta'\|_2\\
&\le
\|\widehat{A}\theta-\widehat{b}\|_2
+\|\widehat{A}\theta'-\widehat{b}\|_2+
\xi\|\theta-\theta'\|_2\\
&\le\sqrt\alpha+\Delta_{R}+\xi\|\theta-\theta'\|_2.
\end{aligned}
\]
Since $C_\Theta\xi<\kappa_+$, combining the two inequalities above and rearranging give
\[
\operatorname{dist}
({\theta},\Theta_{\mathrm{id}})
\le
\frac{
C_\Theta(\sqrt\alpha+\Delta_{R})
}{
\kappa_+-C_\Theta\xi
}.
\]
By part (i), $\Theta_{\mathrm{id}}\subseteq\widehat\Theta_\alpha$. Thus,
\[
\begin{aligned}
d_{\mathrm H}
(\widehat\Theta_\alpha,\Theta_{\mathrm{id}})
=\sup_{{\theta}
\in\widehat\Theta_\alpha}
\operatorname{dist}
({\theta},\Theta_{\mathrm{id}})\le\frac{C_\Theta(\sqrt\alpha+\Delta_{R})}{\kappa_+-C_\Theta\xi}.
\end{aligned}
\]
This proves (iii). 
\end{proof}

\subsection{Probability Bounds}\label{append:proof-freq-error-bound}
\begin{lemma}\label{lemma:log-policy-bound-by-TV}
Assume that $(\pi^\star,m^\star)$ is a stationary entropy-regularized mean-field equilibrium, and define
\begin{equation*}
    \pi_{\min}:= \min_{s\in\mathcal{S},a\in\mathcal{A}}\pi^\star(a|s)>0.
\end{equation*}
Let $\wh\pi$ be an estimator of $\pi$. If 
\[
\varepsilon_\pi:=\sup_{s\in\mathcal{S}}d_{\mathsf{TV}}\bigl(\widehat\pi(\cdot|s),\pi^\star(\cdot|s)\bigr)\leq\frac{\pi_{\min}}{2},
\]
then
\[
\|g(\wh\pi)-g(\pi^\star)\|_2\leq\frac{2\eta}{\pi_{\min}}\sqrt{2\vert\mathcal S\vert}\varepsilon_\pi.
\]
\end{lemma}
\begin{proof}
Since $d_{\mathsf{TV}}(\wh\pi(\cdot|s),\pi^\star(\cdot|s))=\sup_{A\subset\mathcal{A}}(\wh\pi(A|s)-\pi^\star(A|s))$, we have
\begin{equation*}
    \vert\wh\pi(a|s)-\pi^\star(a|s)\vert\leq d_{\mathsf{TV}}(\wh\pi(\cdot|s),\pi^\star(\cdot|s))\leq\varepsilon_\pi,
\end{equation*}
and $\min_{s,a}\wh\pi(a|s)\geq\pi_{\min}/2$. Since $\min_{s,a}\pi^\star(a|s)=\pi_{\min}$, using the mean-value theorem,
\begin{equation*}
    \vert\log\wh\pi(a|s)-\log\pi^\star(a|s)\vert\leq\frac{2}{\pi_{\min}}\vert\wh\pi(a|s)-\pi^\star(a|s)\vert.
\end{equation*}
Therefore
\begin{equation*}
\begin{aligned}
   \Vert g(\wh\pi)-g(\pi^\star)\Vert_2 &=\eta\sqrt{\sum_{s\in\mathcal S}\sum_{a\in\mathcal A}\vert\log\wh\pi(a|s)-\log\pi^\star(a|s)\vert^2}\\
   &\leq\frac{2\eta}{\pi_{\min}}\sqrt{\sum_{s\in\mathcal S}\sum_{a\in\mathcal A}\vert\wh\pi(a|s)-\pi^\star(a|s)\vert^2}\\
   &\leq\frac{2\eta}{\pi_{\min}}\sqrt{\sum_{s\in\mathcal S}\sum_{a\in\mathcal A}\varepsilon_\pi\vert\wh\pi(a|s)-\pi^\star(a|s)\vert}\leq\frac{2\eta\sqrt{2\vert\mathcal S\vert}}{\pi_{\min}}\varepsilon_\pi.
\end{aligned}
\end{equation*}
This completes the proof.
\end{proof}
\begin{lemma}[Statistical error of frequency estimators]\label{lemma:frequency-est-errors}
Suppose the \(M\) trajectories are independent, initialized from \(m^\star\), and generated according to the stationary equilibrium dynamics. Assume
\begin{equation}
M\geq\frac{2\log(6\vert\mathcal S\vert/\delta)}{m_{\min}^2},\qquad MT\geq\frac{32\log(6\vert\mathcal S\vert\vert\mathcal A\vert/\delta)}{m_{\min}^2\pi_{\min}^2}.\label{eq:min-sample-size-2}
\end{equation}
Then, with probability at least \(1-\delta\), all empirical conditional frequencies are well-defined, and
\begin{align}
d_{\mathsf{TV}}(\widehat m,m^\star)&\leq \ol\varepsilon_m:=\frac{\vert\mathcal S\vert}{2}\sqrt{\frac{\log(6\vert\mathcal S\vert/\delta)}{2M}},\label{eq:freq-m-error}\\
\sup_{s\in\mathcal S}d_{\mathsf{TV}}(\widehat\pi(\cdot|s),\pi^\star(\cdot|s))&\leq\ol\varepsilon_\pi:=\frac{\vert\mathcal A\vert}{m_{\min}}\sqrt{\frac{2\log(6\vert\mathcal S\vert\vert\mathcal A\vert/\delta)}{MT}},\label{eq:freq-pi-error}\\
\|\widehat P-P(m^\star)\|_2&\leq\ol\varepsilon_P:=\frac{26}{3}\sqrt{\frac{\vert\mathcal S\vert\vert\mathcal A\vert\log(6\vert\mathcal S\vert\vert\mathcal A\vert/\delta)}{MTm_{\min}\pi_{\min}}}.\label{eq:freq-P-error}
\end{align}
\end{lemma}
\begin{proof}[Proof of Lemma \ref{lemma:frequency-est-errors}]
We divide the proof to four steps.
\vspace{-0.2cm}
\paragraph{Step I: Population estimation.} For each trajectory $i$ and state $s$, define
\[
X_i(s)=\frac1T\sum_{t=0}^{T-1}\mathbf 1\{s_t^{(i)}=s\}.
\]
Since $s_0^{(i)}\sim m^\star$ and $m^\star$ is invariant under the equilibrium dynamics, we have $s_t^{(i)}\sim m^\star$ for every $t=0,1,\cdots,T-1$. Consequently,
\[
\mathbb E[X_i(s)]=m^\star(s),
\qquad 0\le X_i(s)\le 1.
\]
Moreover, the random variables $X_1(s),\ldots,X_M(s)$ are independent. Since
\[
\widehat m(s)=\frac1M\sum_{i=1}^M X_i(s),
\]
By Hoeffding's inequality [Lemma \ref{lemma:hoeffding-inequality}], for any $\epsilon>0$.
\[
\mathbb P\left(|\widehat m(s)-m^\star(s)|>\epsilon\right)\le 2e^{-2M\epsilon^2}.
\]
Matching $\epsilon$ and $\delta$ gives
\[
\mathbb P\left(|\widehat m(s)-m^\star(s)|>\sqrt{\frac{\log(6\vert\mathcal S\vert/\delta)}{2M}}\right)\le\frac{\delta}{3\vert\mathcal S\vert}.
\]
We then take a union bound and conclude that, with probability at least $1-\delta/3$
\begin{equation}
\max_{s\in\mathcal S}|\widehat m(s)-m^\star(s)|\leq\sqrt{\frac{\log(6\vert\mathcal S\vert/\delta)}{2M}}.\label{eq:max-freq-popmeasure-error}
\end{equation}
On the complementary event,
\[
d_{\mathsf{TV}}(\widehat m,m^\star)
\le\frac12\sum_{s\in\mathcal S} |\widehat m(s)-m^\star(s)|\le\frac{\vert\mathcal S\vert}{2}\sqrt{\frac{\log(6\vert\mathcal S\vert/\delta)}{2M}}.
\]
Furthermore, \eqref{eq:min-sample-size-2} implies
\[
\sqrt{\frac{\log(6\vert\mathcal S\vert/\delta)}{2M}}\leq\frac{m_{\min}}{2}.
\]
By \eqref{eq:max-freq-popmeasure-error},
\begin{equation}
N(s)=MT\widehat m(s)\in\left[\frac{1}{2}MTm^\star(s),\frac{3}{2}MTm^\star(s)\right]
\qquad \text{for all}\ s\in\mathcal S.
\label{eq:freq-state-coverage}
\end{equation}

\paragraph{Step II: Policy estimation.}
For every $(s,a)\in\mathcal S\times\mathcal A$, define
\[
Z_{i,t}^{s,a}=\mathbf1\{s_t^{(i)}=s\}
\left(\mathbf1\{a_t^{(i)}=a\}-\pi^\star(a|s)\right).
\]
Conditionally on the history up to $s_t^{(i)}$, the action is sampled according to $\pi^\star(\cdot|s_t^{(i)})$. Hence the variables 
$$Z_{1,0}^{s,a},Z_{1,1}^{s,a},\cdots,Z_{1,T-1}^{s,a},Z_{2,0}^{s,a},Z_{2,1}^{s,a},\cdots,Z_{2,T-1}^{s,a},\cdots,Z_{M,0}^{s,a},Z_{M,1}^{s,a},\cdots,Z_{M,T-1}^{s,a},$$ 
ordered chronologically across trajectories, form a bounded martingale-difference sequence. In particular,
\[
|Z_{i,t}^{s,a}|\le 1.
\]
Applying Azuma-Hoeffding inequality [Lemma \ref{lemma:azuma-hoeffding}], for any $\epsilon>0$,
\begin{equation*}
\bbP\left(\left\vert\sum_{i=1}^M\sum_{t=0}^{T-1}Z_{i,t}^{s,a}\right\vert>\epsilon\right)\leq 2\exp\left(-\frac{\epsilon^2}{2MT}\right).
\end{equation*}
and a union bound, with probability at least $1-\delta/3$,
\begin{equation}
\max_{s\in\mathcal S,a\in\mathcal A}
|N(s,a)-N(s)\pi^\star(a|s)|\le \sqrt{2MT\log(6\vert\mathcal S\vert\vert\mathcal A\vert/\delta)}.
\label{eq:freq-action-martingale}
\end{equation}
Combining this event with \eqref{eq:freq-state-coverage}, with probability at least $1-2\delta/3$,
\[
\begin{aligned}
|\widehat\pi(a|s)-\pi^\star(a|s)|=\frac{|N(s,a)-N(s)\pi^\star(a|s)|}{N(s)}\le\frac{2}{m_{\min}}\sqrt{\frac{2\log(6\vert\mathcal S\vert\vert\mathcal A\vert/\delta)}{MT}}.
\end{aligned}
\]
Therefore,
\[
\sup_{s\in\mathcal S}d_{\mathsf{TV}}(\widehat\pi(\cdot|s),\pi^\star(\cdot|s))\le\frac{\vert\mathcal A\vert}{m_{\min}}\sqrt{\frac{2\log(6\vert\mathcal S\vert\vert\mathcal A\vert/\delta)}{MT}}.
\]
Moreover, \eqref{eq:min-sample-size-2} yields
$$\sqrt{2MT\log(6\vert\mathcal S\vert\vert\mathcal A\vert/\delta)}\le\frac{MTm_{\min}\pi_{\min}}{4}.$$
By \eqref{eq:max-freq-popmeasure-error} and \eqref{eq:freq-action-martingale},
\begin{equation}
\begin{aligned}
N(s,a)
&\in\left[N(s)\pi^\star(a|s)-\sqrt{2MT\log(6\vert\mathcal S\vert\vert\mathcal A\vert/\delta)},N(s)\pi^\star(a|s)+\sqrt{2MT\log(6\vert\mathcal S\vert\vert\mathcal A\vert/\delta)}\right]\\
&\subset\left[\frac{1}{4}MTm^\star(s)\pi^\star(a|s),\frac{7}{4}MTm^\star(s)\pi^\star(a|s)\right],\qquad\text{for all}\ s\in\mathcal{S},\ a\in\mathcal{A}.
\end{aligned}\label{eq:state-action-visit-bound}
\end{equation}
Thus, all state-action pairs have positive empirical counts.

\paragraph{Step III: Transition estimation.}
For each $(s,a)\in\mathcal S\times\mathcal A$, let
\[
p_{s,a}=P(\cdot|s,a,m^\star),\qquad \rho(s,a)=m^\star(s)\pi^\star(a|s).
\]
Consider the $\mathbb R^n$-valued random vectors
\[
Y_{i,t}^{s,a} = \mathbf1\{s_t^{(i)}=s,a_t^{(i)}=a\}
\left(e_{s_{t+1}^{(i)}}-p_{s,a}\right).
\]
We use the chronological filtration that reveals each current state-action pair before the subsequent state transition. With respect to this filtration, the vectors $Y_{i,t}^{s,a}$ form a martingale-difference sequence satisfying
\[
\|Y_{i,t}^{s,a}\|_2\le\sqrt2.
\]
Let $\mathcal F_{i,t}$ denote the information immediately before sampling $s_{t+1}^{(i)}$. Conditionally on $(s_t^{(i)},a_t^{(i)})=(s,a)$, we have $s_{t+1}^{(i)}\sim p_{s,a}$. Hence
\begin{equation*}
    \bbE\left[\Big\Vert e_{s_{t+1}^{(i)}}-p_{s,a}\Big\Vert_2^2\middle|\mathcal F_{i,t}\right]=\sum_{s'\in\mathcal S}p_{s,a}(s')\big\Vert e_{s'}-p_{s,a}\big\Vert_2^2=1-\Vert p_{s,a}\Vert_2^2.
\end{equation*} 
Then
\[
\mathbb E\left[
\|Y_{i,t}^{s,a}\|_2^2
\mid\mathcal F_{i,t}
\right]=
\mathbf1\{s_t^{(i)}=s,a_t^{(i)}=a\}
\left(1-\|p_{s,a}\|_2^2\right).
\]
Consequently, the predictable quadratic variation is
\begin{equation*}
V_{s,a}=\sum_{i=1}^M\sum_{t=0}^{T-1}
\mathbb E\left[
\|Y_{i,t}^{s,a}\|_2^2
\mid\mathcal F_{i,t}
\right]=\left(1-\|p_{s,a}\|_2^2\right)N(s,a)
\le N(s,a).
\end{equation*}
Let $\mathcal E_{\mathrm{cov}}$ denote the intersection of the state- and action-count concentration events established in Steps I and II. Under the assumed sample-size conditions,
\[
\mathbb P(\mathcal E_{\mathrm{cov}})
\ge1-\frac{2\delta}{3}.
\]
Moreover, on $\mathcal E_{\mathrm{cov}}$, \eqref{eq:state-action-visit-bound} shows
\[
\frac{MT\rho(s,a)}4
\le N(s,a)\le2MT\rho(s,a)
\]
simultaneously for all $(s,a)$. Therefore, on this event, $V_{s,a}\le2MT\rho(s,a)$. By the variance-restricted Hilbert-space Freedman inequality [Lemma~\ref{lemma:freedman-hilbert}],
\[
\mathbb P\Bigg(\Bigg\|\sum_{i=1}^M\sum_{t=0}^{T-1}Y_{i,t}^{s,a}\Bigg\|_2
\ge\epsilon,V_{s,a}\le2MT\rho(s,a)\Bigg)\le 2\exp\left(
-\frac{\epsilon^2/2}{2MT\rho(s,a)+\sqrt2\epsilon/3}\right).
\]
Taking $q=\log\frac{6|\mathcal S||\mathcal A|}{\delta}$, and
\[
\epsilon=2\sqrt{MT\rho(s,a)q}+\frac{2\sqrt2}{3}q,
\]
makes the right-hand side at most $2e^{-q}=\delta/(3|\mathcal S||\mathcal A|)$. A union bound over all state-action pairs gives
\[
\begin{aligned}
\mathbb P\bigg(
\mathcal E_{\mathrm{cov}}\cap\bigg\{\exists(s,a)\in\mathcal S\times\mathcal A:\,\Bigg\|\sum_{i=1}^M\sum_{t=0}^{T-1}Y_{i,t}^{s,a}\Bigg\|_2>2\sqrt{MT\rho(s,a)q}+\frac{2\sqrt2}{3}q\bigg\}\bigg)\le\frac{\delta}{3}.
\end{aligned}
\]
Combining this with the probability bound for
$\mathcal E_{\mathrm{cov}}$, we conclude that,
with probability at least $1-\delta$, the event $\mathcal E_{\mathrm{cov}}$ holds, and
\[
\begin{aligned}
\Bigg\|\sum_{i=1}^M\sum_{t=0}^{T-1}Y_{i,t}^{s,a}\Bigg\|_2 &\le 2\sqrt{MT\rho(s,a)q}+\frac{2\sqrt2}{3}q\\
&=2\sqrt{MT\rho(s,a)\log(6\vert\mathcal S\vert\vert\mathcal A\vert/\delta)}+\frac{2\sqrt2}{3}\log(6\vert\mathcal S\vert\vert\mathcal A\vert/\delta).
\end{aligned}
\]
simultaneously for all $(s,a)\in\mathcal S\times\mathcal A$. Since
\[
\sum_{i=1}^M\sum_{t=0}^{T-1}Y_{i,t}^{s,a}=N(s,a)(\widehat p_{s,a}-p_{s,a})
\]
and $N(s,a)\ge MT\rho(s,a)/4$, we obtain
\[
\|\widehat p_{s,a}-p_{s,a}\|_2\le 8\sqrt{\frac{\log(6\vert\mathcal S\vert\vert\mathcal A\vert/\delta)}{MT\rho(s,a)}}
+\frac{8\sqrt2}{3}\frac{\log(6\vert\mathcal S\vert\vert\mathcal A\vert/\delta)}{MT\rho(s,a)}.
\]
Finally, using
$\rho(s,a)\ge m_{\min}\pi_{\min}$ and \eqref{eq:min-sample-size-2},
\[
\begin{aligned}
\|\widehat P-P(m^\star)\|_2&\le\|\widehat P-P(m^\star)\|_{\mathrm F}\\
&\le 8\sqrt{\frac{\vert\mathcal S\vert\vert\mathcal A\vert\log(6\vert\mathcal S\vert\vert\mathcal A\vert/\delta)}{MTm_{\min}\pi_{\min}}}
+
\frac{8\sqrt{2\vert\mathcal S\vert\vert\mathcal A\vert}}{3}
\frac{\log(6\vert\mathcal S\vert\vert\mathcal A\vert/\delta)}{MTm_{\min}\pi_{\min}}\\
&\le 8\sqrt{\frac{\vert\mathcal S\vert\vert\mathcal A\vert\log(6\vert\mathcal S\vert\vert\mathcal A\vert/\delta)}{MTm_{\min}\pi_{\min}}}
+
\frac{2}{3}\sqrt{\frac{\vert\mathcal S\vert\vert\mathcal A\vert\log(6\vert\mathcal S\vert\vert\mathcal A\vert/\delta)}{MT}}.
\end{aligned}
\]
Since $m_{\min}\pi_{\min}\leq 1$, we complete the proof of \eqref{eq:freq-P-error}.
\end{proof}

\begin{proof}[Proof of Theorem \ref{thm:freq-error-bound}]
Use the error bounds \eqref{eq:freq-m-error}, \eqref{eq:freq-pi-error}, and \eqref{eq:freq-P-error} on their joint event in Lemma~\ref{lemma:frequency-est-errors}. Take $M$ and $MT$ sufficiently large for \eqref{eq:min-sample-size-2} and $\overline\varepsilon_\pi\leq\pi_{\min}/2$. Write
\[
\overline\xi=\sqrt{\vert\mathcal S\vert\vert\mathcal A\vert}L_\phi\overline\varepsilon_m+\frac{\gamma\vert\mathcal S\vert}{1-\gamma}\overline\varepsilon_P.
\]

{\noindent (i)} Under point identification, take the sample sizes large enough that $\overline\xi\leq\kappa/2$.
By Theorem~\ref{thm:offline-error-bound} and Lemma~\ref{lemma:log-policy-bound-by-TV},
\begin{align*}
    \big\Vert\wh\theta-\theta^\star\big\Vert&\leq\frac{2}{\kappa}\left[\sqrt{\vert\mathcal S\vert\vert\mathcal A\vert}L_\phi\Vert\theta^\star\Vert_2\,\varepsilon_m+ \frac{\gamma}{1-\gamma}(\Vert\theta^\star\Vert_2+\eta\log\vert\mathcal{A}\vert)\sqrt{\vert\mathcal S\vert}\varepsilon_P+\frac{2\eta\sqrt{2\vert\mathcal S\vert}}{\pi_{\min}}\varepsilon_\pi\right]\leq\frac{2\ol\Delta_R}{\kappa}.
\end{align*}
where
\[
\begin{aligned}
	\ol\Delta_R&=L_\phi R\sqrt{\frac{\vert\mathcal S\vert^3\vert\mathcal A\vert\log(6\vert\mathcal S\vert/\delta)}{8M}}\\
	&\ \ +\frac{26\gamma(R+\eta\log\vert\mathcal A\vert)}{3(1-\gamma)}\sqrt{\frac{\vert\mathcal S\vert^2\vert\mathcal A\vert\log(6\vert\mathcal S\vert\vert\mathcal A\vert/\delta)}{m_{\min}\pi_{\min}MT}}+\frac{4\eta\sqrt{\vert\mathcal S\vert\vert\mathcal A\vert^2\log(6\vert\mathcal S\vert\vert\mathcal A\vert/\delta)}}{m_{\min}\pi_{\min}\sqrt{MT}}.
\end{aligned}
\]
{\noindent (ii)} Similar to our proof in (i), we take the $\ol\Delta_R$ above. By Lemma \ref{lemma:frequency-est-errors}, with probability at least $1-\delta$, we have
$$\alpha=\ol\Delta_R^2\geq \Delta_R^2,$$
and by Theorem~\ref{thm:offline-set-estimation}, on the same event,
$\Theta_{\mathrm{id}}\subseteq\wh\Theta_\alpha.$ Under strict feasibility, take the sample sizes large enough that $\overline\xi\leq\kappa_+/(2C_\Theta)$. Then Theorem~\ref{thm:offline-set-estimation} gives
\begin{equation*}
d_\mathrm{H}(\wh\Theta_\alpha,\Theta_{\mathrm{id}})\leq\frac{4C_\Theta}{\kappa_+}\ol\Delta_R.
\end{equation*}
Comparing with the order in \eqref{eq:nonergodic-offline-set-rate}, we complete the proof.
\end{proof}

\subsection{Ergodicity}\label{append:proof-ergodic-freq-bound}
\begin{lemma}[Population estimation under mixing]
\label{lemma:mixing-population-estimation}
Let $K_\star$ be the equilibrium-induced transition kernel: 
$$K_\star(s,s^\prime)=\sum_{a\in\mathcal A} P(s^\prime|s,a,m^\star)\pi^\star(a|s),\qquad s,s^\prime\in\mathcal S,$$
and suppose that $K_\star$ is irreducible and aperiodic. Define the mixing time
\[
\tau_{\mathrm{mix}}^\star=\min\left\{t\ge1:\max_{s\in\mathcal S}d_{\mathsf{TV}}(K_\star^{t}(s,\cdot),m^\star)\le\frac14\right\}.
\]
Then, for any $\delta\in(0,1)$, with probability at least $1-\delta$,
\[
\max_{s\in\mathcal S}|\widehat m(s)-m^\star(s)|\le\sqrt{\frac{9\tau_{\mathrm{mix}}^\star\log(4|\mathcal S|/\delta)}{2MT}},
\]
and
\begin{equation*}
d_{\mathsf{TV}}(\widehat m,m^\star)\le
\sqrt{\frac{9\tau_{\mathrm{mix}}^\star}{2MT}\left(\vert\mathcal S\vert\log 2+\log\frac{4}{\delta}\right)}.
\end{equation*}
\end{lemma}

\begin{proof}[Proof of Lemma~\ref{lemma:mixing-population-estimation}]
If $MT\le\tau_{\mathrm{mix}}^\star$, the claimed bound is trivial since $d_{\mathsf{TV}}(\widehat m,m^\star)\le1$ and its proposed upper bound is at least one. Hence, we assume $MT>\tau_{\mathrm{mix}}^\star$.

Concatenate the $M$ independent trajectories by setting
\[
X_{(i-1)T+t+1}=s_t^{(i)},
\quad i\in[M],\quad t=0,\ldots,T-1.
\]
Then the resulting process $(X_1,\ldots,X_{MT})$ is a time-inhomogeneous Markov chain whose transition kernels are
\[
K_j=
\begin{cases}
K_\star, & j\notin\{T,2T,\ldots,(M-1)T\},\\
\mathbf1(m^\star)^\top,
& j\in\{T,2T,\ldots,(M-1)T\}.
\end{cases}
\]
In particular, the transition at each trajectory boundary independently resets the process to $m^\star$. which eliminates dependence on preceding states and improves mixing. For $1\le t<MT$, define
\[
d_X(t)=
\max_{1\le i\le MT-t}\max_{x,y\in\mathcal S}
d_{\mathsf{TV}}\left(
\mathcal L(X_{i+t}|X_i=x),
\mathcal L(X_{i+t}|X_i=y)
\right),
\]
and let
\[
\tau_K(\epsilon)
=
\min\{1\le t<MT:d_X(t)\le\epsilon\}.
\]
Also, define
\[
\beta_\star(t)=\max_{x,y\in\mathcal S}d_{\mathsf{TV}}\left(K_\star^t(x,\cdot),K_\star^t(y,\cdot)\right).
\]
By the triangle inequality and the
definition of $\tau_{\mathrm{mix}}^\star$,
\[
\beta_\star(\tau_{\mathrm{mix}}^\star)\le
2\max_{x\in\mathcal S}
d_{\mathsf{TV}}\left(
K_\star^{\tau_{\mathrm{mix}}^\star}(x,\cdot),m^\star\right)\le\frac12.
\]

Consider any interval of $\tau_{\mathrm{mix}}^\star$ transitions in the concatenated process. If no trajectory boundary occurs, the transition kernel over this interval is $K_\star^{\tau_{\mathrm{mix}}^\star}$. If a boundary occurs, the reset to $m^\star$ eliminates dependence on the initial state, and the conditional distributions coincide. Consequently,
\[
d_X(\tau_{\mathrm{mix}}^\star)
\le\beta_\star(\tau_{\mathrm{mix}}^\star)
\le\frac12,
\]
which implies
\[
\tau_K(1/2)\le\tau_{\mathrm{mix}}^\star.
\]
Therefore, the mixing parameter appearing in the Markov-chain McDiarmid inequality (Lemma~\ref{lemma:markov-mcdiarmid})
satisfies
\[
\tau_{\min}=\inf_{0\le\epsilon<1}\tau_K(\epsilon) \left(\frac{2-\epsilon}{1-\epsilon}\right)^2\le9\tau_K(1/2)\le9 \tau_{\mathrm{mix}}^\star.
\]
For each fixed $A\subset\mathcal S$, define the counter
\[
f_A(X_1,\ldots,X_{MT})=\frac{1}{MT}\sum_{j=1}^{MT}\mathbf1\{X_j\in A\}.
\]
Since each trajectory starts from $m^\star$ and $m^\star K_\star=m^\star$, we have
\[
f_A(X_1,\ldots,X_{MT})=\widehat m(A),
\qquad
\mathbb E f_A=m^\star(A).
\]
Moreover, changing any single coordinate of $(X_1,\ldots,X_{MT})$ changes $f_A$ by at most $1/(MT)$. Thus, its bounded difference coefficients satisfy
\[
c_j=\frac{1}{MT},\qquad
\|c\|_2^2=\frac{1}{MT}.
\]
Applying the Markov-chain McDiarmid inequality (Lemma \ref{lemma:markov-mcdiarmid}) yields, for every $\epsilon>0$,
\[
\mathbb P\left(
|\widehat m(A)-m^\star(A)|\ge\epsilon
\right)\le
2\exp\left(
-\frac{2\epsilon^2}{\|c\|_2^2\tau_{\min}}
\right)\le
2\exp\left(
-\frac{2MT\epsilon^2}{9\tau_{\mathrm{mix}}^\star}
\right).
\]
The variational characterization of total variation distance gives
\[
d_{\mathsf{TV}}(\widehat m,m^\star)=\max_{A\subseteq\mathcal S}|\widehat m(A)-m^\star(A)|.
\]
Since there are $2^{\vert\mathcal S\vert}$ subsets of $\mathcal{S}$. Taking a union bound, we have
\[
\mathbb P\left(d_{\mathsf{TV}}(\widehat m,m^\star)\ge\epsilon\right)\le 2^{\vert\mathcal S\vert+1}\exp\left(
-\frac{2MT\epsilon^2}{9\tau_{\mathrm{mix}}^\star}
\right),
\]
and
\[\mathbb P\left(\max_{s\in\mathcal S}|\widehat m(s)-m^\star(s)|\ge\epsilon\right)\le 2\vert\mathcal S\vert\exp\left(
-\frac{2MT\epsilon^2}{9\tau_{\mathrm{mix}}^\star}
\right).\]
Hence with probability at least $1-\delta$, we have
\[
\max_{s\in\mathcal S}|\widehat m(s)-m^\star(s)|\leq\sqrt{\frac{9\tau_{\mathrm{mix}}^\star}{2MT}\log\frac{4\vert\mathcal S\vert}{\delta}}
\]
and
\[
d_{\mathsf{TV}}(\widehat m,m^\star)\le\sqrt{\frac{9\tau_{\mathrm{mix}}^\star}{2MT}\left(\vert\mathcal S\vert\log 2+\log\frac{4}{\delta}\right)},
\]
since the complement of either event has probability less than $\delta/2$. Thus we complete the proof.
\end{proof}

\begin{lemma}[Frequency estimation under ergodicity]
\label{lemma:ergodic-frequency-errors}
Suppose the offline dataset consists of $M$ independent trajectories of length $T$, initialized from the stationary equilibrium distribution $m^\star$. Assume that the equilibrium-induced Markov chain with transition kernel 
$$K_\star(s^\prime)=\sum_{a\in\mathcal A}P(s^\prime|s,a,m^\star)\pi(a|s)$$ is irreducible and aperiodic, with mixing time
\[
\tau_{\mathrm{mix}}^\star=\min\left\{t\ge1:\max_{s\in\mathcal S}d_{\mathsf{TV}}(K_\star^{t}(s,\cdot),m^\star)\le\frac14\right\}.
\]
Suppose
\begin{equation}
MT\ge\max\bigg\{
\frac{18\tau_{\mathrm{mix}}^\star\log(12\vert\mathcal S\vert/\delta)}{m_{\min}^2},\frac{32\log(6\vert\mathcal S\vert\vert\mathcal A\vert/\delta)}{m_{\min}^2\pi_{\min}^2}\bigg\}.
\label{eq:ergodic-min-sample-size}
\end{equation}
For $\delta>0$, define
\begin{equation}
\ol\varepsilon_m:=\sqrt{\frac{9\tau_{\mathrm{mix}}^\star}{2MT}\left(\vert\mathcal S\vert\log 2+\log\frac{12}{\delta}\right)}.\label{eq:ergodic-m-error}
\end{equation}
Then the following statements hold:
\begin{itemize}
\item[(i)] Consider the coverage event
\begin{align*}
    \mathcal{E}_{\mathrm{cov}}=\bigg\{\forall s\in\mathcal S, a\in\mathcal A,\ N(s)\geq\frac{1}{2}MTm^\star(s),\ N(s,a)\geq\frac{1}{4}MTm^\star(s)\pi^\star(a|s),\qquad& \\
    \text{and}\ d_\mathsf{TV}(\wh m,m^\star)\leq\ol\varepsilon_m\bigg\}.&
\end{align*}
Under this event, all empirical conditional frequencies are well-defined. Then $$\bbP(\mathcal{E}_{\mathrm{cov}})\geq 1-2\delta/3.$$
\item[(ii)] Furthermore, with probability at least $1-\delta$, the coverage event $\mathcal{E}_{\mathrm{cov}}$ holds, and jointly,
\begin{align}
\sup_{s\in\mathcal S}d_\mathsf{TV}(\wh\pi(\cdot|s),\pi^\star(\cdot|s))&\leq\ol\varepsilon_\pi:=\frac{\vert\mathcal A\vert}{m_{\min}}
\sqrt{\frac{2\log(6\vert\mathcal S\vert\vert\mathcal A\vert/\delta)}{MT}},
\label{eq:ergodic-pi-error}\\
\Vert\wh P-P(m^\star)\Vert_2&\leq\ol\varepsilon_P:=\frac{26}{3}\sqrt{
\frac{\vert\mathcal S\vert\vert\mathcal A\vert\log(6\vert\mathcal S\vert\vert\mathcal A\vert/\delta)}{MTm_{\min}\pi_{\min}}
}.
\label{eq:ergodic-P-error}
\end{align}
Here $\widehat P$ is the empirical transition-frequency estimator of $P(m^\star)$.
\end{itemize}
\end{lemma}

\begin{proof}
We write
\[
q_m=\sqrt{\frac{9\tau_{\mathrm{mix}}^\star
\log(12\vert\mathcal S\vert/\delta)}{2MT}},
\qquad
q_\pi=
\sqrt{\frac{2\log(6\vert\mathcal S\vert\vert\mathcal A\vert/\delta)}{MT}}.
\]
By Lemma~\ref{lemma:mixing-population-estimation}, with probability at least $1-\delta/3$,
\[
\max_s|\widehat m(s)-m^\star(s)|\le q_m.
\]
The sample-size condition \eqref{eq:ergodic-min-sample-size} implies $q_m\le m_{\min}/2$. Consequently, for all $s\in\mathcal{S}$,
\[
\frac12 MTm^\star(s) \le N(s)\le \frac32 MTm^\star(s)
\]

Next, by the Azuma-Hoeffding argument in Step II of the proof of Theorem~\ref{lemma:frequency-est-errors}, with probability at least $1-\delta/3$,
\[
\max_{s,a}
|N(s,a)-N(s)\pi^\star(a|s)|
\le MTq_\pi.
\]
On the intersection of these events,
\[
|\widehat\pi(a|s)-\pi^\star(a|s)|
\le\frac{2q_\pi}{m_{\min}},
\]
which implies \eqref{eq:ergodic-pi-error}. By the sample-size condition \eqref{eq:ergodic-min-sample-size}, $q_\pi\le m_{\min}\pi_{\min}/4$, and we obtain
\[
\frac14 MT\rho(s,a)
\le N(s,a)\le
\frac74 MT\rho(s,a),
\]
where $\rho(s,a)=m^\star(s)\pi^\star(a|s)$. A union bound then implies $\bbP(\mathcal{E}_{\mathrm{cov}})\geq 1-2\delta/3$.

Finally, the Hilbert-space Freedman argument from Step III of the proof of Lemma~\ref{lemma:frequency-est-errors}, applied jointly with the preceding coverage events and the sample size condition \eqref{eq:ergodic-min-sample-size}, yields
\[
\begin{aligned}
\|\widehat P-P(m^\star)\|_2
&\le
8\sqrt{\frac{\vert\mathcal S\vert\vert\mathcal A\vert\log(6\vert\mathcal S\vert\vert\mathcal A\vert/\delta)}
{MTm_{\min}\pi_{\min}}}+
\frac{8\sqrt{2\vert\mathcal S\vert\vert\mathcal A\vert}}{3}
\frac{\log(6\vert\mathcal S\vert\vert\mathcal A\vert/\delta)}{MTm_{\min}\pi_{\min}}\\
&\leq\frac{26}{3}\sqrt{\frac{\vert\mathcal S\vert\vert\mathcal A\vert\log(6\vert\mathcal S\vert\vert\mathcal A\vert/\delta)}
{MTm_{\min}\pi_{\min}}},
\end{aligned}
\]
with an additional failure probability of at most $\delta/3$. A union bound over the three concentration events completes the proof.
\end{proof}

\begin{proof}[Proof of Theorem~\ref{thm:ergodic-offline-reward-convergence}]
Use the error bounds \eqref{eq:ergodic-m-error}, \eqref{eq:ergodic-pi-error}, and \eqref{eq:ergodic-P-error} on their joint event in Lemma~\ref{lemma:ergodic-frequency-errors}. Take $MT$ sufficiently large for \eqref{eq:ergodic-min-sample-size} and $\overline\varepsilon_\pi\leq\pi_{\min}/2$. Write
\[
\overline\xi=\sqrt{\vert\mathcal S\vert\vert\mathcal A\vert}L_\phi\overline\varepsilon_m+\frac{\gamma\vert\mathcal S\vert}{1-\gamma}\overline\varepsilon_P.
\]

{\noindent (i)} Under point identification, take $MT$ large enough that $\overline\xi\leq\kappa/2$.
By Theorem~\ref{thm:offline-error-bound},
\begin{align*}
    \big\Vert\wh\theta-\theta^\star\big\Vert&\leq\frac{2}{\kappa}\left[\sqrt{\vert\mathcal S\vert\vert\mathcal A\vert}L_\phi\Vert\theta^\star\Vert_2\,\varepsilon_m+ \frac{\gamma}{1-\gamma}(\Vert\theta^\star\Vert_2+\eta\log\vert\mathcal{A}\vert)\sqrt{\vert\mathcal S\vert}\varepsilon_P+\frac{2\eta\sqrt{2\vert\mathcal S\vert}}{\pi_{\min}}\varepsilon_\pi\right]\\
    &\leq\frac{2}{\kappa}\Bigg[L_\phi R\sqrt{\frac{9\vert\mathcal S\vert\vert\mathcal A\vert\tau_{\mathrm{mix}}^\star}{2MT}\left(\vert\mathcal S\vert\log 2+\log\frac{12}{\delta}\right)}\\
    &\qquad\quad +\frac{26\gamma(R+\eta\log\vert\mathcal A\vert)}{3(1-\gamma)}\sqrt{\frac{\vert\mathcal S\vert^2\vert\mathcal A\vert\log(6\vert\mathcal S\vert\vert\mathcal A\vert/\delta)}{m_{\min}\pi_{\min}MT}}+\frac{4\eta\sqrt{\vert\mathcal S\vert\vert\mathcal A\vert^2\log(6\vert\mathcal S\vert\vert\mathcal A\vert/\delta)}}{m_{\min}\pi_{\min}\sqrt{MT}}\Bigg].
\end{align*}
Comparing with the order in \eqref{eq:offline-point-rate}, we complete the proof of (i). 

{\noindent (ii)} Use the bracketed expression above as $\overline\Delta_R$, so $\Delta_R\leq\overline\Delta_R$ on the joint event. Taking $\alpha=\overline\Delta_R^2$ yields set inclusion by Theorem~\ref{thm:offline-set-estimation}. Under strict feasibility and $A\neq 0$, take $MT$ large enough that $\overline\xi\leq\kappa_+/(2C_\Theta)$. The same theorem then gives $d_{\mathrm H}(\widehat\Theta_\alpha,\Theta_{\mathrm{id}})\leq 4C_\Theta\overline\Delta_R/\kappa_+$ on that event.
\end{proof}

\subsection{Parametric Linear Transition Models}\label{append:proof-linear-model-reward-error}
Throughout this subsection, we fix the failure probability $\delta\in(0,1)$ and suppose
\[
MT\ge\max\left\{\frac{18\tau_{\mathrm{mix}}^\star\log(24\vert\mathcal S\vert/\delta)}{m_{\min}^2},
\frac{32\log(12\vert\mathcal S\vert\vert\mathcal A\vert/\delta)}{m_{\min}^2\pi_{\min}^2}\right\}.
\]
Define
\[
\bar\varepsilon_m
=
\sqrt{
\frac{9\tau_{\mathrm{mix}}^\star}{2MT}
\left(\vert\mathcal S\vert\log2+\log\frac{24}{\delta}\right)
}.
\]
Applying Theorem~\ref{lemma:ergodic-frequency-errors} with confidence parameter $\delta/2$, we obtain a coverage event $\mathcal E_{\mathrm{cov}}$ such that
\[
\mathbb P(\mathcal E_{\mathrm{cov}})
\ge1-\delta/3.
\]
On this event,
\begin{equation}
d_{\mathsf{TV}}(\widehat m,m^\star)\le\bar\varepsilon_m, \label{eq:ergodic-linear-population-error}
\end{equation}
and
\[
N(s)\ge\frac{MT}{2}m^\star(s),\qquad
N(s,a)\ge\frac{MT}{4}m^\star(s)\pi^\star(a|s)
\]
for every $(s,a)\in\mathcal S\times\mathcal A$.

\subsubsection{Ridge Estimator for the Transition Kernel}
\begin{theorem}[Ridge-based transition estimation]
\label{thm:ridge-transition-error}
Suppose the transition kernel admits the linear representation
\[
P(m)=\Psi(m)U^\star,
\]
where $\Psi(m)\in\mathbb R^{nk\times q}$ and
$U^\star\in\mathbb R^{q\times n}$. Assume that
\[
\begin{aligned}
\|\psi(s,a,m)\|_2&\le 1,\\
\|\psi(s,a,m)-\psi(s,a,m')\|_2
&\le L_\psi d_{\mathsf{TV}}(m,m'),\\
\|U^\star\|_2&\le R_U
\end{aligned}
\]
for some $L_\psi>0$ and $R_U\geq\sqrt{2}$. Furthermore, suppose the population feature covariance satisfies
\[
G_\psi=\sum_{s,a}m^\star(s)\pi^\star(a|s)\psi(s,a,m^\star)\psi(s,a,m^\star)^\top\succeq\lambda_\psi I_q
\]
for some $\lambda_\psi>0$. Consider the ridge estimator
\[
\widehat U_\lambda=(\widehat X^\top\widehat X+\lambda I_q)^{-1}\widehat X^\top Y,
\qquad
\widehat P=\Psi(\widehat m)\widehat U_\lambda,\quad\lambda>0.
\]
For $\delta\in(0,1)$, let
\begin{equation*}
\bar\varepsilon_m:=\sqrt{\frac{9\tau_{\mathrm{mix}}^\star}{2MT}\left(\vert\mathcal S\vert+\log\frac{24}{\delta}\right)},
\end{equation*}
which is the population estimation bound from Theorem~\ref{lemma:ergodic-frequency-errors}, applied with confidence level $1-\delta/3$. Suppose its sample-size conditions hold and
\[
L_\psi\bar\varepsilon_m
\le\frac{\sqrt{\lambda_\psi}}4.
\]
Then, with probability at least $1-2\delta/3$,
\begin{equation}
\begin{aligned}
\|\widehat P-P(m^\star)\|_2
&\le
\frac{\sqrt{\vert\mathcal S\vert\vert\mathcal A\vert}}
{\lambda+MT\lambda_\psi/16}
\bigg[
\left(\sqrt{2MT\log\frac{6}{\delta}}+\frac{2\sqrt{2}}{3}\log\frac{6}{\delta}\right)+\lambda R_U\bigg]\\
&\qquad+
L_\psi\sqrt{\vert\mathcal S\vert\vert\mathcal A\vert}\left(\frac{16(\sqrt{2}+R_U)}{\lambda_\psi}+ R_U\right)\bar\varepsilon_m.
\end{aligned}
\label{eq:ridge-transition-error}
\end{equation}
\end{theorem}

\begin{proof}
We divide our proof into four steps.
\paragraph{Step I: Decompose the error of the ridge estimator.} Define the feature matrix $X_\star\in\mathbb{R}^{MT\times q}$ and the transition noise matrix $\Xi\in\mathbb{R}^{MT\times\vert\mathcal S\vert}$ by
\[
X_\star=
\left[\psi(s_j,a_j,m^\star)^\top\right]_{j=1}^{MT},
\qquad
\Xi=Y-X_\star U^\star.
\]
By construction,
\[
\widehat U_\lambda-U^\star=(\widehat X^\top\widehat X+\lambda I_q)^{-1}
\left[\widehat X^\top\Xi-\widehat X^\top(\widehat X-X_\star)U^\star-\lambda U^\star\right].
\]
Decomposing
\[
\widehat X^\top\Xi
=
X_\star^\top\Xi+
(\widehat X-X_\star)^\top\Xi,
\]
we obtain
\begin{equation}
\begin{aligned}
\|\widehat U_\lambda-U^\star\|_2
&\le\Big\Vert(\widehat X^\top\widehat X+\lambda I_q)^{-1}\big\Vert_2\\
&\quad\times\Big(\|X_\star^\top\Xi\|_2+\|(\widehat X-X_\star)^\top\Xi\|_2+\Vert\widehat X^\top(\widehat X-X_\star)U^\star\Vert_2+\lambda\Vert U^\star\Vert_2\Big).\label{eq:U-error-decomp}
\end{aligned}
\end{equation}
Using the feature assumptions, 
\begin{equation*}
\Vert\wh X-X_\star\Vert_2\leq\Vert\wh X-X_\star\Vert_\mathrm{F}\leq\sqrt{MT}L_\psi\varepsilon_m,\qquad
\Vert\wh X\Vert_2\leq\Vert\wh X\Vert_\mathrm{F}\leq\sqrt{MT},
\end{equation*}
and
\begin{equation*}
\Vert\Xi\Vert_2^2\leq\Vert\Xi\Vert_\mathrm{F}^2=\sum_{j=1}^{MT}\Vert e_{s_j'}-P(\cdot|s_j,a_j)\Vert^2\leq 2MT.
\end{equation*}
Combining these bounds with \eqref{eq:U-error-decomp}, we have
\begin{equation}
\|\widehat U_\lambda-U^\star\|_2
\le\frac{\|X_\star^\top\Xi\|_2 +MTL_\psi\varepsilon_m (\sqrt2+R_U) +\lambda R_U}{\lambda_{\min}(\widehat X^\top\widehat X)+\lambda}.\label{eq:ridge-est-decomp}
\end{equation}
\paragraph{Step II: Bound the minimum eigenvalue.} Let $\mathcal E_{\mathrm{cov}}$ be the coverage event in Theorem~\ref{lemma:ergodic-frequency-errors}, at confidence level $1-\delta/3$. On this event,
\[
\varepsilon_m\le\bar\varepsilon_m:=\sqrt{
\frac{9\tau_{\mathrm{mix}}^\star}{2MT}\left(\vert\mathcal S\vert+\log\frac{24}{\delta}\right)
},
\qquad
N(s,a)\ge\frac{MT}{4}m^\star(s)\pi^\star(a|s).
\]
It follows that
\[
X_\star^\top X_\star=\sum_{s\in\mathcal S}\sum_{a\in\mathcal A}N(s,a)\psi(s,a,m^\star)\psi(s,a,m^\star)^\top\succeq\frac{MT}{4}G_\psi\succeq\frac{MT\lambda_\psi}{4}I_q.
\]
Moreover,
\[
\|\widehat X-X_\star\|_2
\le\sqrt{MT} L_\psi\bar\varepsilon_m.
\]
By Weyl's inequality and the assumed bound on $\bar\varepsilon_m$,
\[
\sigma_{\min}(\widehat X)\ge\frac{\sqrt{MT\lambda_\psi}}2-\sqrt{MT} L_\psi\bar\varepsilon_m\ge\frac{\sqrt{MT\lambda_\psi}}4.
\]
Consequently,
\[
\lambda_{\min}(\widehat X^\top\widehat X)\ge\frac{MT\lambda_\psi}{16}.
\]
\paragraph{Step III: Bound $X_\star^\top\Xi$.} Define the matrix-valued process
\[
Z_j=\psi(s_j,a_j,m^\star)\,\xi_j^\top,
\qquad
\text{where}\ \xi_j=e_{s'_j}-P(\cdot|s_j,a_j,m^\star).
\]
Conditionally on the history $$\mathcal{F}_{j-1}:=\sigma(s_1,a_1,s_1',s_2,a_2,s_2',\cdots,s_{j-1},a_{j-1},s_{j-1}',s_j,a_j),$$ one have
\[
    \bbE[\xi_j|\mathcal{F}_{j-1}]=0,\qquad
    \bbE[\Vert\xi_j\Vert_2^2|\mathcal{F}_{j-1}]=1-\Vert P(\cdot|s_j,a_j,m^\star)\Vert_2^2.
\]
Since $\psi(s_j,a_j,m^\star)$ is $\mathcal F_{j-1}$-measurable, we have
\[
\mathbb E[Z_j\mid\mathcal F_{j-1}]=0,
\]
and $(Z_j)_{j=1}^{MT}$ is a martingale difference sequence. Furthermore,
\begin{equation*}
    \|Z_j\|_{\mathrm F}\le\Vert\psi(s_j,a_j,m^\star)\Vert_2\Vert\xi_j\Vert_2\le\sqrt{2},
\end{equation*}
and
\begin{align*}
\mathbb E[\|Z_j\|_{\mathrm F}^2
\mid\mathcal F_{j-1}]&=\Vert\psi(s_j,a_j,m^\star)\Vert_2^2\,\bbE\left[\Vert\xi_j\Vert_2^2|\mathcal{F}_{j-1}\right]\\
&=\Vert\psi(s_j,a_j,m^\star)\Vert_2^2\left(1-\Vert P(\cdot|s_j,a_j,m^\star)\Vert_2^2\right)
\le 1.
\end{align*}
Therefore, the predictable quadratic variation is almost surely bounded by $MT$. Applying Lemma~\ref{lemma:freedman-hilbert} with
\[
b=\sqrt{2},\qquad \sigma^2=MT,
\]
we obtain, for any $\epsilon>0$, $X_\star^\top\Xi=\sum_{j=1}^{MT}Z_j$ satisfies
\[
\mathbb P\left(\big\|X_\star^\top\Xi\big\|_{\mathrm F}\ge\epsilon\right)\le2\exp\left(-\frac{\epsilon^2/2}{MT+\epsilon\sqrt{2}/3}\right).
\]
Now let
\[
\epsilon=\sqrt{2MT\log\frac6\delta}+\frac{2\sqrt{2}}{3}\log\frac{6}{\delta}.
\]
By direct calculation,
\[
\epsilon^2\ge 2\log\frac6\delta\left(MT+\frac{\sqrt{2}}{3}\epsilon\right).
\]
Consequently,
\[
\mathbb P\left(\big\|X_\star^\top\Xi\big\|_{\mathrm F}\ge\epsilon\right)\le\frac\delta3.
\]
Since $\|X_\star^\top\Xi\|_2\le\|X_\star^\top\Xi\|_{\mathrm F}$, we conclude that, with probability at least $1-\delta/3$,
\begin{equation}
\|X_\star^\top\Xi\|_2\le\|X_\star^\top\Xi\|_{\mathrm F}\le \sqrt{2}\left(\sqrt{MT\log\frac6\delta}+\frac{2}{3}\log\frac6\delta\right).
\label{eq:ridge-martingale-error}
\end{equation}
Let $\mathcal{E}_1$ be the event that \eqref{eq:ridge-martingale-error} holds.

\paragraph{Step IV: Obtain the final bound.} Recall that in Step II, we show that on the event $\mathcal{E}_\mathrm{cov}$, one have
\[
\lambda_{\min}(\widehat X^\top\widehat X)\ge\frac{L\lambda_\psi}{16},\qquad \varepsilon_m\le\bar\varepsilon_m:=\sqrt{\frac{9\tau_{\mathrm{mix}}^\star}{2MT}\left(\vert\mathcal S\vert+\log\frac{24}{\delta}\right)}.
\]
On the event $\mathcal{E}_1\cap\mathcal{E}_\mathrm{cov}$, which has probability at least $1-2\delta/3$, we combine these estimates with \eqref{eq:ridge-martingale-error} and the preceding ridge-error decomposition \eqref{eq:ridge-est-decomp} to obtain
\[
\|\widehat U_\lambda-U^\star\|_2
\le\frac{1}{\lambda+MT\lambda_\psi/16}\left[\sqrt{2MT\log\frac{6}{\delta}}+\frac{2\sqrt{2}}{3}\log\frac{6}{\delta}+MTL_\psi\bar\varepsilon_m
(\sqrt2+R_U)
+\lambda R_U\right].
\]
Finally, since
\[
\widehat P-P(m^\star)=\Psi(\widehat m)(\widehat U_\lambda-U^\star)+(\Psi(\widehat m)-\Psi(m^\star))U^\star,
\]
and
\[
\begin{aligned}
\|\Psi(\widehat m)\|_2\le\sqrt{\vert\mathcal S\vert\vert\mathcal A\vert},\qquad
\|\Psi(\widehat m)-\Psi(m^\star)\|_2
\le\sqrt{\vert\mathcal S\vert\vert\mathcal A\vert}L_\psi\bar\varepsilon_m,
\end{aligned}
\]
we obtain
\begin{equation}
\begin{aligned}
\|\widehat P-P(m^\star)\|_2
&\le \frac{\sqrt{\vert\mathcal S\vert\vert\mathcal A\vert}}
{\lambda+MT\lambda_\psi/16}
\bigg[\sqrt{2MT\log\frac{6}{\delta}}+\frac{2\sqrt{2}}{3}\log\frac{6}{\delta}\\
&\qquad+ MTL_\psi\bar\varepsilon_m
(\sqrt2+R_U) +\lambda R_U
\bigg]+\sqrt{\vert\mathcal S\vert\vert\mathcal A\vert}L_\psi R_U\bar\varepsilon_m.
\end{aligned}
\end{equation}
Rearranging this expression concludes the proof.
\end{proof}

\subsubsection{Softmax-parametrized Policy}
\begin{lemma}[Covering number of the softmax policy class]
\label{lemma:softmax-covering}
Let $\Omega\subseteq B(0,R_\omega)\subseteq\mathbb R^p$, and let
\[
\mathcal M_\rho=\{m\in\mathcal P(\mathcal S):d_{\mathsf{TV}}(m,m^\star)\le\rho\}.
\]
Suppose that
\[
\|\chi(s,a,m)\|_2\le R_\chi
\]
and
\[
\|\chi(s,a,m)-\chi(s,a,m')\|_2\le L_\chi d_{\mathsf{TV}}(m,m').
\]
Let
\[
\Pi_\rho=\{\pi_{\omega,m}(\cdot|\cdot): \omega\in\Omega,\ m\in\mathcal M_\rho\},
\]
equipped with the metric
\[
d_{\log}(\pi,\widetilde\pi)=\max_{s\in\mathcal S,a\in\mathcal A}|\log\pi(a|s)-\log\widetilde\pi(a|s)|.
\]
Then, for every $\epsilon>0$,
\begin{equation*}
\mathcal N(\epsilon,\Pi_\rho,d_{\log})
\le\left(1+\frac{8R_\chi R_\omega}{\epsilon}\right)^p
\left(1+\frac{8R_\omega L_\chi\rho}{\epsilon}
\right)^{|\mathcal S|-1}.
\end{equation*}
\end{lemma}

\begin{proof}
For any $(\omega,m),(\omega',m')\in B_{R_\omega}\times\mathcal P(\mathcal S)$, since the log-sum-exp function is 1-Lipschitz in the infinity norm, the log-softmax representation gives
\begin{align*}
&\vert\log\pi_{\omega,m}(a|s)-\log\pi_{\omega',m'}(a|s)\vert\\
&\qquad\leq\big\vert\chi(s,a,m)^\top\omega-\chi(s,a,m^\prime)^\top\omega'\big\vert+\left\vert\log\sum_{b\in\mathcal{A}}e^{\chi(s,b,m)^\top\omega}-\log\sum_{b\in\mathcal{A}}e^{\chi(s,b,m')^\top\omega'}\right\vert\\
&\qquad\leq\big\vert\chi(s,a,m)^\top\omega-\chi(s,a,m^\prime)^\top\omega'\big\vert+\max_{b\in\mathcal A}\big\vert\chi(s,b,m)^\top\omega-\chi(s,b,m^\prime)^\top\omega'\big\vert\\
&\qquad\leq 2R_\chi\Vert\omega-\omega^\prime\Vert+2R_\omega L_\chi d_\mathsf{TV}(m,m^\prime).
\end{align*}
Hence
\begin{equation*}
    d_{\log}(\pi_{\omega,m},\pi_{\omega',m'})\leq 2R_\chi\Vert\omega-\omega^\prime\Vert_2+2R_\omega L_\chi d_\mathsf{TV}(m,m^\prime)
\end{equation*}
Choose an $\epsilon/(4R_\chi)$-net of $\Omega$ and an $\epsilon/(4R_\omega L_\chi)$-net of $\mathcal M_\rho$. By Lemma~\ref{lemma:volumetric-covering}, their cardinalities are bounded by
\[
\left(1+\frac{8R_\chi R_\omega}{\epsilon}\right)^p
\quad
\text{and}\quad
\left(1+\frac{8R_\omega L_\chi\rho}{\epsilon}
\right)^{|\mathcal S|-1},
\]
respectively. The product net induces an $\epsilon$-net of $\Pi_\rho$ under $d_{\log}$, proving the result.
\end{proof}

\begin{theorem}[Softmax policy estimation]
\label{thm:softmax-policy-estimation}
Let $\chi:\mathcal S\times\mathcal A\times\mathcal P(\mathcal S)\to\bbR^p$ be a known feature mapping. Suppose that the equilibrium policy $\pi^\star$ admits the parametrization
\[
\pi^\star(a|s)=\frac{\exp(\chi(s,a,m^\star)^\top\omega^\star)}{\sum_{b\in\mathcal A}\exp(\chi(s,b,m^\star)^\top\omega^\star)},
\]
where $\omega^\star$ belongs to a compact parameter set $\Omega$. Assume
\[
\|\chi(s,a,m)\|_2\le R_\chi,\qquad
\|\chi(s,a,m)-\chi(s,a,m')\|_2
\le L_\chi d_{\mathsf{TV}}(m,m'),
\]
and $\sup_{\omega\in\Omega}\|\omega\|_2\le R_\omega$. Let $\wh m$ be the frequency estimator of population distribution $m^\star$, and $\wh\omega$ be the maximum likelihood estimator of parameter $\omega$:
\begin{equation*}
\wh\omega\in\argmax_{\omega\in\Omega}\sum_{j=1}^{MT}\log\pi_{\omega,\wh m}(a_j|s_j).
\end{equation*}
Define
\[
\mathcal{H}_{MT}(\delta):=\frac{1}{MT}\bigg(2\mathcal C_{MT}^\pi
+4\mathcal C_{MT}^m+6\log\frac{12}{\delta}+5\bigg) +R_\omega^2L_\chi^2\ol{\varepsilon}_m^2,
\]
where
\begin{equation*}
\begin{aligned}
\mathcal{C}_{MT}^\pi&=p\log(1+8MTR_\chi R_\omega) +\vert\mathcal S\vert\log(1+8MTR_\omega L_\chi\ol{\varepsilon}_m),\\
\mathcal{C}_{MT}^m&=\vert\mathcal S\vert\log(1+2MTR_\omega L_\chi\ol{\varepsilon}_m).
\end{aligned}
\end{equation*}
Assume
\begin{equation*}
    \mathcal{H}_{MT}(\delta)\leq\frac{m_{\min}\pi_{\min}}{8}.
\end{equation*}
Then with probability at least $1-2\delta/3$,
\begin{equation}
\|\widehat g-g(\pi^\star)\|_2\le4\sqrt2\,\eta \sqrt{\frac{\mathcal H_{MT}(\delta)}{m_{\min}\pi_{\min}}},\label{eq:softmax-g-est-error}
\end{equation}
\end{theorem}

\begin{proof}
We divide our proof into four steps.
\paragraph{Step I: A uniform log-likelihood inequality.} We fix a policy $\pi:\mathcal{S}\to\mathcal{P}(\mathcal{A})$, and define the Hellinger affinity
\begin{equation*}
    A_s(\pi)=\sum_{a\in\mathcal{A}}\sqrt{\pi(a|s)\pi^\star(a|s)}=1-\frac{1}{2}\mathsf H^2(\pi(\cdot|s),\pi^\star(\cdot|s))
\end{equation*}
for each state $s\in\mathcal S$. Consider the process
\begin{equation*}
    Z^\pi_\ell = \prod_{j=1}^\ell\frac{1}{A_{s_j}(\pi)}\sqrt{\frac{\pi(a_j|s_j)}{\pi^\star(a_j|s_j)}},\quad\ell=1,\cdots,MT.
\end{equation*}
Let $\mathcal{F}_{j-1}=\sigma(s_1,a_1,s_1',\cdots,s_{j-1},a_{j-1},s_{j-1}',s_j)$ be the history before action $a_j$. Then $a_j\sim\pi^\star(\cdot|s_j)$ conditionally on $\mathcal{F}_{j-1}$, and
\begin{equation*}
\bbE\left[\frac{1}{A_{s_j}(\pi)}\sqrt{\frac{\pi(a_j|s_j)}{\pi^\star(a_j|s_j)}}\middle|\mathcal{F}_{j-1}\right]=\sum_{a\in\mathcal A}\frac{1}{A_{s_j}(\pi)}\sqrt{\pi(a|s_j)\pi^\star(a|s_j)}=1,
\end{equation*}
and $Z_\ell^\pi$ is a nonnegative martingale, and $\bbE[Z_{MT}^\pi]=1$. By Markov's inequality, for any $\delta'>0$,
\begin{equation*}
\bbP\left(Z_{MT}^\pi>\frac{1}{\delta^\prime}\right)\leq\delta^\prime.
\end{equation*}
Using the inequality $-\log(1-x)\geq x$, we conclude that, with probability at least $1-\delta^\prime$,
\begin{equation*}
\mathcal{R}_{MT}(\pi):=\sum_{j=1}^{MT}\mathsf H^2(\pi(\cdot|s_j),\pi^\star(\cdot|s_j))+\sum_{j=1}^{MT}\log\frac{\pi(a_j|s_j)}{\pi^\star(a_j|s_j)}\leq 2\log\frac{1}{\delta^\prime}.
\end{equation*}
\paragraph{Step II: Make the inequality uniform over the policy class.} Let
\begin{equation*}
    \Pi_{\rho}:=\left\{\pi_{\omega,m}:\omega\in\Omega, m\in\mathcal{P}(\mathcal{S})\ \text{and}\ d_\mathsf{TV}(m,m^\star)\leq\rho\right\}.
\end{equation*}
By Lemma \ref{lemma:softmax-covering}, one can construct a $1/(MT)$-net $\wt\Pi_\rho$ in the metric $d_{\log}$, such that
\begin{equation}
    \log\big\vert\wt\Pi_\rho\big\vert\leq p\log(1+8MTR_\chi R_\omega) +(\vert\mathcal S\vert-1)\log(1+8MTR_\omega L_\chi\rho).\label{eq:softmax-policy-net-cover}
\end{equation}
By a union bound, with probability at least $1-\delta/6$,
\begin{equation}
\mathcal{R}_{MT}(\wt\pi)\leq 2\left(\log\big\vert\wt\Pi_\rho\big\vert+\log\frac{6}{\delta}\right).\label{eq:softmax-policy-net-high-prob-control}
\end{equation}
simultaneously for all $\wt\pi\in\wt\Pi_\rho$. Now for any $\pi\in\Pi_\rho$, choose $\wt\pi\in\wt\Pi_\rho$ such that $d_{\log}(\pi,\wt\pi)\leq 1/(MT)$. Since $\mathsf H^2(p,q)=2-2\langle\sqrt{p},\sqrt{q}\rangle$, by Cauchy-Schwarz inequality,
\begin{align*}
    \left\vert \mathsf H^2\big(\pi(\cdot|s),\pi^\star(\cdot|s)\big)-\mathsf H^2\big(\wt\pi(\cdot|s),\pi^\star(\cdot|s)\big)\right\vert&=2\left\vert\big\langle \sqrt{\wt\pi(\cdot|s)}-\sqrt{\pi(\cdot|s)},\sqrt{\pi^\star(\cdot|s)}\big\rangle_{\mathcal A}\right\vert\\
    &\leq 2\big\Vert \sqrt{\wt\pi(\cdot|s)}-\sqrt{\pi(\cdot|s)}\big\Vert_2\underbrace{\big\Vert\sqrt{\pi^\star(\cdot|s)}\big\Vert_2}_{=1}.
\end{align*}
Since $d_{\log}(\pi,\wt\pi)=\max_{s\in\mathcal S,a\in\mathcal A}\vert\log\pi(a|s)-\log\wt\pi(a|s)\vert\leq 1/(MT)$, we have
\begin{equation*}
\big\Vert \sqrt{\wt\pi(\cdot|s)}-\sqrt{\pi(\cdot|s)}\big\Vert_2^2=\sum_{a\in\mathcal{A}}\pi(a|s)\left(1-\sqrt{\frac{\wt\pi(a|s)}{\pi(a|s)}}\right)^2\leq (e^{1/(2MT)}-1)^2
\end{equation*}
Hence
\begin{equation*}
    \left\vert \mathsf H^2\big(\pi(\cdot|s),\pi^\star(\cdot|s)\big)-\mathsf H^2\big(\wt\pi(\cdot|s),\pi^\star(\cdot|s)\big)\right\vert\leq 2(e^{1/(2MT)}-1)\leq\frac{2}{MT}.
\end{equation*}
Consequently,
\[
\begin{aligned}
|\mathcal R_{MT}(\pi)
-\mathcal R_{MT}(\widetilde\pi)|&\le
\sum_{j=1}^{MT}\left|\mathsf H^2(\pi(\cdot|s_j),\pi^\star(\cdot|s_j))-\mathsf H^2(\widetilde\pi(\cdot|s_j),\pi^\star(\cdot|s_j))\right|\\
&\quad+\sum_{j=1}^{MT}
\left|\log\pi(a_j|s_j)-\log\widetilde\pi(a_j|s_j)\right|\\
&\le 2+1=3.
\end{aligned}
\]
Combining this estimate with \eqref{eq:softmax-policy-net-cover} and \eqref{eq:softmax-policy-net-high-prob-control}, we conclude that, with probability at least $1-\delta/6$,
\begin{equation}
    \sup_{\pi\in\Pi_\rho}\mathcal{R}_{MT}(\pi)\leq 2\left(p\log(1+8MTR_\chi R_\omega) +\vert\mathcal S\vert\log(1+8MTR_\omega L_\chi\rho)+\log\frac{6}{\delta}\right)+3.\label{eq:softmax-policy-uniform-high-prob-control}
\end{equation}
Let $\mathcal{E}_2$ be the event that \ref{eq:softmax-policy-uniform-high-prob-control} holds. Then $\bbP(\mathcal{E}_2)\geq 1-\delta/6$.

\paragraph{Step III: Derive a uniform bound for average log ratio.} Define the logit perturbations
\begin{equation*}
    \iota_m(s,a):=\left[\chi(s,a,m)-\chi(s,a,m^\star)\right]^\top\omega^\star.
\end{equation*}
Then for $m\in\mathcal{M}_\rho:=\{m\in\mathcal{P}(\mathcal S):d_\mathsf{TV}(m,m^\star)\leq\rho\}$, we have $$\vert\iota_m(s,a)\vert\leq R_\omega L_\chi\rho.$$ 
Note that
\begin{equation*}
    \pi_{\omega^\star,m}(a|s)=\frac{e^{\chi(s,a,m^\star)^\top\omega^\star}e^{\iota_m(s,a)}}{\sum_{b\in\mathcal A} e^{\chi(s,b,m^\star)^\top\omega^\star}e^{\iota_m(s,b)}}=\frac{\pi^\star(a|s)\,e^{\iota_m(s,a)}}{\bbE_{b\sim\pi^\star(\cdot|s)}e^{\iota_m(s,b)}}.
\end{equation*}
Then
\begin{align*}
\log\frac{\pi_{\omega^\star,m}(a|s)}{\pi^\star(a|s)}&=
\iota_m(s,a)-\log\bbE_{b\sim\pi^\star(\cdot|s)}e^{\iota_m(s,b)}\\
&=\left[\iota_m(s,a)-\bbE_{b\sim\pi^\star(\cdot|s)}\iota_m(s,b)\right]+\left[\bbE_{b\sim\pi^\star(\cdot|s)}\iota_m(s,b)-\log\bbE_{b\sim\pi^\star(\cdot|s)}e^{\iota_m(s,b)}\right]\\
&=\iota_m(s,a)-\bbE_{b\sim\pi^\star(\cdot|s)}\iota_m(s,b)-D_\mathrm{KL}(\pi^\star(\cdot|s)\Vert\pi_{\omega^\star,m}(\cdot|s)),
\end{align*}
where the last identity follows because
\begin{align}
    D_\mathrm{KL}(\pi^\star(\cdot|s)\Vert\pi_{\omega^\star,m}(\cdot|s))&=\bbE_{b\sim\pi^\star(\cdot|s)}\log\frac{\pi^\star(b|s)}{\pi_{\omega^\star,m}(b|s)}\nonumber\\
    &=-\bbE_{b\sim\pi^\star(\cdot|s)}\iota_m(s,b)+\log\bbE_{b\sim\pi^\star(\cdot|s)}e^{\iota_m(s,b)}.\label{eq:softmax-policy-KL-decomp}
\end{align}
Consequently,
\begin{equation}
\begin{aligned}
&\sum_{j=1}^{MT}\log\frac{\pi^\star(a_j|s_j)}{\pi_{\omega^\star,m}(a_j|s_j)}\\
&\qquad=\underbrace{-\sum_{j=1}^{MT}
\left[\iota_m(s_j,a_j) -\mathbb E_{b\sim \pi^\star(\cdot|{s_j})}\iota_m(s_j,b)\right]}_{\rm (A)} +
\underbrace{\sum_{j=1}^{MT} D_{\mathrm{KL}}
\left(\pi^\star(\cdot|s_j)\Vert\pi_{\omega^\star,m}(\cdot\mid s_j)\right)}_{\rm (B)}.
\end{aligned}\label{eq:empirical-hellinger-tail-control}
\end{equation}
We first bound (A). For each $m\in\mathcal{M}_\rho$, define $$W_j(m)=\iota_m(s_j,a_j) -\mathbb E_{b\sim \pi^\star(\cdot|{s_j})}\iota_m(s_j,b).$$ 
This is a martingale difference sequence with respect to $\mathcal{F}_{j-1}=\sigma(s_1,a_1,s_1',\cdots,s_{j-1},a_{j-1},s_{j-1}',s_j)$. By the boundedness and Lipschitz continuity of $m\mapsto\iota_m(\cdot,\cdot)$, 
$$\vert W_j(m)\vert\leq 2R_\omega L_\chi\rho,\quad\text{and}\quad \vert W_j(m)-W_j(m^\prime)\vert\leq 2R_\omega L_\chi d_\mathsf{TV}(m,m^\prime),\qquad m,m'\in\mathcal{M}_\rho.$$ 
By Lemma \ref{lemma:volumetric-covering}, we choose a $1/(MTR_\omega L_\chi)$-net $\wt{\mathcal{M}}_\rho\subset\mathcal{M}_\rho$ in total variation, with
$$\log\big\vert\wt{\mathcal{M}}_\rho\big\vert\leq(\vert\mathcal S\vert-1)\log\left(1+2MTR_\omega L_\chi\rho\right)=:\mathcal{C}_{MT}^m.$$
Applying the Azuma-Hoeffding inequality in Lemma \ref{lemma:azuma-hoeffding}, we have
\begin{equation*}
    \bbP\left(\left\vert\frac{1}{MT}\sum_{j=1}^{MT}W_j(m)\right\vert\geq\epsilon\right)\leq 2\exp\left(-\frac{MT\epsilon^2}{8R_\omega^2L_\chi^2\rho^2}\right).
\end{equation*}
Extending the result uniformly using the Lipschitz property of $m\mapsto W_j(m)$, we conclude that, with probability at least $1-\delta/6$,
\begin{equation}
\sup_{m\in\mathcal M_\rho}
\left|\frac{1}{MT}\sum_{j=1}^{MT}W_j(m)\right|
\le
2R_\omega L_\chi\rho\sqrt{
\frac{2(\mathcal C_{MT}^m+\log(12/\delta))}{MT}
}
+\frac{2}{MT}.\label{eq:empirical-hellinger-tail-A-control}
\end{equation}
Next we bound (B). By \eqref{eq:softmax-policy-KL-decomp},
\begin{equation*}
    D_\mathrm{KL}(\pi^\star(\cdot|s)\Vert\pi_{\omega^\star,m}(\cdot|s))=\log\bbE_{a\sim\pi^\star(\cdot|s)}\exp\left(\iota_m(s,a)-\bbE_{a\sim\pi^\star(\cdot|s)}\iota_m(s,a)\right).
\end{equation*}
Since $\vert\iota_m(s,a)\vert\leq R_\omega L_\chi\rho$, by Lemma \ref{lemma:hoeffding},
\begin{equation*}
D_\mathrm{KL}(\pi^\star(\cdot|s)\Vert\pi_{\omega^\star,m}(\cdot|s))\leq\frac{R_\omega^2L_\chi^2\rho^2}{2},
\end{equation*}
which holds uniformly for all $m\in\mathcal{M}_\rho$ and $s\in\mathcal{S}$. In particular,
\begin{equation}
\sup_{m\in\mathcal{M}_\rho}\frac{1}{MT}\sum_{j=1}^{MT} D_{\mathrm{KL}} \left(\pi^\star(\cdot|s_j)\Vert\pi_{\omega^\star,m}(\cdot\mid s_j)\right)\leq\frac{R_\omega^2L_\chi^2\rho^2}{2}.\label{eq:empirical-hellinger-tail-B-control}
\end{equation}
We combine \eqref{eq:empirical-hellinger-tail-control}, \eqref{eq:empirical-hellinger-tail-A-control} and \eqref{eq:empirical-hellinger-tail-B-control} to conclude that, with probability at least $1-\delta/6$,
\begin{equation}
\begin{aligned}
\sup_{m\in\mathcal{M}_\rho}\left\vert\frac{1}{MT}\sum_{j=1}^{MT}\log\frac{\pi^\star(a_j|s_j)}{\pi_{\omega^\star,m}(a_j|s_j)}\right\vert&\leq 2R_\omega L_\chi\rho\sqrt{\frac{2(\mathcal C_{MT}^m+\log(12/\delta))}{MT}}+\frac{2}{MT}+\frac{R_\omega^2L_\chi^2\rho^2}{2}\\
&\leq\frac{4(\mathcal C_{MT}^m+\log(12/\delta))+2}{MT} + R_\omega^2L_\chi^2\rho^2.
\end{aligned}\label{eq:avg-log-ratio-control}
\end{equation}
Here the last inequality follows from AM-GM inequality. Let $\mathcal{E}_3$ be the event that \eqref{eq:avg-log-ratio-control} holds. Then $\bbP(\mathcal{E}_3)\geq 1-\delta/6$.

\paragraph{Step IV: Use the MLE optimality condition.} Since $\wh\omega$ maximizes the likelihood at $\wh{m}$, we have
\begin{equation*}
\sum_{j=1}^{MT}\log\pi_{\wh\omega,\wh m}(a_j|s_j)\geq\sum_{j=1}^{MT}\log\pi_{\omega^\star,\wh m}(a_j|s_j).
\end{equation*}
For simplicity, we write $\wh\pi=\pi_{\wh\omega,\wh m}$ and $\pi^0=\pi_{\omega^\star,\wh m}$. Then
\begin{equation}
\sum_{j=1}^{MT}\mathsf H^2(\wh\pi(\cdot|s_j),\pi^\star(\cdot|s_j))=\mathcal{R}_{MT}(\wh\pi)+\sum_{j=1}^{MT}\log\frac{\pi^\star(a_j|s_j)}{\wh\pi(a_j|s_j)}\leq \mathcal{R}_{MT}(\wh\pi)+\sum_{j=1}^{MT}\log\frac{\pi^\star(a_j|s_j)}{\pi^0(a_j|s_j)}.
\label{eq:softmax-policy-empirical-hellinger-control}
\end{equation}
Now we need to control the two terms in \eqref{eq:softmax-policy-empirical-hellinger-control}. We consider the coverage event $\mathcal{E}_{\mathrm{cov}}$ in Theorem \ref{lemma:ergodic-frequency-errors}, at confidence level $1-\delta/3$. Fix $$\rho=\ol{\varepsilon}_m=\sqrt{\frac{9\tau_{\mathrm{mix}}^\star}{2MT}\left(\vert\mathcal S\vert+\log\frac{24}{\delta}\right)}.$$ 
On the event $\mathcal{E}_\mathrm{cov}\cap\mathcal{E}_2\cap\mathcal{E}_3$, we have $d_{\mathsf{TV}}(\wh m,m^\star)\leq\rho$. Applying \eqref{eq:softmax-policy-uniform-high-prob-control} and \eqref{eq:avg-log-ratio-control} to $\wh m\in\mathcal{M}_\rho$, we conclude that, with probability at least $1-2\delta/3$,
\begin{equation}
\begin{aligned}
&\frac{1}{MT}\sum_{j=1}^{MT}\mathsf H^2(\wh\pi(\cdot|s_j),\pi^\star(\cdot|s_j))\\
&\quad\leq \frac{2\left(\mathcal{C}_{MT}^\pi+\log(6/\delta)\right)+3}{MT}+\frac{4(\mathcal C_{MT}^m+\log(12/\delta))+2}{MT}+R_\omega^2L_\chi^2\ol{\varepsilon}_m^2\\
&\quad\leq\mathcal{H}_{MT}(\delta),
\end{aligned}
\end{equation}
where
\begin{equation*}
\begin{aligned}
\mathcal{C}_{MT}^\pi&=p\log(1+8MTR_\chi R_\omega) +\vert\mathcal S\vert\log(1+8MTR_\omega L_\chi\ol{\varepsilon}_m),\\
\mathcal{C}_{MT}^m&=\vert\mathcal S\vert\log(1+2MTR_\omega L_\chi\ol{\varepsilon}_m),
\end{aligned}
\end{equation*}
and
\begin{equation*}
\mathcal{H}_{MT}(\delta):=\frac{1}{MT}\bigg(2\mathcal C_{MT}^\pi
+4\mathcal C_{MT}^m+6\log\frac{12}{\delta}+5\bigg) +R_\omega^2L_\chi^2\ol{\varepsilon}_m^2.
\end{equation*}

\paragraph{Step V: Convert Hellinger error into log-policy error.} On the population coverage event $\mathcal{E}_{\mathrm{cov}}$, one have $\widehat m(s)\ge m_{\min}/2$ for all $s\in\mathcal S$. Therefore,
\[
\sum_{s\in\mathcal{S}}\mathsf H^2(\widehat\pi(\cdot|s),\pi^\star(\cdot|s))\le\frac2{m_{\min}}\sum_{s\in\mathcal S}\widehat m(s)\mathsf H^2(\widehat\pi(\cdot|s),\pi^\star(\cdot|s))\le\frac{2\mathcal H_{MT}(\delta)}{m_{\min}}.
\]
Let $MT$ be large enough that $$\mathcal H_{MT}(\delta)\le\frac{ m_{\min}\pi_{\min}}{8}.$$ Then, for every state-action pair $(s,a)\in\mathcal S\times\mathcal A$,
\[
\left|\sqrt{\widehat\pi(a|s)}-\sqrt{\pi^\star(a|s)}\right|\le\frac{\sqrt{\pi_{\min}}}{2}.
\]
Since \(\pi^\star(a|s)\ge\pi_{\min}\), this implies
\[
\sqrt{\widehat\pi(a|s)}\ge\frac{\sqrt{\pi_{\min}}}{2}.
\]
Using the mean-value theorem,
\begin{align*}
\left\vert\log\widehat\pi(a|s)-\log\pi^\star(a|s)\right\vert
&\leq 2\max\left\{\frac{1}{\sqrt{\widehat\pi(a|s)}},\frac{1}{\sqrt{\pi^\star(a|s)}}\right\}\left|\sqrt{\widehat\pi(a|s)}-\sqrt{\pi^\star(a|s)}\right|\\
&\le
\frac4{\sqrt{\pi_{\min}}}
\left|\sqrt{\widehat\pi(a|s)}-\sqrt{\pi^\star(a|s)}\right|.
\end{align*}
Squaring and summing over all state-action pairs gives
\[
\|\widehat g-g(\pi^\star)\|_2^2
\le\frac{16\eta^2}{\pi_{\min}}
\sum_s \mathsf H^2(\widehat\pi(\cdot|s),\pi^\star(\cdot|s))\le
\frac{32\eta^2}{m_{\min}\pi_{\min}}
\mathcal H_{MT}(\delta).
\]
Hence,
\[
\|\widehat g-g(\pi^\star)\|_2\le4\sqrt2\,\eta \sqrt{\frac{\mathcal H_{MT}(\delta)}{m_{\min}\pi_{\min}}}.
\]
This completes the proof.
\end{proof}

\subsubsection{Reward Estimation Error for Linear Models}
Now we give a formal proof of Theorem \ref{thm:linear-model-reward-error}. Here we let $\kappa=\sigma_+(A)>0$ be the smallest positive singular value of $A$, and assume the sample size $MT$ are sufficiently large, so that
\[
\sqrt{\vert\mathcal S\vert\vert\mathcal A\vert}L_\phi\bar\varepsilon_m +\frac{\gamma\vert\mathcal S\vert}{1-\gamma}
\bar\varepsilon_P\le\frac{\kappa}{2},
\]
Since both $\phi$ and $\psi$ are bounded and Lipschitz, the augmented feature map $\chi=(\phi,\psi)$ satisfies $\|\chi(s,a,m)\|_2\le\sqrt2$ and
\[
\|\chi(s,a,m)-\chi(s,a,m')\|_2\le\sqrt{L_\phi^2+L_\psi^2}\, d_{\mathsf{TV}}(m,m').
\]
\begin{proof}[Proof of Theorem \ref{thm:linear-model-reward-error}]
Fix $\delta>0$. Let $\mathcal{E}_\mathrm{cov}$ be the common coverage event in Theorem~\ref{lemma:ergodic-frequency-errors}, and let $\mathcal E_1,\mathcal E_2,\mathcal E_3$ denote the ridge martingale, uniform likelihood-ratio, and comparator concentration events, respectively. In particular, \eqref{eq:ridge-martingale-error} holds on $\mathcal{E}_1$, \eqref{eq:softmax-policy-uniform-high-prob-control} holds on $\mathcal{E}_2$, and \eqref{eq:avg-log-ratio-control} holds on $\mathcal{E}_3$. By the preceding results,
\[
\begin{aligned}
\mathbb P(\mathcal E_{\mathrm{cov}}^c)\le\delta/3,\quad
\mathbb P(\mathcal E_1^c)\le\delta/3,\quad
\mathbb P(\mathcal E_2^c) \le\delta/6,\quad
\mathbb P(\mathcal E_3^c)\le\delta/6.
\end{aligned}
\]
Then a union bound gives
\begin{equation*}
\bbP(\mathcal{E}_\mathrm{cov}\cap\mathcal{E}_1\cap\mathcal{E}_2\cap\mathcal{E}_3)\geq 1-\frac{\delta}{3}-\frac{\delta}{3}-\frac{\delta}{6}-\frac{\delta}{6} = 1-\delta.
\end{equation*}
All three estimation bounds \eqref{eq:ergodic-linear-population-error}, \eqref{eq:ridge-transition-error}, \eqref{eq:softmax-g-est-error} hold on this intersection:
\begin{align*}
d_\mathsf{TV}(\wh m,m^\star)&\leq\ol\varepsilon_m:=\sqrt{\frac{9\tau_{\mathrm{mix}}^\star}{2MT}\left(\vert\mathcal S\vert+\log\frac{24}{\delta}\right)},\\
\|\widehat P-P(m^\star)\|_2
&\le\ol\varepsilon_P:=
\frac{\sqrt{\vert\mathcal S\vert\vert\mathcal A\vert}}
{\lambda+MT\lambda_\psi/16}\bigg(\sqrt{2MT\log\frac{6}{\delta}}+\frac{2\sqrt{2}}{3}\log\frac{6}{\delta}+\lambda R_U\bigg)\\
&\qquad\qquad + L_\psi\sqrt{\vert\mathcal S\vert\vert\mathcal A\vert}\left[\frac{16}{\lambda_\psi}(\sqrt{2}+R_U)+ R_U\right]\bar\varepsilon_m,\\
\|\widehat g-g(\pi^\star)\|_2&\le\ol\varepsilon_g:= 4\sqrt2\,\eta \sqrt{\frac{\mathcal H_{MT}(\delta)}{m_{\min}\pi_{\min}}},
\end{align*}
where
\[
\mathcal H_{MT}(\delta):=\frac{1}{MT}\bigg(2\mathcal{C}^{\pi}_{MT}+4\mathcal{C}^{m}_{MT}+6\log\frac{12}{\delta}+5\bigg) +R_\omega^2(L_\phi^2+L_\psi^2)\ol{\varepsilon}_m^2
\]
and
\begin{equation*}
\begin{aligned}
\mathcal{C}^{\pi}_{MT}&=(d+q)\log(1+8\sqrt{2} MTR_\omega) +\vert\mathcal S\vert\log\left(1+8MTR_\omega \sqrt{L_\phi^2+L_\psi^2}\,\ol{\varepsilon}_m\right)\\
\mathcal{C}^{m}_{MT}&= \vert\mathcal S\vert\log\left(1+2MTR_\omega \sqrt{L_\phi^2+L_\psi^2}\,\ol{\varepsilon}_m\right).
\end{aligned}
\end{equation*}
Now the subsequent reward-estimation guarantees follows from the preceding Theorems.

\vspace{0.2cm}
{\noindent (i)} We assume $M$ and $T$ are large enough so that
\begin{equation*}
\sqrt{\vert\mathcal S\vert\vert\mathcal A\vert}L_\phi\ol\varepsilon_m+\frac{\gamma \vert\mathcal S\vert}{1-\gamma}\bar\varepsilon_P\leq\frac{\kappa}{2}.
\end{equation*}
Under identifiability, by Theorem~\ref{thm:offline-error-bound}, with probability at least $1-\delta$,
\begin{align*}
\|\widehat\theta-\theta^\star\|_2\le \frac{2}{\kappa}\left(\sqrt{\vert\mathcal S\vert\vert\mathcal A\vert}L_\phi\|\theta^\star\|_2\,\ol\varepsilon_m
+ \frac{\gamma\sqrt{\vert\mathcal S\vert}}{1-\gamma}
(R+\eta\log\vert\mathcal A\vert)\bar\varepsilon_P+\bar\varepsilon_g\right)\le\frac{2\ol\Delta_R}{\kappa},
\end{align*}
where
\[
\begin{aligned}
\ol\Delta_R&:=\left[\sqrt{\vert\mathcal S\vert\vert\mathcal A\vert}\left(RL_\phi+ \frac{33\gamma\sqrt{\vert\mathcal S\vert}L_\psi R_U(R+\eta\log\vert\mathcal A\vert)}{(1-\gamma)\lambda_\psi}
\right)+R_\omega\eta\sqrt{\frac{32(L_\phi^2+L_\psi^2)}{m_{\min}\pi_{\min}}}\right]\ol\varepsilon_m\\
&\quad + \frac{16\gamma\sqrt{\vert\mathcal S\vert^2\vert\mathcal A\vert}(R+\eta\log\vert\mathcal A\vert)}{(1-\gamma)\lambda_\psi MT}\bigg(\sqrt{2MT\log\frac{6}{\delta}}+\frac{2\sqrt{2}}{3}\log\frac{6}{\delta}+\lambda R_U\bigg)\\
&\quad +\frac{4\sqrt{2}\eta}{\sqrt{m_{\min}\pi_{\min}MT}}\sqrt{6\vert\mathcal S\vert\log\left(1+8MTR_\omega \sqrt{L_\phi^2+L_\psi^2}\,\ol{\varepsilon}_m\right)}\\
&\quad+\frac{4\sqrt{2}\eta}{\sqrt{m_{\min}\pi_{\min}MT}}\sqrt{2(d+q)\log(1+8\sqrt{2} MTR_\omega)+6\log\frac{12}{\delta}+5}.
\end{aligned}
\]
Then with probability at least $1-\delta$,
\begin{equation*}
\|\widehat\theta-\theta^\star\|_2=\mathcal{O}\left(\frac{\mathfrak{M}_{\text{lin}}^\star(MT,\delta)+\mathfrak{P}_{\text{lin}}^\star(MT,\delta)+\mathfrak{G}_{\text{lin}}^\star(MT,\delta)}{\kappa\sqrt{MT}}\right).
\end{equation*}

\vspace{0.2cm}
{\noindent (ii)} Under partial identification, use the upper bound
\[
\Delta_R\le
R\sqrt{\vert\mathcal S\vert\vert\mathcal A\vert}L_\phi\ol\varepsilon_m
+\frac{\gamma\sqrt{\vert\mathcal S\vert}}{1-\gamma}
\left(R+\eta\log\vert\mathcal A\vert\right)
\bar\varepsilon_P+\bar\varepsilon_g\le\overline\Delta_R.
\]
The upper bound satisfies
\begin{equation*}
\ol\Delta_R=\mathcal{O}\left(\frac{\mathfrak{M}_{\text{lin}}(MT,\delta)+\mathfrak{P}_{\text{lin}}(MT,\delta)+\mathfrak{G}_{\text{lin}}(MT,\delta)}{\sqrt{MT}}\right).
\end{equation*}
We assume $M$ and $T$ are large enough so that
\begin{equation*}
\sqrt{\vert\mathcal S\vert\vert\mathcal A\vert}L_\phi\ol\varepsilon_m+\frac{\gamma \vert\mathcal S\vert}{1-\gamma}\bar\varepsilon_P\leq\frac{\kappa_+}{2C_\Theta}.
\end{equation*}
By Theorem \ref{thm:offline-set-estimation}, choosing \(\alpha=\overline\Delta_R^2\) yields
\[
\mathbb P\left(\Theta_{\mathrm{id}}
\subseteq\widehat\Theta_\alpha\right)\ge1-\delta,
\]
and, under the strict-feasibility assumption,
\[
d_{\mathrm H}(\widehat\Theta_\alpha,\Theta_{\mathrm{id}})
\le
\frac{4C_\Theta}{\kappa_+}\overline\Delta_R
\]
on the same event, where $C_\Theta$ is determined by the geometric property of $\Theta$.
\end{proof}

\subsection{Minimax Lower Bound}

\begin{proof}[Proof of Theorem~\ref{thm:minimax-lower-bound}]
Write $N=MT$. We prove the lower bounds by constructing two subfamilies and applying Le Cam's two-point method \citep{yu1997assouad}.

\paragraph{Step I: A general two-point lower bound.}
Let $P_0,P_1$ be two data-generating distributions, and let $t_0,t_1$ be their estimation targets in a metric space $(\mathcal T,\ell)$. Suppose we want to test if an unknown distribution is $P_0$ or $P_1$. For any estimator $\widehat t$, define the test
\[
\varphi=\argmin_{i\in\{0,1\}}\ell(\widehat t,t_i).
\]
If $\varphi\neq i$, the triangle inequality $\ell(t_0,t_1)\leq \ell(\wh t,t_0)+\ell(\wh t,t_1)$ implies
\[
\ell(\widehat t,t_i)\ge\frac12\ell(t_0,t_1).
\]
Therefore,
\[
\begin{aligned}
	\max_{i\in\{0,1\}}
	\mathbb E_{P_i}\ell(\widehat t,t_i)&=\max_{i\in\{0,1\}}\bbE_{P_i}\left[\mathbf{1}\{\varphi\neq i\}\,\ell(\wh t,t_i)+\mathbf{1}\{\varphi= i\}\,\ell(\wh t,t_i)\right]\\
	&\ge\max_{i\in\{0,1\}}\bbE_{P_i}\left[\mathbf{1}\{\varphi\neq i\}\frac{\ell(t_0,t_1)}{2}\right]\\
	&=\frac{\ell(t_0,t_1)}{2}\max_{i\in\{0,1\}}P_i(\varphi=1-i)\\
	&\ge\frac{\ell(t_0,t_1)}4\left[P_0(\varphi=1)+ P_1(\varphi=0)\right]\\
	&\ge\frac{\ell(t_0,t_1)}4\left[1-d_{\mathrm{TV}}(P_0, P_1)\right],
\end{aligned}
\]
where the last line follows from the data processing inequality for total variance:
\begin{equation}
\begin{aligned}
	d_\mathsf{TV}(P_0,P_1)\geq d_\mathsf{TV}(\varphi_\sharp P_0,\varphi_\sharp P_1)&=\frac{1}{2}\big(\vert P_0(\varphi=0)-P_1(\varphi=0)\vert+\vert P_0(\varphi=1)-P_1(\varphi=1)\vert\big)\\
	&=\big\vert 1-P_0(\varphi=1)-P_1(\varphi=0)\big\vert.
\end{aligned}\label{eq:hypothesis-test-TV}
\end{equation}
In particular, if
\[
D_{\mathrm{KL}}(P_0\Vert P_1)\le\frac1{32},
\]
Pinsker's inequality yields $d_{\mathrm{TV}}(P_0,P_1)\le\sqrt{D_{\mathrm{KL}}(P_0\Vert P_1)/2}\le 1/8$, so
	\begin{equation}
		\max_{i\in\{0,1\}}
		\mathbb E_{P_i}\ell(\widehat t,t_i)
		\ge\frac7{32}\ell(t_0,t_1).
		\label{eq:minimax-le-cam}
	\end{equation}
	
\paragraph{Step II: A common MFG construction.} Choose the uniform transition kernel
\[
P(s'|s,a,m)=\frac1{|\mathcal S|},\qquad s,s'\in\mathcal S,\quad a\in\mathcal A.
\]
For every policy and population distribution, the resulting population distribution after one step is uniform. Hence the unique stationary population distribution $m^\star$ is
\[
m^\star(s)=\frac1{|\mathcal S|}\quad\text{for all}\ s\in\mathcal S.
\]
The equilibrium-induced Markov chain is irreducible and aperiodic, with mixing time one. The continuation value
\[
\gamma\sum_{s'\in\mathcal S}P(s'|s,a,m^\star)v(s')
\]
is independent of the action $a\in\mathcal A$. Consequently, for any linearly parameterized reward $r_\theta$, the unique optimal policy at $m^\star$ is
\begin{equation}
\pi_\theta^\star(a|s)=\frac{\exp(r_\theta(s,a,m^\star)/\eta)}{\sum_{b\in\mathcal A}\exp(r_\theta(s,b,m^\star)/\eta)}.
\label{eq:minimax-softmax-policy}
\end{equation}
Since the stationary population distribution is unique, the MFE is also unique. Moreover, this transition model admits the linear representation
\[
\psi(s,a,m)=1,\qquad U^\star=(1/|\mathcal S|,\cdots,1/|\mathcal S|),
\]
with $\|\psi\|_2=1$ and feature covariance $G_\psi=1$.
	
\paragraph{Step III: Lower bound for identified-set estimation.} Since $\Theta$ has nonempty interior, choose $\theta^\circ\in\operatorname{int}(\Theta)\setminus\{0\}$ and $\rho>0$ such that $\overline B_2(\theta^\circ,\rho)\subseteq\Theta$. Let $\upsilon=\theta^\circ/\|\theta^\circ\|_2$. Choose a fixed constant $c\in(0,1]$ small enough that
\[
c(\|\theta^\circ\|_2+\rho)\le 1.
\]
Define the reward feature
\[
	\phi(s,a,m)=c\upsilon\mathbf1_{\{a=1\}},
\]
so that
\[
r_\theta(s,a,m)=c\langle\upsilon,\theta\rangle\mathbf1_{\{a=1\}}.
\]
Clearly, $\|\phi(s,a,m)\|_2\le1$, and the feature is independent of $m$. Consider the parameter subfamily
\[
\theta_u=\theta^\circ+u\upsilon,\qquad 0\le u\le \rho/2.
\]
Every $\theta_u$ belongs to the interior of $\Theta$. By \eqref{eq:minimax-softmax-policy}, the equilibrium policy $\pi_u^\star$ under $r_{\theta_u}$ is state-independent and satisfies
\begin{equation}
\pi_u^\star(a|s)=\begin{cases}
	\displaystyle\frac{e^{x_u}}{|\mathcal A|-1+e^{x_u}},\quad a=1,\\[5mm]
	\displaystyle\frac{1}{|\mathcal A|-1+e^{x_u}},\quad a\in\mathcal A\setminus\{1\},
\end{cases}
\qquad\text{where}\ 
x_u=\frac{c}{\eta}
\left(\langle\upsilon,\theta^\circ\rangle+u\right),\label{eq:pi-u-expression}
\end{equation}
and we abuse the notation $\pi_u^\star=\pi_u^\star(\cdot|s)$ for simplicity.
	
We next characterize the identified set. Note the state-selection matrix $E=I_{\vert\mathcal S\vert}\otimes\mathbf 1_{\vert\mathcal A\vert}$. Because the transition kernel is action-independent, we have $P(m^\star)=EK$, where the state-transition matrix $K$ satisfies $K(s,s')=1/|\mathcal S|$ for all $s,s'\in\mathcal S$, and
\[
D=E(\gamma K-I_{\vert\mathcal S\vert}).
\]
Since $K$ is stochastic and $\gamma<1$, the matrix $\gamma K-I_{\vert\mathcal S\vert}$ is invertible, and $\operatorname{Im}(D)=\operatorname{Im}(E)$. Hence
\[
\Pi_D^\perp=I_{\vert\mathcal S\vert\vert\mathcal A\vert}-E(E^\top E)^{-1}E^\top=I_{\vert\mathcal S\vert\vert\mathcal A\vert}-\frac{1}{|\mathcal A|}EE^\top=I_{|\mathcal S|}\otimes\left(I_{|\mathcal A|}-\frac{1}{|\mathcal A|}\mathbf 1_{|\mathcal A|}\mathbf 1_{|\mathcal A|}^\top\right).
\]
Then for any vector $z\in\mathbb{R}^{\vert\mathcal S\vert\vert\mathcal A\vert}$ indexed by $(s,a)$, we have
\begin{equation}
	(\Pi_D^\perp z)(s,a)=z(s,a)-\frac{1}{|\mathcal A|}\sum_{b\in\mathcal A}z(s,b).\label{eq:action-centering}
\end{equation}
We first derive the projected feature matrix $A=\Pi_D^\perp F$. The corresponding feature matrix $F$ has rows
\[
F_{(s,a),:}=c\,\mathbf1_{\{a=1\}}\upsilon^\top.
\]
By action-centering \eqref{eq:action-centering}, $A=\Pi_D^\perp F$ has rows
\begin{equation}
(\Pi_D^\perp F)_{(s,a),:}=c\left(\mathbf1_{\{a=1\}}-\frac{1}{|\mathcal A|}\right)\upsilon^\top.\label{eq:minimax-proj-feature-expression}
\end{equation}
Consequently, 
\begin{equation}
\begin{aligned}
	A^\top A&=c^2|\mathcal S|\sum_{a\in\mathcal A}\left(\mathbf1_{\{a=1\}}-\frac{1}{|\mathcal A|}\right)^2\upsilon\upsilon^\top\\
	&=c^2|\mathcal S|\left[
	\left(1-\frac{1}{|\mathcal A|}\right)^2
	+\left(|\mathcal A|-1\right)\frac{1}{|\mathcal A|^2}
	\right]\upsilon\upsilon^\top\\
	&=c^2|\mathcal S|\left(1-\frac{1}{|\mathcal A|}\right)\upsilon\upsilon^\top.
\end{aligned}\label{eq:minimax-proj-feature-svd}
\end{equation}
Hence $\operatorname{rank}(A)=1$, with the smallest positive singular value
\[
	\kappa_+=\sigma_1(A)=c\sqrt{|\mathcal S|\left(1-\frac{1}{|\mathcal A|}\right)}>0.
\]
Importantly, $A$ is fixed and does not depend on the choice of reward $r_\theta$. 

Now we derive the log-policy vector $b_u=\Pi_D^\perp g(\pi_u^\star)$. By \eqref{eq:pi-u-expression},
\begin{equation*}
	\eta\log\pi_u^\star(a|s)=c\left(\langle\upsilon,\theta_u\rangle\right)\mathbf 1_{\{a=1\}} -\eta\log(|\mathcal A|-1+e^{x_u})
\end{equation*}
By action-centering \eqref{eq:action-centering}, \begin{equation}
	b_u(s,a)=c\left(\mathbf 1_{\{a=1\}}-\frac{1}{|\mathcal A|}\right)\langle\upsilon,\theta_u\rangle.\label{eq:b-u-expression}
\end{equation}
By \eqref{eq:b-u-expression} and \eqref{eq:minimax-proj-feature-expression}, we have $A\theta_u=b_u$, and $\ker(A)=\{\upsilon\}^\perp$ by \eqref{eq:minimax-proj-feature-svd}. By Theorem \ref{thm:reward-identification}, the identified set under $\theta_u$ is therefore
\begin{equation}
\Theta_{\mathrm{id}}(\pi^\star_u,m^\star)=\left\{\theta\in\Theta:\langle\upsilon,\theta\rangle=\langle\upsilon,\theta_u\rangle\right\}=\left\{\theta\in\Theta:\langle\upsilon,\theta\rangle=\langle\upsilon,\theta^\circ\rangle+u\right\}.
\label{eq:minimax-identified-slices}
\end{equation}
Furthermore, $\theta_u\in\Theta_{\mathrm{id}}(u)$ and
\[
\operatorname{dist}(\theta_u,\partial\Theta)\ge \rho-u\ge \rho/2.
\]
Hence the interior feasibility radius satisfies $\rho_{\mathrm{id}}(u)\ge\rho/2$ uniformly over the subfamily. In particular, the identification geometry constant satisfies
\[
C_\Theta(u)\le 1+\frac{2\operatorname{diam}(\Theta)}{\rho}.
\]
Let $\bbP_u^{N}$ denote the distribution of the complete offline dataset under parameter $\theta_u$. The states in the offline dataset are uniform and their law does not depend on $u$. The action observations have the categorical distribution specified in \eqref{eq:pi-u-expression}. We define
\[
	B(x)=\log(|\mathcal A|-1+e^x).
\]
Its first and second derivatives satisfy
\[
B'(x)=\frac{e^x}{|\mathcal A|-1+e^x},\qquad B''(x)=\frac{e^x(|\mathcal A|-1)}{(|\mathcal A|-1+e^x)^2} \le\frac14.
\]
By Taylor's theorem, for any $u_0,u_1\in[0,\rho/2)$,
\begin{equation}
\begin{aligned}
	D_{\mathrm{KL}}\left(\pi_{u_0}^\star\|\pi_{u_1}^\star\right)&=\frac{e^{x_{u_0}}}{e^{B(x_{u_0})}}\left[B(x_{u_1})-B(x_{u_0})-(x_{u_1}-x_{u_0})\right] +\frac{|\mathcal A|-1}{e^{B(x_{u_0})}}\left[B(x_{u_1})-B(x_{u_0})\right]\\
	&=B(x_{u_1})-B(x_{u_0})-B'(x_{u_0})(x_{u_1}-x_{u_0})\\
	&\leq\frac{1}{8}(x_{u_0}-x_{u_1})^2.
\end{aligned}\label{eq:bregman-kl-div}
\end{equation}
By the chain rule for KL divergence, 
\[
\begin{aligned}
D_{\mathrm{KL}}\left(\mathbb P_{u_0}^{N}\big\Vert\mathbb P_{u_1}^{N}\right)=ND_{\mathrm{KL}}\left(\pi_{u_0}^\star\|\pi_{u_1}^\star\right)\le\frac N8(x_{u_0}-x_{u_1})^2=\frac{Nc^2(u_0-u_1)^2}{8\eta^2}.
\end{aligned}
\]
Take
\[
u_0=0,\qquad u_1=h(N):=\frac{\eta}{2c\sqrt N}.
\]
For sufficiently large $N$, we have $h(N)\le\rho/2$, and
\[
D_{\mathrm{KL}}\left(\bbP_0^{N}\Vert \bbP_{h(N)}^{N}\right)\le\frac1{32}.
\]
By \eqref{eq:minimax-identified-slices}, the two identified sets lie in parallel hyperplanes separated by $h(N)$. Therefore,	
\[
d_{\mathrm H}\left(\Theta_{\mathrm{id}}(\pi^\star_0,m^\star),\Theta_{\mathrm{id}}(\pi^\star_{h(N)},m^\star)\right)\ge h(N).
\]
Applying Le Cam's two-point method \eqref{eq:minimax-le-cam} with Hausdorff loss gives
\[
\begin{aligned}
\inf_{\widehat\Theta}\sup_{0\le u\le\rho/2}\mathbb E_{\bbP_u^{N}}d_{\mathrm H}\left(\widehat\Theta,\Theta_{\mathrm{id}}(\pi^\star_u,m^\star)\right)&\geq \inf_{\widehat\Theta}\max_{u\in\{0,h(N)\}}\mathbb E_{\bbP_u^{N}}d_{\mathrm H}\left(\widehat\Theta,\Theta_{\mathrm{id}}(\pi^\star_u,m^\star)\right)\\
&\ge\frac7{32}h(N)=\frac{7\eta}{64c\sqrt N}.
\end{aligned}
\]
This proves part (i).

\paragraph{Step IV: Lower bound for point estimation.}
Now we suppose $d\le|\mathcal S|(|\mathcal A|-1)$, and choose an orthonormal basis $e_1,\ldots,e_d$ of $\mathbb R^d$ such that
\[
\langle e_j,\theta^\circ\rangle=\frac{\|\theta^\circ\|_2}{\sqrt d}>0,\qquad j=1,\ldots,d.
\]
Such a basis exists by an orthogonal change of coordinates.
	
Select $d$ distinct state-action pairs $(s_j,a_j)$, with $a_j\in\mathcal A\setminus\{a_0\}$ for some fixed $a_0\in\mathcal A$. This is possible because $d\le|\mathcal S|(|\mathcal A|-1)$. Define
\[
\phi(s,a,m)=\begin{cases}
	e_j,&(s,a)=(s_j,a_j),\\ 0,&\text{otherwise},
\end{cases}
\]
For each state $s\in\mathcal S$, let $\mathcal I_s$ be the set of indices $j$ such that $s_j=s$. Then $|\mathcal I_s|\le|\mathcal A|-1$. By action centering \eqref{eq:action-centering}, the projected feature matrix $A=\Pi_D^\perp F$ has rows
\begin{equation*}
	(\Pi_D^\perp F)_{(s,a),:}=\sum_{j\in\mathcal I_s}\mathbf{1}_{\{a_j=a\}}e_j-\frac{1}{|\mathcal A|}\sum_{j\in\mathcal I_s} e_j.
\end{equation*}
Now we assume $A\theta=0$ for some $\theta\in\mathbb{R}^d$. Then
\begin{equation*}
	0=(A\theta)_{(s,a)}=\sum_{j\in\mathcal I_s}\mathbf{1}_{\{a_j=a\}}\langle e_j,\theta\rangle-\frac{1}{|\mathcal A|}\sum_{j\in\mathcal I_s}\langle e_j,\theta\rangle.
\end{equation*}
Clearly, $a_0\notin\mathcal A_s$ for any $s\in\mathcal S$. Then for every $s\in\mathcal S$,
\begin{equation*}
	\frac{1}{|\mathcal A|}\sum_{j\in\mathcal I_s}\langle e_j,\theta\rangle=0.
\end{equation*}
Now for every $j=1,\cdots,d$, combining the two equalities above yields 
\begin{equation*}
	0=(A\theta)_{(s_j,a_j)}=\langle e_j,\theta\rangle-\frac{1}{|\mathcal A|}\sum_{i\in\mathcal I_{s_j}}\langle e_i,\theta\rangle=\langle e_j,\theta\rangle.
\end{equation*}
Hence $\langle e_j,\theta\rangle=0$ for every $j=1,\cdots,d$, and, because $\{e_1,\cdots,e_d\}$ is an orthonormal basis of $\bbR^d$, we have $\theta=0$. Therefore,
\[
\ker A=\{0\},\qquad\operatorname{rank}(A)=d.
\]

Consider the one-dimensional subfamily
\[
\theta_u=\theta^\circ+u e_1,\qquad 0\le u\le\rho/2.
\]
Notably, $A$ does not depend on $\theta_u$ and has full column rank, hence the smallest singular value $\sigma_+(A)$ is uniformly bounded away from zero for MFGs generated by this subfamily. Furthremore, 
\[
\Theta_{\mathrm{id}}(\pi^\star_u,m^\star)=\{\theta_u\},
\]
where the equilibrium policy is given by
\begin{equation*}
\pi_u^\star(a|s)=\begin{cases}\displaystyle\frac{\exp(\langle e_j,\theta^\circ\rangle/\eta+u\mathbf1_{\{j=1\}}/\eta)}{|\mathcal A|-|\mathcal I_s|+\sum_{j\in\mathcal I_s}\exp(\langle e_j,\theta^\circ\rangle/\eta+u\mathbf1_{\{j=1\}}/\eta)},\quad a=a_j\ \text{for some}\ j\in\mathcal I_s,\\[5mm]
\displaystyle\frac{1}{|\mathcal A|-|\mathcal I_s|+\sum_{j\in\mathcal I_s}\exp(\langle e_j,\theta^\circ\rangle/\eta+u\mathbf1_{\{j=1\}}/\eta)},\quad a\neq a_j\ \text{for any}\ j\in\mathcal I_s.
\end{cases}
\end{equation*}
The equilibrium population $m^\star$ remains uniform. Under $\theta_u$, the equilibrium action distributions differ from those under $\theta^\circ$ only at state $s_1$, where one action logit changes by $u/\eta$. Since the state distribution is uniform, the chain rule for KL divergence gives 
\begin{equation*}
D_{\mathrm{KL}}\left(\bbP_0^{N}\Vert\bbP_u^{N}\right)=N\bbE_{s\sim m^\star}D_{\mathrm{KL}}(\pi_0^\star(\cdot|s)\|\pi_u^\star(\cdot|s))=\frac{N}{|\mathcal S|}D_{\mathrm{KL}}(\pi_0^\star(\cdot|s_1)\|\pi_u^\star(\cdot|s_1)).
\end{equation*}
Using the same technique for deriving \eqref{eq:bregman-kl-div}, we have
\begin{equation*}
	D_{\mathrm{KL}}(\pi_0^\star(\cdot|s_1)\|\pi_u^\star(\cdot|s_1))\leq\frac{u^2}{8\eta^2}
\end{equation*}
Therefore
\[
D_{\mathrm{KL}}\left(\bbP_0^{N}\Vert \bbP_u^{N}\right)\le\frac{Nu^2}{8\eta^2|\mathcal S|}.
\]
Choose
\[
u=h'(N):=\frac{\eta\sqrt{|\mathcal S|}}{2\sqrt N}.
\]
For sufficiently large $N$, $h'(N)\le \rho/2$, and
\[
D_{\mathrm{KL}}\left(\bbP_0^{N}\Vert \bbP_{h'(N)}^{N}\right)\le\frac1{32}.
\]
Since $\|\theta_{h'(N)}-\theta_0\|_2=h'(N)$, applying Le Cam's two-point method \eqref{eq:minimax-le-cam} with Euclidean loss yields
\[
\begin{aligned}
\inf_{\widehat\theta}\sup_{0\le u\le\rho/2}\mathbb E_{\bbP_u^N}\|\widehat\theta-\theta_u\|_2&\geq\inf_{\widehat\theta}\max_{u\in\{0,h'(N)\}}\mathbb E_{\bbP_u^N}\|\widehat\theta-\theta_u\|_2\ge \frac7{32}h'(N)=\frac{7\eta\sqrt{|\mathcal S|}}{64\sqrt N}.
\end{aligned}
\]
This proves part (ii) and completes the proof.
\end{proof}

\section{Statistical Bounds for Finite-horizon Non-stationary MFG}
\subsection{Stability of the Finite-horizon Inverse Bellman System}\label{append:fh-inverse-stability}

\begin{theorem}[Finite-horizon point estimation]
\label{thm:fh-point-estimation}
Suppose that
$(\boldsymbol{\pi}^\star,\boldsymbol{m}^\star)$
is a finite-horizon MFE generated by $\boldsymbol{\theta}^\star\in\Theta$, where $\Theta\subseteq\mathbb R^{Hd}$ is nonempty, closed, and convex. Let Assumption~\ref{assump:linear-reward} hold, and $\|\theta_h^\star\|_2\le R$ for every $h\in[H]$. Suppose the joint identifiability condition holds:
\[
\kappa:=
\sigma_{\min}\left(
\boldsymbol{\Pi}_{\mathbf D}^{\perp}
(\boldsymbol m^\star)
\mathbf F(\boldsymbol m^\star)
\right)>0.
\]
Let $\widehat{\boldsymbol m}$, $\widehat{\boldsymbol\pi}$, and $(\widehat P_h)_{h=1}^H$ be estimators of the equilibrium population distributions, policies, and transition matrices, with estimation errors bounded by
\[
\max_{h\in[H]}
d_{\mathsf{TV}}(\widehat m_h,m_h^\star)\leq\varepsilon_m,\qquad
\varepsilon_P=\max_{h\in[H]}
\|\widehat P_h-P_h(m_h^\star)\|_2\leq\varepsilon_P,\qquad
\max_{h\in[H]}
\|g(\widehat\pi_h)-g(\pi_h^\star)\|_2\leq\varepsilon_g.
\]
Consider the joint least-squares estimator
\begin{equation}
\label{eq:fh-point-estimator}
\widehat{\boldsymbol\theta}\in\arg\min_{\boldsymbol\theta\in\Theta}\left\|\boldsymbol{\Pi}_{\widehat{\mathbf D}}^\perp\left(\widehat{\mathbf F}\boldsymbol\theta-\widehat{\mathbf g}\right)\right\|_2^2,
\end{equation}
where $\widehat{\mathbf F}=\mathbf F(\widehat{\boldsymbol m})$, $\widehat{\mathbf g}=\mathbf g(\widehat{\boldsymbol\pi})$, and $\widehat{\mathbf D}$ is defined as in \eqref{eq:fh-D-matrix}, with its transition blocks replaced by $\widehat P_h$. Suppose the estimation errors satisfy
\begin{equation}
\label{eq:fh-point-small-error}
\sqrt{\vert\mathcal S\vert\vert\mathcal A\vert}L_\phi\varepsilon_m+\min\left\{\gamma H,\frac{\gamma}{1-\gamma}\right\}\vert\mathcal S\vert\varepsilon_P<\kappa.
\end{equation}
Then the estimator \eqref{eq:fh-point-estimator} is unique and satisfies
\begin{equation}
\label{eq:fh-point-error}
\|\widehat{\boldsymbol\theta}-\boldsymbol{\theta}^\star\|_2\le
\frac{\sqrt{\vert\mathcal S\vert\vert\mathcal A\vert}L_\phi \|\boldsymbol{\theta}^\star\|_2\varepsilon_m +\min\left\{\frac{\gamma H^{3/2}}{\sqrt{3}},\frac{\gamma\sqrt H}{1-\gamma}\right\}\sqrt{|\mathcal S|}(R+\eta\log\vert\mathcal A\vert)\varepsilon_P +\sqrt H\varepsilon_g}{\kappa-\sqrt{\vert\mathcal S\vert\vert\mathcal A\vert}L_\phi\varepsilon_m-\min\left\{\gamma H,\frac{\gamma}{1-\gamma}\right\}\vert\mathcal S\vert\varepsilon_P}.
\end{equation}
\end{theorem}

\begin{proof}
For notational simplicity, write
\[
\mathbf F=\mathbf F(\boldsymbol m^\star),\qquad\mathbf D=\mathbf D(\boldsymbol m^\star),\qquad\mathbf g=\mathbf g(\boldsymbol\pi^\star),\qquad\boldsymbol\Pi^\perp=\boldsymbol\Pi_{\mathbf D}^\perp(\boldsymbol m^\star).
\]
Also, let $\widehat{\boldsymbol\Pi}^\perp=\boldsymbol\Pi_{\widehat{\mathbf D}}^\perp$.

\paragraph{Step I: Lower bound on the smallest singular value of $\mathbf D$.} Define the uniform action-averaging matrix
\[
U=\frac{1}{|\mathcal A|}E^\top\in\mathbb R^{|\mathcal S|\times|\mathcal S||\mathcal A|}.
\]
By $E^\top E=|\mathcal A|I_{|\mathcal S|}$, we have
\[
UE=I_{|\mathcal S|}, \qquad\|U\|_2=\frac1{\sqrt{|\mathcal A|}}.
\]
Let $\mathbf U=I_H\otimes U$ and define $\mathbf K=\mathbf U\mathbf D$. By the block structure of $\mathbf D$,
\[
\mathbf K=
\begin{bmatrix}
I_{|\mathcal S|} &-\gamma UP_1&&&\\
&I_{|\mathcal S|} &-\gamma UP_2&&\\
&&\ddots&\ddots&\\
&&&I_{|\mathcal S|} &-\gamma UP_{H-1} \\
&&&& I_{|\mathcal S|}
\end{bmatrix}=I-\gamma\mathbf{T},
\]
where $P_h=P_h(m_h^\star)$, and $\mathbf T\in\bbR^{H|\mathcal S|\times H|\mathcal S|}$ is the strictly block upper-triangular matrix whose $(h,h+1)$ block is $UP_h$. Note that $\mathbf T^H=0$. By Neumann's expansion,
\[
\mathbf K^{-1}=\sum_{j=0}^{H-1}\gamma^j\mathbf T^j.
\]
Since both $U$ and $P_h$ are row-stochastic, the product $UP_h$ is row-stochastic. Furthremore, every nonzero block of $\mathbf T^j$ is a product of row-stochastic matrices and is therefore row-stochastic. For any row-stochastic $|\mathcal S|\times|\mathcal S|$ matrix $M$,
\begin{equation*}
\|M\|_2=\sqrt{\rho(M^\top M)}\leq\sqrt{\Vert M^\top M\Vert_1}\le\sqrt{\Vert M^\top\Vert_1\Vert M\Vert_1}=\sqrt{\|M\|_\infty\|M\|_1}\le\sqrt{|\mathcal S|}.
\end{equation*}
It follows that
\[
\|\mathbf T^j\|_2\le\sqrt{|\mathcal S|},\qquad j=1,\ldots,H-1.
\]
Hence
\[
\|\mathbf K^{-1}\|_2\le1+\sqrt{|\mathcal S|}\sum_{j=1}^{H-1}\gamma^j\leq \sqrt{|\mathcal S|}\min\left\{H,\frac{1}{1-\gamma}\right\}.
\]
For any $\mathbf v\in\mathbb R^{H|\mathcal S|}$,
\[
\begin{aligned}
\|\mathbf v\|_2=\|\mathbf K^{-1}\mathbf U\mathbf D\mathbf v\|_2\le\min\left\{H,\frac{1}{1-\gamma}\right\}\sqrt{\frac{|\mathcal S|}{|\mathcal A|}}\|\mathbf D\mathbf v\|_2.
\end{aligned}
\]
Therefore,
\begin{equation}\label{eq:fh-D-singular-bound}
\sigma_{\min}(\mathbf D)\ge\frac{\sqrt{|\mathcal A|}}{\min\left\{H,(1-\gamma)^{-1}\right\}\sqrt{|\mathcal S|}}>0.
\end{equation}

\paragraph{Step II: Perturbation of the
projected feature matrix.} By the Lipschitz continuity of $\phi$,
\[
\|\widehat F_h-F(m_h^\star)\|_2\le\sqrt{|\mathcal S||\mathcal A|}L_\phi\varepsilon_m.
\]
Because $\mathbf F$ and
$\widehat{\mathbf F}$ are block diagonal,
\begin{equation*}
\|\widehat{\mathbf F}-\mathbf F\|_2\le\sqrt{|\mathcal S||\mathcal A|}L_\phi\varepsilon_m.
\end{equation*}
Similarly, boundedness of $\phi$ implies
\[
\|\mathbf F\|_2\le\sqrt{|\mathcal S||\mathcal A|}.
\]
The matrices $\mathbf D$ and $\widehat{\mathbf D}$ differ only in their first block superdiagonal. Consequently,
\[
\|\widehat{\mathbf D}-\mathbf D\|_2\le\gamma\varepsilon_P.
\]
Applying the orthogonal-projection perturbation Lemma~\ref{lemma:projection-gap} and \eqref{eq:fh-D-singular-bound},
we obtain
\begin{equation*}
\label{eq:fh-projector-perturbation}
\|\widehat{\boldsymbol\Pi}^\perp-\boldsymbol\Pi^\perp\|_2\le\frac{\|\widehat{\mathbf D}-\mathbf D\|_2}{\sigma_{\min}(\mathbf D)}\le\min\left\{H,\frac{1}{1-\gamma}\right\}\frac{\sqrt{|\mathcal S|}}{\sqrt{|\mathcal A|}}\gamma\varepsilon_P.
\end{equation*}
Now define the projected matrices
\[
\mathbf A=\boldsymbol\Pi^\perp\mathbf F,\qquad\widehat{\mathbf A}=\widehat{\boldsymbol\Pi}^\perp\widehat{\mathbf F}.
\]
By the triangle inequality,
\begin{equation}
\begin{aligned}
\|\widehat{\mathbf A}-\mathbf A\|_2&\le\|\widehat{\mathbf F}-\mathbf F\|_2+\|\widehat{\boldsymbol\Pi}^\perp-\boldsymbol\Pi^\perp\|_2\|\mathbf F\|_2\\
&\le\sqrt{|\mathcal S||\mathcal A|}L_\phi\varepsilon_m+\min\left\{\gamma H,\frac{\gamma}{1-\gamma}\right\}|\mathcal S|\varepsilon_P.
\end{aligned}\label{eq:fh-coeff-approx}
\end{equation}
Since $\sigma_{\min}(\mathbf A)=\kappa$, Weyl's inequality gives
\begin{equation}
\label{eq:fh-empirical-singular}
\sigma_{\min}(\widehat{\mathbf A})\geq \kappa-\sqrt{|\mathcal S||\mathcal A|}L_\phi\varepsilon_m-\min\left\{\gamma H,\frac{\gamma}{1-\gamma}\right\}|\mathcal S|\varepsilon_P.
\end{equation}
By \eqref{eq:fh-point-small-error}, this quantity is strictly positive.

\paragraph{Step III: Bound the empirical
residual at $\boldsymbol{\theta}^\star$.} The equilibrium Bellman equations imply
\[
\mathbf F\boldsymbol{\theta}^\star-\mathbf D\mathbf v^\star=\mathbf g,
\]
where $\mathbf v^\star=[(V_1^\star)^\top,\ldots,(V_H^\star)^\top]^\top$. Since $\widehat{\boldsymbol\Pi}^\perp\widehat{\mathbf D}=0$,
\[
\widehat{\boldsymbol\Pi}^\perp(\widehat{\mathbf F}\boldsymbol{\theta}^\star-\widehat{\mathbf g})=\widehat{\boldsymbol\Pi}^\perp\Big[(\widehat{\mathbf F}-\mathbf F)\boldsymbol{\theta}^\star-(\widehat{\mathbf D}-\mathbf D)\mathbf v^\star-(\widehat{\mathbf g}-\mathbf g)\Big].
\]
Therefore,
\begin{equation}\label{eq:fh-residual-decomposition}
\left\|\widehat{\boldsymbol\Pi}^\perp(\widehat{\mathbf F}\boldsymbol{\theta}^\star-\widehat{\mathbf g})\right\|_2
\le\sqrt{|\mathcal S||\mathcal A|}L_\phi\|\boldsymbol{\theta}^\star\|_2\,\varepsilon_m +\|(\widehat{\mathbf D}-\mathbf D)\mathbf v^\star\|_2+\sqrt H\varepsilon_g.
\end{equation}
It remains to control the continuation value functions. By backward induction on the finite-horizon soft Bellman equations, boundedness of the rewards and entropy yields
\[
\|V_h^\star\|_\infty\le\sum_{j=0}^{H-h}\gamma^j(R+\eta\log\vert\mathcal A\vert)\leq \min\left\{H-h+1,\frac{1}{1-\gamma}\right\}(R+\eta\log\vert\mathcal A\vert).
\]
Since the last block of $\widehat{\mathbf D}-\mathbf D$ is zero, we have
\[
\begin{aligned}
\|(\widehat{\mathbf D}-\mathbf D)\mathbf v^\star\|_2^2&= \gamma^2\sum_{h=1}^{H-1}\|(\widehat P_h-P_h)V_{h+1}^\star\|_2^2\\
&\le\gamma^2\varepsilon_P^2\sum_{h=1}^{H-1}\|V_{h+1}^\star\|_2^2\\
&\le\gamma^2\varepsilon_P^2\vert\mathcal S\vert\,(R+\eta\log \vert\mathcal A\vert)^2\min\left\{\sum_{\ell=1}^{H-1}\ell^2,\frac{H}{(1-\gamma)^2}\right\}\\
&=\gamma^2\varepsilon_P^2\vert\mathcal S\vert\,(R+\eta\log \vert\mathcal A\vert)^2\min\left\{\frac{(H-1)H(2H-1)}{6},\frac{H}{(1-\gamma)^2}\right\}.
\end{aligned}
\]
Hence
\begin{equation}\label{eq:fh-value-error}
\|(\widehat{\mathbf D}-\mathbf D)\mathbf v^\star\|_2\le\min\left\{\frac{\gamma H^{3/2}}{\sqrt{3}},\frac{\gamma\sqrt H}{1-\gamma}\right\}\sqrt{\vert\mathcal S\vert}(R+\eta\log\vert\mathcal A\vert)\varepsilon_P.
\end{equation}
Combining \eqref{eq:fh-residual-decomposition} and \eqref{eq:fh-value-error}, we obtain
\begin{equation}
\label{eq:fh-point-residual-bound}
\begin{aligned}
\left\|\widehat{\boldsymbol\Pi}^\perp(\widehat{\mathbf F}\boldsymbol{\theta}^\star-\widehat{\mathbf g})\right\|_2&\le\sqrt{\vert\mathcal S\vert\vert\mathcal A\vert}L_\phi\|\boldsymbol{\theta}^\star\|_2\varepsilon_m\\
&\qquad+\min\left\{\frac{\gamma H^{3/2}}{\sqrt{3}},\frac{\gamma\sqrt H}{1-\gamma}\right\}\sqrt{\vert\mathcal S\vert}(R+\eta\log\vert\mathcal A\vert)\varepsilon_P+\sqrt H\varepsilon_g.
\end{aligned}
\end{equation}

\paragraph{Step IV: Apply least-squares optimality.}
Define $\widehat{\mathbf b}=\widehat{\boldsymbol\Pi}^\perp\widehat{\mathbf g}$.
Then
\[
\widehat{\boldsymbol{\theta}}=\arg\min_{\boldsymbol{\theta}\in\Theta}\|\widehat{\mathbf A}\boldsymbol{\theta}-\widehat{\mathbf b}\|_2^2.
\]
Since $\Theta$ is closed and convex and $\widehat{\mathbf A}$ has full column rank, the objective is strongly convex and has a unique minimizer. By the first-order optimality condition,
\[
\left\langle\widehat{\mathbf A}\widehat{\boldsymbol\theta}-\widehat{\mathbf b},\widehat{\mathbf A}(\boldsymbol{\theta}^\star-\widehat{\boldsymbol\theta})\right\rangle\ge0.
\]
Rearranging and applying Cauchy--Schwarz,
\[
\big\|\widehat{\mathbf A}(\widehat{\boldsymbol\theta}-\boldsymbol{\theta}^\star)\big\|_2^2\le\left\langle\widehat{\mathbf A}\boldsymbol{\theta}^\star-\widehat{\mathbf b},\widehat{\mathbf A}(\boldsymbol{\theta}^\star-\widehat{\boldsymbol\theta})\right\rangle\le\big\|\widehat{\mathbf A}\boldsymbol{\theta}^\star-\widehat{\mathbf b}\big\|_2\big\|\widehat{\mathbf A}(\widehat{\boldsymbol\theta}-\boldsymbol{\theta}^\star)\big\|_2.
\]
It follows that
\[
\big\|\widehat{\boldsymbol\theta}-\boldsymbol{\theta}^\star\big\|_2\le\frac{\|\widehat{\mathbf A}\boldsymbol{\theta}^\star -\widehat{\mathbf b}\|_2}{\sigma_{\min}(\widehat{\mathbf A})}.
\]
Substituting \eqref{eq:fh-empirical-singular} and \eqref{eq:fh-point-residual-bound} establishes \eqref{eq:fh-point-error}.
\end{proof}

\begin{theorem}[Finite-horizon confidence-set estimation]\label{thm:fh-confidence}
Suppose that $(\boldsymbol{\pi}^\star,\boldsymbol m^\star)$ is an MFE generated by $\boldsymbol{\theta}^\star\in\Theta$, where $\Theta\subseteq\mathbb R^{Hd}$ is nonempty, compact, and convex, with
\[
\sup_{\boldsymbol{\theta}\in\Theta}
\max_{h\in[H]}\|\theta_h\|_2\le R.
\]
Define
\begin{equation}\label{eq:fh-confidence-radii}
\begin{aligned}
\Delta_{H,R}&=\sqrt{H}\left[\sqrt{|\mathcal S||\mathcal A|}L_\phi R\varepsilon_m+\min\left\{\frac{\gamma H}{\sqrt{3}},\frac{\gamma}{1-\gamma}\right\}\sqrt{|\mathcal S|}(R+\eta\log|\mathcal A|)\varepsilon_P+\varepsilon_g\right],\\
\xi_H&=\sqrt{|\mathcal S||\mathcal A|}L_\phi\varepsilon_m+\min\left\{\gamma H,\frac{\gamma}{1-\gamma}\right\} |\mathcal S|\varepsilon_P.
\end{aligned}
\end{equation}
For $\alpha\ge0$, consider the confidence set
\begin{equation*}
\widehat\Theta_\alpha=\left\{\boldsymbol{\theta}\in\Theta:\left\|\boldsymbol{\Pi}_{\widehat{\mathbf D}}^\perp\left(\widehat{\mathbf F}\boldsymbol{\theta}-\widehat{\mathbf g}\right)\right\|_2^2\le\alpha\right\}.
\end{equation*}
Then the following conclusions hold.
\begin{itemize}[itemsep=-2pt,topsep=1pt]
\item[(i)] (Identified-set inclusion).
If $\alpha\ge\Delta_{H,R}^2$, then $\Theta_{\mathrm{id}}\subseteq\widehat\Theta_\alpha$.

\item[(ii)] (Hausdorff error under partial identification). Suppose $\mathbf A=\boldsymbol{\Pi}_{\mathbf D}^\perp(\boldsymbol m^\star)\mathbf F(\boldsymbol m^\star)$ has rank $r\ge1$, and let $\kappa_+=\sigma_r(\mathbf A)>0$. Let $\Theta$ satisfy the strict feasibility condition, with identification geometry constant $C_\Theta$. If $\xi_H<\kappa_+/C_\Theta$, then for every $\alpha\ge\Delta_{H,R}^2$,
\begin{equation}
\label{eq:fh-confidence-Hausdorff-general}
d_{\mathrm H}(\widehat\Theta_\alpha,\Theta_{\mathrm{id}})\le\frac{C_\Theta(\sqrt\alpha+\Delta_{H,R})}{\kappa_+-C_\Theta\xi_H}.
\end{equation}
In particular, choosing $\alpha=\Delta_{H,R}^2$ gives
\begin{equation*}
d_{\mathrm H}(\widehat\Theta_{\Delta_{H,R}^2},\Theta_{\mathrm{id}})\le\frac{2C_\Theta\Delta_{H,R}}{\kappa_+-C_\Theta\xi_H}.
\end{equation*}

\item[(iii)] (Full identifiability).
If $\operatorname{rank}(\mathbf A)=Hd$, the interior-feasibility condition in (ii) is unnecessary. Writing $\kappa=\sigma_{\min}(\mathbf A)$, if $\xi_H<\kappa$, then
\begin{equation*}
d_{\mathrm H}(\widehat\Theta_{\Delta_{H,R}^2},\{\boldsymbol{\theta}^\star\})\le\frac{2\Delta_{H,R}}{\kappa-\xi_H}.
\end{equation*}
\end{itemize}
\end{theorem}

\begin{proof}
We divide our proof to three steps.
\paragraph{Step I: Uniform control of the empirical residual.} Use the projected feature matrices $\mathbf A$ and $\widehat{\mathbf A}$ from the preceding proof, and write $\mathbf b=\boldsymbol\Pi^\perp\mathbf g$ and $\widehat{\mathbf b}=\widehat{\boldsymbol\Pi}^\perp\widehat{\mathbf g}$. Fix any $\boldsymbol{\theta}\in\Theta_{\mathrm{id}}$. By the identification theorem, there exists a compatible value-function sequence
$\mathbf v^{\boldsymbol{\theta}}$ satisfying
\[\mathbf F\boldsymbol{\theta}-\mathbf D\mathbf v^{\boldsymbol{\theta}}=\mathbf g.
\]
Because the parameter belongs to $\Theta$, the associated reward satisfies $|r_{\theta_h}(s,a,m)|\le R$. The finite-horizon soft Bellman recursion therefore implies
\[
\|V_{h+1}^{\boldsymbol{\theta}}\|_\infty\le(R+\eta\log|\mathcal A|)\min\left\{H-h,\frac{1}{1-\gamma}\right\},\qquad h\in[H-1].
\]
As in Step III of the proof of Theorem~\ref{thm:fh-point-estimation}, we have
\[
\|\widehat{\mathbf A}\boldsymbol{\theta}-\widehat{\mathbf b}\|_2\le\Delta_{H,R}:=\sqrt{H}\left[\sqrt{|\mathcal S||\mathcal A|}L_\phi R\varepsilon_m+\min\left\{\frac{\gamma H}{\sqrt{3}},\frac{\gamma}{1-\gamma}\right\}\sqrt{|\mathcal S|}(R+\eta\log|\mathcal A|)\varepsilon_P+\varepsilon_g\right].
\]
The bound is uniform over $\boldsymbol{\theta}\in\Theta_{\mathrm{id}}$. Therefore, (i) is proved by
\begin{equation}\label{eq:fh-confidence-uniform-residual}
\sup_{\boldsymbol{\theta}\in\Theta_{\mathrm{id}}}\|\widehat{\mathbf A}\boldsymbol{\theta}-\widehat{\mathbf b}\|_2\le\Delta_{H,R}.
\end{equation}

\paragraph{Step II: Distance to the population affine solution space.} In \eqref{eq:fh-coeff-approx}, we establish
\begin{equation}\label{eq:fh-confidence-A-perturbation}
\|\widehat{\mathbf A}-\mathbf A\|_2\le\xi_H:=\sqrt{|\mathcal S||\mathcal A|}L_\phi\varepsilon_m+\min\left\{\gamma H,\frac{\gamma}{1-\gamma}\right\}|\mathcal S|\varepsilon_P.
\end{equation}
Assume $\operatorname{rank}(\mathbf A)=r\ge1$, and define
\[
\mathcal L=\{\boldsymbol{\theta}\in\mathbb R^{Hd}:\mathbf A\boldsymbol{\theta}=\mathbf b\}.
\]
Since $\Theta_{\mathrm{id}}\ne\varnothing$, the affine space $\mathcal L$ is nonempty. Let $\kappa_+=\sigma_r(\mathbf A)$. For any $\boldsymbol{\theta}\in\mathbb R^{Hd}$, let $\mathbf y$ be its Euclidean projection onto $\mathcal L$. Then
\[
\boldsymbol{\theta}-\mathbf y\in\ker(\mathbf A)^\perp,
\]
and hence
\begin{equation*}
\|\mathbf A\boldsymbol{\theta}-\mathbf b\|_2=\|\mathbf A(\boldsymbol{\theta}-\mathbf y)\|_2\ge\kappa_+\|\boldsymbol{\theta}-\mathbf y\|_2=\kappa_+\operatorname{dist}(\boldsymbol{\theta},\mathcal L).
\end{equation*}

Next, use the interior-feasibility assumption. Let $\boldsymbol{\theta}^\circ\in\Theta_{\mathrm{id}}$ satisfy $B_2(\boldsymbol{\theta}^\circ,\rho_{\mathrm{id}}) \subseteq\Theta$. Fix $\boldsymbol{\theta}\in\Theta$. If $\operatorname{dist}(\boldsymbol{\theta},\mathcal L)=0$, then $\boldsymbol{\theta}\in\Theta_{\mathrm{id}}$ and the desired comparison is immediate. Otherwise, let $\mathbf y$ be the projection of $\boldsymbol{\theta}$ onto $\mathcal L$ and define
\[
\mathbf z=\boldsymbol{\theta}^\circ+\frac{\rho_{\mathrm{id}}}{\operatorname{dist}(\boldsymbol{\theta},\mathcal L)}(\mathbf y-\boldsymbol{\theta}),\qquad
t=\frac{\operatorname{dist}(\boldsymbol{\theta},\mathcal L)}{\operatorname{dist}(\boldsymbol{\theta},\mathcal L)+\rho_{\mathrm{id}}}.
\]
Since $\|\mathbf z-\boldsymbol{\theta}^\circ\|_2=\rho_{\mathrm{id}}$, we have $\mathbf z\in\Theta$. By convexity,
\[
\boldsymbol{\theta}'=(1-t)\boldsymbol{\theta}+t\mathbf z\in\Theta.
\]
Direct substitution also gives
\[
\boldsymbol{\theta}'=(1-t)\mathbf y+t\boldsymbol{\theta}^\circ\in\mathcal L.
\]
Therefore $\boldsymbol{\theta}'\in\Theta_{\mathrm{id}}$. Moreover,
\[
\|\boldsymbol{\theta}-\boldsymbol{\theta}'\|_2\le(1-t)\|\boldsymbol{\theta}-\mathbf y\|_2+t\|\boldsymbol{\theta}-\boldsymbol{\theta}^\circ\|_2\le\frac{\rho_{\mathrm{id}}\operatorname{dist}(\boldsymbol{\theta},\mathcal L)}{\operatorname{dist}(\boldsymbol{\theta},\mathcal L)+\rho_{\mathrm{id}}}+\frac{\operatorname{diam}(\Theta)\operatorname{dist}(\boldsymbol{\theta},\mathcal L)}{\operatorname{dist}(\boldsymbol{\theta},\mathcal L)+\rho_{\mathrm{id}}}.
\]
Consequently,
\begin{equation*}
\operatorname{dist}(\boldsymbol{\theta},\Theta_{\mathrm{id}})\le C_\Theta\operatorname{dist}(\boldsymbol{\theta},\mathcal L),\qquad\text{where}\ C_\Theta=1+\frac{\operatorname{diam}(\Theta)}{\rho_{\mathrm{id}}}.
\end{equation*}
Combining the previous inequalities, we obtain, for every
$\boldsymbol{\theta}\in\Theta$,
\begin{equation}
\label{eq:fh-confidence-error-bound}
\operatorname{dist}(\boldsymbol{\theta},\Theta_{\mathrm{id}})\le\frac{C_\Theta}{\kappa_+}\|\mathbf A\boldsymbol{\theta}-\mathbf b\|_2.
\end{equation}

\paragraph{Step III: Hausdorff error.}
Fix any $\boldsymbol{\theta}\in\widehat\Theta_\alpha$ and choose a nearest point $\boldsymbol{\theta}'\in\Theta_{\mathrm{id}}$. Such a point exists because $\Theta_{\mathrm{id}}$ is compact. By \eqref{eq:fh-confidence-error-bound},
\[
\|\mathbf A(\boldsymbol{\theta}-\boldsymbol{\theta}')\|_2=\|\mathbf A\boldsymbol{\theta}-\mathbf b\|_2\ge\frac{\kappa_+}{C_\Theta}\|\boldsymbol{\theta}-\boldsymbol{\theta}'\|_2.
\]
On the other hand, using \eqref{eq:fh-confidence-uniform-residual} and \eqref{eq:fh-confidence-A-perturbation},
\[
\begin{aligned}
\|\mathbf A(\boldsymbol{\theta}-\boldsymbol{\theta}')\|_2&\le\|\widehat{\mathbf A}(\boldsymbol{\theta}-\boldsymbol{\theta}')\|_2+\xi_H\|\boldsymbol{\theta}-\boldsymbol{\theta}'\|_2\\
&\le\|\widehat{\mathbf A}\boldsymbol{\theta}-\widehat{\mathbf b}\|_2+\|\widehat{\mathbf A}\boldsymbol{\theta}'-\widehat{\mathbf b}\|_2+
\xi_H\|\boldsymbol{\theta}-\boldsymbol{\theta}'\|_2\\
&\le\sqrt\alpha+\Delta_{H,R}+\xi_H\|\boldsymbol{\theta}-\boldsymbol{\theta}'\|_2.
\end{aligned}
\]
Since $C_\Theta\xi_H<\kappa_+$, combining the two inequalities above and rearranging give
\[
\operatorname{dist}(\boldsymbol{\theta},\Theta_{\mathrm{id}})\le\frac{C_\Theta(\sqrt\alpha+\Delta_{H,R})}{\kappa_+-C_\Theta\xi_H}.
\]
By part (i), $\Theta_{\mathrm{id}}\subseteq\widehat\Theta_\alpha$. Thus,
\[
\begin{aligned}
d_{\mathrm H}(\widehat\Theta_\alpha,\Theta_{\mathrm{id}})=\sup_{\boldsymbol{\theta}\in\widehat\Theta_\alpha}\operatorname{dist}(\boldsymbol{\theta},\Theta_{\mathrm{id}})\le\frac{C_\Theta(\sqrt\alpha+\Delta_{H,R})}{\kappa_+-C_\Theta\xi_H}.
\end{aligned}
\]
This proves (ii). 

Finally, suppose $\operatorname{rank}(\mathbf A)=Hd$. Then $\mathcal L=\{\boldsymbol{\theta}^\star\}$ and $\Theta_{\mathrm{id}}=\{\boldsymbol{\theta}^\star\}$. For every $\boldsymbol{\theta}\in\Theta$,
\[
\|\mathbf A(\boldsymbol{\theta}-\boldsymbol{\theta}^\star)\|_2\ge\kappa\|\boldsymbol{\theta}-\boldsymbol{\theta}^\star\|_2.
\]
Repeating Step III with $C_\Theta=1$ gives
\[
d_{\mathrm H}(\widehat\Theta_{\Delta_{H,R}^2},\{\boldsymbol{\theta}^\star\})\le\frac{2\Delta_{H,R}}{\kappa-\xi_H},
\]
without any interior-feasibility assumption. This proves (iii).
\end{proof}

\subsection{Frequency Estimators}
\label{sec:fh-freq-statistical}
\begin{lemma}[Finite-horizon empirical coverage]
\label{lemma:fh-coverage}
Fix $\delta\in(0,1)$ and define
\begin{equation*}
\varepsilon_m=\sqrt{\frac{|\mathcal S|\log 2+\log(12H/\delta)}{2N}},\quad
\varepsilon_\rho=2\sqrt{\frac{|\mathcal S||\mathcal A|\log 2+\log(12H/\delta)}{2N}}.
\end{equation*}
Suppose $\varepsilon_m\le m_{\min}/2$ and
$\varepsilon_\rho\le\rho_{\min}$. Define the coverage event
\begin{equation}\label{eq:fh-Ecov}
\begin{aligned}
\mathcal E_{\mathrm{cov}}=\bigg\{
&\max_{h\in[H]}d_{\mathsf{TV}}(\widehat m_h,m_h^\star)\le\varepsilon_m,\ \max_{h\in[H]}\|\widehat\rho_h-\rho_h^\star\|_1\le\varepsilon_\rho,\\
&\ \frac{1}{2}m_h^\star(s)\le\widehat m_h(s)\le \frac{3}{2}m_h^\star(s)
\ \ \text{for all}\ h\in[H],s\in\mathcal S,\\
&\ \frac{1}{2}\rho_h^\star(s,a)\le\widehat\rho_h(s,a)\le\frac{3}{2}\rho_h^\star(s,a)
\ \ \text{for all}\ h\in[H],s\in\mathcal S,a\in\mathcal A\bigg\}.
\end{aligned}
\end{equation}
Then $$\mathbb P(\mathcal E_{\mathrm{cov}})\ge1-\delta/3.$$
In particular, all empirical state and state-action visitation counts are strictly positive on $\mathcal E_{\mathrm{cov}}$.
\end{lemma}
\begin{proof}
For each fixed $h\in[H]$ and subset $B\subseteq\mathcal S$, the random variables $$\mathbf 1\{s_h^{(i)}\in B\},\quad i\in[N]$$
are independent Bernoulli random variables with mean $m_h^\star(B)$. Using Hoeffding's inequality [Lemma \ref{lemma:hoeffding-inequality}],
\[
\mathbb P\big(|\widehat m_h(B)-m_h^\star(B)|>t\big)\le2\exp(-2Nt^2).
\]
Since $d_{\mathsf{TV}}(\widehat m_h,m_h^\star)=\max_{B\subseteq\mathcal S}|\widehat m_h(B)-m_h^\star(B)|$, a union bound over at most $2^{\vert\mathcal S\vert}$ subsets and $H$ decision steps gives
\[
\mathbb P\left(\max_{h\in[H]}d_{\mathsf{TV}}(\widehat m_h,m_h^\star)>\varepsilon_m\right)\le 2H2^{\vert\mathcal S\vert} e^{-2N\varepsilon_m^2}\le\frac\delta6.
\]
Similarly, at a fixed step the pairs $(s_h^{(i)},a_h^{(i)})$ are i.i.d. with law $\rho_h^\star$. Using $\|\widehat\rho_h-\rho_h^\star\|_1=2d_{\mathsf{TV}}(\widehat\rho_h,\rho_h^\star)$ and a union bound over $2^{\vert\mathcal S\vert\vert\mathcal A\vert}$ subsets of $\mathcal S\times\mathcal A$ gives
\[
\mathbb P\left(\max_{h\in[H]}\|\widehat\rho_h-\rho_h^\star\|_1>\varepsilon_\rho\right)\le 2H2^{\vert\mathcal S\vert\vert\mathcal A\vert}e^{-N\varepsilon_\rho^2/2}\le\frac\delta6.
\]
On the intersection of these two events, for every $(h,s,a)\in[H]\times\mathcal S\times\mathcal A$,
\[
\widehat m_h(s)\ge m_h^\star(s)-\varepsilon_m\ge\frac12m_h^\star(s),
\]
and
\[
\widehat\rho_h(s,a)\ge\rho_h^\star(s,a)-\frac12\varepsilon_\rho\ge\frac12\rho_h^\star(s,a).
\]
The second inequalities follow from the stated sample-size conditions. The upper bounds with factor $3/2$ follow similarly. Thus the intersection is contained in $\mathcal E_{\mathrm{cov}}$, which proves the theorem.
\end{proof}

\begin{theorem}[Finite-horizon frequency estimation]
\label{thm:fh-frequency}
Suppose the assumptions of Lemma
\ref{lemma:fh-coverage} hold. For each $h\in[H]$,
define the empirical policy and transition estimators
by
\begin{equation*}
\begin{aligned}
\widehat\pi_h(a|s)&=\frac{\widehat\rho_h(s,a)}{\widehat m_h(s)},\\
\widehat P_h(s'|s,a)&=\frac{\sum_{i=1}^N\mathbf 1\{s_h^{(i)}=s,\,a_h^{(i)}=a,\,s_{h+1}^{(i)}=s'\}}{N\widehat\rho_h(s,a)}.
\end{aligned}
\end{equation*}
Both estimators are well-defined on $\mathcal E_{\mathrm{cov}}$. Then, with probability at least $1-\delta$, the coverage event $\mathcal E_{\mathrm{cov}}$ holds and the following bounds hold simultaneously for every $h\in[H]$:
\begin{equation}\label{eq:fh-frequency-log-policy}
\|g(\widehat\pi_h)-g(\pi_h^\star)\|_2\le\eta\sqrt{\frac{12\left(|\mathcal S||\mathcal A|+\log(3H/\delta)\right)}{N\rho_{\min}}},
\end{equation}
and
\begin{equation*}
\big\|\widehat P_h-P_h(m_h^\star)\big\|_2\le\sqrt{\frac{2|\mathcal S||\mathcal A|}{N\rho_{\min}}} \left(1+\sqrt{\log(3H|\mathcal S||\mathcal A|/\delta)}\right),
\end{equation*}
where $\widehat P_h$ is the $|\mathcal S||\mathcal A|\times |\mathcal S|$ matrix representation of the empirical transition kernel. Consequently, the stacked log-policy vector satisfies
\begin{equation}\label{eq:fh-frequency-stacked-log}
\|\mathbf g(\widehat{\boldsymbol\pi})-\mathbf g(\boldsymbol\pi^\star)\|_2\le\eta\sqrt{\frac{12H\left(|\mathcal S||\mathcal A|+\log(3H/\delta)\right)}{N\rho_{\min}}}.
\end{equation}
\end{theorem}

\begin{proof}
We divide the proof into three steps. Throughout, observations from distinct trajectories are independent. For each fixed $h$, the state-action-transition triples are therefore i.i.d., although observations at different steps of the same trajectory may be dependent.

\paragraph{Step I: Conditional concentration
for the empirical policy.} Fix $h\in[H]$ and $s\in\mathcal S$. Since $\wh\pi(a|s)=\wh\rho(s,a)/\wh m(s)$, on the event \eqref{eq:fh-Ecov},
\begin{equation*}
\frac{1}{3}\leq\frac{\wh{\pi}_h(a|s)}{\pi_h^\star(a|s)}\leq 3.
\end{equation*}
We let $q_{s,a}=\log\frac{\pi_h^\star(a|s)}{\wh\pi_h(a|s)}$, so $q_{s,a}\geq -\log 3$. By Taylor's theorem with integral remainder, the function
\begin{equation}
    q\mapsto\frac{e^{q}-1-q}{q^2}=\int_0^1(1-t)e^{qt}dt \label{eq:exp-taylor-approx}
\end{equation}
is monotone increasing, and we have
\begin{equation*}
e^{q_{s,a}}-1-q_{s,a}\geq\frac{\log 3-2/3}{(\log 3)^2} q_{s,a}^2\geq\frac{1}{3}q_{s,a}^2.
\end{equation*}
Hence
\begin{equation*}
\begin{aligned}
D_{\mathrm{KL}}(\wh\pi_h(\cdot|s)\,\|\,\pi^\star_h(\cdot|s))&=\sum_{a\in\mathcal{A}}\wh\pi_h(a|s)\left(\frac{\pi_h^\star(a|s)}{\wh\pi_h(a|s)}-1-\log\frac{\pi_h^\star(a|s)}{\wh\pi_h(a|s)}\right)\\
&\geq\frac{1}{3}\sum_{a\in\mathcal A}\wh\pi_h(a|s)\left(\log\pi_h^\star(a|s)-\log\wh\pi_h(a|s)\right)^2.
\end{aligned}
\end{equation*}
Averaging over $s\sim\wh m_h$ and applying the KL chain rule
\begin{equation*}
D_{\mathrm{KL}}(\wh\rho_h\,\|\,\rho_h^\star)=D_{\mathrm{KL}}(\wh m_h\,\|\,m_h^\star)+\bbE_{s\sim\wh m_h}D_{\mathrm{KL}}(\wh\pi_h(\cdot|s)\,\|\,\pi_h^\star(\cdot|s)),
\end{equation*}
we have
\begin{equation*}
    \sum_{s\in\mathcal S,a\in\mathcal A}\wh\rho_h(s,a)\left(\log\pi_h^\star(a|s)-\log\wh\pi_h(a|s)\right)^2\leq 3D_{\mathrm{KL}}(\wh\rho_h\,\|\,\rho_h^\star).
\end{equation*}
By the definition of $g$, and the estimate $\wh\rho_h(s,a)\geq\rho_h^\star(s,a)/2$, we have
\begin{equation*}
    \left\Vert g(\wh\pi_h)-g(\pi_h^\star)\right\Vert_2^2\leq\frac{6\eta^2}{\rho_{\min}} D_{\mathrm{KL}}(\wh\rho_h\,\|\,\rho_h^\star).
\end{equation*}
By Lemma \ref{lemma:multinomial-KL-concentration},
\begin{equation*}
\bbE\left[\exp\left(\frac{N}{2}D_\mathrm{KL}(\wh\rho_h\,\|\,\rho_h^\star)\right)\right]\leq 2^{\vert\mathcal S\vert\vert\mathcal A\vert-1}
\end{equation*}
Applying Markov's inequality to this exponential, we have
\[
\mathbb P\left(D_{\mathrm{KL}}(\widehat\rho_h\,\|\,\rho_h^\star)>\epsilon\right) \le 2^{\vert\mathcal S\vert\vert\mathcal A\vert-1}e^{-N\epsilon/2}.
\]
We can make the right-hand side $ \delta/(3H)$ by choosing
$$
\epsilon=\frac{2\left[(\vert\mathcal S\vert\vert\mathcal A\vert-1)\log 2+\log(3H/\delta)\right]}{N}.
$$
A union bound over $h\in[H]$ defines an event
$\mathcal E_{\mathrm{KL}}$ with probability at least
$1-\delta/3$ on which
\begin{equation}
D_{\mathrm{KL}}(\wh\rho_h\,\|\,\rho_h^\star)\leq\frac{2}{N}\left[(\vert\mathcal S\vert\vert\mathcal A\vert-1)\log 2+\log(3H/\delta)\right]\quad\text{for every}\ h\in[H].\label{eq:rho-KL-concentration-event}
\end{equation}
Therefore, simultaneously over $h\in[H]$,
\[
\left\|g(\widehat\pi_h)-g(\pi_h^\star)\right\|_2^2
\le\frac{12\eta^2}{N\rho_{\min}}\left(|\mathcal S||\mathcal A|+\log(3H/\delta)\right).
\]
which proves \eqref{eq:fh-frequency-log-policy}.
Summing over $h$ also establishes
\eqref{eq:fh-frequency-stacked-log}.

\paragraph{Step II: Conditional concentration
for the empirical transition kernels.} Fix $h\in[H]$ and $(s,a)\in\mathcal S\times\mathcal A$. Write
\[
p_{h,s,a}=P_h(\cdot| s,a,m_h^\star)\in\mathbb R^{\vert\mathcal S\vert},
\]
and $N_{h,s,a}=N\widehat\rho_h(s,a)$. Given the observed state-action pairs $(s_h^{(i)},a_h^{(i)})_{i=1}^N$, we define
\[
\mathcal F_h=\sigma\big((s_h^{(i)},a_h^{(i)})_{i=1}^N\big),\qquad \mathcal C_{h,s,a}=\left\{N_{h,s,a}\ge \frac{N\rho_{\min}}2\right\}.
\]
Note that $\mathcal C_{h,s,a}\in\mathcal F_h$ and $\mathcal E_{\mathrm{cov}}\subseteq\mathcal C_{h,s,a}$. The next-state observations associated with $(s,a)$ are independent and identically distributed according to $p_{h,s,a}$. Write their one-hot encodings as $Y_1,\ldots,Y_{N_{h,s,a}}\in\{0,1\}^{\vert\mathcal S\vert}$. Then
\[
\widehat P_h(\cdot| s,a)=\frac{1}{N_{h,s,a}}\sum_{j=1}^{N_{h,s,a}}Y_j,\qquad \mathbb E[Y_j]=p_{h,s,a}.
\]
For $N_{h,s,a}>0$, independence gives
\[
\mathbb E\left[\left\|\widehat P_h(\cdot| s,a)-p_{h,s,a}\right\|_2^2\,\middle|\,\mathcal{F}_h\right]=\frac{1-\|p_{h,s,a}\|_2^2}{N_{h,s,a}}\le\frac{1}{N_{h,s,a}}.
\]
By Jensen's inequality,
\[
\mathbb E\left[\left\|\widehat P_h(\cdot| s,a)-p_{h,s,a}\right\|_2\,\middle|\,\mathcal{F}_h\right]\le\frac1{\sqrt{N_{h,s,a}}}.
\]
Changing any one next-state observation changes the empirical probability vector by at most $\sqrt2/N_{h,s,a}$ in Euclidean norm. Thus, conditionally on $\mathcal{F}_h$, McDiarmid's inequality in Lemma~\ref{lemma:mcdiarmid} yields, on $\{N_{h,s,a}>0\}$ and for any $v>0$,
\[
\mathbb P\left(\left\|\widehat P_h(\cdot|s,a)-p_{h,s,a}\right\|_2>\frac{1+v}{\sqrt{N_{h,s,a}}}\,\middle|\,\mathcal{F}_h\right)\le e^{-v^2}.
\]
Let
\[
v=\sqrt{\log\frac{3H|\mathcal S||\mathcal A|}{\delta}},\qquad r_N=(1+v)\sqrt{\frac{2}{N\rho_{\min}}}.
\]
Since $(1+v)/\sqrt{N_{h,s,a}}\le r_N$ on $\mathcal C_{h,s,a}$, and $\mathcal C_{h,s,a}\in\mathcal{F}_h$, the tower property implies
\[
\begin{aligned}
&\mathbb P\bigg(\mathcal C_{h,s,a}\cap\left\{\|\widehat P_h(\cdot| s,a)-p_{h,s,a}\|_2>r_N\right\}\bigg)\\
&\qquad=\mathbb E\left[\mathbf1_{\mathcal C_{h,s,a}}\mathbb P\left(\left.\|\widehat P_h(\cdot| s,a)-p_{h,s,a}\|_2>r_N\,\right|\,\mathcal F_h\right)\right]\\
&\qquad\le\mathbb E\left[\mathbf1_{\mathcal C_{h,s,a}}\mathbb P\left(\left.\|\widehat P_h(\cdot| s,a)-p_{h,s,a}\|_2>\frac{1+v}{\sqrt{N_{h,s,a}}}\,\right|\,\mathcal F_h\right)\right]\\
&\qquad\le e^{-v^2} =\frac{\delta}{3H|\mathcal S||\mathcal A|}.
\end{aligned}
\]
Taking a union bound over all $(h,s,a)\in[H]\times\mathcal S\times\mathcal A$ and using 
$$\mathcal E_{\mathrm{cov}}\subseteq \bigcap_{(h,s,a)\in[H]\times\mathcal S\times\mathcal A}\mathcal C_{h,s,a}$$ 
establishes
\[
\begin{aligned}
&\mathbb P\left(\mathcal E_{\mathrm{cov}}\cap\left\{\max_{h,s,a}\left\|\widehat P_h(\cdot| s,a)-P_h(\cdot| s,a,m_h^\star)\right\|_2>\sqrt{\frac2{N\rho_{\min}}}\left(1+\sqrt{\log\frac{3H|\mathcal S||\mathcal A|}{\delta}}\right)\right\}\right)\le\frac{\delta}{3}.
\end{aligned}
\]
By the relation between spectral and Frobenius norms,
\[
\begin{aligned}
\|\widehat P_h-P_h(m_h^\star)\|_2&\le\|\widehat P_h-P_h(m_h^\star)\|_F\\
&\le\sqrt{|\mathcal S||\mathcal A|}\,\max_{(s,a)\in\mathcal S\times\mathcal A}\left\|\widehat P_h(\cdot| s,a)-P_h(\cdot| s,a,m_h^\star)\right\|_2.
\end{aligned}
\]
It follows that
\begin{equation}
\max_{h\in[H]}\|\widehat P_h-P_h(m_h^\star)\|_2\le\sqrt{\frac{2|\mathcal S||\mathcal A|}{N\rho_{\min}}} \left(1+\sqrt{\log(3H|\mathcal S||\mathcal A|/\delta)}\right)\label{eq:fh-frequency-transition-duplicate}
\end{equation}
outside an event of probability at most $\delta/3$, jointly with $\mathcal E_{\mathrm{cov}}$.

\paragraph{Step III: Combine the concentration events.} By Lemma \ref{lemma:fh-coverage}, $\mathbb P(\mathcal E_{\mathrm{cov}}^c)\le\delta/3$. By Step I, the KL concentration event $\mathcal E_{\mathrm{KL}}$ defined in \eqref{eq:rho-KL-concentration-event} satisfies $\mathbb P(\mathcal E_{\mathrm{KL}}^c)\le \delta/3$. Furthermore, Step II establishes that
\[
\mathbb P\left(\mathcal E_{\mathrm{cov}}\cap\left\{\max_{h\in[H]}\|\widehat P_h-P_h(m_h^\star)\|_2>\varepsilon_P\right\}\right)\le\frac{\delta}{3},
\]
where $\varepsilon_P$ is the right-hand side of \eqref{eq:fh-frequency-transition-duplicate}. Therefore, by a union bound, the coverage, log-policy, and transition estimation bounds hold simultaneously with probability at least
\[
1-\frac{\delta}{3}-\frac{\delta}{3}-\frac{\delta}{3}=1-\delta.
\]
This completes the proof.
\end{proof}

\begin{proof}[Proof of Theorem~\ref{thm:fh-freq-convergence}]
For point estimation, take $N$ large enough that $\xi_H\leq\kappa/2$, where $\xi_H$ is defined in \eqref{eq:fh-confidence-radii}. Combining Theorem \ref{thm:fh-point-estimation} and Theorem \ref{thm:fh-frequency},
\begin{equation*}
\begin{aligned}
\Vert\wh{\boldsymbol{\theta}}-\boldsymbol{\theta}^\star\Vert_2&\leq\frac{1}{\kappa-\xi_H}\left[\sqrt{\vert\mathcal S\vert\vert\mathcal A\vert}L_\phi\Vert\boldsymbol{\theta}^\star\Vert_2\,\varepsilon_m+\min\left\{\frac{\gamma H^{3/2}}{\sqrt3},\frac{\gamma\sqrt H}{1-\gamma}\right\}\sqrt{|\mathcal S|}(R+\eta\log\vert\mathcal A\vert)\varepsilon_P+\sqrt{H}\varepsilon_g\right]\\
&\leq\frac{2\sqrt H\mathfrak{D}_{\mathrm{freq}}^H}{\kappa},
\end{aligned}
\end{equation*}
where
\[
\begin{aligned}
\mathfrak{D}_{\mathrm{freq}}^H&:=\sqrt{\vert\mathcal S\vert\vert\mathcal A\vert}L_\phi R\sqrt{\frac{|\mathcal S|+\log(12H/\delta)}{2N}}\\
&\qquad+\min\left\{\frac{\gamma H}{\sqrt3},\frac{\gamma}{1-\gamma}\right\}\sqrt2|\mathcal S||\mathcal A|^{1/2}(R+\eta\log\vert\mathcal A\vert)\frac{1+\sqrt{\log(3H\vert\mathcal S\vert\vert\mathcal A\vert/\delta)}}{\sqrt{N\rho_{\min}}}\\
&\qquad+\eta\sqrt{\frac{12(\vert\mathcal S\vert\vert\mathcal A\vert+\log(3H/\delta)}{N\rho_{\min}}}
\end{aligned}
\]
This proves (i). For the confidence set estimation, we use the following upper bound of the confidence radius \eqref{eq:fh-confidence-radii}
\begin{equation*}
\begin{aligned}
\Delta_{H,R}\leq\ol\Delta_{H,R}&:=\sqrt{H}\mathfrak{D}_{\mathrm{freq}}^H,
\end{aligned}
\end{equation*}
Choosing $\alpha=\ol\Delta_{H,R}^2\geq\Delta_{H,R}^2$, by Theorem~\ref{thm:fh-confidence}, we have
\begin{equation*}
\bbP\left(\Theta_{\mathrm{id}}\subseteq\wh\Theta_\alpha\right)\geq 1-\delta.
\end{equation*}
Let $\mathbf A\neq 0$ and the strict feasibility condition hold. We also assume $N$ is large enough so that $\xi_H\leq\kappa_+/(2C_\Theta)$. On the same event, by \eqref{eq:fh-confidence-Hausdorff-general}, we have
\begin{equation*}
d_\mathrm{H}\left(\Theta_{\mathrm{id}},\wh\Theta_\alpha\right)\leq\frac{C_\Theta(\ol\Delta_{H,R}+\Delta_{H,R})}{\kappa_+-C_\Theta\xi_H}\leq\frac{4C_\Theta}{\kappa_+}\ol\Delta_{H,R}.
\end{equation*}
Then we complete the proof.
\end{proof}

\subsection{Parametric Linear Models}
\label{sec:fh-linear-statistical}

\begin{theorem}[Finite-horizon ridge transition estimation]
\label{thm:fh-ridge}
Suppose, uniformly in $s,a,m,m'$ and $h\in[H]$,
\[
\|\psi(s,a,m)\|_2\le1,\quad \|\psi(s,a,m)-\psi(s,a,m')\|_2\le L_\psi d_{\mathsf{TV}}(m,m'),\quad \|U_h^\star\|_2\le R_U.
\]
Assume the population feature covariance satisfies
\begin{equation*}
G_h:=\sum_{s\in\mathcal S,a\in\mathcal A}\rho_h^\star(s,a)
\psi(s,a,m_h^\star)\psi(s,a,m_h^\star)^\top
\succeq\lambda_\psi I_q,
\qquad h\in[H]
\end{equation*}
for some $\lambda_\psi>0$. Let $\varepsilon_m,\varepsilon_\rho$ be as in Lemma~\ref{lemma:fh-coverage} and suppose
\begin{equation}
\varepsilon_\rho+2L_\psi\varepsilon_m\le\lambda_\psi/2.\label{eq:fh-min-ridge-size}
\end{equation}
Define
\[
\zeta_N(\delta)=\frac{1+2\sqrt{\log(3H/\delta)}}{\sqrt N}.
\]
Then, with probability at least $1-2\delta/3$, simultaneously for every $h\in[H]$,
\begin{equation}\label{eq:fh-ridge-U-bound}
\|\widehat U_h-U_h^\star\|_\mathrm{F}\le\frac2{\lambda_\psi}\left[\zeta_N(\delta)+(\sqrt2+R_U)L_\psi\varepsilon_m+\frac{\lambda}{N}\sqrt{|\mathcal S|} R_U\right]
\end{equation}
and
\begin{equation}\label{eq:fh-ridge-P-bound}
\big\|\widehat P_h-P_h(m_h^\star)\big\|_2\le\frac{\sqrt{|\mathcal S||\mathcal A|}}{\lambda_\psi}\left[2\zeta_N(\delta)+\left(2\sqrt2+3R_U\right)L_\psi\varepsilon_m+\frac{2\lambda}{N}\sqrt{|\mathcal S|} R_U\right].
\end{equation}
\end{theorem}

\begin{proof}
We divide our proofs to three steps. In comparison to the empirical design matrix $\wh X_h$, we define the true design matrix $X_h^\star$ with rows $[X_h^\star]_{i,:}=\psi(s_h^{(i)},a_h^{(i)},m_h^\star)^\top$.
\paragraph{Step I: Noise concentration.} We fix $h\in[H]$ and abbreviate, for brevity, $X^\star=X_h^\star$, $\widehat X=\widehat X_h$, $Y=Y_h$, $U^\star=U_h^\star$. Let $$\Xi=Y-X^\star U^\star.$$ 
The rows of $\Xi$ satisfy
\[
\xi_i=e_{s_{h+1}^{(i)}}-P_h(\cdot\,|\, s_h^{(i)},a_h^{(i)},m_h^\star),\quad\ \|\xi_i\|_2\le\sqrt2.
\]
Define $$Z_i=\psi(s_h^{(i)},a_h^{(i)},m_h^\star)\xi_i^\top.$$
Then $\mathbb E Z_i=0$, the $Z_i$ are independent across trajectories,
$\|Z_i\|_F\le\sqrt2$, and
\[
\mathbb E\|Z_i\|_F^2=\mathbb E\left[\|\psi(s_h,a_h,m_h^\star)\|_2^2\{1-\|P_h(\cdot\mid s_h,a_h,m_h^\star)\|_2^2\}\right]\le1.
\]
Independence and the vanishing cross terms imply
\[
\mathbb E\left\|\frac1N\sum_{i=1}^NZ_i\right\|_\mathrm{F}
\le\frac1{\sqrt N}.
\]
Changing one observed triple alters the norm of this average by at most $2\sqrt2/N$. McDiarmid's inequality in Lemma~\ref{lemma:mcdiarmid} therefore gives
\[
\mathbb P\left(\left\|\frac1N(X^\star)^\top\Xi\right\|_\mathrm{F}>\frac{1}{\sqrt N}+2\sqrt{\frac{\log(3H/\delta)}N}\right)\le\frac\delta{3H}.
\]
A union bound over $h\in[H]$ defines an event $\mathcal E_{\mathrm{noise}}$ with probability at least $1-\delta/3$ on which
\begin{equation}
\frac{1}{N}\big\|(X_h^\star)^\top\Xi_h\big\|_\mathrm{F}\le\zeta_N(\delta)\quad\text{for every}\ h\in[H].\label{eq:fh-ridge-noise-event-ineq}
\end{equation}
\paragraph{Step II: Bound the ridge error.} The ridge normal equations yield
\begin{align*}
\big(\wh X^\top\wh X+\lambda I_q\big)\big(\widehat U_h-U^\star\big)
&=\big(\wh X^\top\wh X+\lambda I_q\big)\left[\big(\wh X^\top\wh X+\lambda I_q\big)^{-1}\wh X^\top Y-U^\star\right]\\
&=\widehat X^\top\Xi+\widehat X^\top(X^\star-\widehat X)U^\star-\lambda U^\star.
\end{align*}
Hence
\begin{equation}
    \big\Vert\wh U_h-U^\star\big\Vert_\mathrm{F}\leq\big\|N(\wh X^\top \wh X+\lambda I)^{-1}\big\|_2\left[\left\|\frac1N\widehat X^\top\Xi\right\|_\mathrm{F}+\left\|\frac1N\widehat X^\top(X^\star-\widehat X)U^\star\right\|_\mathrm{F}+\frac{\lambda}{N}\|U^\star\|_\mathrm{F}\right].\label{eq:fh-ridge-error-decomp}
\end{equation}
On the event $\mathcal E_{\mathrm{cov}}$, we have
\[
\|\widehat X-X^\star\|_\mathrm{F}\le\sqrt N L_\psi\varepsilon_m,
\quad\|\widehat X\|_\mathrm{F}\le\sqrt N,
\quad\|\Xi\|_\mathrm{F}\le\sqrt{2N}.
\]
By \eqref{eq:fh-ridge-noise-event-ineq}, on the event $\mathcal E_{\mathrm{cov}}\cap\mathcal E_{\mathrm{noise}}$, with $\mathbb P(\mathcal E_{\mathrm{cov}}\cap\mathcal E_{\mathrm{noise}})\ge1-2\delta/3$, we have
\begin{equation}
\left\|\frac1N\widehat X^\top\Xi\right\|_\mathrm{F}\le\left\|\frac1N(X^\star)^\top\Xi\right\|_\mathrm{F}+\sqrt2L_\psi\varepsilon_m\le\zeta_N(\delta)+\sqrt2L_\psi\varepsilon_m,\label{eq:fh-ridge-error-decomp-control1}
\end{equation}
and
\begin{equation}
\left\|\frac1N\widehat X^\top(X^\star-\widehat X)U^\star\right\|_\mathrm{F}\le R_UL_\psi\varepsilon_m,\qquad \lambda\|U^\star\|_\mathrm{F}\le\lambda\sqrt{|\mathcal S|} R_U.\label{eq:fh-ridge-error-decomp-control2}
\end{equation}
Let $\widehat G=N^{-1}\widehat X^\top\widehat X$. The empirical state-action frequencies and feature Lipschitz condition give
\begin{align*}
\|\widehat G-G_h\|_2&\le \sum_{s\in\mathcal S}\sum_{a\in\mathcal A}|\widehat\rho_h(s,a)-\rho_h^\star(s,a)|
\|\psi(s,a,m_h^\star)\|_2^2\\
&\quad+\sum_{s\in\mathcal S}\sum_{a\in\mathcal A}\widehat\rho_h(s,a)
\big\|\psi(s,a,\widehat m_h)\psi(s,a,\widehat m_h)^\top -\psi(s,a,m_h^\star)\psi(s,a,m_h^\star)^\top\big\|_2\\
&\le\varepsilon_\rho+2L_\psi\varepsilon_m.
\end{align*}
By \eqref{eq:fh-min-ridge-size}, $\lambda_{\min}(\widehat G)\ge\lambda_\psi/2$, and
\begin{equation}
\|N(\widehat X^\top\wh X+\lambda I)^{-1}\|=\left\|\left(\widehat G+\frac{\lambda}{N} I\right)^{-1}\right\|_2\le\frac{2}{\lambda_\psi}.\label{eq:fh-ridge-min-eigen}
\end{equation}
Combining \eqref{eq:fh-ridge-error-decomp}, \eqref{eq:fh-ridge-error-decomp-control1}, \eqref{eq:fh-ridge-error-decomp-control2} and \eqref{eq:fh-ridge-min-eigen} gives \eqref{eq:fh-ridge-U-bound}. 

\paragraph{Step III: Bound the transition estimation error.} Finally, since
\[
\widehat P_h-P_h(m_h^\star)=\Psi(\widehat m_h)(\widehat U_h-U_h^\star)+[\Psi(\widehat m_h)-\Psi(m_h^\star)]U_h^\star,
\]
we have
\begin{align*}
\big\Vert\widehat P_h-P_h(m_h^\star)\big\Vert_2
&\leq\Vert\Psi(\widehat m_h)\Vert_2\big\Vert\widehat U_h-U_h^\star\big\Vert_2
+\big\Vert\Psi(\widehat m_h)-\Psi(m_h^\star)\big\Vert_2\big\Vert U_h^\star\big\Vert_2\\
&\leq\sqrt{|\mathcal S||\mathcal A|}\left(\big\Vert\widehat U_h-U_h^\star\big\Vert_2+L_\psi\varepsilon_m\big\Vert U_h^\star\big\Vert_2\right)\\
&\leq\sqrt{|\mathcal S||\mathcal A|}\left(\big\Vert\widehat U_h-U_h^\star\big\Vert_2+\frac{L_\psi\varepsilon_m}{\lambda_\psi}\big\Vert U_h^\star\big\Vert_2\right),
\end{align*}
where we use
\[
\|\Psi(\widehat m_h)\|_\mathrm{F}\le\sqrt{|\mathcal S||\mathcal A|},\qquad
\|\Psi(\widehat m_h)-\Psi(m_h^\star)\|_\mathrm{F}
\le\sqrt{|\mathcal S||\mathcal A|}L_\psi\varepsilon_m,\qquad 0<\lambda_\psi\leq\Vert G\Vert_2\leq 1.
\]
Applying \eqref{eq:fh-ridge-U-bound} and boundedness of $U_h^\star$ proves \eqref{eq:fh-ridge-P-bound} and concludes the proof.
\end{proof}

\paragraph{Softmax policy estimation.}
Consider the family
\[
\pi_{\omega,m}(a| s)=\frac{\exp(\chi(s,a,m)^\top\omega)}{\sum_{b\in\mathcal A}\exp(\chi(s,b,m)^\top\omega)},
\]
where $\chi:\mathcal S\times\mathcal A\times\mathcal P(\mathcal S)\to\mathbb R^p$ is known. We assume that, for each $h$,
$\pi_h^\star=\pi_{\omega_h^\star,m_h^\star}$ for some
$\omega_h^\star\in\Omega$, where $\Omega\subseteq\mathbb R^p$
is compact. Set
\[
\widehat\omega_h\in\arg\max_{\omega\in\Omega}\sum_{i=1}^N\log\pi_{\omega,\widehat m_h}(a_h^{(i)}\,|\, s_h^{(i)}),\qquad\widehat\pi_h=\pi_{\widehat\omega_h,\widehat m_h}.
\]

\begin{theorem}[Finite-horizon softmax policy estimation]
\label{thm:fh-softmax}
Suppose that, uniformly over $s,a,m,m'$ and $\omega\in\Omega$,
\[
\|\chi(s,a,m)\|_2\le R_\chi,\qquad \|\chi(s,a,m)-\chi(s,a,m')\|_2\le L_\chi d_{\mathsf{TV}}(m,m'),\qquad \|\omega\|_2\le R_\omega.
\]
Assume the softmax model is correctly specified as above. Set
\begin{equation*}
K_N(\delta):=\frac{2}{N}\left[(\vert\mathcal S\vert\vert\mathcal A\vert-1)\log 2+\log(3H/\delta)\right].
\end{equation*}
Then, with probability at least $1-2\delta/3$,
\begin{equation*}
\max_{h\in[H]} D_{\mathrm{KL}}(\wh\rho_h\,\|\,\rho_h^\star)\leq K_N(\delta).
\end{equation*}
If in addition
\begin{equation}
3K_N(\delta)+\frac{3}{2}R_\omega^2L_\chi^2\epsilon_m^2\le\frac{\rho_{\min}}{4}.\label{eq:fh-softmax-sample-size}
\end{equation}
then, 
\begin{equation}\label{eq:fh-log-policy-bound}
\max_{h\in[H]}\|g(\widehat\pi_h)-g(\pi_h^\star)\|_2\le\eta\sqrt{\frac{64K_N(\delta) + 24R_\omega^2L_\chi^2\varepsilon_m^2}{\rho_{\min}}}.
\end{equation}
Consequently,
$$\|\mathbf g(\widehat{\boldsymbol\pi})-\mathbf g(\boldsymbol\pi^\star)\|_2\le\eta\sqrt{\frac{64HK_N(\delta) + 24HR_\omega^2L_\chi^2\varepsilon_m^2}{\rho_{\min}}}.$$
\end{theorem}
\begin{proof}
We divide our proof to three steps.
\paragraph{Step I: Control the KL divergence between empirical and fitted policies.} We first fix $h\in[H]$, and suppress the step subscript for brevity. On event $\mathcal E_{\mathrm{cov}}$, each $\widehat m(s)$ is positive. Define the empirical policy 
$$\wt\pi(a|s)=\frac{\widehat\rho(s,a)}{\widehat m(s)},\quad a\in\mathcal A,\ s\in\mathcal{S}.$$
By the chain rule for KL divergence,
\begin{equation}
   \begin{aligned}
    D_{\mathrm{KL}}(\widehat\rho\,\|\,\rho^\star)&=D_{\mathrm{KL}}(\widehat m\|m^\star)+\bbE_{s\sim\wh m}\left[D_{\mathrm{KL}}(\wt\pi(\cdot|s)\,\|\,\pi^\star(\cdot|s))\right]\\
    &\ge\bbE_{s\sim\wh m}\left[D_{\mathrm{KL}}(\wt\pi(\cdot|s)\,\|\,\pi^\star(\cdot|s))\right].
\end{aligned}\label{eq:fh-softmax-kl-chain}
\end{equation}
For a comparator, we put $\pi^0=\pi_{\omega^\star,\widehat m}$
and $K=R_\omega L_\chi d_{\mathsf{TV}}(\widehat m,m^\star)$. With $$\iota(s,a)=[\chi(s,a,\widehat m)-\chi(s,a,m^\star)]^\top\omega^\star,$$
we have $|\iota(s,a)|\le K$ and
\[
\log\frac{\pi^0(a|s)}{\pi^\star(a|s)}=\iota(s,a)-\log\sum_{b\in\mathcal A}\pi^\star(b|s)\,e^{\iota(s,b)}.
\]
By Hoeffding's lemma [Lemma \ref{lemma:hoeffding}] and the $2K$ bound for log-softmax perturbations,
\[
\bbE_{a\sim\pi^\star(\cdot|s)}\log\frac{\pi^\star(a|s)}{\pi^0(a|s)}\le\frac{K^2}{2},\qquad\max_{s\in\mathcal S,a\in\mathcal A}\left|\log\frac{\pi^\star(a|s)}{\pi^0(a|s)}\right|\le2K.
\]
Hence
\begin{equation*}
\begin{aligned}
\sum_{s\in\mathcal S,a\in\mathcal A}&\widehat\rho(s,a)\log\frac{\pi^\star(a|s)}{\pi^0(a|s)}
\\
&\quad=\sum_{s\in\mathcal S,a\in\mathcal A}\rho^\star(s,a)\log\frac{\pi^\star(a|s)}{\pi^0(a|s)}+\sum_{s\in\mathcal S,a\in\mathcal A}\left[\widehat\rho(s,a)-\rho^\star(s,a)\right]\log\frac{\pi^\star(a|s)}{\pi^0(a|s)}\\
&\quad\le\sum_{s\in\mathcal S}m^\star(s)\frac{K^2}{2}+2K\sum_{s\in\mathcal S,a\in\mathcal A}\left|\widehat\rho(s,a)-\rho^\star(s,a)\right|\\
&\quad=\frac{K^2}{2}+2K\|\widehat\rho-\rho^\star\|_1.
\end{aligned}
\end{equation*}
By optimality of the MLE,
\[
\sum_{s\in\mathcal{S},a\in\mathcal{A}}\wh\rho(s,a)\log\wh\pi(a|s)\geq\sum_{s\in\mathcal{S},a\in\mathcal{A}}\wh\rho(s,a)\log\pi^0(a|s).
\]
Since $\wh\rho(s,a)=\wh m(s)\wt\pi(a|s)$, we have
\begin{align*}
\sum_{s\in\mathcal S}\widehat m(s)D_{\mathrm{KL}}(\wt\pi(\cdot|s)\,\|\,\wh\pi(\cdot|s))&\le\sum_{s\in\mathcal S}\widehat m(s)D_{\mathrm{KL}}(\wt\pi(\cdot|s)\,\|\,\pi^0(\cdot|s))\\
&=\sum_{s\in\mathcal S}\widehat m(s)D_{\mathrm{KL}}(\wt\pi(\cdot|s)\,\|\,\pi^\star(\cdot|s))+\sum_{s\in\mathcal S,a\in\mathcal A}\widehat\rho(s,a)\log\frac{\pi^\star(a|s)}{\pi^0(a|s)}\\
&\le\sum_{s\in\mathcal S}\widehat m(s)D_{\mathrm{KL}}(\wt\pi(\cdot|s)\,\|\,\pi^\star(\cdot|s))+\frac{K^2}{2}+2K\|\widehat\rho-\rho^\star\|_1\\
&\le D_{\mathrm{KL}}(\wh\rho\,\|\,\rho^\star)+\frac{K^2}{2}+2K\|\widehat\rho-\rho^\star\|_1.
\end{align*}
where we use \eqref{eq:fh-softmax-kl-chain} to obtain the last inequality. By Pinsker's inequality,
$$
\|\widehat\rho-\rho^\star\|_1\le\sqrt{2D_{\mathrm{KL}}(\widehat\rho\,\|\,\rho^\star)}.
$$
Therefore, using $2K\sqrt{2D_{\mathrm{KL}}(\widehat\rho\,\|\,\rho^\star)}\le 2D_{\mathrm{KL}}(\widehat\rho\,\|\,\rho^\star)+K^2$, we have
\begin{equation}\label{eq:fh-deterministic-KL}
\sum_{s\in\mathcal S}\widehat m(s)D_{\mathrm{KL}}
(\wt\pi(\cdot|s)\,\|\,\wh\pi(\cdot|s))\leq 3D_{\mathrm{KL}}(\widehat\rho\,\|\,\rho^\star)+\frac{3}{2}K^2.
\end{equation}
This entire argument is deterministic. Under the same concentration event $\mathcal{E}_\mathrm{KL}$ defined in \eqref{eq:rho-KL-concentration-event}, which holds with probability at least $1-\delta/3$, we define
\[
K_N(\delta):=\frac{2}{N}\left[(\vert\mathcal S\vert\vert\mathcal A\vert-1)\log 2+\log(3H/\delta)\right].
\]
Combining this with $\mathcal E_{\mathrm{cov}}$ and
\eqref{eq:fh-deterministic-KL}, we conclude that,  with probability at least $1-2\delta/3$,
\begin{equation}
\sum_{s\in\mathcal S}\widehat m_h(s)D_{\mathrm{KL}}(\wt\pi_h(\cdot|s)\,\|\,\wh\pi_h(\cdot|s))\leq 3K_N(\delta)+\frac{3}{2}R_\omega^2L_\chi^2\varepsilon_m^2\label{eq:fitted-empirical-KL-control}
\end{equation}
simultaneously for all $h\in[H]$. 

\paragraph{Step II: Establish local positivity of the fitted policy.} By the definition \eqref{eq:fh-Ecov} of event $\mathcal{E}_{\mathrm{cov}}$, we have
$$\frac13\pi^\star(a|s)\leq\wt\pi(a|s)\leq 3\pi^\star(a|s),\quad\text{for all}\ (s,a)\in\mathcal S\times\mathcal A.$$
We assume $$\wh\pi(a|s)<\frac{1}{4}\wt\pi(a|s)$$ for some $(s,a)\in\mathcal S\times\mathcal A$. By the data-processing inequality for KL divergence, reducing the action distribution to the binary event $\{a\}$, and using the inequality $\log x>1-1/x$, we have
\[
\begin{aligned}
D_{\mathrm{KL}}(\widetilde\pi(\cdot|s)\|\widehat\pi(\cdot|s))&\ge D_{\mathrm{KL}}\left(\operatorname{Bernoulli}(\widetilde\pi(a|s))\|\operatorname{Bernoulli}(\widehat\pi(a|s))\right)\\
&\ge\widetilde\pi(a|s)\log\frac{\widetilde\pi(a|s)}{\widehat\pi(a|s)}+(1-\widetilde\pi(a|s))\log\frac{1-\widetilde\pi(a|s)}{1-\widehat\pi(a|s)}\\
&\ge\widetilde\pi(a|s)\left(\frac{\wh\pi(a|s)}{\wt\pi(a|s)}-1-\log\frac{\widehat\pi(a|s)}{\widetilde\pi(a|s)}\right)\\
&\ge\left(\log 4-\frac{3}{4}\right)\wt\pi(a|s).
\end{aligned}
\]
Then on $\mathcal E_{\mathrm{cov}}$, we have $\wh\rho(s,a)\geq \rho_{\min}/2$, and
\begin{equation*}
\sum_{s\in\mathcal S}\widehat m(s)D_{\mathrm{KL}}(\wt\pi(\cdot|s)\,\|\,\wh\pi(\cdot|s))\geq\left(\log 4-\frac{3}{4}\right)\wh\rho(s,a)\geq \frac{\rho_{\min}}{4},
\end{equation*}
which contradicts \eqref{eq:fitted-empirical-KL-control} and the sample size condition \eqref{eq:fh-softmax-sample-size}. Therefore
\begin{equation*}
    \frac{\wh\pi(a|s)}{\wt\pi(a|s)}\geq\frac{1}{4}\quad\text{for all}\ s,a\in\mathcal S\times\mathcal A.
\end{equation*}

\paragraph{Step III: Bound the log policy error.} 
We write $q_{s,a}=\log\frac{\wh\pi(a|s)}{\wt\pi(a|s)}$. Since $q_{s,a}\geq-\log4$, as our derivation in \eqref{eq:exp-taylor-approx},
\[
e^{q_{s,a}} - 1-q_{s,a}\geq\frac{\log4-3/4}{(\log 4)^2}q_{s,a}^2\geq\frac{1}{4}q_{s,a}^2.
\]
Since $\sum_{a\in\mathcal A}\wt\pi(a|s)e^{q_{s,a}}=1$, we have
\begin{equation*}
\begin{aligned}
D_{\mathrm{KL}}(\wt\pi(\cdot|s)\,\|\,\wh\pi(\cdot|s))&=\sum_{a\in\mathcal A}\wt\pi(a|s)(e^{q_{s,a}}-1-q_{s,a})\\
&\geq\frac{1}{4}\sum_{a\in\mathcal A}\wt\pi(a|s)\,q_{s,a}^2=\frac{1}{4}\sum_{a\in\mathcal A}\wt\pi(a|s)\left(\log\frac{\wh\pi(a|s)}{\wt\pi(a|s)}\right)^2. 
\end{aligned}
\end{equation*}
Similarly,
\begin{equation*}
\begin{aligned}
D_{\mathrm{KL}}(\wt\pi(\cdot|s)\,\|\,\pi^\star(\cdot|s))&\geq\frac{1}{4}\sum_{a\in\mathcal A}\wt\pi(a|s)\left(\log\frac{\pi^\star(a|s)}{\wt\pi(a|s)}\right)^2. 
\end{aligned}
\end{equation*}
Combining the above two bounds, the AM-GM inequality, \eqref{eq:fh-softmax-kl-chain} and \eqref{eq:fitted-empirical-KL-control}, we have
\begin{equation}
\begin{aligned}
\sum_{s\in\mathcal S,a\in\mathcal A}&\wh\rho(s,a)\left\vert\log\wh\pi(a|s)-\log\pi^\star(a|s)\right\vert^2\\
&\leq 8\sum_{s\in\mathcal S}\wh m(s)D_{\mathrm{KL}}(\wt\pi(\cdot|s)\,\|\,\wh\pi(\cdot|s))+8\sum_{s\in\mathcal S}\wh m(s)D_{\mathrm{KL}}(\wt\pi(\cdot|s)\,\|\,\pi^\star(\cdot|s))\\
&\leq 8\left(4D_{\mathrm{KL}}(\wh\rho\,\|\,\rho^\star)+\frac{3}{2}K^2\right).
\end{aligned}
\end{equation}
Finally, since $\wh\rho_h(s,a)\geq\rho_{\min}/2$ on event $\mathcal{E}_{\mathrm{cov}}$, it follows immediately that on $\mathcal{E}_{\mathrm{cov}}\cap \mathcal{E}_{\mathrm{KL}}$,
\[
\begin{aligned}
\|g(\widehat\pi_h)-g(\pi_h^\star)\|_2^2&\le\sum_{s\in\mathcal S,a\in\mathcal A}\frac{2\wh\rho_h(s,a)}{\rho_{\min}}\eta^2\left|\log\wh\pi_h(a|s)-\log\pi_h^\star(a|s)\right|^2\le\frac{8\eta^2\big(8K_N(\delta) + 3R_\omega^2L_\chi^2\varepsilon_m^2\big)}{\rho_{\min}}.
\end{aligned}
\]
This proves \eqref{eq:fh-log-policy-bound} and its stacked counterpart.
\end{proof}

\begin{proof}[Proof of Theorem~\ref{thm:fh-linear-convergence}]
We first merge Lemma \ref{lemma:fh-coverage}, Theorem \ref{thm:fh-ridge}, and Theorem \ref{thm:fh-softmax}. Consider the concentration events $\mathcal{E}_{\mathrm{cov}}$, defined in \eqref{eq:fh-Ecov}, $\mathcal E_{\mathrm{noise}}$, defined in \eqref{eq:fh-ridge-noise-event-ineq}, and $\mathcal{E}_{\mathrm{KL}}$ in \eqref{eq:rho-KL-concentration-event}. Then
\begin{equation*}
\bbP\left(\mathcal{E}_{\mathrm{cov}}\cap\mathcal E_{\mathrm{noise}}\cap\mathcal{E}_{\mathrm{KL}}\right)\geq 1-\frac{\delta}{3}-\frac{\delta}{3}-\frac{\delta}{3}=1-\delta.
\end{equation*}
On this intersection, we have
\begin{align*}
\max_{h\in[H]}d_{\mathsf{TV}}(\wh m_h,m_h^\star)\leq\ol\varepsilon_m&:=\sqrt{\frac{|\mathcal S|+\log(12H/\delta)}{2N}},\\
\max_{h\in[H]}\big\|\widehat P_h-P_h(m_h^\star)\big\|_2\le\ol\varepsilon_P&:=\frac{\sqrt{|\mathcal S||\mathcal A|}}{\lambda_\psi}\left[\frac{2+4\sqrt{\log(3H/\delta)}}{\sqrt N}+5R_UL_\psi\ol\varepsilon_m+\frac{2\lambda}{N}\sqrt{|\mathcal S|} R_U\right],\\
\max_{h\in[H]}\big\|g(\wh\pi_h)-g(\pi^\star_h)\big\|_2\leq\ol\varepsilon_g&:= 8\eta\sqrt{\frac{2|\mathcal S||\mathcal A|+2\log(3H/\delta)}{N\rho_{\min}}} +\eta R_\omega\sqrt{\frac{24(L_\phi^2+L_\psi^2)}{\rho_{\min}}}\ol\varepsilon_m
\end{align*}
Let $\overline\xi_H$ be the bound in \eqref{eq:fh-confidence-radii} with $\varepsilon_m,\varepsilon_P$ replaced by $\overline\varepsilon_m,\overline\varepsilon_P$. For point estimation, take $N$ large enough that $\overline\xi_H\leq\kappa/2$. By Theorem \ref{thm:fh-point-estimation},
\begin{equation*}
\begin{aligned}
&\Vert\wh{\boldsymbol{\theta}}-\boldsymbol{\theta}^\star\Vert_2\\
&\qquad\leq\frac{1}{\kappa-\ol\xi_H}\left[\sqrt{\vert\mathcal S\vert\vert\mathcal A\vert}L_\phi\Vert\boldsymbol{\theta}^\star\Vert_2\,\varepsilon_m+\min\left\{\frac{\gamma H^{3/2}}{\sqrt 3},\frac{\gamma \sqrt H}{1-\gamma}\right\}\sqrt{|\mathcal S|}(R+\eta\log\vert\mathcal A\vert)\varepsilon_P+\sqrt{H}\varepsilon_g\right]\\
&\qquad\leq\frac{2\sqrt{H}\mathfrak{D}_{\mathrm{lin}}^H}{\kappa},
\end{aligned}
\end{equation*}
where
\[
\begin{aligned}
\mathfrak{D}_{\mathrm{lin}}^H&:=\Bigg[\sqrt{\vert\mathcal S\vert\vert\mathcal A\vert}L_\phi R+\frac{5c_{H,\gamma}|\mathcal S||\mathcal A|^{1/2}}{\lambda_\psi}(R+\eta\log\vert\mathcal A\vert)R_UL_\psi+\eta\sqrt{\frac{24R_\omega^2(L_\phi^2+L_\psi^2)}{\rho_{\min}}}\Bigg]\,\ol\varepsilon_m\\
&\qquad\qquad+\min\left\{\frac{\gamma H}{\sqrt 3},\frac{\gamma}{1-\gamma}\right\}\frac{|\mathcal S||\mathcal A|^{1/2}}{\lambda_\psi}(R+\eta\log\vert\mathcal A\vert)\left(\frac{2+4\sqrt{\log(3H/\delta)}}{\sqrt N}+\frac{2\lambda}{N}\sqrt{|\mathcal S|}R_U\right)\\
&\qquad\qquad+8\eta\sqrt{\frac{2(|\mathcal S||\mathcal A|+\log(3H/\delta))}{N\rho_{\min}}}
\end{aligned}
\]
This proves \eqref{eq:fh-linear-point-bound}. For the confidence set estimation, we define the confidence radius
\begin{equation*}
\begin{aligned}
\ol\Delta_{H,R}&:=\sqrt H\mathfrak{D}_{\mathrm{lin}}^H.
\end{aligned}
\end{equation*}
Since $\alpha=\ol\Delta_{H,R}^2\geq\Delta_{H,R}^2$, where $\Delta_{H,R}$ is defined by \eqref{eq:fh-confidence-radii}, by Theorem~\ref{thm:fh-confidence}, we have $$\bbP(\Theta_{\mathrm{id}}\subseteq\wh\Theta_\alpha)\geq 1-\delta.$$ 
If $N$ is large enough so that  
$$\ol\xi_H\leq\frac{\kappa_+}{2C_\Theta},$$ 
by \eqref{eq:fh-confidence-Hausdorff-general}, we have
\begin{equation*}
d_\mathrm{H}\left(\wh\Theta_\alpha,\Theta_{\mathrm{id}}\right)\leq\frac{2C_\Theta}{\kappa_+-C_\Theta\ol\xi_H}\ol\Delta_{H,R}\leq\frac{4C_\Theta}{\kappa_+}\ol\Delta_{H,R}.
\end{equation*}
This proves \eqref{eq:fh-linear-Hausdorff}.
\end{proof}

\subsection{Minimax Lower Bound}
\begin{proof}[Proof of Theorem \ref{thm:fh-minimax-lower-bound}]
We fix a reference action $a_0\in\mathcal A$ and an alternative action $a_1\ne a_0$. Fix $b=R/\sqrt d$ and $\Theta=\prod_{h=1}^H[-b,b]^d$, so every feasible stepwise parameter has Euclidean norm at most $R$.  Let
$$
\mathcal W=\{f\in\mathbb R^{|\mathcal S||\mathcal A|}:f(s,a_0)=0\ \text{for all}\ s\in\mathcal S\};
$$
then $\dim\mathcal W=|\mathcal S|(|\mathcal A|-1)$.  Take a nonzero $f_1\in\mathcal W$.
\begin{itemize}
\item In the point identification case, choose a completion $f_2,\ldots,f_d\in\mathcal W\setminus\{0\}$ so that $f_1,\ldots,f_d$ are linearly independent and $\|f_j\|_\infty\le1$. Set the time-independent reward feature map
\begin{equation}
\phi(s,a,m)=\frac{1}{\sqrt d}\begin{pmatrix}
	f_1(s,a)\\ \vdots \\ f_d(s,a)
\end{pmatrix}.\label{eq:fh-pt-minimax-features}
\end{equation}
The stepwise reward is $r_{\theta_h}(s,a,m)=\theta_h^\top f(s,a)/\sqrt d$, where $f=(f_1,\cdots,f_d):\mathcal S\times\mathcal A\to [-1,1]^d$.
\item In the partial identification case, set
\begin{equation}
\phi(s,a,m)=\frac{1}{\sqrt d}\begin{pmatrix}
	f_1(s,a)\\ 1 \\ \vdots \\ 1
\end{pmatrix}.\label{eq:fh-set-minimax-features}
\end{equation}
Then the stepwise reward becomes
\[
r_{\theta_h}(s,a,m)=\frac{1}{\sqrt d}\left[\theta_{h,1}f_1(s,a)+\sum_{j=2}^d\theta_{h,j}\right].
\]
\end{itemize}
Both feature maps are independent of $m$ and satisfy $\|\phi(s,a,m)\|_2\le1$.  In either construction, we consider the case that only the first reward coefficients $(\theta_{h,1})$ in the true parameter are nonzero and in $[-b/4,b/4]$, and write $(t_h)$ for their stepwise values. That is, the reward functions $(r_{\theta_h})$ are parameterized by the vector
\begin{equation}
\boldsymbol{\theta}=\boldsymbol{\theta}(t)=(\underbrace{t_1,0,\cdots,0}_{\theta_1},\underbrace{t_2,0,\cdots,0}_{\theta_2},\cdots,\underbrace{t_H,0,\cdots,0}_{\theta_H}),\qquad t\in\left[-\frac{b}{4},\frac{b}{4}\right]^H.\label{eq:fh-minimax-true-param}
\end{equation}
	
\paragraph{Identification and identified-set geometry.}
We first establish a fact valid for any action-dependent transition sequence.  Let $\mathbf D$ denote the block Bellman matrix of \eqref{eq:fh-D-matrix}, and let $\mathbf F$ be the block-diagonal feature matrix from \eqref{eq:fh-stacked-linear-system}.  Assume $\boldsymbol{z}=(z_1,\cdots,z_H)\in\bbR^{Hd}$ satisfies $\mathbf F\boldsymbol z\in\operatorname{Im}(\mathbf D)$.  

\begin{itemize}[itemsep=0pt,topsep=1pt]
\item In the point identification case, take $\boldsymbol w\in\bbR^{H|\mathcal S|}$ with $\mathbf F\boldsymbol z=\mathbf D\boldsymbol w$, and set $w_{H+1}=0$.  For $h=H$, evaluating both sides at every reference-action row $(s,a_0)$ gives $0=\phi(s,a_0,m)^\top z_H=w_H(s)$. Then $w_H=0$, and all remaining action rows imply $\sum_{j=1}^d z_{H,j}f_j(s,a)=0$, so $z_H=0$ by linear independence of $f_1,\cdots,f_d$. Repeating the same argument backward proves $\boldsymbol z=0$. Hence $\operatorname{Im}(\mathbf F)\cap\operatorname{Im}(\mathbf D)=\{0\}$. Since $\mathbf F$ has full column rank by definition, and we show in \eqref{eq:fh-D-singular-bound} that $\mathbf{D}$ has full column rank, the projected identification matrix $\mathbf A=\boldsymbol{\Pi}_{\mathbf D}^\perp\mathbf F$ has full column rank $Hd$. In particular, when the true first-coordinate vector is $t=(t_1,\ldots,t_H)$ and all other true coefficients vanish, as in \eqref{eq:fh-minimax-true-param}, the identified set in the point case is the singleton $\{\boldsymbol\theta(t)\}$.
\item In the partial-identification case, by \eqref{eq:fh-set-minimax-features} we have 
$$
(\mathbf F\boldsymbol{z})(h,s,a)=\frac{1}{\sqrt d}\left[z_{h,1}f_1(s,a)+\sum_{j=2}^dz_{h,j}\right].
$$
For any coefficients $\xi_1,\ldots,\xi_H\in\bbR$, set $q_h=\sum_{j=h}^H\gamma^{j-h}\xi_j/\sqrt d$ for $h\in[H]$, and $q_{H+1}=0$. Since any transition kernel $P_h$ is row-stochastic, the block vector $\boldsymbol v=(q_1\mathbf1_{|\mathcal S|},\ldots,q_H\mathbf1_{|\mathcal S|})$ satisfies
\[
(\mathbf D\boldsymbol v)(h,s,a)=q_h-\gamma q_{h+1}=\frac{\xi_h}{\sqrt d},
\]
and $\mathbf D\boldsymbol v=(\xi_1\mathbf1_{|\mathcal S||\mathcal A|},\cdots,\xi_H\mathbf1_{|\mathcal S||\mathcal A|})/\sqrt d$. We then take $\xi_h=\sum_{j=2}^d z_{h,j}$ and subtract $\mathbf D\boldsymbol v$ from the relation $\mathbf F\boldsymbol z\in\operatorname{Im}(\mathbf D)$ to conclude the vector $$[z_{h,1}f_1(s,a)]_{(h,s,a)\in[H]\times\mathcal S\times\mathcal A}\in\operatorname{Im}(\mathbf D).$$ Applying the preceding backward-induction argument proves $z_{H,1}=z_{H-1,1}=\cdots=z_{1,1}=0$. Then
\[
\ker(\boldsymbol{\Pi}_{\mathbf D}^\perp\mathbf F)=\left\{\boldsymbol{z}=(z_1,\cdots,z_H)\in\bbR^{Hd}:z_{h,1}=0\ \text{for}\ h=1,\cdots,H\right\},
\]
and $\operatorname{rank}(\boldsymbol{\Pi}_{\mathbf D}^\perp\mathbf F)=H$. When the true parameter is given by \eqref{eq:fh-minimax-true-param}, the identified set is
\begin{equation}\label{eq:fh-minimax-target-sets}
\mathcal T(t)=\left\{\boldsymbol\theta\in\Theta:\theta_{h,1}=t_h,\ (\theta_{h,2},\cdots,\ \theta_{h,d})\in[-b,b]^{d-1},\ h\in[H]\right\}.
\end{equation}
\end{itemize}
In particular, for any $t,t'\in(-b,b)^H$,
\begin{equation}\label{eq:fh-minimax-target-distance}
\|\boldsymbol\theta(t)-\boldsymbol\theta(t')\|_2=d_{\mathrm H}(\mathcal T(t),\mathcal T(t'))=\|t-t'\|_2.
\end{equation}
Moreover, whenever $\Vert t\Vert_\infty\le b/4$, the point $\boldsymbol\theta(t)$ with all nuisance coordinates zero lies at distance at least $3b/4$ from $\partial\Theta$.  Thus the set classes satisfy Assumption~\ref{assump:fh-strict-feasibility} with a horizon-independent interior radius $\rho_{\mathrm{id}}\geq 3b/4$, though the identification geometry factor $C_{\Theta}$ may grow with $H$.
	
\paragraph{Part (i): General hard cases.} Take $f_1(s,a)=\mathbf1_{\{a=a_1\}}$ for every state $s\in\mathcal S$. Let the transition kernel be action-independent, $P_h(s'\mid s,a,m)=Q_h(s,s')$, where $Q_h$ is a strictly positive, doubly stochastic matrix:  $$Q_h=(1-\lambda_h)I_{|\mathcal S|}+\frac{\lambda_h}{|\mathcal S|}\mathbf1_{|\mathcal S|}\mathbf1_{|\mathcal S|}^\top$$
with $\lambda_h\in[1/4,1/2]$ varying with $h$. Initialize $m_1$ uniformly.  The population flow $(m_h)_{h\in[H]}$ is uniform at every step. In particular, the transition model is linearly parametrized by $\psi(s,a,m)=e_s$ and $U_h^*=Q_h$, with $G_{h,\psi}=I_{|\mathcal S|}/|\mathcal S|\succ 0$.
	
Since transitions are action-independent, the continuation term cancels in action comparisons. For $t\in[-b/4,b/4]^H$, the unique equilibrium policies are state-independent, and
\begin{equation*}
\pi_h^t(a_1|s)=\frac{\exp\big(\frac{t_h}{\eta\sqrt d}\big)}{|\mathcal A|-1+\exp\big(\frac{t_h}{\eta\sqrt d}\big)},\qquad
\pi_h^t(a|s)=\frac1{|\mathcal A|-1+\exp\big(\frac{t_h}{\eta\sqrt d}\big)}\quad \text{for}\ a\ne a_1.
\end{equation*}
The equilibrium and the full-support population flow are unique.
	
Let $E$ be the state-selection matrix $E_{(s,a),:}=e_s$. Then $P_h=EQ_h$, and the block Bellman matrix factorizes as
\[
\mathbf D=(I_H\otimes E)\mathbf B,\qquad \text{where}\ \mathbf B=\begin{bmatrix}
	I_{|\mathcal S|} & -\gamma Q_1 & & &\\
	& I_{|\mathcal S|} & -\gamma Q_2 & & \\
	&&\ddots & \ddots &\\
	& & & I_{|\mathcal S|} & -\gamma Q_{H-1} \\
	&&&& I_{|\mathcal S|}
\end{bmatrix}.
\]  
Note that $\mathbf B$ square, block upper triangular, and invertible.  Then
\[
\boldsymbol\Pi_{\mathbf D}^\perp=I_H\otimes\left(I_{|\mathcal S||\mathcal A|}-\frac{1}{|\mathcal A|}EE^\top\right),\qquad
\mathbf A=\boldsymbol{\Pi}_{\mathbf D}^\perp\mathbf{F}=I_H\otimes\left[\left(I_{|\mathcal S||\mathcal A|}-\frac{1}{|\mathcal A|}EE^\top\right)F\right].
\]
The nonzero singular values of $\mathbf A$ are therefore those of the fixed stepwise projected feature matrix, repeated $H$ times. Their smallest positive value is independent of $H$ and strictly positive by the identification argument above.
	
Choose the hypercube $\mathcal V=\{-1,1\}^H$ and consider the subfamily $(t^v)_{v\in\mathcal V}$:
\[
t^{v}=a_N v,\qquad\text{where}\ a_N=\frac{\min\{b,\eta\sqrt d\}}{4\sqrt N},\ v\in\mathcal V.
\]
Let $\bbP_v^N$ denote the law of the complete offline dataset under true parameter $\boldsymbol{\theta}(t^v)$. For any pair $v,\tilde v\in\mathcal V$ differing only at coordinate $h$, all data laws agree except for the action at step $h$. Since the $N$ trajectories are independent, following the same argument for deriving \eqref{eq:bregman-kl-div} and applying the chain rule for KL dicergence, we have
\begin{equation*}
	D_{\mathrm{KL}}\big(\mathbb P_{v}^N\,\|\,\mathbb P_{\tilde v}^N\big)=ND_{\mathrm{KL}}\big(\pi_h^{t^v}\,\|\,\pi_h^{t^{\tilde v}}\big)
	\le\frac N8\left(\frac{2a_N}{\eta\sqrt{d}}\right)^2\le\frac1{32}.
\end{equation*}
By Pinsker's inequality, the total variation distance between every pair of neighboring experiments satisfies
\begin{equation}
	d_{\mathsf{TV}}\big(\mathbb P_{v}^N,\mathbb P_{\tilde v}^N\big)\leq\sqrt{\frac{1}{2}D_{\mathrm{KL}}\big(\mathbb P_{v}^N\,\|\,\mathbb P_{\tilde v}^N\big)}\leq\frac{1}{8}.\label{eq:assouad-pinsker}
\end{equation}
Now we apply Assouad's Lemma \citep{yu1997assouad} to obtain the minimax lower bound.
\begin{itemize}[topsep=1pt,itemsep=0pt]
\item In the point identification case, for an arbitrary point estimator $\wh{\boldsymbol{\theta}}$, decode $\widehat v_h\in\{-1,1\}$ as the sign of $\wh{\theta}_{h,1}$, with deterministic tie-breaking. Let $J^v=\sum_{h=1}^H\mathbf1\{\widehat v_h\ne v_h\}$.  Each sign error costs at least $a_N$ in its corresponding coordinate, so
\begin{equation}
\|\widehat{\boldsymbol\theta}-\boldsymbol\theta(t^v)\|_2\ge a_N\sqrt{J^v}\ge\frac{a_NJ^v}{\sqrt H}.\label{eq:fh-hamming-distance-bound}
\end{equation}
Let $v^+,v^-\in\mathcal V$ differ only at coordinate $h$, with $v_h^+=1$ and $v_h^-=-1$. For each $h\in[H]$ and each choice of the remaining $H-1$ signs, the average probability of misclassifying the $h$-th sign under the two neighboring experiments satisfies
\[
\frac{1}{2}\bbP_{v^+}(\wh v_h=-1)+\frac{1}{2}\bbP_{v^-}(\wh v_h=1)\geq\frac{1-d_{\mathsf{TV}}\big(\bbP^N_{v^+},\bbP^N_{v^-}\big)}{2}\ge\frac{7}{16},
\]
where the first inequality follows from the total variation testing inequality \eqref{eq:hypothesis-test-TV}, and the second from \eqref{eq:assouad-pinsker}. Averaging over all vertices yields
\[
\frac1{2^H}\sum_{v\in\mathcal V}\mathbb P_v(\widehat v_h\ne v_h)=
\frac1{2^H}\sum_{v^+\in\mathcal V,v_h^+=1}
\left[\mathbb P_{v^+}(\widehat v_h=-1)+\mathbb P_{v^-}(\widehat v_h=1)\right]\ge\frac{2^{H-1}}{2^H}\frac78=\frac7{16}.
\]
Applying \eqref{eq:fh-hamming-distance-bound} and the bound above, we have
\begin{equation*}
\begin{aligned}
\sup_{v\in\mathcal V}
\mathbb E_v\|\widehat{\boldsymbol\theta}-
\boldsymbol\theta(t^v)\|_2&\geq\frac{1}{2^H}\sum_{v\in\mathcal V}\mathbb E_v\|\widehat{\boldsymbol\theta}-
\boldsymbol\theta(t^v)\|_2\\
&\geq\frac{a_N}{2^H\sqrt H}\sum_{v\in\mathcal V}\bbE_v[J^v]=\frac{a_N}{2^H\sqrt H}\sum_{v\in\mathcal V}\sum_{h=1}^H\bbP_v(\wh v_h\neq v_h)\ge\frac{7a_N\sqrt H}{16},
\end{aligned}
\end{equation*}
which holds for any estimator $\wh\theta$. Consequently,
\begin{equation}\label{eq:fh-minimax-hypercube-point-conclusion}
	\inf_{\widehat{\boldsymbol\theta}}\sup_{v\in\mathcal V}
	\mathbb E_v\|\widehat{\boldsymbol\theta}-
	\boldsymbol\theta(t^v)\|_2
	\ge\frac{7a_N\sqrt H}{16}
	=\frac{7\min\{R/\sqrt d,\eta\sqrt d\}}{64}\sqrt{\frac HN}.
\end{equation}
	
\item For a set estimator $\widehat\Theta$, let $\widehat v$ minimize $d_{\mathrm H}(\widehat\Theta,\mathcal T(t^v))$ over the finite hypercube $\mathcal V$, with deterministic tie-breaking.  By the triangle inequality and \eqref{eq:fh-minimax-target-distance}, for the true $v$,
\[
	2d_{\mathrm H}(\widehat\Theta,\mathcal T(t^v))
	\ge d_{\mathrm H}(\mathcal T(t^{\widehat v}),\mathcal T(t^v))
	=2a_N\sqrt{J^v}.
\]
The same neighboring-hypothesis testing argument therefore establishes \eqref{eq:fh-minimax-stagewise-set} with the same constant as \eqref{eq:fh-minimax-hypercube-point-conclusion}.
\end{itemize}
	
\paragraph{Part (ii): Additional horizon difficulty.}
Assume $|\mathcal S|\ge2$, $\gamma=1$, and $H\ge4$.  Choose special states $s^+,s^-\in\mathcal S$, put $h_0=\lfloor H/2\rfloor$, and set
\[
f_1(s,a)=\bigl(\mathbf1_{\{s=s^+\}}-\mathbf1_{\{s=s^-\}}\bigr)\mathbf1_{\{a=a_1\}}.
\]
Use the same feature construction in \eqref{eq:fh-pt-minimax-features} for the point identification case, with this new $f_1$ and any bounded independent completion in $\mathcal W$, and \eqref{eq:fh-set-minimax-features} for the partial identification case.  

Let $m_1(s^+)=m_1(s^-)=\omega/2$, with $\omega=1$ if $|\mathcal S|=2$, and $\omega=1/2$ if $|\mathcal S|>2$; in the latter case distribute the remaining mass equally over all additional states.  All such additional states are absorbing under every action.
	
Now we define the nonstationary dynamics. For $h<h_0$, action $a_1$ swaps $s^+$ and $s^-$, whereas all other actions leave the state unchanged.  At $h=h_0$, action $a_1$ transitions uniformly to $s^+,s^-$. For any $a\ne a_1$, set
\begin{equation}\label{eq:fh-minimax-hard-transitions}
\begin{aligned}
	P_{h_0}^{\varepsilon}(s^+| s^+,a)&=\frac12+\varepsilon,
	& P_{h_0}^{\varepsilon}(s^-| s^+,a)&=\frac12-\varepsilon,\\	P_{h_0}^{\varepsilon}(s^+| s^-,a)&=\frac12-\varepsilon,
	& P_{h_0}^{\varepsilon}(s^-| s^-,a)&=\frac12+\varepsilon.
\end{aligned}
\end{equation}
For $h>h_0$, all actions leave the state unchanged.  The unknown transition parameter ranges over the $N$-independent interval $\varepsilon\in[0,1/(16H)]$. This is a linearly parametrized transition model with $\psi(s,a,m)=e_{(s,a)}$ and $U_h^\varepsilon$ equal to the stepwise transition table. 

Set $\beta=b/4$, and define the positive constant
\[
\Delta=\eta\log\frac{|\mathcal A|-1+\exp(\beta/(\eta\sqrt d\,))}{|\mathcal A|-1+\exp(-\beta/(\eta\sqrt d\,))}>0.
\]
Prescribe a uniform policy $\pi_h$ on every state for $h\le h_0$. For $h>h_0$, prescribe the softmax policy generated by the statewise immediate reward $\beta f_1(s,a)/\sqrt d$, since the subsequent transitions are action-independent.  Specifically,
\[
	\pi_h(a_1|s)=\frac{\exp(\beta f(s)/(\eta\sqrt d\,))}{|\mathcal A|-1+\exp(\beta f(s)/(\eta\sqrt d\,))},\qquad
	f(s)=f_1(s,a_1)=\mathbf1_{\{s=s^+\}}-\mathbf1_{\{s=s^-\}},
\]
with the remaining actions having equal probabilities. These policies are independent of $\varepsilon$.
	
The corresponding first-coordinate reward parameters are
\begin{equation}\label{eq:fh-minimax-hard-reward-params}
t_h^\varepsilon=\begin{cases}
	 2\varepsilon\sqrt d\,(H-h_0)\Delta,&h<h_0,\\[2mm]
	 \varepsilon\sqrt d\,(H-h_0)\Delta,&h=h_0,\\[2mm]
	\beta,&h>h_0,
\end{cases}
\end{equation}
with all other true coefficients zero. To verify the prescription, for $h=H,H-1,\cdots,h_0+1$, the soft Bellman recursion \eqref{eq:finite-horizon-soft-bellman} with identity transitions gives
\begin{equation*}
	V_h^\varepsilon(s)=\eta\log\left[\exp\left(\frac{\beta f(s)/\sqrt{d}+V_{h+1}^\varepsilon(s)}{\eta}\right)+(|\mathcal A|-1)\exp\left(\frac{V_{h+1}^\varepsilon(s)}{\eta}\right)\right],
\end{equation*}
with $V_{H+1}^\varepsilon\equiv 0$. Then backward-induction from $H$ to $h_0+1$ gives
$$V_{h_0+1}^\varepsilon(s^+)-V_{h_0+1}^\varepsilon(s^-)=(H-h_0)\Delta,\qquad V_{h_0+1}^\varepsilon(s)=\eta(H-h_0)\log|\mathcal A|\quad\text{for}\ s\notin\{s^+,s^-\}.$$
At $h=h_0$, the soft Bellman recursion \eqref{eq:finite-horizon-soft-bellman} with transition kernel $P_{h_0}^\varepsilon$ gives
\[
\begin{aligned}
Q_{h_0}^\varepsilon(s^+,a)&=\frac{t_{h_0}^\varepsilon}{\sqrt d} f_1(s^+,a) + \sum_{s'\in\mathcal S} P_{h_0}^\varepsilon(s'|s^+,a) V_{h_0+1}^\varepsilon(s')\\
&=\begin{cases}
\varepsilon(H-h_0)\Delta+\frac{1}{2}V_{h_0+1}^\varepsilon(s^+)+\frac{1}{2}V_{h_0+1}^\varepsilon(s^-),\quad &a=a_1,\\
(\frac{1}{2}+\varepsilon)V_{h_0+1}^\varepsilon(s^+)+(\frac{1}{2}-\varepsilon)V_{h_0+1}^\varepsilon(s^-),\quad &a\neq a_1.
\end{cases}
\end{aligned}
\] 
The reward $\varepsilon(H-h_0)\Delta$ at $a=a_1$ cancels the continuation-value contrast $\varepsilon V_{h_0+1}^\varepsilon(s^+)-\varepsilon V_{h_0+1}^\varepsilon(s^-)$ at any $a\neq a_1$. So
\[
Q_{h_0}^\varepsilon(s^+,a)=\varepsilon(H-h_0)\Delta+\frac{1}{2}V_{h_0+1}^\varepsilon(s^+)+\frac{1}{2}V_{h_0+1}^\varepsilon(s^-).
\]
Similarly, 
$$Q_{h_0}^\varepsilon(s^-,a_1)=-\varepsilon(H-h_0)\Delta+\frac{1}{2}V_{h_0+1}^\varepsilon(s^+)+\frac{1}{2}V_{h_0+1}^\varepsilon(s^-)$$
It follows that $$V_{h_0}^\varepsilon(s^+)-V_{h_0}^\varepsilon(s^-)=2\varepsilon(H-h_0)\Delta.$$
At every earlier step $h<h_0$, baseline actions $a\neq a_1$ preserve the state while the distinguished action $a_1$ swaps $s^+,s^-$. Then
\[
\begin{aligned}
	Q_h^\varepsilon(s^+,a)&=\frac{t_h^\varepsilon f_1(s^+,a)}{\sqrt d} + \sum_{s'\in\mathcal S} P_h^\varepsilon(s'|s^+,a) V_{h+1}^\varepsilon(s')=
	\begin{cases}
		2\varepsilon(H-h_0)\Delta+V_{h+1}^\varepsilon(s^-),\quad &a=a_1,\\
		V_{h+1}^\varepsilon(s^+),\quad &a\neq a_1.
	\end{cases}
\end{aligned}
\] 
A similar result also holds for $Q_h^\varepsilon(s^-,a)$. Backward induction therefore establishes that the uniform policies at $h\le h_0$ are exactly soft Bellman optimal.  All extra states are absorbing and receive zero distinguished reward, so their prescribed policies are uniform.
	
The prescribed policies $(\pi_h)_{h\in[H]}$ preserve the equal population masses on $s^+,s^-$ at every step. This is immediate before $h_0$ from the state-swap symmetry, at $h_0$ from the opposite perturbations in \eqref{eq:fh-minimax-hard-transitions}, and after $h_0$ from the identity transitions.  Hence $m_h=m_1$ for every $h\in[H]$ and every $\varepsilon>0$, and the equilibrium is unique.  All state-action occupancies are bounded below by a positive constant independent of $H$ and $\varepsilon$, and the tabular transition-feature covariance $G_{h,\psi}=\operatorname{diag}\{m_h(s)\pi_h(a|s)\}$ is uniformly positive definite. Thus Assumptions \ref{assump:fh-measure-positivity} and \ref{assump:fh-linear-feature-coverage} are verified.
	
Because $\Delta\le2\beta/\sqrt d$, the constraint $0\le\varepsilon\le1/(16H)$ implies $0\le t_h^\varepsilon\le b/4$ for every $h\in[H]$. Consequently all true parameters belong to the interior of $\Theta$ with a uniform margin, and the identified-set geometry from \eqref{eq:fh-minimax-target-sets} applies.  The identification argument at the beginning of the proof establishes full rank in the point case and rank $H$ in the set case for every $\varepsilon$.  For fixed $H$, the smallest nonzero identification singular values are uniformly positive over the compact interval of $\varepsilon$, by continuity of the projector and compactness.
	
Compare the hypotheses $\varepsilon=0$ and $\varepsilon>0$. Their policies and population flows coincide, and their trajectory laws differ only in the transition conditional on $h=h_0$, $s\in\{s^+,s^-\}$, and $a\ne a_1$.  By the KL chain rule and the data processing inequality for KL divergence,
\begin{equation*}
\begin{aligned}
	D_{\mathrm{KL}}(\mathbb P_0^N\|\mathbb P_\varepsilon^N)&=N\bbE_{(s_{h_0},a_{h_0})\sim\bbP_0}\left[D_{\mathrm{KL}}\left(P^0_{h_0}(\cdot|s_{h_0},a_{h_0})\,\|\,P^\varepsilon_{h_0}(\cdot|s_{h_0},a_{h_0})\right)\right]\\
	&=N\sum_{s\in\{s^+,s^-\}}\sum_{a\neq a_1}\bbP_0(s_{h_0}=s,a_{h_0}=a)\,D_{\mathrm{KL}}\left(P^0_{h_0}(\cdot|s,a)\,\|\,P^\varepsilon_{h_0}(\cdot|s,a)\right)\\
	&=N\omega\frac{|\mathcal A|-1}{|\mathcal A|}D_{\mathrm{KL}}\left(\operatorname{Bernoulli}\left(\frac12\right)\middle\|\,\operatorname{Bernoulli}\left(\frac12+\varepsilon\right)\right)\\
	&=N\omega\frac{|\mathcal A|-1}{2|\mathcal A|}\log\frac{1}{1-4\varepsilon^2}\le\frac{8}{3} N\varepsilon^2,
	\end{aligned}
\end{equation*}
where the last inequality holds for $\varepsilon\le1/4$. Choose $$\varepsilon_N=\frac{1}{16\max\{\sqrt N,H\}}.$$  Then the KL divergence is at most $1/96$, and Pinsker's inequality gives $d_{\mathrm{TV}}(\mathbb P_0^N,\mathbb P_{\varepsilon_N}^N)\le1/8$. By \eqref{eq:fh-minimax-hard-reward-params} and \eqref{eq:fh-minimax-target-distance}, the point and identified-set targets have the same separation
\begin{equation*}
\begin{aligned}
\|t^{\varepsilon_N}-t^0\|_2=\sqrt d\varepsilon_N(H-h_0)\Delta\sqrt{4h_0-3}\ge\frac{\sqrt d\Delta}{32}\min\!\left\{\frac{H^{3/2}}{\sqrt N},\sqrt H\right\},
\end{aligned}
\end{equation*}
where we use the relations $H-h_0\ge H/2$ and $\sqrt{4h_0-3}\ge\sqrt H$ for $H\ge4$. By Le Cam's two-point inequality \eqref{eq:minimax-le-cam}, for either Euclidean or Hausdorff loss, we have a minimax expected loss of at least one quarter of this separation times $1-d_{\mathrm{TV}}$, hence, writing $T_\varepsilon$ for $\boldsymbol\theta(t^\varepsilon)$ or $\mathcal T(t^\varepsilon)$ according to the loss,
\[
\inf_{\widehat{\mathcal T}}\sup_{\varepsilon\in[0,\frac{1}{16H}]}\mathbb E_\varepsilon\ell(\widehat{\mathcal T},T_\varepsilon)\ge\frac{7\sqrt d\Delta}{1024}\min\!\left\{\frac{H^{3/2}}{\sqrt N},\sqrt H\right\}.
\]
This proves both \eqref{eq:fh-minimax-horizon-point} and \eqref{eq:fh-minimax-horizon-set}.
\end{proof}

\begin{remark}
The lower bounds in part (i) hold for hard families whose equilibrium coverage, transition-feature covariance, and relevant identification singular values are uniformly bounded away from zero independently of $H$. For part (ii), the constructed families satisfy the stated identification and regularity conditions at every fixed horizon, but their identification singular values need not admit an $H$-independent positive lower bound. Thus, part (ii) establishes unavoidable $H^{3/2}$ horizon amplification in the undiscounted setting.
\end{remark}

\section{Technical Lemmas}
\begin{lemma}[Orthogonal-projection perturbation bounds]\label{lemma:projection-gap}
Let $r\leq n$. Let $A\in\mathbb{R}^{n\times r}$ be a full column rank matrix. Define the orthogonal projection onto its column space by
\[
    \Pi_A=AA^\dagger = A(A^\top A)^{-1}A^\top.
\]
Then for any $B\in\mathbb{R}^{n\times r}$, the orthogonal projection $\Pi_B=BB^\dagger$
\[
    \|\Pi_A-\Pi_B\|_2\leq\frac{\|A-B\|_2}{\sigma_{\min}(A)}.
\]
\end{lemma}

\begin{proof}
We first assume $B$ also has full column rank and establish that
\begin{equation}\label{eq:projection-gap-identity}
\|\Pi_A-\Pi_B\|_2 =\|(I-\Pi_A)\Pi_B\|_2 =\|(I-\Pi_B)\Pi_A\|_2.
\end{equation}
Since $\Pi_A$ and $\Pi_B$ are symmetric and idempotent, direct expansion gives
\[
    (\Pi_A-\Pi_B)^2=\Pi_A(I-\Pi_B)\Pi_A +(I-\Pi_A)\Pi_B(I-\Pi_A).
\]
The two terms on the right-hand side are positive semidefinite and act on the mutually orthogonal subspaces $\operatorname{Im}(A)$ and $\operatorname{Im}(A)^\perp$, respectively. Consequently,
\begin{equation}\label{eq:projection-gap-max}
    \|\Pi_A-\Pi_B\|_2^2=\max\big\{\|(I-\Pi_B)\Pi_A\|_2^2,\|(I-\Pi_A)\Pi_B\|_2^2\big\}.
\end{equation}

To show that the two quantities in the maximum are
equal, let $U,V\in\mathbb{R}^{n\times r}$ have
orthonormal columns spanning $\operatorname{Im}(A)$
and $\operatorname{Im}(B)$, respectively. Then
$\Pi_A=UU^\top$ and $\Pi_B=VV^\top$, so
\[
\begin{aligned}
\|(I-\Pi_A)\Pi_B\|_2^2&=\|(I-UU^\top)V\|_2^2\\ &=\lambda_{\max}\big(V^\top(I-UU^\top)V\big)\\
&=1-\sigma_{\min}^2(U^\top V).
\end{aligned}
\]
Similarly,
\[
    \|(I-\Pi_B)\Pi_A\|_2^2
    =1-\sigma_{\min}^2(V^\top U).
\]
Since $U^\top V$ and $V^\top U$ have identical
singular values, the two quantities coincide.
Substituting into \eqref{eq:projection-gap-max}
establishes \eqref{eq:projection-gap-identity}.

By the definition of Moore-Penrose inverse, $(I-\Pi_B)B=0$. Then we apply \eqref{eq:projection-gap-identity} to obtain
\[
\begin{aligned}
\|\Pi_A-\Pi_B\|_2&=\|(I-\Pi_B)\Pi_A\|_2\\
&=\|(I-\Pi_B)AA^\dagger\|_2\\
&=\|(I-\Pi_B)(A-B)A^\dagger\|_2\\
&\leq \|A-B\|_2\|A^\dagger\|_2\\
&=\frac{\|A-B\|_2}{\sigma_{\min}(A)},
\end{aligned}
\]
where we use the fact $\|I-\Pi_B\|_2\leq 1$ and the full column rank assumption on $A$.

Now if $B$ is rank deficient, we choose a unit vector $v\in\ker B$. Then
\[
\|A-B\|_2\ge\|(A-B)v\|_2=\|Av\|_2\ge\sigma_{\min}(A).
\]
Since $\Pi_A$ and $\Pi_B$ are orthogonal
projections,
\[
\|\Pi_A-\Pi_B\|_2\le1\le\frac{\|A-B\|_2}{\sigma_{\min}(A)}.
\]
Thus the result holds in both cases.
\end{proof}

\begin{lemma}[Hoeffding's lemma]\label{lemma:hoeffding}
for any bounded random variable \(X\in[a,b]\) almost surely and any \(\lambda\in\mathbb R\),
\[
\log\mathbb E e^{\lambda(X-\mathbb EX)}\le\frac{\lambda^2(b-a)^2}{8}.
\]
\end{lemma}

\begin{lemma}[Hoeffding's inequality, \cite{hoeffding1963probability}]\label{lemma:hoeffding-inequality}
Let $X_1,\cdots,X_n$ be independent random variables such that $\bbP(X_i\in[a_i,b_i])=1$ for $i=1,\cdots,n$. Then
\begin{equation*}
\bbP\left(\sum_{i=1}^n(X_i-\bbE X_i)\geq\epsilon\right)\leq\exp\left(-\frac{2\epsilon^2}{\sum_{i=1}^n(b_i-a_i)^2}\right).
\end{equation*}
\end{lemma}

\begin{lemma}[Azuma-Hoeffding]\label{lemma:azuma-hoeffding}
Let $(X_n)_{n=1}^\infty$ be a martingale difference sequence with respect to the filtration $(\mathscr{F}_n)_{n=0}^\infty$, i.e. $X_n$ is $\mathscr{F}_n$-measurable and $\bbE[X_n|\mathscr{F}_{n-1}]=0$ for $n\in\mathbb{N}$. If every $X_n$ is conditionally sub-Gaussian with proxy $\sigma_n^2$, i.e.
\begin{equation*}
	\bbE\left[e^{tX_n}|\mathscr{F}_{n-1}\right]\leq\exp\left(\frac{t^2\sigma_n^2}{2}\right)\quad a.s.,
\end{equation*} 
then for every $n\in\mathbb{N}$,
\begin{equation*}
	\mathbb{P}\left(\sum_{i=1}^n X_i\geq \epsilon\right) \leq \exp\left(-\frac{\epsilon^2}{2\sum_{i=1}^n\sigma_i^2}\right).
\end{equation*}
In particular, if there exist predictable sequences $(A_n)_{n=1}^\infty$ and $(B_n)_{n=1}^\infty$ such that
\begin{equation*}
	A_n\leq X_n\leq B_n\quad\text{and}\quad B_n-A_n\leq c_n\quad\text{a.s.\ \ for}\ n=1,2,\cdots,
\end{equation*}
then for every $n\in\mathbb{N}$,
\begin{equation*}
	\mathbb{P}\left(\sum_{i=1}^nX_i\geq \epsilon\right) \leq \exp\left(-\frac{2\epsilon^2}{\sum_{i=1}^nc_i^2}\right).
\end{equation*}
\end{lemma}

\begin{lemma}[Freedman’s inequality in Hilbert spaces, Theorem A.1 in~\cite{peng2024statistical}]\label{lemma:freedman-hilbert}

Let $\mathcal{X}$ be a Hilbert space, $\{X_i\}_{i=1}^n$ be an $\mathcal{X}$-valued martingale-difference sequence adapted to the filtration $\{\mathcal F_i\}_{i=1}^n$, \(Y_i=\sum_{j=1}^iX_j\) be the corresponding martingale, $W_i:=\sum_{j=1}^i\bbE[\Vert X_j\Vert^2|\mathcal F_{j-1}]$ be the corresponding quadratic variation process.

Assume that $\max_{i\in[n]}\Vert X_i\Vert\leq b$ for some constants $b>0$. Then for any $\epsilon,\sigma>0$, the following inequality holds:
\begin{equation*}
\bbP\left(\exists k\in[n]\ \text{such that}\ \Vert Y_k\Vert\geq\epsilon\ \text{and}\ \Vert W_k\Vert\leq\sigma^2\right)\leq 2\exp\left\{-\frac{\epsilon^2/2}{\sigma^2+b\epsilon/3}\right\}.
\end{equation*}
\end{lemma}

\begin{lemma}[McDiarmid’s inequality, Lemma 1.2 in~\cite{mcdiarmid1989method}]\label{lemma:mcdiarmid}
Let $X_1,\cdots,X_N$ be independent random variables, with $X_k$ taking values in a Polish space $\Lambda_k$. Let $f:\prod_{k=1}^N\Lambda_k\to\bbR$ be a function. Suppose there exists a vector $c\in\bbR_{\geq 0}^N$ such that
\begin{equation*}
    \vert f(x)-f(y)\vert\leq\sum_{i=1}^Nc_i\mathbf 1_{\{x_i\neq y_i\}}.
\end{equation*}
Then for any $\epsilon>0$,
\begin{equation*}
    \bbP\left(\vert f(X)-\bbE f(X)\vert\geq\epsilon\right)\leq 2\exp\left(-\frac{2\epsilon^2}{\Vert c\Vert_2^2}\right).
\end{equation*}
\end{lemma}

\begin{lemma}[McDiarmid’s inequality for Markov chains, Corollary 2.11 in~\cite{paulin2015concentration}]\label{lemma:markov-mcdiarmid}
Let $X:=(X_1,\cdots,X_N)$ be a (not necessarily time homogeneous) Markov chain, taking values in a Polish state space
$\Lambda=\Lambda_1\times\cdots\times\Lambda_N$, with mixing time $$\tau(\epsilon)=\min\left\{t\in\bbN:\max_{1\leq i\leq N-t}\sup_{x,y\in\Lambda_i}d_\mathsf{TV}\left(\mathcal{L}(X_{i+t}|X_i=x),\mathcal{L}(X_{i+t}|X_i=y)\right)\leq\epsilon\right\},\quad\epsilon\in[0,1).$$ 
Let
\begin{equation*}
\tau_{\min}=\inf_{0\leq\epsilon<1}\tau(\epsilon)\cdot\left(\frac{2-\epsilon}{1-\epsilon}\right)^2.
\end{equation*}
Let $f:\Lambda\to\bbR$ be a function. Suppose there exists a vector $c\in\bbR_{\geq 0}^N$ such that
\begin{equation*}
    \vert f(x)-f(y)\vert\leq\sum_{i=1}^Nc_i\mathbf 1_{\{x_i\neq y_i\}}.
\end{equation*}
Then for any $\epsilon>0$,
\begin{equation*}
    \bbP\left(\vert f(X)-\bbE f(X)\vert\geq\epsilon\right)\leq 2\exp\left(-\frac{2\epsilon^2}{\Vert c\Vert_2^2\tau_{\min}}\right).
\end{equation*}
\end{lemma}

\begin{lemma}[Volumetric covering bound]
\label{lemma:volumetric-covering}
Let $(\mathcal V,\|\cdot\|)$ be an $n$-dimensional normed vector space, and let $\mathcal K\subseteq\mathcal V$ be a nonempty subset contained in a ball of radius $R>0$. Then, for any $\epsilon>0$,
\begin{equation*}
\mathcal N(\epsilon,\mathcal K,\|\cdot\|)\le\left(1+\frac{2R}{\epsilon}\right)^n,
\end{equation*}
where $\mathcal N$ denotes the covering number, with centers chosen from $\mathcal K$.
\end{lemma}

\begin{proof}
Let $\{x_1,\ldots,x_N\}\subseteq\mathcal K$ be a maximal $\epsilon$-separated set, i.e. $\Vert x_i-x_j\Vert\geq\epsilon$ for all $i\neq j.$ By maximality, this set is an $\epsilon$-net of $\mathcal K$. The balls $B(x_i,\epsilon/2)$ are pairwise disjoint. Since $\mathcal K$ is contained in a ball $B(x_0,R)$, all these smaller balls lie inside $B(x_0,R+\epsilon/2)$. Comparing their $n$-dimensional volumes,
\[
N\operatorname{Vol}(B(0,\epsilon/2))\le\operatorname{Vol}(B(0,R+\epsilon/2)).
\]
By the homogeneity of volume,
\[
N\le\left(\frac{R+\epsilon/2}{\epsilon/2}
\right)^n=\left(1+\frac{2R}{\epsilon}\right)^n.
\]
This completes the proof.
\end{proof}

\begin{lemma}[Concentration of the Multinomial in KL divergence, Theorem I.3 in~\cite{agrawal2020finite}]\label{lemma:multinomial-KL-concentration}
Let $X=(X_1,\cdots,X_k)$ be distributed according to a multinomial distribution with $N$
samples and probabilities $P=(p_1,\cdots,p_k)$, and define
$$\wh P=\left(\frac{X_1}{N},\cdots,\frac{X_k}{N}\right).$$
Then for all $0\leq t\leq N$,
\begin{equation*}
    \bbE\left[\exp\big(tD_\mathrm{KL}(\wh P\,\|\,P)\big)\right]\leq\left(\frac{1}{1-t/N}\right)^{k-1}.
\end{equation*}
\end{lemma}

\section{Experimental Design}\label{append:experimental-design}

In this section, we provide the complete details of the numerical experiments in \S\ref{sec:numerical-experiments}. All benchmarks use $\mathcal S=\{0,\cdots,9\}$ and $\mathcal A=\{0,\cdots,5\}$. The infinite-horizon stationary and fixed-horizon nonstationary experiments use $\gamma=0.90$ and $\eta=0.65$, with rewards linear in the specified feature maps $\phi$. The sample-size grids are described in Sections~\ref{sec:stationary-experiment} and \ref{sec:finite-horizon-experiment}.

\paragraph{Estimation and evaluation.}
Both estimators use empirical population frequencies (pooled over time in stationary games and stepwise in finite-horizon games). For transitions and equilibrium policies, the frequency estimator uses raw conditional frequencies and requires positive counts for every state-action pair (at every decision step in finite-horizon games), whereas the linear-model estimator fits transitions by ridge regression on $\psi$ and policies by softmax maximum likelihood on $(\phi,\psi)$, both evaluated at the empirical population. In the stationary and fixed-horizon experiments, the ridge penalty in the sum-of-squares objective is $\lambda=0.10$. The softmax optimization is restricted to the span of the within-state centered features and a Euclidean ball of radius
\[
R_\omega=\eta^{-1}\sqrt{R^2+q\gamma^2 L^2},\qquad
L=\begin{cases}
	(R+\eta\log 6)/(1-\gamma), & \text{stationary},\\
	(R+\eta\log 6)\sum_{k=0}^{H-h-1}\gamma^k, & \text{step }h,
\end{cases}
\]
where $R$ bounds the norm of the corresponding reward parameter, and $q$ is the transition feature dimension. The raw ridge predictions enter the projected Bellman residual, which is minimized over $\Theta$ for point estimation as in \eqref{eq:offline-projected-estimator} and \eqref{eq:fh-point-estimator-main-body}. In finite-horizon games, we compute the projection by thin QR factorization of the nuisance design. For equilibrium reconstruction, the frequency model holds its estimated transition tables fixed, whereas the linear model evaluates the features at each candidate population and projects the predicted transition rows onto the probability simplex. 

For evaluation, we report mean errors and empirical 5th--95th percentile bands over replications where both fits are available. The relative $\ell^2$-error for point-estimation is $\|\widehat\theta-\theta^\star\|_2/\|\theta^\star\|_2$, using the stacked vectors in finite-horizon games.

\paragraph{Confidence-set calibration.}
For each partial-identification experiment, we use $300$ simulated datasets at each budget to calibrate the radius constants. With those constants fixed, we evaluate whole-set coverage and relative Hausdorff error on $300$ fresh datasets per budget, drawn independently of the calibration datasets. 

Write $\widehat A=\Pi_{\widehat D}^\perp\widehat F$ and $\widehat b=\Pi_{\widehat D}^\perp\widehat g$ (using stacked matrices for finite-horizon games), and let $\mathcal V$ be the vertices of the known true identified set. For each calibration fit, compute the score $\max_{p\in\mathcal V}\|\widehat A p-\widehat b\|_2$. Let $Q_{e,b,n}$ be the $\lceil0.95(B_{\rm cal}+1)\rceil$th order statistic of the $B_{\rm cal}$ available scores for estimator $e$, sweep $b$, and sample size $N$. We use
\[
C_e=\max_{b,n}\frac{\sqrt N\,Q_{e,b,n}}{a_{H,\gamma}},\qquad
r_N=\max\left\{\frac{C_e a_{H,\gamma}}{\sqrt N},\min_{\theta\in\Theta}\|\widehat A\theta-\widehat b\|_2+10^{-10}\right\},\qquad \alpha=r_N^2,
\]
where $N=MT$ and $a_{H,\gamma}=1$ for stationary games. For the finite-horizon sample-size sweep, $N$ counts independent trajectories and $a_{H,\gamma}=c_{H,\gamma}$ from Theorem~\ref{thm:fh-freq-convergence}. The floor is inactive in all evaluation fits. We construct the sets using \eqref{eq:offline-set-estimator} and \eqref{eq:fh-identified-set-estimator}. By convexity, whole-set coverage is equivalent to including all vertices; we report the fraction of available fits satisfying this condition with pointwise $95\%$ Wilson intervals. Relative Hausdorff errors are computed using the midpoint of a numerical bracket for each run, divided by the true set diameter, and averaged over paired evaluation fits. 

\subsection{Infinite-Horizon Stationary MFGs}
\label{append:stationary-experiment}

\subsubsection{Fast-mixing setting}
Let $z_s=2\pi s/10$, $x_s=\cos z_s$, $y_s=\sin z_s$, and $\alpha_a=2\pi a/6$. Define the action contrasts
\[
(c_1,c_2,c_3,c_4,c_5)(a)=(\cos\alpha_a,\sin\alpha_a,\cos 2\alpha_a,\sin 2\alpha_a,(-1)^a).
\]
Both stationary point-identification games use
$\theta^\star=(1.55,-1.25,1.10,0.90)^\top$ and $\Theta=[-4,4]^4$.
Write $n_j(s)=[m(s-j)+m(s+j)]/2$ for $j=1,2$, with state indices taken modulo $10$. Define the population terms
\begin{equation*}
\begin{aligned}
	L_s&=\tanh\big[5(0.55m(s)+0.45n_1(s)-0.1)\big],\\
	S_s&=\tanh\big[5((n_1(s)+n_2(s))/2-0.1)\big],\\
	A_s&=\tanh\big[1.8\textstyle\sum_u m(u)\cos(z_s-z_u)\big],\\
	Q_s&=\tanh\big[1.8\textstyle\sum_u m(u)\cos(2(z_s-z_u))\big],\\
	K&=\tanh\big[4(\textstyle\sum_u m(u)^2-0.1)\big].
\end{aligned}
\end{equation*}
Let
\[
\begin{aligned}
a_{3s}&=1+0.32L_s+0.24A_s,\qquad a_{4s}=1+0.33S_s+0.24Q_s,\\
a_{5s}&=0.65+0.24L_s+0.20S_s+0.16K+0.12A_sQ_s.
\end{aligned}
\]
The reward features are
\[
\phi(s,a,m)=\frac1{4.8}\begin{pmatrix}
	a_{3s}c_3(a)+0.70x_s+(0.60+0.20Q_s)c_1(a)\\
	a_{4s}c_4(a)+0.70y_s+(0.60+0.24L_s)c_2(a)\\
	-a_{5s}c_5(a)\\
	a_{3s}x_sc_3(a)+0.40y_s+(0.50+0.25L_sA_s)c_2(a)+0.20S_sQ_sc_1(a)
\end{pmatrix}.
\]
Set $\rho_s=\tanh(2.5\cos(2z_s))$ and $h_s(m)=0.85\rho_s+0.15\sum_u\rho_um(u)$. Define
\[
B=\begin{pmatrix}1&1&1\\1&-1&-1\\-1&1&-1\\-1&-1&1\end{pmatrix},\qquad \psi(s,a,m)=\frac14\left(\mathbf1_4+B
\begin{pmatrix}0.15c_1\\0.15c_2\\0.78h_s(m)\end{pmatrix}\right).
\]
The transition kernel is $P(s'\mid s,a,m)=\psi(s,a,m)^\top U^\star_{:,s'}$, where
\begin{align*}
	U^\star_{j,s'}&=0.10/10+0.90\frac{\exp(\ell_j(s'))}{\sum_u\exp(\ell_j(u))},\\
	\ell_j(s')&=0.35x_{s'}+1.20(B_{j,1}x_{s'}+B_{j,2}y_{s'})
	+2.20B_{j,3}\rho_{s'}.
\end{align*}
At each state the action dependence of $D(m)v$ lies in $\operatorname{span}\{1,c_1,c_2\}$. Since $a_{3s},a_{4s},a_{5s}$ are positive, $F(m)b=D(m)v$ implies $b_1+x_sb_4=b_2=b_3=0$ by orthogonality of the contrasts. Varying $s$ gives $b=0$, proving point identification for every $m$. At equilibrium, $\lambda_{\min}(G_\psi)=0.00201$.

\subsubsection{Slow-mixing setting}
\label{append:persistent-benchmark}
Write $s_\pm=(s\pm1)\bmod10$, and let $e_s$ denote a coordinate vector. Define
\begin{align*}
	b_\pm(s,a,m)&=0.09(1\pm0.70c_1+0.40c_2)(1-0.60m(s_\pm)),\\
	\psi_{\rm p}(s,a,m)&=(1-b_--b_+)e_s+b_-e_{s_-}+b_+e_{s_+},\\
	U^\star_{\rm p}&=0.925 I_{10}+(0.075/10)\mathbf1_{10}\mathbf1_{10}^\top.
\end{align*}
The kernel is $P_{\rm p}(s'\,|\,s,a,m)=\psi_{\rm p}(s,a,m)^\top U^\star_{{\rm p},:,s'}$.
Writing $x=(x_s)_s$ and $y=(y_s)_s$, the reward map is
\[
\phi_{\rm p}(s,a,m)=\frac1{3.7}\begin{pmatrix}
	c_1(a)+0.35x_s\\
	c_2(a)+0.35y_s\\
	\psi_{\rm p}(s,a,m)^\top x\\
	-(0.50+2m(s))(0.55+0.45c_2)+0.40\psi_{\rm p}(s,a,m)^\top y
\end{pmatrix}.
\]
The projected singular values at equilibrium are $(1.5532,1.4846,0.3717,0.1747)$, and $\lambda_{\min}(G_\psi)=0.04885$. Both stationary benchmarks have positive transition probabilities. Their equilibrium state and state-action chains have mixing times $2$ (fast) and $10$ (slow) at TV threshold $1/4$.

\subsubsection{Simulation protocol}
We initialize the population uniformly and alternate a soft best response with an update to the invariant distribution. The generating games use value iteration with Bellman and population tolerances $10^{-12}$ in supremum and $\ell_1$ norms, respectively. For fitted games, both benchmarks use soft policy iteration with exact evaluation (supremum residual) at tolerance $10^{-12}$ with the same population tolerance. The fitted Bellman and stationarity residuals are at most $1.1\times10^{-12}$.

All trajectories start independently from $m^\star$ and follow \eqref{eq:offline-mfg-data}. The two nested sweeps share their initial $50$ trajectories of length $20$; the fixed-$T$ sweep adds independent trajectories and the fixed-$M$ sweep extends existing trajectories. We use $300$ replications with seeds $20261225$ (fast) and $20261201$ (slow), pairing estimators on each dataset. The linear model uses $R=8$ and $q=4$ (fast) or $q=10$ (slow). At the smallest budget, both fits are available in $245$ fast and $265$ slow replications; the linear-model fit is always available.

\subsubsection{Partial-identification setting}
\label{append:stationary-partial-benchmark}
Modify the fast-mixing game by setting
\[
U^\star_{{\rm set},j,s}=\tfrac12(U^\star_{j,s}+U^\star_{j,(s+5)\bmod10}),\qquad
\phi_{\rm set}(s,a,m)=\frac1{\sqrt2}(\phi(s,a,m)^\top,x_s,y_s)^\top.
\]
The transition features are unchanged. Use $\Theta=[-4,4]^6$ and true parameter $(\beta^\star,z^\star)$, where $\beta^\star$ is the fast-mixing reward parameter and $z^\star=(1,-0.75)^\top$. Since $U^\star_{\rm set}x=U^\star_{\rm set}y=0$, the projection removes the two additional state features. The first four columns remain independent by the fast-mixing contrast argument, so $\Theta_{\rm id}=\{\beta^\star\}\times[-4,4]^2$. Its diameter is $8\sqrt2$, its projected design has smallest positive singular value $0.6338$, and both chains mix in two steps.

We reuse the stationary sampling and estimation protocol with $R=4\sqrt6$, $q=4$, and $(\phi_{\rm set},\psi)$ for the linear-model policy fit (seed $20261226$). Calibration yields $C_{\rm freq}=233.22$ and $C_{\rm lin}=65.42$. For $\theta=(\beta,z)\in\widehat\Theta_\alpha$, its distance to $\Theta_{\rm id}$ is $\|\beta-\beta^\star\|_2$. We bound its maximum by branch-and-bound over the four $\beta$ coordinates: on a box with $l_i\leq t_i=\beta_i-\beta_i^\star\leq u_i$, use the affine bound $\sum_i t_i^2\leq\sum_i[(l_i+u_i)t_i-l_iu_i]$ and convex support problems for upper bounds, with feasible points for lower bounds. The reverse directed distance is the maximum over the four true vertices, bracketed using convex projections and support bounds. The combined Hausdorff bracket has width at most $0.005$ times its lower endpoint plus $10^{-9}$.

\subsection{Finite-Horizon Non-Stationary MFGs}
\label{append:finite-horizon-experiment}

\subsubsection{Point identification}
\label{append:fh-point-design}
Use the fast-mixing reward map $\phi$, $H=6$, $\Theta=[-4,4]^{24}$, and $\alpha_h=2\pi(h-1)/H$. The transition features and base destination profiles are
\begin{align*}
	\psi_{\rm f}(s,a,m)&=\tfrac14\left(\mathbf1_4+0.32B
	(c_1,c_2,0.75x_s+0.25\textstyle\sum_u x_um(u))^\top\right),\\
	\bar U_{j,s'}&=0.45/10+0.55\frac{\exp(\bar\ell_j(s'))}{\sum_u\exp(\bar\ell_j(u))},\\
	\bar\ell_j(s')&=0.50x_{s'}+1.65(B_{j,1}x_{s'}+B_{j,2}y_{s'})
	+0.80B_{j,3}\cos(2z_{s'}).
\end{align*}
The generating game is
\begin{equation*}
\begin{aligned}
	m_1(s)&=\tfrac1{10}(1+0.45x_s-0.25y_s),\\
	\theta_h^\star&=\theta^\star+
	(0.45\cos\alpha_h,0.30\sin\alpha_h,
	0.25\sin(\alpha_h+\pi/4),0.35\cos(2\alpha_h))^\top,\\
	U^\star_{h,j,s'}&=\bar U_{j,(s'-(h-1))\bmod10},\qquad
	P_h(s'\mid s,a,m)=\psi_{\rm f}(s,a,m)^\top U^\star_{h,:,s'}.
\end{aligned}
\end{equation*}
The fast-mixing contrast argument applies at each step, proving full joint projected rank. In this case, $\min_{h\in[H]}\lambda_{\min}(G_{h,\psi})$ and the minimum state-action probability over decision steps are $0.00642$ and $0.00295$, respectively.

\paragraph{Simulation protocol.}
The two fixed-horizon experiments use nested independent trajectories starting at $m_1$. We simulate sufficient statistics directly: at each step, conditional on current state counts, sample action and destination counts by multinomial draws with probabilities $\pi_h^\star(a\mid s)P_h(s'\mid s,a,m_h^\star)$, then propagate the destination totals. The point experiment uses $300$ replications (seed $20261203$) and stepwise linear fits with $R=8$, $q=4$. For generating and reconstructed equilibria, initialize the flow at $(m_1,\ldots,m_1)$ and alternate backward soft dynamic programming with forward population propagation until the maximum stepwise $\ell_1$ population change is at most $10^{-12}$. All fitted games converge within seven iterations, with Bellman and population consistency residuals at most $2.8\times10^{-15}$ and $10^{-12}$, respectively.

\subsubsection{Partial identification}
\label{append:fh-set-design}
Keep $H$, $\gamma$, $\eta$, and $\psi_{\rm f}$ from the point-identification model. Let $v_s=(x_s,y_s)^\top$, $g_s=\cos(2z_s)$, $\widetilde g_s=\sin(2z_s)$, $\tau=0.10$, and $W_{j,:}=0.22(B_{j,1},B_{j,2})$. Set
\begin{align*}
	m_1(s)&=\tfrac1{10}(1+2\tau g_s),\\
	U^{\rm set}_{h,j,s'}&=\tfrac1{10}(1+2W_{j,:}v_{s'}+2\tau(-1)^h g_{s'}
	+0.08\cos\alpha_h B_{j,3}\widetilde g_{s'}),\\
	P_h(s'\mid s,a,m)&=\psi_{\rm f}(s,a,m)^\top U^{\rm set}_{h,:,s'}.
\end{align*}
With $\zeta(m)=\min\{1,\max\{0,(g^\top m+\tau)/(2\tau)\}\}$, define
\[
\phi_{\rm set}(s,a,m)=\frac1{\sqrt2}\begin{pmatrix}
	\phi(s,a,m)\\
	(1-\zeta(m))v_s-\gamma\zeta(m)W^\top\psi_{\rm f}(s,a,m)
\end{pmatrix}.
\]
The true step parameters are $(\sqrt2\theta_h^\star,0,0)$, and the parameter domain is $$\Theta=\prod_{h=1}^6([-32,32]^4\times[-b_0,b_0]^2),$$ where $b_0=2/\sqrt3$. The destination moments give $\zeta(m_h^\star)=\mathbf1_{\{h\text{ odd}\}}$ and $\sum_{s'}P_h(s'\,|\,s,a,m)v_{s'}=W^\top\psi_{\rm f}(s,a,m)$. As before, the higher action contrasts identify the first 4 coefficients at each step, collected in $\beta$. For the remaining coefficients $u_h\in\mathbb R^2$, backward substitution from zero terminal value difference gives the constraints $u_{2k-1}=u_{2k}$, $k=1,2,3$: the even-step value shifts $v_s^\top u_{2k}/\sqrt2$ cancel the odd-step reward shifts precisely under these constraints, by independence of the two action contrasts in $W^\top\psi_{\rm f}$. Thus, in orthonormal coordinates $t_k=(u_{2k-1}+u_{2k})/\sqrt2$ and $\delta_k=(u_{2k-1}-u_{2k})/\sqrt2$, the identified set is
\[
\Theta_{\rm id}=\left\{(\beta^\star,t,\mathbf{0}_6):t\in\left[-\sqrt2 b_0,\sqrt2 b_0\right]^6\right\},
\]
with $64$ vertices and diameter $8$. The projected design has smallest positive singular value $0.245$. In this case, $\min_{h\in[H]}\lambda_{\min}(G_{h,\psi})$ and the minimum state-action probability are $0.00647$ and $0.00358$.

We reuse the point-identification first-stage models on $(\phi,\psi_{\rm f})$, constructing the projected residual with $\phi_{\rm set}$ over the full box $\Theta$ (seed $20261209$). Calibration yields $C_{\rm freq}=54.44$ and $C_{\rm lin}=16.97$. The squared distance from a feasible $(\beta,u)$ to the true set is $\|\beta-\beta^\star\|_2^2+\tfrac12\sum_{k=1}^3\|u_{2k-1}-u_{2k}\|_2^2$. Write $\widehat A=(A_\beta,C)$ and let $U$ contain the left singular vectors in the thin SVD of $A_\beta$. At fixed $u$, the residual ellipsoid in $\beta$ has center $A_\beta^\dagger(\widehat b-Cu)$ and squared radius in residual coordinates $r_N^2-\|(I-UU^\top)(\widehat b-Cu)\|_2^2$ when this is nonnegative. The $\beta$ box is inactive (the maximum coordinate bound over all fits is $7.86$). We use trust-region solves for feasible slices and branch-and-bound over $u$, with quadratic upper bounds obtained by eliminating $\beta$ at residual multipliers above $\sigma_{\min}(A_\beta)^{-2}$. On each subbox, we bound the quadratic by vertex evaluation if it is convex in each coordinate, or by a concave quadratic majorant otherwise. The reverse distance is bracketed by projections of the $64$ true vertices and support bounds. The target bracket width is $0.005$ times the lower endpoint plus $10^{-9}$, with at most $127$ outward search nodes per fit. The largest relative gap is $10.49\%$ for individual fits and $1.04\%$ for plotted means.

\subsubsection{Horizon sweep}
\label{append:fh-horizon-design}
Partition the states into $\mathcal S_+=\{0,\cdots,4\}$ and $\mathcal S_-=\{5,\cdots,9\}$, and the actions into $A_0=\{0,1,2\}$ and $A_1=\{3,4,5\}$. Let $h_0=\lfloor H/3\rfloor$, $\delta=0.0015$, $\varepsilon=0.015$. For action groups $(A_0,A_1)$, the probabilities of remaining in the current community are
\[
\begin{cases}
	(1-\delta,\delta),&h<h_0,\\
	(1/2+\varepsilon,1/2),&h=h_0,\\
	(1-\delta,1-\delta),&h>h_0.
\end{cases}
\]
Each community initially has mass $1/2$ and conditional distribution $w=(0.30,0.25,0.20,0.15,0.10)$. At step $h$, conditional destination probabilities within either community are proportional to $$w_j[1+0.08\cos(2\pi(h-1+j)/9)],\quad j=0,\cdots,4,$$ replacing $w$ by $(0.38,0.24,0.1775,0.125,0.0775)$ at $h=h_0-1$. The four transition features indicate the source community and action group.

Let $x(s)=\pm1$ on $\mathcal S_\pm$, and let $b_a$ denote row $a$ of
\[
\begin{pmatrix}0&0&0\\1&0&0\\-1&0&0\\0&1&0.5\\0&-1&0.5\\0&0&-1\end{pmatrix}.
\]
The reward map and parameter domain are
\[
\phi(s,a,m)=\frac13\begin{pmatrix}
	[1+0.3(m(\mathcal S_+)-1/2)]x(s)\mathbf1_{\{a\in A_1\}}\\
	0.90x(s)+0.80b_{a,1}\\b_{a,2}\\b_{a,3}
\end{pmatrix},\qquad \Theta=[-32,32]^{4H}.
\]
For $h>h_0$, set $\theta_h^\star=(0,19/3,0,0)^\top$; for $h\leq h_0$, set $\theta_h^\star=(t_h,0,0,0)^\top$, where
\[
\rho=\gamma(1-2\delta),\qquad G_{H,\gamma}=3.8\sum_{j=0}^{H-h_0-1}\rho^j,
\qquad t_{h_0}=3\gamma\varepsilon G_{H,\gamma},\qquad
t_h=2t_{h_0}\rho^{h_0-h}\quad(h<h_0).
\]
This yields uniform policies through $h_0$ and immediate-reward softmax policies thereafter, with mass $1/2$ in each community at equilibrium. Both discounts therefore generate the same trajectory law. The four within-state action contrasts are independent, implying full projected rank by backward substitution. At $H=30$, the smallest projected singular values are $0.185$ ($\gamma=0.8$) and $0.087$ ($\gamma=1$). The sensitivity to the reset perturbation is
\[
\left\|\frac{\partial\boldsymbol\theta^\star}{\partial\varepsilon}\right\|_2
=3\gamma G_{H,\gamma}\left(1+4\sum_{j=1}^{h_0-1}\rho^{2j}\right)^{1/2}.
\]
Over the tested horizons, this grows approximately as $H^{3/2}$ when $\gamma=1$, whereas both geometric sums are bounded for $\gamma=0.8$.

We use three independent sweeps of $300$ replications per horizon $H$ and discount $\gamma$ (seeds $20261222$, $20261223$, $20261224$), with separate datasets across discounts and paired estimators within datasets. We use entropy regularization $\eta=0.65$ and a ridge penalty of $\lambda=0.10$ in the stepwise transition sum-of-squares objective. The linear policy fits use $R=64$ and $q=4$. The horizon plot pools all $900$ replications and scales each $H^p$ reference by $1.15$ times the largest ratio of the upper empirical band endpoint to $H^p$ across estimators and horizons, with $p=1/2$ for $\gamma=0.8$ and $p=3/2$ for $\gamma=1$.

\end{document}